\documentclass[10pt,twocolumn,letterpaper]{article}

\usepackage[pagenumbers]{cvpr}   % Fast draft mode (skips heavy lineno passes)

\usepackage{url}

\usepackage{xspace}
\usepackage{booktabs}
\usepackage{multirow}
\usepackage{array}
\usepackage{float}
\usepackage{threeparttable}
\usepackage{siunitx}
\usepackage{adjustbox}
\usepackage{capt-of}

\usepackage{amsmath}
\usepackage{amssymb}
\usepackage{bm}
\usepackage{graphicx}
\usepackage{caption}
\usepackage{cuted}
\usepackage{pifont}

\newcommand{\nebula}{\textsc{Nebula}\xspace}

\usepackage{xcolor}
\usepackage{comment}
\usepackage{etoolbox}
\usepackage{placeins}

\newtoggle{showMK}
\newtoggle{showMNK}
\toggletrue{showMK}
\toggletrue{showMNK}
\iftoggle{showMK}
    {\newcommand{\MK}[1]{\textcolor{blue}{#1}}}
    {\newcommand{\MK}[1]{}}

\iftoggle{showMNK}
    {\newcommand{\MNK}[1]{\textcolor{teal}{#1}}}
    {\newcommand{\MNK}[1]{}}
\DeclareCaptionFont{MKcaption}{\color{blue}}
\DeclareCaptionFont{MNKcaption}{\color{teal}}
\iftoggle{showMK}
{
    
}
{
    \excludecomment{MKsection}
}
\iftoggle{showMNK}
{
    
}
{
    \excludecomment{MNKsection}
}
\newcommand{\currentReviewColor}{}

\AtBeginEnvironment{table}{\ifdefempty{\currentReviewColor}{}{\color{\currentReviewColor}}}
\AtBeginEnvironment{table*}{\ifdefempty{\currentReviewColor}{}{\color{\currentReviewColor}}}
\AtBeginEnvironment{tabular}{\ifdefempty{\currentReviewColor}{}{\color{\currentReviewColor}}}
\AtBeginEnvironment{tabular*}{\ifdefempty{\currentReviewColor}{}{\color{\currentReviewColor}}}
\definecolor{cvprblue}{rgb}{0.21,0.49,0.74}
\usepackage[pagebackref,breaklinks,colorlinks,allcolors=cvprblue]{hyperref}
\usepackage[table]{xcolor}

\def\confName{CVPR}
\def\confYear{2027}

\title{\nebula: A Spherical Representation for Panoramic Depth Estimation}
\author{
\begin{tabular}{ccc}
Jerome Quenum %\thanks{Corresponding author: jerome.quenum@nebius.com}
&
David Eigen
&
Michael Gormish
\end{tabular}
\\[1em]
\makebox[\textwidth][c]{Nebius, Inc.}
\vspace{-4em}
}

\begin{document}
\raggedbottom
\maketitle

\begin{strip}
    \centering
    \includegraphics[width=\textwidth]{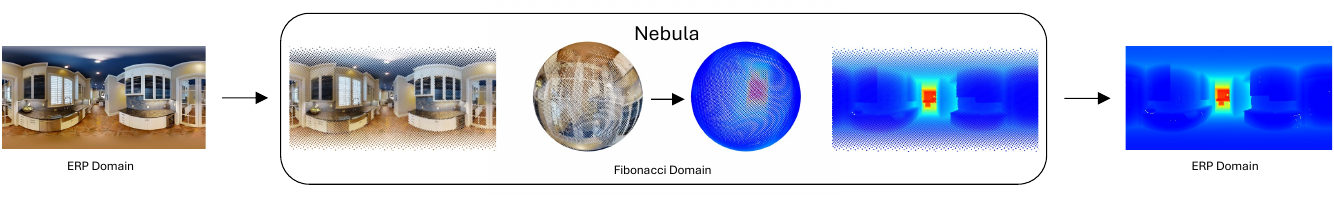}
    \captionsetup{hypcap=false}
    \captionof{figure}{\nebula samples panoramic RGB observations onto a Fibonacci sphere and predicts metric depth directly at the spherical points. }

    \label{fig:teaser}
\end{strip}

% ======================================================================
% ABSTRACT
% ======================================================================

\begin{abstract}
\label{abstract}

We present \textbf{\nebula}, a points-to-points (P2P) monocular depth estimator for panoramas that represents and processes the scene as a point cloud on the unit sphere rather than as a distorted 2D image. Unlike conventional models operating directly on equirectangular images, which must account for severe projection distortion near the poles, or tangent-projection approaches that require processing and reconciling multiple projected views, \nebula lifts image pixels onto a Fibonacci sphere lattice and predicts per-point depth directly on the sphere, without intermediate 2D reprojection. A hierarchical spherical \textit{slot convolution} network captures local geometry through learned stencil convolutions over spherical neighborhoods and subsequently aggregates global scene context through a compact, face-partitioned bottleneck. We train \nebula from random initialization with native metric-depth supervision using only the target dataset, without external images, pretrained backbones, or depth teachers. We evaluate on Stanford 2D-3D-S, Matterport3D, and Structured3D, with parameter-matched U-Net and ViT controls and protocol-specific comparisons to non-foundation panoramic methods. Beyond depth estimation, we investigate per-point aleatoric uncertainty through a heteroscedastic negative log-likelihood objective and epistemic uncertainty through Monte Carlo dropout. On Stanford 2D-3D-S, Matterport3D, and Structured3D, \nebula achieves $\mathrm{\textit{AbsRel}}=\textit{0.1404}$, $\text{0.1387}$, and $\textit{0.0363}$, respectively, in the Fibonacci domain. On Stanford 2D-3D-S, retaining the $\textit{50\%}$ of points with lowest epistemic uncertainty reduces AbsRel from $\textit{0.1404}$ to $\textit{0.1116}$.

\enlargethispage{2\baselineskip}

\par\vspace{0.3em}
\noindent\rule{0.45\columnwidth}{0.4pt}

\vspace{0.2em}
\noindent{\normalfont\footnotesize
Corresponding author: jerome.quenum@nebius.com
}

\end{abstract}

% ======================================================================
% INTRODUCTION
% ======================================================================

\section{Introduction}
\label{introduction}

$360^\circ$ panoramic cameras are increasingly used in robotics, indoor mapping, virtual and augmented reality, and autonomous systems, where recovering scene geometry over the full field of view is essential (Figure~\ref{fig:teaser}). Equirectangular projection (ERP) provides a convenient representation of the entire viewing sphere as a single image, but does so at the cost of substantial spatial distortion. In particular, the mapping from the sphere to a rectangular pixel grid is highly non-uniform, causing regions near the poles to be increasingly stretched relative to those near the equator. Consequently, convolutional architectures developed for perspective images do not transfer naturally to panoramic input. Existing approaches typically address this mismatch by operating directly on the distorted ERP grid, decomposing the panorama into multiple complementary, perspective or tangent views \citep{wang2020bifuse, wang2022bifuse++, jiang2021unifuse}, or introducing projection-aware operators and spherical kernels \citep {coors2018spherenet}.

We take a different approach. Rather than designing an image architecture that compensates for equirectangular distortion, we remove the equirectangular grid from the model representation altogether. We represent a panorama as a set of $N$ points distributed over the unit sphere using a Fibonacci lattice, which provides approximately uniform sampling with respect to solid angle~\citep{gonzalez2010measurement}. RGB values are sampled from the corresponding ERP locations and associated with these spherical points. Importantly, the absolute spherical coordinates are used to construct the sampling geometry and neighborhoods, but are not provided as per-point input features to the local encoder. The resulting model therefore learns from appearance and relative spherical neighborhoods, with absolute spherical position introduced only at the coarse face-global bottleneck.

Building on this representation, we introduce \nebula, a hierarchical spherical \emph{slot convolution} network that predicts metric depth directly at the sampled sphere points. For each point, neighboring samples are assigned to a fixed set of $S$ ordered spherical slots, defining a consistent local stencil over the sphere. A learned operator aggregates features across these slots before progressively combining local and global context through a compact hierarchical architecture. Unlike conventional image convolutions, the resulting operator is not tied to a rectangular pixel lattice, as commonly used in rectilinear images; unlike tangent-view methods, it does not require projecting the panorama into a collection of perspective images during inference. Depth is predicted directly on the spherical representation.

This formulation provides several useful properties. Because Fibonacci sampling is approximately uniform in solid angle, the network operates over a substantially more uniform spatial representation than the ERP pixel grid. Moreover, the learned operators are defined over local spherical neighborhoods rather than fixed image dimensions or resolution-specific positional-embedding tables. The same canonical points and topology are retained across training, validation, and testing, including masked-reconstruction when used. The same representation also provides a natural domain for point-wise uncertainty estimation.

%Learning a general spherical representation, however, is constrained by the limited availability of large-scale panoramic datasets with metric depth annotations. Compared with perspective imagery, relatively few $360^\circ$ datasets provide dense, high-quality metric depth, and individual datasets often cover narrow scene distributions. Our primary experiments train \nebula from random initialization on each target dataset's native metric depth, without importing external images, pretrained weights, or teacher-generated depth. In a separate Stanford 2D-3D-S study, we examine square and spherical masked RGB reconstruction as initialization strategies using only the target training images. These pretraining experiments are reported as  ablations, separately from supervised training from scratch (Appendix~\ref{sec:appendix_ablation_pretraining}).

% For uncertainty evaluation, we freeze the backbone and depth head of the validation-selected models trained without masked pretraining and fit only a per-point uncertainty head. Reported optimization pitfalls in heteroscedastic regression motivate this separation~\citep{seitzer2022pitfalls}. We compare a Gaussian negative log-likelihood objective with an objective based on the corresponding depth-training loss. We estimate epistemic uncertainty using Monte Carlo dropout while keeping normalization statistics fixed. The training and evaluation protocol is defined in Section~\ref{sec:experiments_setup}.

Taken together, this work introduces a points-to-points formulation of monocular panoramic depth estimation in which both the input representation and output predictions reside directly on the sphere. \nebula combines a hierarchical spherical slot-convolution architecture with direct native-depth training and per-point aleatoric and epistemic uncertainty estimation. We evaluate these design choices through ablations of spherical neighborhood size, hierarchical pooling, positional encoding, and training objectives (Section~\ref{sec:experiments_ablations}), and benchmark the resulting model on Stanford 2D-3D-S, Matterport3D, and Structured3D using native GT supervision. We use parameter-matched U-Net and ViT models as architectural controls, with test accuracy evaluated at the same Fibonacci points and on the ERP grid. Published panoramic depth results are presented separately with their source evaluation protocols in Appendix~\ref{sec:appendix_benchmarks}.

\section{Related Work}
\label{sec:related_work}

\paragraph{Monocular depth estimation.}
Perspective depth estimation has moved from supervised CNNs~\citep{eigen2014depth, laina2016deeper} to mixed-dataset relative-depth models~\citep{ranftl2020towards}, transformer decoders~\citep{ranftl2021vision}, and metric extensions~\citep{bhat2023zoedepth, yin2023metric3d}. Foundation models such as Depth Anything~\citep{yang2024depth, yang2024depthv2, cao2025panda, li20252,lin2026depth} show that large-scale pseudo-labeled data drives robustness.  Most of these, however, are trained with rectangular arrays for use with perspective cameras, while our method uses a spherical representation specific to $360^\circ$ panoramas.
%Our setting is complementary, since we train from scratch on each dataset's native labels, so differences in accuracy reflect the representation rather than pretraining scale.

\paragraph{Panoramic depth estimation.}
Most panoramic methods keep the ERP image as the working representation and adapt image architectures to its distortion, using distortion-aware kernels~\citep{zioulis2018omnidepth}, horizontal-structure aggregation~\citep{sun2021hohonet, pintore2021slicenet}, or fusion of ERP with cubemap views~\citep{wang2020bifuse, wang2022bifuse++, jiang2021unifuse}. Tangent-view methods process locally perspective patches and then reconcile them~\citep{shen2022panoformer, li2022omnifusion, li2021panodepth}, which adds per-view processing and fusion at inference. Others add transformer context, frequency-domain processing, semantic or normal cues, or spherical CRFs~\citep{yun2022improving, junayed2022himode, berenguel2023fredsnet, mohadikar2025sn360, cao2024monocular}. Recent work adapts large pretrained perspective models with pseudo-labeled panoramas~\citep{cao2025panda, li20252, lin2026depth}. All of these still predict on an ERP or projected grid. \nebula removes ERP from the learned representation, instead processing Fibonacci points sampled directly on the sphere.

\paragraph{Learning on the sphere and on point sets.}
Spherical CNNs define convolution through spherical harmonics or $\mathrm{SO}(3)$ correlation~\citep{cohen2018spherical, esteves2023scaling}, which gives equivariance but is costly at high resolution. Distortion-aware ERP filters~\citep{su2017learning} keep the image grid, and graph methods operate on a discretized sphere~\citep{defferrard2020deepsphere}. SphereUFormer~\citep{benny2025sphereuformer} applies local attention over an icosphere hierarchy. Fibonacci lattices give near-uniform spherical sampling~\citep{gonzalez2010measurement} and have been used for intermediate context inside ERP depth networks~\citep{shen2026fsg}. General point networks aggregate over unordered or learned neighborhoods~\citep{qi2017pointnet, qi2017pointnet++, wang2019dynamic, thomas2019kpconv, zhao2021point} but do not exploit the fact that panoramic samples lie on a known manifold. \nebula uses Fibonacci points as both input and output domain and gives every neighborhood a fixed, ordered set of directional slots, so one learned stencil is shared across the sphere without spectral transforms, graph construction, or per-image neighbor search.

\paragraph{Predictive uncertainty.}
Predictive uncertainty is commonly split into aleatoric and epistemic components, and \citet{kendall2017uncertainties} combine heteroscedastic regression with MC dropout~\citep{gal2016dropout} for dense tasks including depth. Fitting a variance head jointly with the predictor can be unstable~\citep{seitzer2022pitfalls}. To our knowledge, uncertainty is rarely evaluated in panoramic depth work. A per-point output domain lets us study both components directly on the sphere as selective-prediction signals. Extended related work is in Appendix~\ref{sec:appendix_related_work}.
% ======================================================================
% PROPOSED METHOD
% ======================================================================

\section{Proposed Method}
\label{sec:proposed_method}

% ----------------------------------------------------------------------
% ARCHITECTURE OVERVIEW
% ----------------------------------------------------------------------

\subsection{Architecture Overview}
\label{sec:proposed_method_architecture_overview}

\begin{figure*}[ht]
    \centering
    \makebox[\linewidth][c]{%
        \includegraphics[width=6.in,
        height=\linewidth,
        % keepaspectratio]{figures/main_paper/architecture/proposed_method_architecture_overview_figure.png}%
        keepaspectratio]{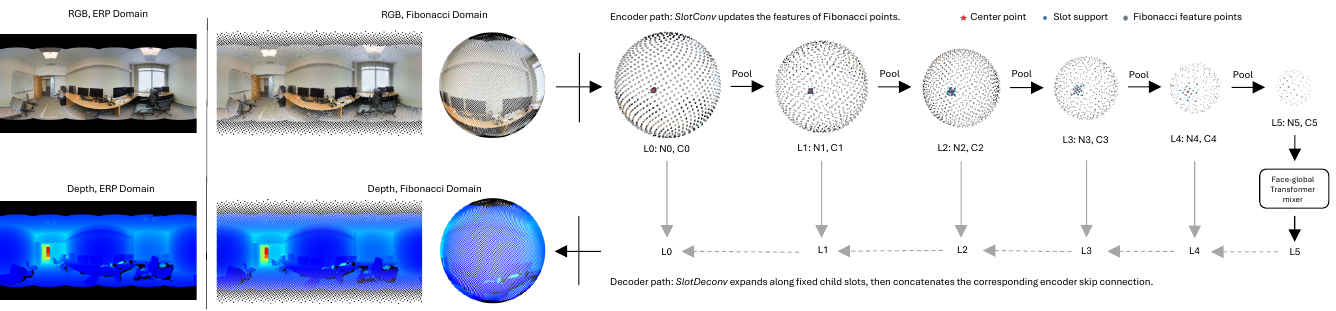}%
    }
    \caption{
    Overview of \nebula. RGB observations from an equirectangular panorama
    are sampled onto a Fibonacci sphere and processed through a
    hierarchical spherical encoder--decoder. The architecture diagram
    illustrates $2^{14}$ points for visualization purposes while the main
    model operates on $2^{17}$ points (131,072 points). \textit{Slot Convolutions} operate over deterministic neighborhoods, resolution is reduced by \textit{child-slot pooling}, and a compact transformer exchanges global information among $K=32$ truncated-icosahedron regions. The decoder reverses the hierarchy through  \textit{Slot Deconvolution} and predicts metric depth and uncertainty directly at the Fibonacci samples.
    }
    \label{fig:proposed_method_architecture_overview_figure}
\end{figure*}

Given a $360^\circ$ image, \nebula samples RGB observations onto a
near-uniform Fibonacci lattice on the unit sphere and predicts depth directly
at these spherical points as shown in Figure~\ref{fig:proposed_method_architecture_overview_figure}.
The resulting point set is processed by a hierarchical encoder--decoder built from spherical \textit{Slot Convolutions} or \textit{SlotConv},
our local operator for fixed directional neighborhoods on the sphere.
Resolution is reduced through progressively coarser Fibonacci lattices 
using \textit{SlotConv} followed by child-slot pooling and recovered through \textit{Slot Deconvolution}, with encoder skip connections. At the coarsest level, a compact transformer exchanges global information among $K=32$ spherical regions corresponding to the faces of a
truncated icosahedron. The final high-resolution spherical representation is
mapped directly to metric depth and predictive uncertainty.

Importantly, absolute spherical coordinates are not provided as per-point
input features. Geometry determines sampling locations, neighborhood topology,
hierarchical correspondences, and slot assignments, while the
learned local feature stream contains appearance features only. Absolute
spherical position is introduced only at the coarse face-global bottleneck.
Thus, local processing remains point-native while global reasoning retains
access to spherical position.

% ----------------------------------------------------------------------
% SPHERICAL POINT REPRESENTATION
% ----------------------------------------------------------------------

\subsection{Fibonacci Lattice Point Representation}
\label{sec:proposed_method_fibonacci_lattice_point_representation}

\begin{figure*}[ht]
    \centering
    \makebox[\linewidth][c]{%
        \includegraphics[width=\linewidth]{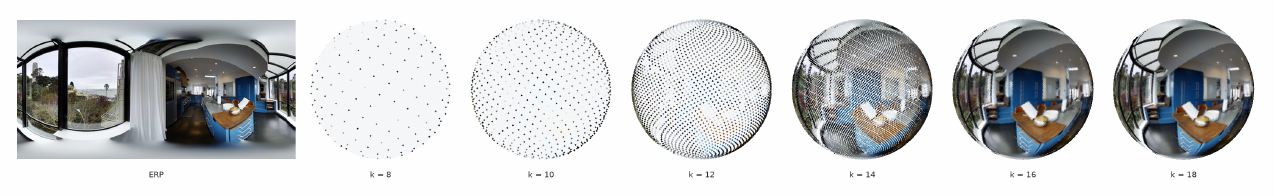}%
    }
    \caption{
    Equirectangular RGB panorama (ERP) and its point-native spherical
    resampling at multiple Fibonacci domain resolutions. The first column shows the $256\times512$ ERP image. The remaining columns show RGB values sampled
    on the unit sphere using $2^k$ Fibonacci points for
    $k\in\{8,10,12,14,16,18\}$.
    }
    \label{fig:proposed_method_fibonacci_lattice_point_representation}
\end{figure*}

Let
$\mathbf{I}\in\mathbb{R}^{H\times W\times3}$
denote an equirectangular panorama. Rather than processing $\mathbf{I}$ on its
latitude--longitude grid, we resample the observation onto $N$ directions on
the unit sphere using a Fibonacci lattice. For
$i\in\{0,\ldots,N-1\}$, we define
\begin{equation}
\begin{aligned}
y_i &= 1-\frac{2i}{N-1},
&\qquad r_i &= \sqrt{1-y_i^2},\\
\theta_i &= i\phi_{\mathrm{g}},
&\qquad \phi_{\mathrm{g}} &= \pi(3-\sqrt{5}).
\end{aligned}
\label{eq:fibonacci_parameters}
\end{equation}
and
\begin{equation}
\mathbf{p}_i
=
\begin{bmatrix}
r_i\cos\theta_i &
y_i &
r_i\sin\theta_i
\end{bmatrix}^{\top}
\in
\mathbb{S}^{2}.
\label{eq:fibonacci_point}
\end{equation}

Writing
$\mathbf{p}_i=(x_i,y_i,z_i)$,
the corresponding normalized ERP sampling coordinates are

\begin{equation}
u_i
=
\frac{\operatorname{atan2}(x_i,z_i)}{2\pi}
+
\frac{1}{2},
\qquad
v_i
=
\frac{\arcsin(y_i)}{\pi}
+
\frac{1}{2}.
\label{eq:erp_mapping}
\end{equation}

RGB values are sampled at $(u_i,v_i)$ to obtain $\mathbf{f}_i$ such that
$\mathbf{f}_i=[R_i,G_i,B_i]^{\top}\in\mathbb{R}^{3}$, giving
\begin{equation}
\mathbf{X}_0
=
\left\{
\mathbf{f}_i
\right\}_{i=0}^{N-1}.
\label{eq:initial_spherical_representation}
\end{equation}
Absolute Cartesian and angular coordinates determine the ERP sampling locations and the fixed
geometric topology used by subsequent layers, while the initial learned
per-point feature is the sampled RGB observation. Figure~\ref{fig:proposed_method_fibonacci_lattice_point_representation}
illustrates the resulting point-native representation at multiple Fibonacci
sampling resolutions. Additional details on the Fibonacci sampling geometry
and ERP coordinate convention are provided in
Appendix~\ref{sec:appendix_spherical_geometry} and
Appendix~\ref{sec:appendix_erp_sampling}, respectively. The canonical point coordinates, ordering, and hierarchical assignments remain fixed across training, validation, and testing, including RGB reconstruction when used.

% ----------------------------------------------------------------------
% SLOT CONVOLUTION AND DECONVOLUTION
% ----------------------------------------------------------------------

\subsection{Slot Convolution and Deconvolution}
\label{sec:proposed_method_slotconv}

The central local operator in \nebula is the \textit{Slot Convolution} or \textit{SlotConv}. Conventional image convolution associates learned parameters with fixed offsets on a Cartesian grid. We instead associate learned parameters with fixed \emph{directions} around each point on the sphere.

For every center point
$\mathbf{p}_{\text{center}}\in\mathbb{S}^{2}$, we construct a deterministic
local east--north tangent reference frame relative to the global north direction. Each
slot $s$ specifies a fixed local offset $(\Delta e_s,\Delta n_s)$. Defining
the tangent displacement as
\[
\mathbf{t}_s
=
\Delta e_s\,
\mathbf{p}_{\text{local east}}
+
\Delta n_s\,
\mathbf{p}_{\text{local north}},
\]
we use the level-dependent characteristic spacing
$\delta_\ell\approx\sqrt{4\pi/N_\ell}$ and set
$\alpha_s=\delta_\ell\|\mathbf{t}_s\|_2$. For non-center slots,
$\hat{\mathbf{t}}_s=\mathbf{t}_s/\|\mathbf{t}_s\|_2$, giving the continuous
spherical target
\begin{equation}
\mathbf{p}_{\text{target},s}
=
\mathbf{p}_{\text{center}}
\cos\alpha_s
+
\hat{\mathbf{t}}_s
\sin\alpha_s.
\label{eq:proposed_method_slot_target}
\end{equation}

Note that initial RGB and depth values at Fibonacci points are obtained by
sampling from the ERP image, with the sampler documented in Appendix~\ref{sec:appendix_erp_sampling}. For the slot topology discussed here, each slot corresponds to a
continuous target 
$\mathbf{p}_{\text{target},s}$
on the sphere. Because 
the Fibonacci lattice is discrete, this continuous slot target generally does not 
always coincide exactly with a sample. For each placement of the center, each slot is assigned to a nearby Fibonacci
point while enforcing uniqueness among the slots.
The topology is deterministic, image-independent, and precomputed once; the
forward pass therefore requires only indexed feature gathering and fixed-order
slot mixing. Our current model uses $S=16$ slots. The complete tangent reference 
frame construction, pole handling, slot offsets, and discrete assignment procedure are provided in
Appendix~\ref{sec:appendix_slot_topology}.

At hierarchy level $\ell$, let
$
\mathbf{X}_{\ell}
\in
\mathbb{R}^{B\times N_{\ell}\times C_{\mathrm{in}}},
$
where $N_{\ell}$ is the number of Fibonacci points at level $\ell$. Let
$\mathcal{N}_{\ell}(i,s)$ denote the neighboring point assigned to slot
$s$ of spherical center point $i$ in $\mathbf{X}_{\ell}$. Each slot has a learned channel-mixing matrix
$\mathbf{W}_{\ell,s}\in\mathbb{R}^{C_{\mathrm{in}}\times C_{\mathrm{out}}}$.
The directional neighborhood is transformed and aggregated as
\begin{equation}
\mathbf{y}_i
=
\sum_{s=0}^{S-1}
\mathbf{x}_{\mathcal{N}_{\ell}(i,s)}
\mathbf{W}_{\ell,s}.
\label{eq:proposed_method_slotconv}
\end{equation}
In the network block, the \textit{Slot Convolution} is followed by normalization and a pointwise nonlinearity;
the block applies two such \textit{Slot Convolution} layers in sequence. We expand on \textit{Slot Deconvolution} in
  Appendix~\ref{sec:appendix_slot_deconvolution}. The complete
  per-level channel configuration, number of \textit{Slot Convolution} blocks,
  normalization, activation, and encoder--decoder layout are provided in
  Appendix~\ref{sec:appendix_method_architecture}.

The operator therefore associates a distinct learned channel transformation
with each fixed spherical direction. Slot-specific matrices determine how
features arriving from each local spherical direction are mixed into the output
feature. Unlike a $k$-nearest-neighbor point operator, the neighborhood ordering
is fixed and geometrically meaningful; unlike image convolution, the stencil is
defined directly on the sphere rather than on a rectangular image grid.

% ----------------------------------------------------------------------
% HIERARCHICAL SPHERICAL ENCODER--DECODER
% ----------------------------------------------------------------------

\subsection{Hierarchical Spherical Encoder--Decoder}
\label{sec:proposed_method_fibonacci_hierarchy}

To aggregate information over progressively larger spherical regions,
\nebula constructs a deterministic hierarchy of coarser Fibonacci lattices.
Let $N_{\ell}$ denote the number of Fibonacci samples at hierarchy level $\ell$.
The current model uses downsampling factor $F=4$ at each encoder transition,
\begin{equation}
N_{\ell+1}
=
\left\lceil
\frac{N_{\ell}}{F}
\right\rceil.
\label{eq:proposed_method_hierarchy_size}
\end{equation}

Each coarser level is a newly constructed Fibonacci lattice rather than a
subset of retained fine points. Fixed fine-to-coarse correspondences are
precomputed using spherical proximity under a balanced parent-capacity
constraint. The complete assignment procedure is given in
Appendix~\ref{sec:appendix_hierarchy_topology}.

Before spatial reduction, each fine-scale feature is locally stabilized using
the same fixed $S=16$ local spherical slot neighborhood used by the local
operator in our final model. Let $\mathbf{x}_{\text{local max},i}$ denote the channel-wise maximum
over the valid local slot neighbors of point $i$. We use the residual-max
prefilter
\begin{equation}
\mathbf{x}_{\text{prefiltered},i}
=
\frac{1}{2}
\mathbf{x}_i
+
\frac{1}{2}
\mathbf{x}_{\text{local max},i}.
\label{eq:proposed_method_residual_max}
\end{equation}

We then apply a learned 4:1 pooling operator using an MLP: Each fine child receives a deterministic child-slot index $k_c\in\{0,1,2,3\}$ according to its position in the coarse parent's canonical tangent frame; the four per-slot feature summaries are concatenated and transformed by a learned pooling MLP to produce the coarse feature (full formulation in Appendix~\ref{sec:appendix_hierarchy_topology}). Spatial reduction therefore preserves coarse directional structure rather than collapsing all children through unordered pooling; parent assignments and child-slot labels are fixed and image-independent, and only the pooling MLP is learned.

The decoder reverses the same fixed hierarchy. Let
$\operatorname{parent}_{\ell}(i)$ and
$\operatorname{childslot}_{\ell}(i)\in\{0,1,2,3\}$ denote the precomputed
coarse parent and child slot of fine point $i$. The reconstructed
fine representation is

\begin{equation}
\mathbf{u}_{\text{fine},i}
=
\mathbf{x}_{\operatorname{parent}_{\ell}(i)}
\mathbf{U}_{\ell,\operatorname{childslot}_{\ell}(i)}
+
\mathbf{b}_{\ell}.
\label{eq:proposed_method_slotdeconv}
\end{equation}
Children of the same coarse point therefore receive the same parent feature
but apply different learned projections according to spherical direction. The
upsampled representation is concatenated with the corresponding encoder skip
feature and processed by \textit{Slot Convolutions}. No learned multi-parent
interpolation or intermediate ERP feature map is used.

The complete balanced parent assignment, child-slot construction,
and pooling implementation are provided in
Appendix~\ref{sec:appendix_hierarchy_topology}. Additional implementation
details for  \textit{Slot Deconvolution} are provided in
Appendix~\ref{sec:appendix_slot_deconvolution}.

% ----------------------------------------------------------------------
% FACE-GLOBAL CONTEXT
% ----------------------------------------------------------------------

\subsection{Face-Global Context}
\label{sec:proposed_method_global_bottleneck}

Local processing through the hierarchy progressively enlarges the receptive
field, while explicit global interaction is introduced only at the coarsest
representation. At the global level, the spherical canvas is partitioned into $K=32$
truncated-icosahedron regions. Let $\mathcal{F}_k$ denote the coarsest-level points used for feature aggregation within face $k$.

We construct one face summary per
region by mean pooling,
\begin{equation}
\mathbf{h}_{\text{face},k}
=
\frac{1}{|\mathcal{F}_k|}
\sum_{i\in\mathcal{F}_k}
\mathbf{x}_i.
\label{eq:proposed_method_face_summary}
\end{equation}

% $\mathbf{c}_{\text{face},k}=\nobreak(x_k,y_k,z_k,\allowbreak\rho_k,\theta_k,\phi_k)$
We also construct a coordinate summary $\mathbf{c}_{\text{face},k}=(x_k,y_k,z_k,\rho_k,\theta_k,\phi_k)$ by component-wise averaging the point-coordinate representations within each face. This summary provides the geometric information used for positional encoding in the coarse-level transformer.

Only these 32 face tokens are processed by the three-layer global
transformer, providing full-sphere communication without applying
quadratic attention over the complete high-resolution spherical point
set. The difference between the transformer output and its input face
tokens is scaled element-wise by a learned channel vector shared across
faces, then broadcast and added to the corresponding bottleneck point
features.

%The transformed face-token
%residual is broadcast back to every valid bottleneck point in the
%corresponding face,
%The global module thus updates the point representation
%without replacing the fixed spherical hierarchy.

Absolute spherical position is introduced only at this bottleneck, using the centroid-derived face angles $(\widetilde{\theta}_k, \widetilde{\phi}_k)$, which are recomputed from the mean Cartesian coordinates $(x_k,y_k,z_k)$ contained in $\mathbf{c}_{\text{face},k}$. These angles are then encoded using eight sinusoidal frequencies, linearly projected, and added to the corresponding face token (see Appendix~\ref{sec:appendix_global_attention} for the full definition).

Global attention additionally incorporates a learned pairwise spherical bias. For each ordered face pair $(i,j)$, we compute the coordinate difference, wrapping its azimuthal component to $[-\pi, \pi]$, before computing the norm below. We define
\begin{equation}
\mathbf{r}_{\text{face},ij}
=
\mathrm{concat}\left(
\mathbf{c}_{\text{face},i}
-
\mathbf{c}_{\text{face},j}
,~
%\;\middle\|\;
\left\|
\mathbf{c}_{\text{face},i}
-
\mathbf{c}_{\text{face},j}
\right\|_2
\right).
\label{eq:proposed_method_relative_face_feature}
\end{equation}

A two-layer MLP maps $\mathbf{r}_{\text{face},ij}$ to one additive bias per attention head.
Complete positional-encoding, attention-bias, and transformer details are
provided in Appendix~\ref{sec:appendix_global_attention}.

% ----------------------------------------------------------------------
% DEPTH AND UNCERTAINTY
% ----------------------------------------------------------------------

\subsection{Depth and Uncertainty Prediction}
\label{sec:proposed_method_prediction_heads}

Let
$\mathbf{h}_{\text{final},i}\in\mathbb{R}^{C_0}$
denote the final decoder feature at spherical point $i$. The depth head
predicts scalar logit $z_{\text{depth},i}$ and constrains metric depth to the
configured interval $[d_{\min},d_{\max}]$,
\begin{equation}
\hat d_i
=
d_{\min}
+
\left(
d_{\max}-d_{\min}
\right)
\sigma
\left(
z_{\text{depth},i}
\right),
\label{eq:proposed_method_depth_head}
\end{equation}
where $\sigma(\cdot)$ denotes the sigmoid function.

% Our metric-depth objective uses dataset-specific loss combinations.
% For Structured3D and Matterport3D, we use
% %
% \begin{equation}
% \mathcal{L}_{\mathrm{depth}}
% =
% \mathcal{L}_{\mathrm{Charb}}
% +
% 0.1\,\mathcal{L}_{\mathrm{edge}},
% \label{eq:proposed_method_depth_objective}
% \end{equation}
% %
% where $\mathcal{L}_{\mathrm{Charb}}$ is the pointwise Charbonnier
% depth loss with $\epsilon=10^{-3}$~m, and
% $\mathcal{L}_{\mathrm{edge}}$ is the balanced signed-log
% spherical neighbor-edge term.

% For Stanford 2D-3D-S, we disable the edge loss and instead use
% %
% \begin{equation}
% \mathcal{L}_{\mathrm{depth}}
% =
% \mathcal{L}_{\mathrm{Charb}}
% +
% 0.1\,\mathcal{L}_{\mathrm{gvar}}
% +
% 0.05\,\mathcal{L}_{\mathrm{rotc}},
% \label{eq:proposed_method_depth_objective_stanford}
% \end{equation}
% %
% where $\mathcal{L}_{\mathrm{gvar}}$ matches local predicted
% and target depth variance over spherical neighborhoods,
% and $\mathcal{L}_{\mathrm{rotc}}$ encourages consistency
% under small rotations by resampling RGB observations and
% detached predictions onto the same canonical points.

% Complete definitions and implementation details are provided in
% Appendix~\ref{sec:appendix_depth_objective}.

Our loss is a combination of Charbonnier and edge losses,
\begin{equation}
\begin{aligned}
\mathcal{L}_{\mathrm{depth}}
&=\mathcal{L}_{\mathrm{Charb}}+0.1\mathcal{L}_{\mathrm{edge}}.
%\mathcal{L}_{\mathrm{depth}}^{\mathrm{Stanford}}
%&=\mathcal{L}_{\mathrm{Charb}}+0.1\mathcal{L}_{\mathrm{gvar}} +0.05\mathcal{L}_{\mathrm{rotc}}.
\end{aligned}
\label{eq:proposed_method_depth_objective}
\end{equation}
%
%Here S3D and MP denote Structured3D and Matterport3D, respectively.
$\mathcal{L}_{\mathrm{Charb}}$ is the pointwise Charbonnier depth loss with
$\epsilon=10^{-3}$~m, and $\mathcal{L}_{\mathrm{edge}}$ is the balanced signed-log
spherical neighbor-edge term.

For Structured3D and Matterport3D, we use this loss exactly.  For Stanford 2D-3D-S, because of its small size, we replace the edge term with two auxiliary losses, $0.1\,L_{\mathrm{gvar}} + 0.05\,L_{\mathrm{rotc}}$: $L_{\mathrm{gvar}}$ matches local predicted and target depth variance over spherical neighborhoods, and $L_{\mathrm{rotc}}$ enforces consistency under small rotations by resampling RGB observations and detached predictions onto the same canonical points. Complete definitions and implementation details are provided in Appendix~\ref{sec:appendix_depth_objective}.

% For Stanford 2D-3D-S, because of its small size we also apply two auxiliary losses with 0.1 weight:
% $\mathcal{L}_{\mathrm{gvar}}$ matches local
% predicted and target depth variance over spherical neighborhoods; and
% $\mathcal{L}_{\mathrm{rotc}}$ enforces consistency under small
% rotations by resampling RGB observations and detached predictions onto the
% same canonical points.
% Complete definitions and implementation details are provided in
% Appendix~\ref{sec:appendix_depth_objective}.

Following heteroscedastic regression~\citep{kendall2017uncertainties},
a separate head predicts per-point log variance
\begin{equation}
s_{\mathrm{alea},i}=\log\sigma_{\mathrm{alea},i}^{2}.
\label{eq:proposed_method_log_variance}
\end{equation}
After metric-depth training, we freeze the backbone, depth predictor,
and normalization statistics and fit only this head using Gaussian
negative log-likelihood. Here, $N_{\mathrm{valid}}$ counts the locations in a panorama retained by the depth-target validity mask. The calibration objective, up to an additive constant, is

\begin{equation}
\mathcal L_{\mathrm{unc}}
=\frac{1}{N_{\mathrm{valid}}}
\sum_{i=1}^{N_{\mathrm{valid}}}
\left[
\frac{1}{2}\exp(-s_{\mathrm{alea},i})\rho_{\mathrm{depth},i}
+\frac{1}{2}s_{\mathrm{alea},i}
\right],
\label{eq:proposed_method_heteroscedastic}
\end{equation}
where $\rho_{\mathrm{depth},i}=(\hat d_i-d_i)^2$ is the squared residual
of the fixed predictor. The objective is averaged over panoramas.
This Gaussian residual model is distinct from the robust loss used to
train depth; its variance is measured in squared metric-depth units.

At inference time, epistemic uncertainty is estimated using
$T=10$ MC-dropout passes~\citep{gal2016dropout,kendall2017uncertainties},
with normalization statistics fixed. We compute variance across these
predictions using denominator $T$. The reported depth remains the
separate deterministic prediction with dropout disabled; this pass also
provides the aleatoric variance. Total variance adds the aleatoric and
MC-dropout variances, as defined in
Appendix~\ref{sec:appendix_prediction_heads}.
The component names describe these estimation procedures and do not
establish an identifiable physical decomposition of prediction error.

Thus, depth and both uncertainty estimates are defined at the same
Fibonacci sample locations. Implementation details are provided in
Appendix~\ref{sec:appendix_prediction_heads}, and evaluation is reported
in Appendix~\ref{sec:appendix_additional_uncertainty}.

\section{Experiments}
\label{sec:experiments}

We evaluate \nebula along four dimensions: (1) in-domain metric depth,
(2) the contributions of the spherical representation, architecture, and
target-dataset training recipe, (3) predictive uncertainty, and (4) training-data efficiency.

% ++++++++++++++++++++++++++++++++++++++++++++++++++++++++++++++++++++++
% EXPERIMENTAL SETUP
% ++++++++++++++++++++++++++++++++++++++++++++++++++++++++++++++++++++++

\subsection{Experimental Setup}
\label{sec:experiments_setup}

\paragraph{Benchmarks and training data.}

We evaluate on Structured3D~\citep{zheng2020structured3d},
Stanford 2D-3D-S~\citep{armeni2017joint}, and
Matterport3D~\citep{chang2017matterport3d}. We
train each model from random initialization using only the
corresponding dataset's training images and native metric-depth
labels, without external images, pretrained backbones, or depth
teachers. Complete dataset descriptions, benchmark splits,
validity masks, and dataset-specific depth ranges are provided
in Appendix~\ref{sec:appendix_dataset_details}.

% ++++++++++++++++++++++++++++++++++++++++++++++++++++++++++++++++++++++
% EVALUATION PROTOCOL
% ++++++++++++++++++++++++++++++++++++++++++++++++++++++++++++++++++++++

\paragraph{Evaluation protocol.}

%We adopt \emph{in-domain metric} evaluation without test-time alignment.
All models are evaluated by measuring error over the spherical Fibonacci points, as well as over the ERP projection. This allows us to compare our spherical model directly with rectilinear models on ERP, over both domains.
Fibonacci-domain
evaluation uses identical canonical point coordinates, ordering, and
assignments for all models, with ERP predictions sampled at these
points for image-based controls. For ERP evaluation, \nebula
predictions are interpolated onto the ERP grid, while image-based
controls retain their native ERP outputs. The domains weight viewing
directions differently.

Unless otherwise stated, downstream evaluation uses depths in
$[0.1,10.0]$~m. We report AbsRel, SqRel, RMSE, RMSE$_{\log}$, MAE and
$\delta_1$, $\delta_2$, $\delta_3$, with natural logarithms for
RMSE$_{\log}$ and per-image averaging. All models use validation AbsRel to select the best checkpoint, which is evaluated on
the full held-out test partition in both domains. 
Complete masking, sampling and
evaluation protocols are provided in Appendix~\ref{sec:appendix_protocol}.

% ++++++++++++++++++++++++++++++++++++++++++++++++++++++++++++++++++++++
% TRAINING CURRICULUM
% ++++++++++++++++++++++++++++++++++++++++++++++++++++++++++++++++++++++

%\paragraph{Training curriculum.}

%After metric-depth training from random initialization, the backbone,
%depth head, and normalization statistics are frozen, and an aleatoric
%log-variance head is fitted using Gaussian negative log-likelihood.
%The original deterministic depth predictions are retained during
%uncertainty evaluation.

%To assess masked representation pretraining, a separate Stanford
%study compares random initialization, square MAE (\textit{sqMAE}),
%and spherical MAE (\textit{sMAE}) before the same native-depth
%training recipe. Reconstruction uses only target-dataset training
%images, with masking and reconstruction settings detailed in
%Appendix~\ref{sec:appendix_ablation_pretraining}.

% ++++++++++++++++++++++++++++++++++++++++++++++++++++++++++++++++++++++
% IMPLEMENTATION DETAILS
% ++++++++++++++++++++++++++++++++++++++++++++++++++++++++++++++++++++++

\paragraph{Implementation details.}

We use $N=131{,}072$ Fibonacci points, $256\times512$ ERP inputs,
six hierarchy levels, and $S=16$ local slots. Note the number of Fibonacci points $N$ matches the number of pixels in the ERP projection.  Depth stages use AdamW~\citep{loshchilov2017decoupled}.
Initial learning rates are $10^{-4}$ for Structured3D and Matterport3D and
$3\times10^{-4}$ for Stanford; corresponding weight decays are $10^{-6}$,
$0.1$ and $0.1$. Effective batch sizes are 64, 16 and 16, respectively.
%Augmentation resamples observations while
%retaining the canonical model coordinates and topology.
Training uses validation-based learning-rate reduction and stopping.
Complete architecture, optimization, hardware allocation, per-GPU batching, gradient accumulation, augmentation, and
initialization settings are provided in
Appendix~\ref{sec:appendix_training_details}.

\begin{figure}[!t]
    \centering
    \includegraphics[width=0.75\columnwidth]{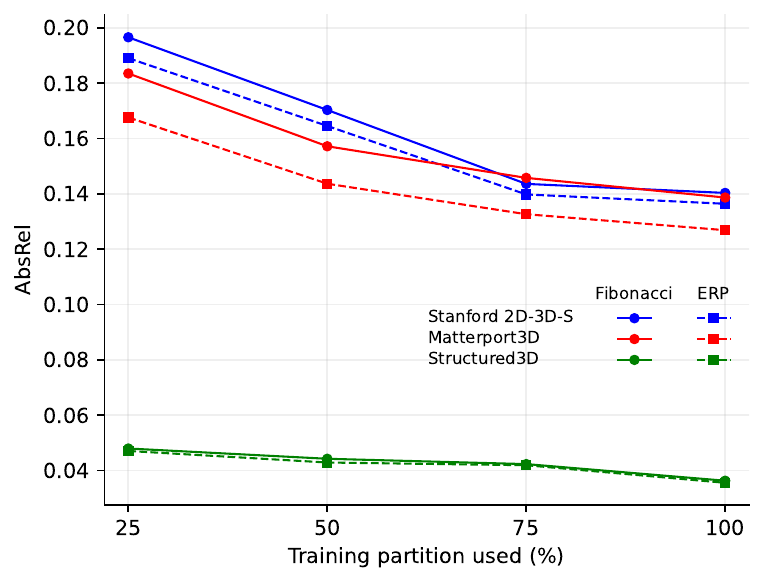}
    \caption{Training-data scaling of \nebula across Structured3D, Stanford 2D-3D-S, and Matterport3D. This suggests that both more data and greater scene variance may be helpful.}
    \label{fig:scaling_nebula}
\end{figure}

% ======================================================================
% COMPARISON WITH PRIOR WORK
% ======================================================================

\subsection{Main Comparisons}
\label{sec:experiments_comparison}

% ======================================================================
% FULL-WIDTH QUANTITATIVE COMPARISON TABLE
% ======================================================================

\begin{table*}[t]
\centering
\caption{Native metric-depth comparison on Structured3D, Stanford 2D-3D-S
and Matterport3D. \emph{Loss} denotes the domain in which depth supervision is applied (ERP grid or Fibonacci (Fib.) points).}
\label{tab:main_comparison}
\scriptsize
\setlength{\tabcolsep}{1.5pt}
\renewcommand{\arraystretch}{1.0}
\begin{adjustbox}{max width=\textwidth,center}
\begin{tabular}{@{}ll*{8}{c}@{\hspace{20pt}}*{8}{c}@{}}
\toprule
\multirow{2}{*}{\textbf{Method}} & \multirow{2}{*}{\textbf{Loss}} & \multicolumn{8}{c}{\textbf{Fibonacci domain}} & \multicolumn{8}{c}{\textbf{ERP domain}}\\
\cmidrule(lr){3-10}\cmidrule(lr){11-18}
 & & AbsRel$\downarrow$ & SqRel$\downarrow$ & RMSE$\downarrow$ & RMSE$_{\log}\downarrow$ & MAE$\downarrow$ & $\delta_1\uparrow$ & $\delta_2\uparrow$ & $\delta_3\uparrow$ & AbsRel$\downarrow$ & SqRel$\downarrow$ & RMSE$\downarrow$ & RMSE$_{\log}\downarrow$ & MAE$\downarrow$ & $\delta_1\uparrow$ & $\delta_2\uparrow$ & $\delta_3\uparrow$\\
\midrule
 & & \multicolumn{16}{c}{\textbf{Structured3D}}\\
\midrule
% U-Net & ERP
\multirow{2}{*}{U-Net} & ERP
  & 0.0525 & 0.0343 & 0.1480 & 0.0872 & 0.0750 & 0.9664 & 0.9876 & 0.9941
  & 0.0508 & 0.0288 & 0.1329 & 0.0829 & 0.0686 & 0.9664 & 0.9880 & 0.9950 \\
% U-Net & Fib.
& Fib.
  & 0.0471 & 0.0307 & 0.1323 & \underline{0.0773} & 0.0669 & 0.9735 & \underline{0.9907} & \underline{0.9953}
  & 0.0497 & 0.0435 & 0.2168 & 0.0967 & 0.0667 & 0.9697 & 0.9896 & 0.9950 \\
\arrayrulecolor{gray}
\specialrule{0.25pt}{0pt}{0pt}
\arrayrulecolor{black}
% ViT--DPT & ERP
\multirow{2}{*}{ViT--DPT} & ERP
  & 0.0574 & 0.0378 & 0.1683 & 0.0947 & 0.0834 & 0.9690 & 0.9884 & 0.9933
  & 0.0537 & 0.0302 & 0.1476 & 0.0877 & 0.0737 & 0.9723 & 0.9905 & 0.9947 \\
% ViT--DPT & Fib.
& Fib.
  & 0.0599 & 0.0398 & 0.1715 & 0.0975 & 0.0875 & 0.9663 & 0.9875 & 0.9929
  & 0.0569 & 0.0324 & 0.1520 & 0.0913 & 0.0787 & 0.9690 & 0.9895 & 0.9943 \\
\arrayrulecolor{gray}
\specialrule{0.25pt}{0pt}{0pt}
\arrayrulecolor{black}
% \nebula & ERP
\multirow{2}{*}{\nebula} & ERP
  & \underline{0.0417} & \underline{0.0258} & \underline{0.1304} & 0.0793 & \underline{0.0588} & \underline{0.9789} & 0.9905 & 0.9945
  & \underline{0.0361} & \textbf{0.0192} & \textbf{0.1050} & \underline{0.0652} & \textbf{0.0482} & \underline{0.9834} & \underline{0.9931} & \underline{0.9961} \\
% \nebula & Fib.
& Fib.
  & \textbf{0.0363} & \textbf{0.0251} & \textbf{0.1154} & \textbf{0.0668} & \textbf{0.0525} & \textbf{0.9844} & \textbf{0.9931} & \textbf{0.9960}
  & \textbf{0.0356} & \underline{0.0204} & \underline{0.1063} & \textbf{0.0645} & \underline{0.0492} & \textbf{0.9854} & \textbf{0.9939} & \textbf{0.9966} \\
\midrule
 & & \multicolumn{16}{c}{\textbf{Stanford 2D-3D-S}}\\
\midrule
% U-Net & ERP
\multirow{2}{*}{U-Net} & ERP
  & 0.1596 & 0.1441 & 0.6195 & 0.2509 & 0.3675 & 0.7627 & 0.9170 & 0.9650
  & 0.1553 & 0.1323 & 0.5836 & 0.2424 & 0.3435 & 0.7755 & 0.9216 & 0.9679 \\
% U-Net & Fib.
& Fib.
  & 0.1554 & 0.1338 & 0.5915 & 0.2386 & 0.3456 & 0.7781 & 0.9278 & 0.9719
  & 0.1537 & 0.1288 & 0.5662 & 0.2337 & 0.3279 & 0.7860 & 0.9295 & 0.9729 \\
\arrayrulecolor{gray}
\specialrule{0.25pt}{0pt}{0pt}
\arrayrulecolor{black}
% ViT--DPT & ERP
\multirow{2}{*}{ViT--DPT} & ERP
  & 0.2474 & 0.2527 & 0.8443 & 0.3378 & 0.5323 & 0.5685 & 0.8515 & 0.9383
  & 0.2374 & 0.2253 & 0.7841 & 0.3231 & 0.4926 & 0.5943 & 0.8648 & 0.9451 \\
% ViT--DPT & Fib.
& Fib.
  & 0.2619 & 0.2776 & 0.8522 & 0.3503 & 0.5483 & 0.5368 & 0.8369 & 0.9320
  & 0.2513 & 0.2485 & 0.7937 & 0.3363 & 0.5094 & 0.5597 & 0.8508 & 0.9387 \\
\arrayrulecolor{gray}
\specialrule{0.25pt}{0pt}{0pt}
\arrayrulecolor{black}
% \nebula & ERP
\multirow{2}{*}{\nebula} & ERP
  & \underline{0.1446} & \underline{0.1128} & \textbf{0.5560} & \underline{0.2172} & \underline{0.3307} & \textbf{0.8163} & \textbf{0.9443} & \underline{0.9787}
  & \underline{0.1406} & \underline{0.1045} & \textbf{0.5244} & \underline{0.2100} & \underline{0.3089} & \textbf{0.8272} & \textbf{0.9461} & \underline{0.9801} \\
% \nebula & Fib.
& Fib.
  & \textbf{0.1404} & \textbf{0.1087} & \underline{0.5606} & \textbf{0.2137} & \textbf{0.3267} & \underline{0.8099} & \underline{0.9432} & \textbf{0.9795}
  & \textbf{0.1364} & \textbf{0.0997} & \underline{0.5285} & \textbf{0.2074} & \textbf{0.3047} & \underline{0.8211} & \underline{0.9455} & \textbf{0.9808} \\
\midrule
 & & \multicolumn{16}{c}{\textbf{Matterport3D}}\\
\midrule
% U-Net & ERP
\multirow{2}{*}{U-Net} & ERP
  & \underline{0.1474} & \textbf{0.1763} & 0.6495 & \underline{0.2173} & 0.3679 & 0.8246 & 0.9358 & 0.9669
  & 0.1345 & \underline{0.1462} & 0.5855 & 0.2021 & 0.3209 & 0.8436 & \underline{0.9428} & \textbf{0.9723} \\
% U-Net & Fib.
& Fib.
  & 0.1500 & 0.1856 & \underline{0.6488} & 0.2180 & \underline{0.3656} & 0.8255 & \underline{0.9364} & \textbf{0.9681}
  & 0.1582 & 0.3214 & 0.7729 & 0.2362 & 0.3437 & 0.8369 & 0.9395 & 0.9703 \\
\arrayrulecolor{gray}
\specialrule{0.25pt}{0pt}{0pt}
\arrayrulecolor{black}
% ViT--DPT & ERP
\multirow{2}{*}{ViT--DPT} & ERP
  & 0.2424 & 0.3438 & 0.9434 & 0.3421 & 0.5890 & 0.6144 & 0.8447 & 0.9264
  & 0.2184 & 0.2780 & 0.8354 & 0.3155 & 0.5035 & 0.6588 & 0.8660 & 0.9376 \\
% ViT--DPT & Fib.
& Fib.
  & 0.2318 & 0.3383 & 0.9102 & 0.3237 & 0.5628 & 0.6592 & 0.8584 & 0.9311
  & 0.2117 & 0.2750 & 0.8088 & 0.3013 & 0.4839 & 0.6922 & 0.8750 & 0.9409 \\
\arrayrulecolor{gray}
\specialrule{0.25pt}{0pt}{0pt}
\arrayrulecolor{black}
% \nebula & ERP
\multirow{2}{*}{\nebula} & ERP
  & 0.1475 & 0.1934 & 0.6560 & 0.2204 & 0.3796 & \underline{0.8262} & 0.9306 & 0.9644
  & \underline{0.1318} & 0.1551 & \underline{0.5832} & \underline{0.2014} & \underline{0.3205} & \underline{0.8493} & 0.9405 & 0.9698 \\
% \nebula & Fib.
& Fib.
  & \textbf{0.1387} & \underline{0.1766} & \textbf{0.6219} & \textbf{0.2084} & \textbf{0.3531} & \textbf{0.8442} & \textbf{0.9372} & \underline{0.9678}
  & \textbf{0.1269} & \textbf{0.1443} & \textbf{0.5598} & \textbf{0.1939} & \textbf{0.3071} & \textbf{0.8589} & \textbf{0.9443} & \underline{0.9722} \\
\bottomrule
\end{tabular}
\end{adjustbox}
% \vspace{1mm}
% \begin{minipage}{\textwidth}
% \scriptsize
% % We use $^{\dagger}$ and $^{\ddagger}$ to denote Fibonacci- and ERP-domain depth supervision, respectively, throughout the rest of this work.
% % % $\downarrow$: lower is better; $\uparrow$: higher is better.
% \end{minipage}
\end{table*}

For comparison baselines, we use a conventional U-Net~\citep{ronneberger2015u} and a plain ViT
encoder with a DPT multiscale decoder~\citep{ranftl2021vision}
documented respectively in Section~\ref{sec:appendix_unet_architecture}, and Section~\ref{sec:appendix_vit_dpt_architecture} as architectural controls. The models are scaled to approximately 57.72\text{M}
parameters: $57{,}718{,}197$ for \nebula, $57{,}718{,}997$ for U-Net, and $57{,}718{,}853$
for ViT-DPT.

Within each dataset, the controls use the corresponding training
recipe, dataset split, loss weights, augmentation policy, effective
batch size and validation-convergence rule.

% Table~\ref{tab:main_comparison} shows the results. On Stanford and Matterport3D,
\noindent\textbf{Fibonacci and ERP Evaluation.} On Stanford and Matterport3D (Table~\ref{tab:main_comparison}), \nebula trained with Fibonacci-domain supervision achieves lower AbsRel than all Fibonacci- and ERP-supervised U-Net and ViT-DPT controls in both evaluation domains. ERP-supervised \nebula also does so, except on Matterport3D in the Fibonacci domain, where it is on par with the ERP-supervised U-Net. On Structured3D, \nebula also leads
across all reported depth metrics in both domains.

% On Stanford and Matterport3D, \nebula achieves lower AbsRel than
% both Fibonacci- and ERP-supervised U-Net and ViT-DPT controls,
% in both evaluation domains. On Structured3D, \nebula also leads
% across all reported depth metrics in both domains.

% Moreover, \nebula trained with Fibonacci
% points loss outperforms baselines not only  evaluating in the Fibonacci domain, but even when evaluating in the ERP domain.  This further confirms the benefit of our spherical architecture.

\noindent\textbf{Area-Weighted ERP Evaluation.} Uniform ERP averaging overrepresents polar regions relative to their spherical area. We therefore re-evaluate the same ERP predictions using cosine-latitude weights (Appendix~\ref{sec:appendix_area_weighted_erp}). Under Fibonacci supervision, \nebula achieves area-weighted AbsRel of $0.0386$, $0.1403$, and $0.1398$ on Structured3D, Stanford 2D-3D-S, and Matterport3D, respectively, improving over the strongest matched control by $19.4\%$, $10.1\%$, and $7.4\%$. Under ERP supervision, \nebula likewise achieves the lowest area-weighted AbsRel on all three datasets.

% Moreover, \nebula trained with Fibonacci-domain supervision also achieves lower AbsRel than all baselines when evaluated in the ERP domain, which further supports the benefit of the spherical architecture.

%On Matterport3D,
%the advantage is more selective, with U-Net remaining competitive
%on SqRel and $\delta_3$, suggesting that the benefits of spherical
%processing vary across error criteria.

% TODO: this also should say something (maybe in second para) comparing between Fib and ERP, and that Nebula with Fib loss is better not just on Fib but also even when evaluating on ERP.

% ======================================================================
% FULL-WIDTH QUALITATIVE COMPARISON FIGURE
% ======================================================================

\providecommand{\nebulaexpqualcell}[1]{%
  \begin{minipage}[c]{0.092\textwidth}\centering%
  \IfFileExists{#1}{\includegraphics[width=\linewidth]{#1}}%
  {\fbox{\parbox[c][0.046\textwidth][c]{0.90\linewidth}{\centering\scriptsize Pending}}}%
  \end{minipage}}

\begin{figure*}[!t]
\centering
\begingroup
\setlength{\tabcolsep}{1pt}
\scriptsize
\begin{tabular}{@{}c*{10}{c}@{}}
\toprule
 & \shortstack{ERP RGB} & \shortstack{RGB$_\mathrm{P}$} &
\shortstack{ERP Depth GT} & \shortstack[c]{Depth GT$_\mathrm{P}$} &
U-Net$^{\dagger}$ & U-Net$^{\ddagger}$ &
ViT--DPT$^{\dagger}$ & ViT--DPT$^{\ddagger}$ &
\nebula$_{\mathrm{P}}^{\dagger}$ & \nebula$_{\mathrm{I}}^{\dagger}$\\
\midrule
(a) & \nebulaexpqualcell{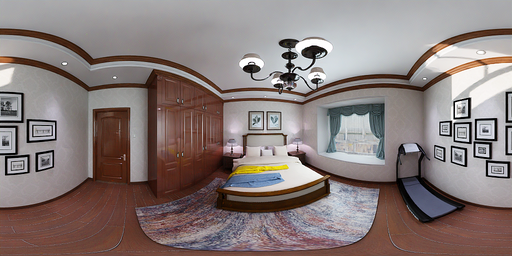} &
\nebulaexpqualcell{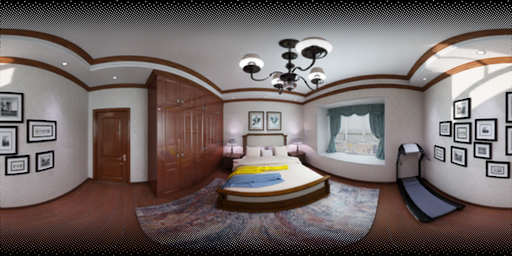} &
\nebulaexpqualcell{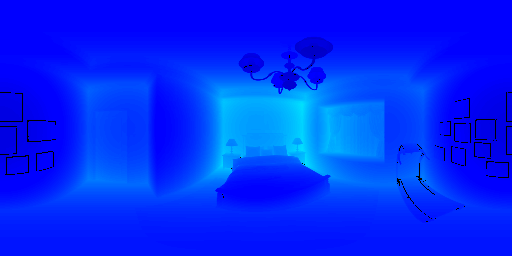} &
\nebulaexpqualcell{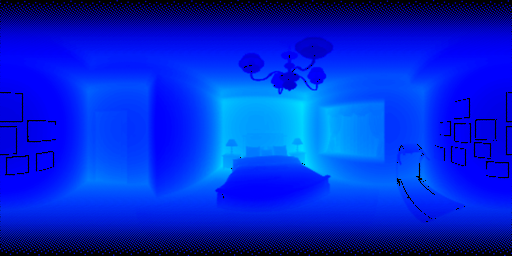} &
\nebulaexpqualcell{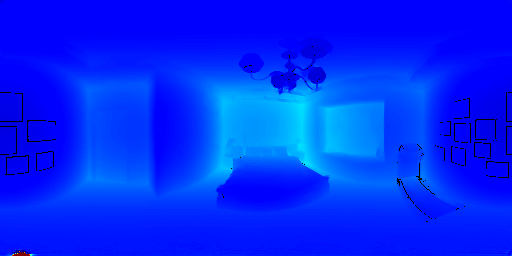} &
\nebulaexpqualcell{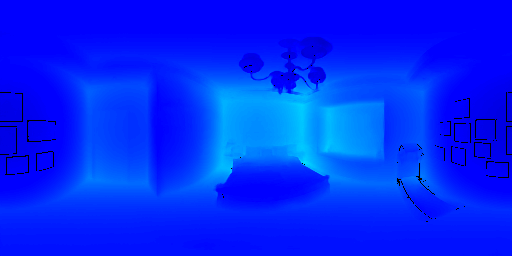} &
\nebulaexpqualcell{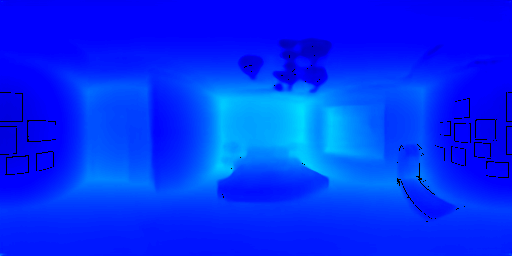} &
\nebulaexpqualcell{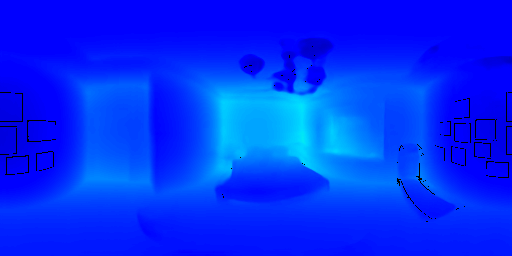} &
%%%%%%%%%%
\nebulaexpqualcell{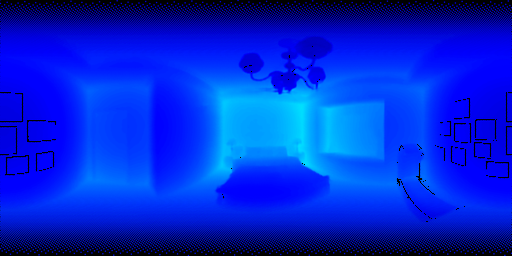} &
\nebulaexpqualcell{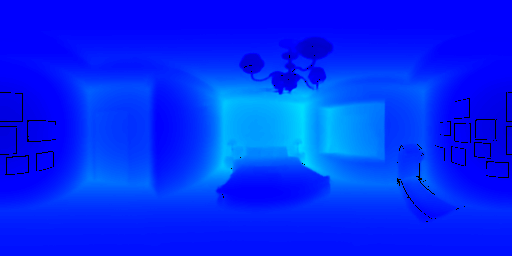}\\[3mm]
 & \nebulaexpqualcell{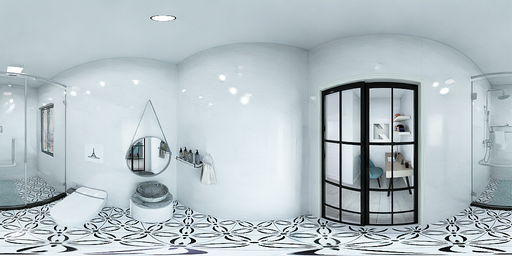} &
\nebulaexpqualcell{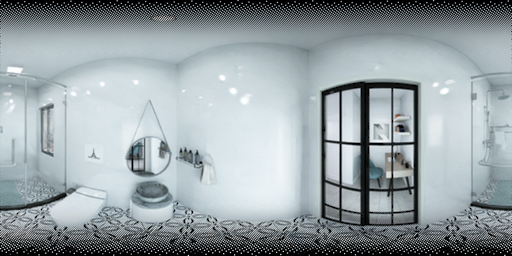} &
\nebulaexpqualcell{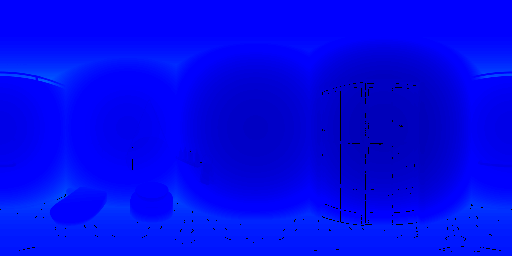} &
\nebulaexpqualcell{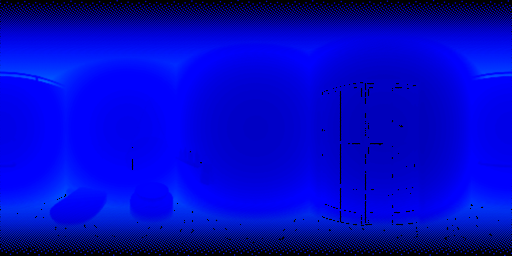} &
\nebulaexpqualcell{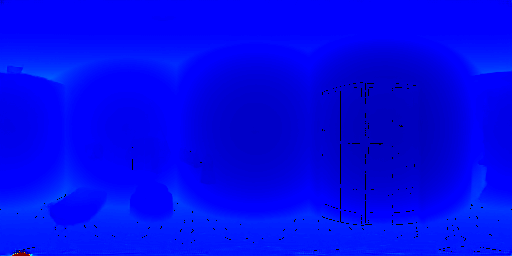} &
\nebulaexpqualcell{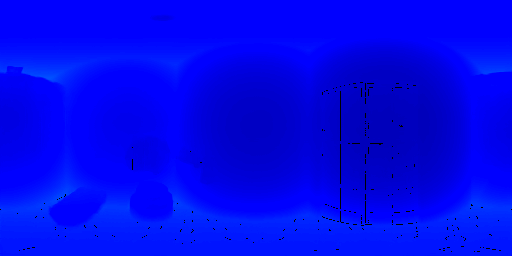} &
\nebulaexpqualcell{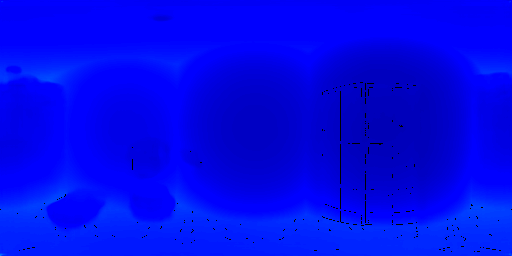} &
\nebulaexpqualcell{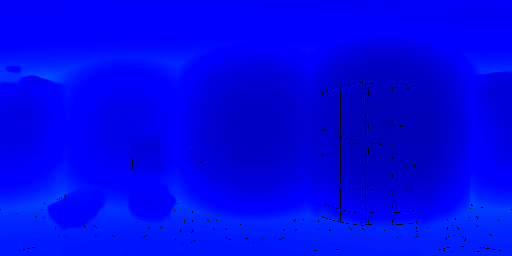} &
\nebulaexpqualcell{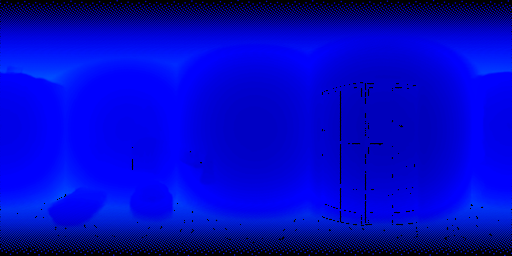} &
\nebulaexpqualcell{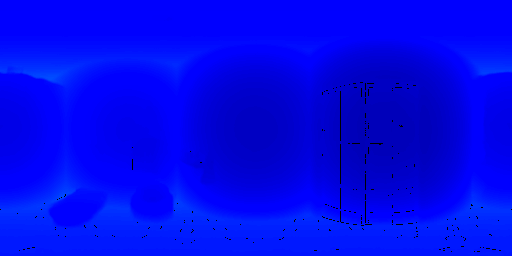}\\[3mm]
 & \nebulaexpqualcell{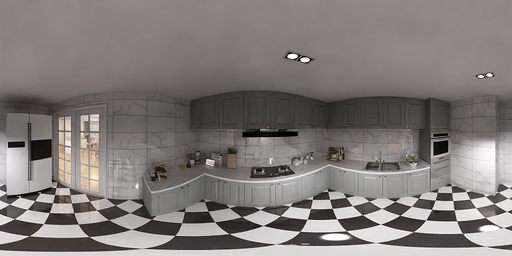} &
\nebulaexpqualcell{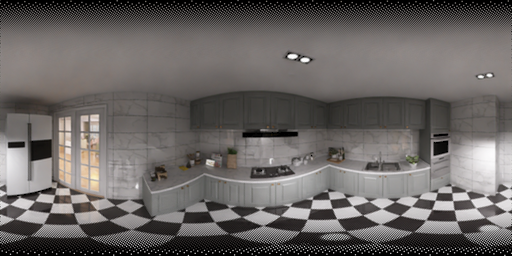} &
\nebulaexpqualcell{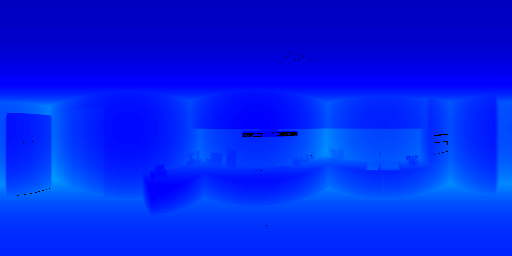} &
\nebulaexpqualcell{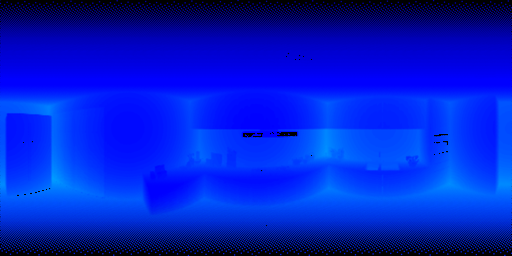} &
\nebulaexpqualcell{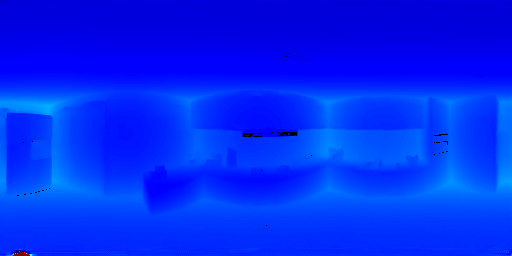} &
\nebulaexpqualcell{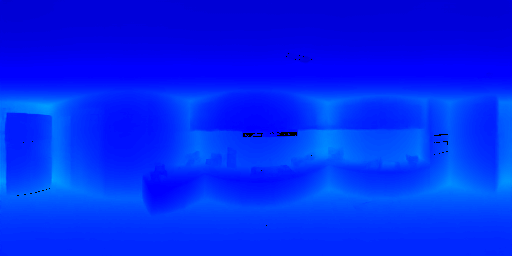} &
\nebulaexpqualcell{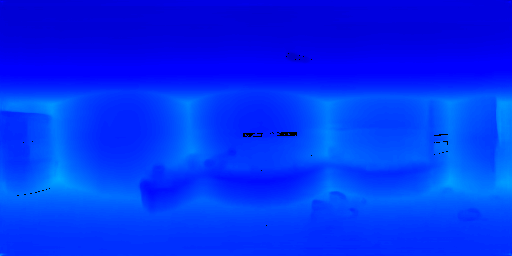} &
\nebulaexpqualcell{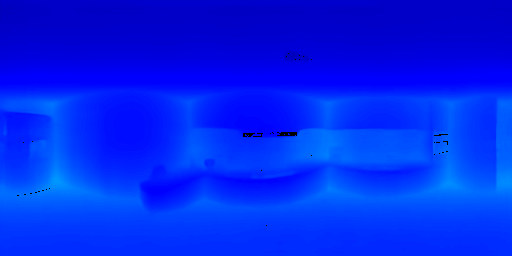} &
\nebulaexpqualcell{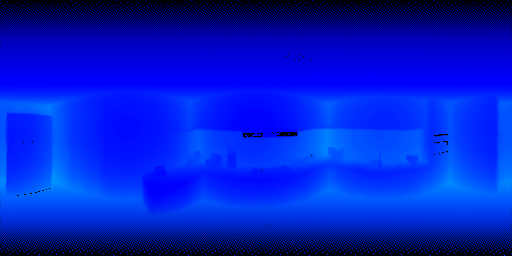} &
\nebulaexpqualcell{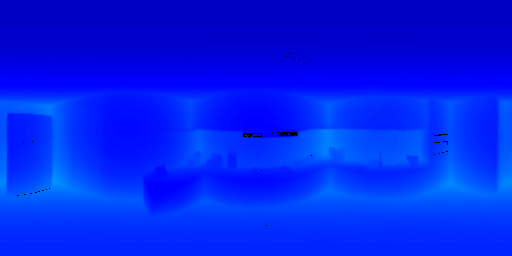}\\[3mm]
\midrule
(b) & \nebulaexpqualcell{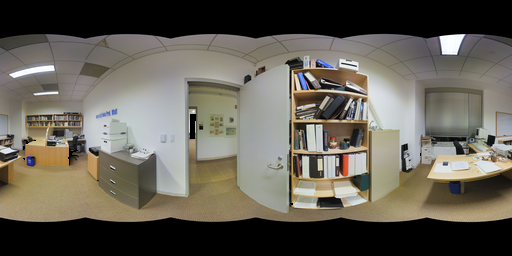} &
\nebulaexpqualcell{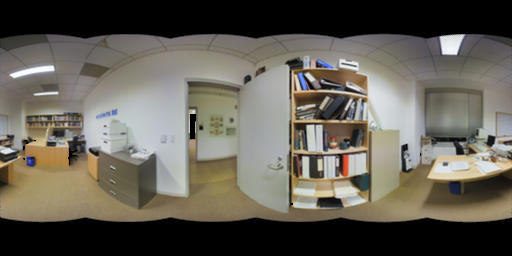} &
\nebulaexpqualcell{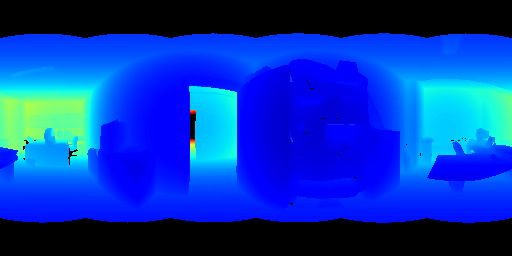} &
\nebulaexpqualcell{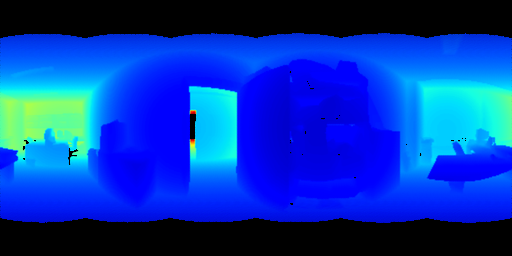} &
\nebulaexpqualcell{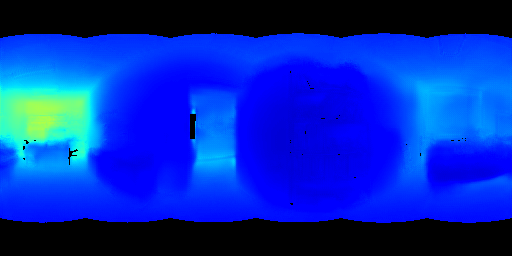} &
\nebulaexpqualcell{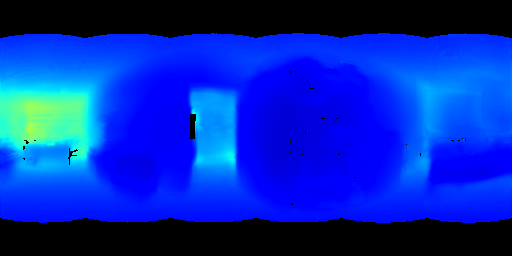} &
\nebulaexpqualcell{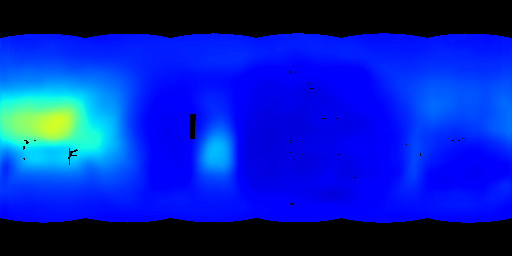} &
\nebulaexpqualcell{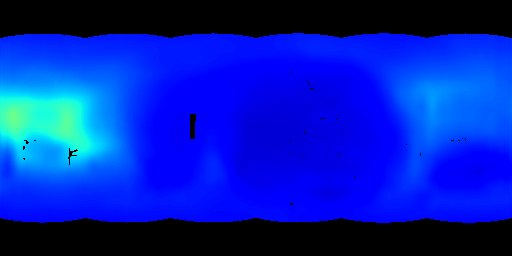} &
\nebulaexpqualcell{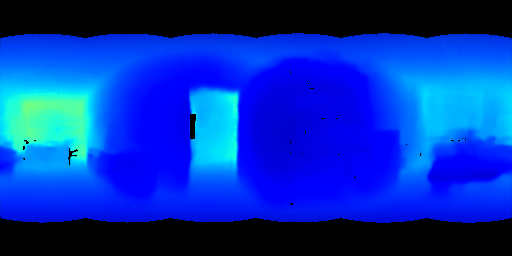} &
\nebulaexpqualcell{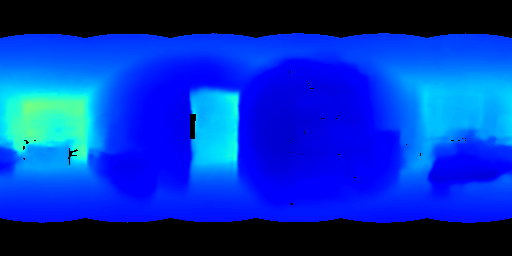}\\[3mm]
 & \nebulaexpqualcell{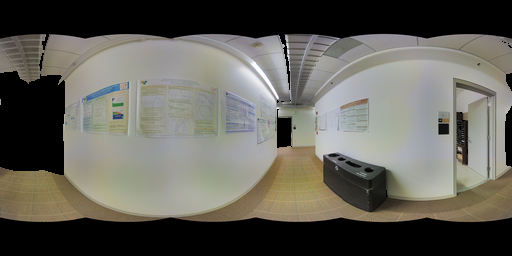} &
\nebulaexpqualcell{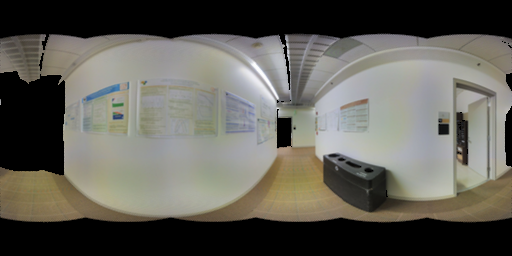} &
\nebulaexpqualcell{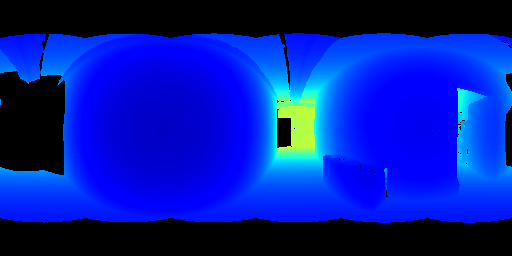} &
\nebulaexpqualcell{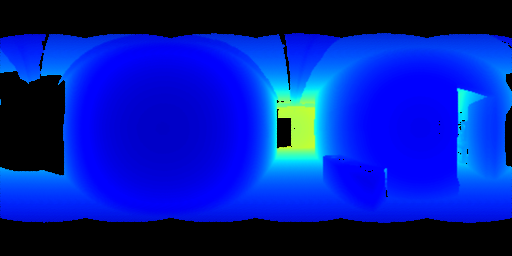} &
\nebulaexpqualcell{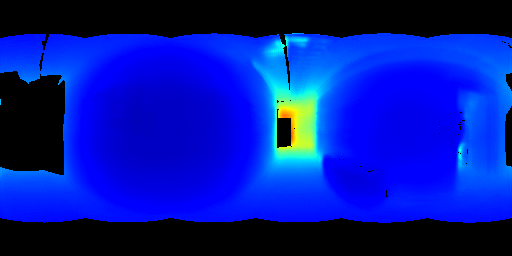} &
\nebulaexpqualcell{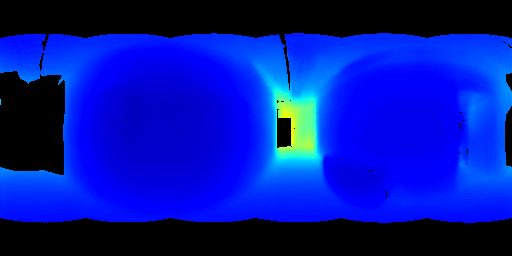} &
\nebulaexpqualcell{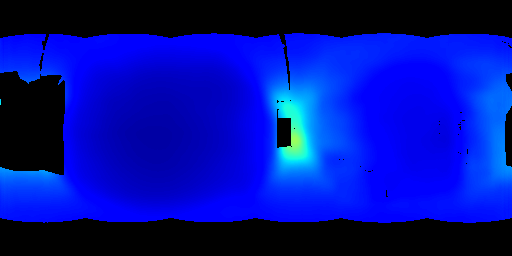} &
\nebulaexpqualcell{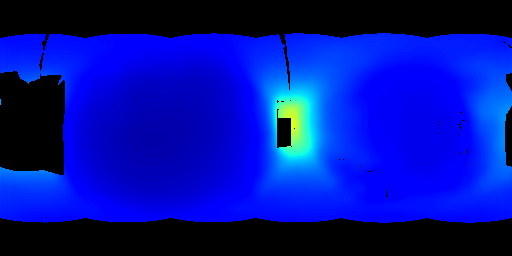} &
\nebulaexpqualcell{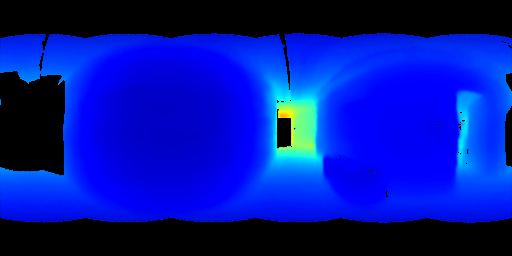} &
\nebulaexpqualcell{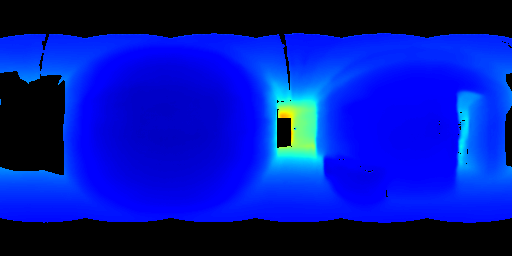}\\[3mm]
 & \nebulaexpqualcell{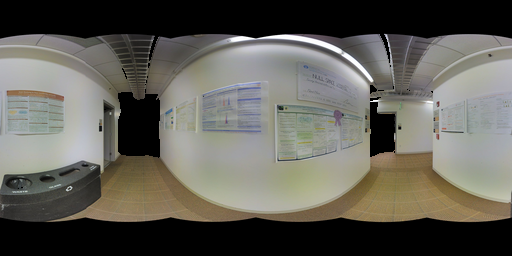} &
\nebulaexpqualcell{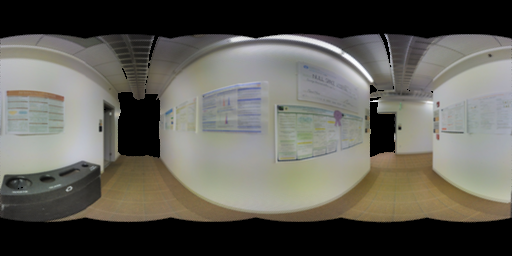} &
\nebulaexpqualcell{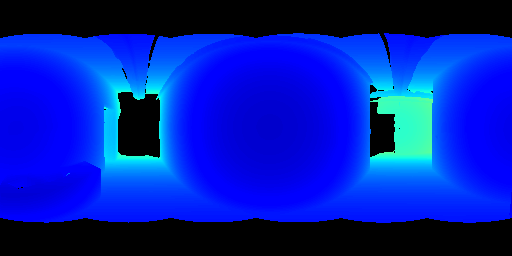} &
\nebulaexpqualcell{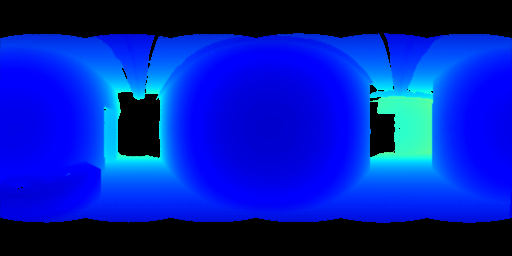} &
\nebulaexpqualcell{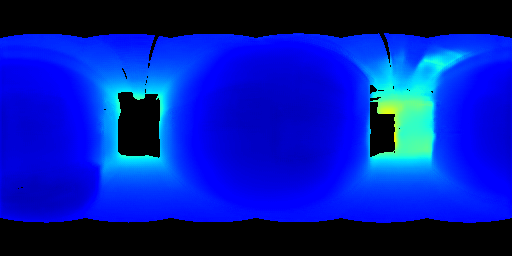} &
\nebulaexpqualcell{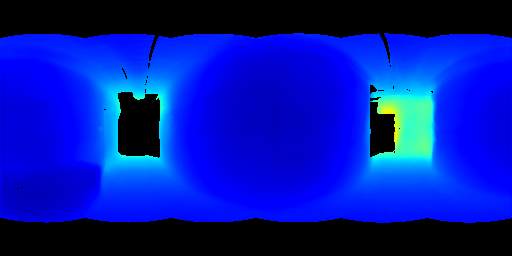} &
\nebulaexpqualcell{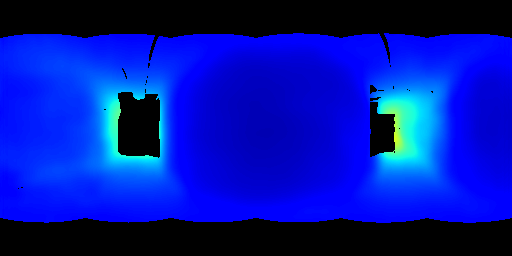} &
\nebulaexpqualcell{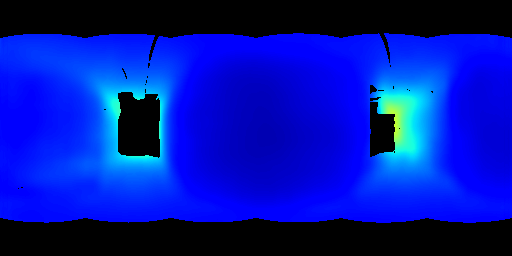} &
\nebulaexpqualcell{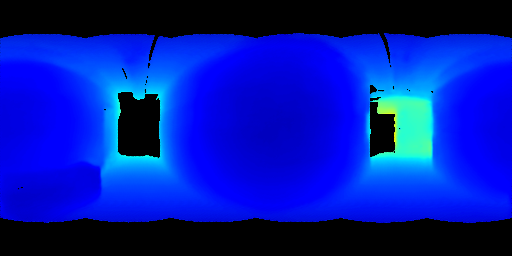} &
\nebulaexpqualcell{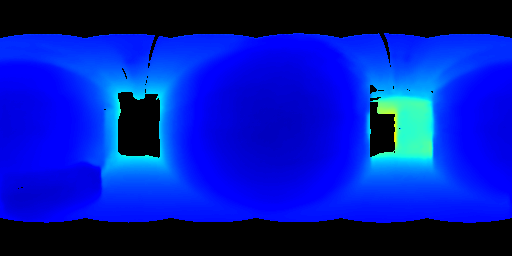}\\[3mm]
\midrule
(c) & \nebulaexpqualcell{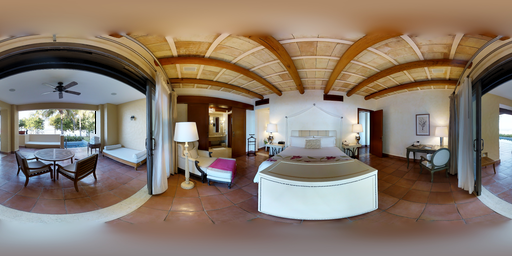} &
\nebulaexpqualcell{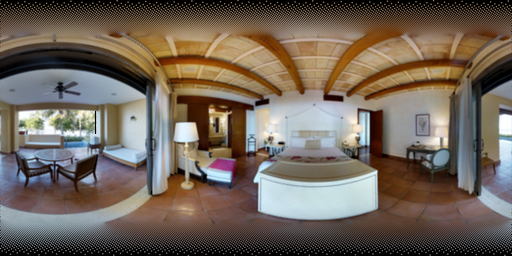} &
\nebulaexpqualcell{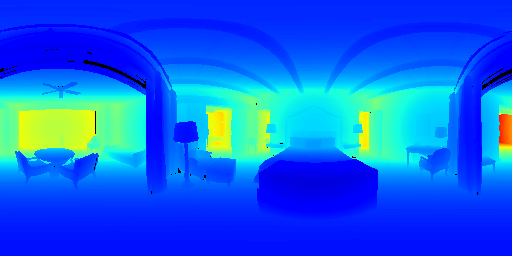} &
\nebulaexpqualcell{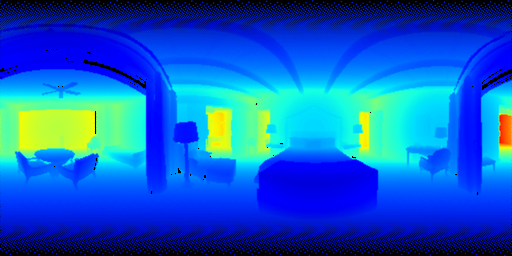} &
\nebulaexpqualcell{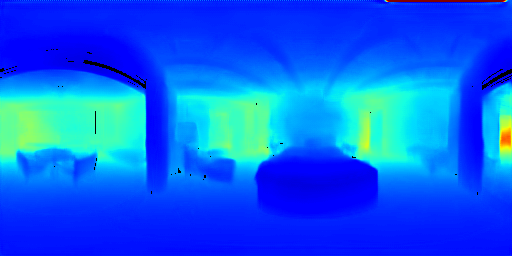} &
\nebulaexpqualcell{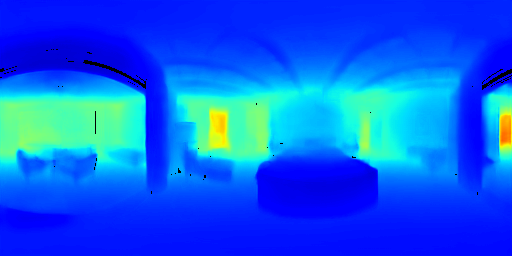} &
\nebulaexpqualcell{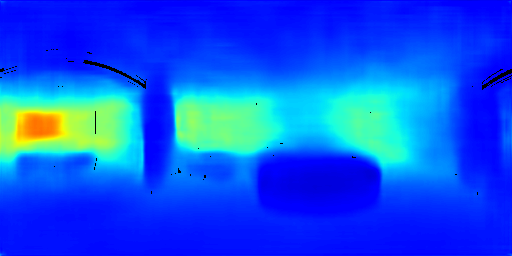} &
\nebulaexpqualcell{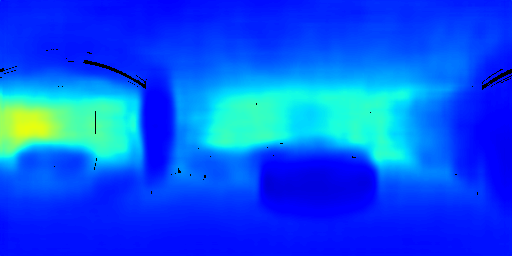} &
\nebulaexpqualcell{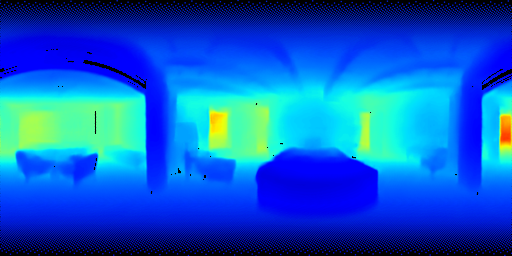} &
\nebulaexpqualcell{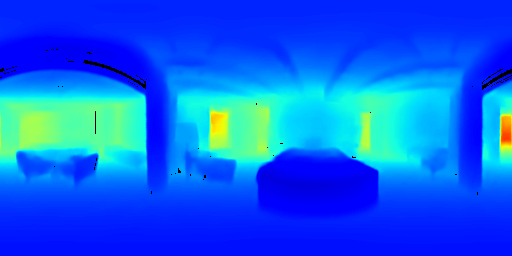}\\[3mm]
 & \nebulaexpqualcell{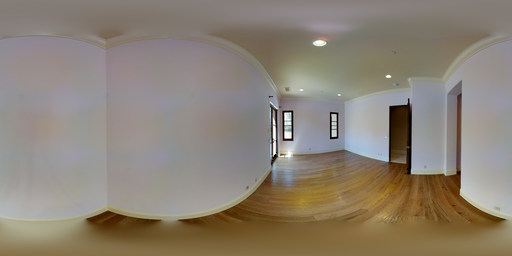} &
\nebulaexpqualcell{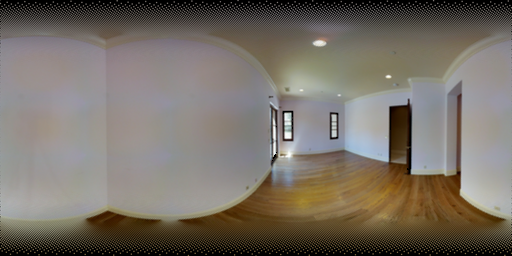} &
\nebulaexpqualcell{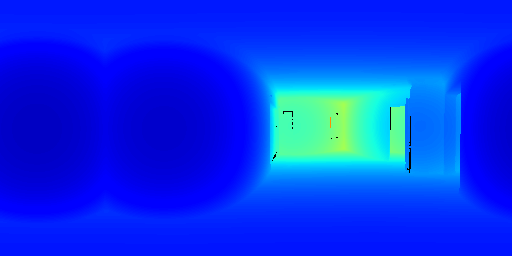} &
\nebulaexpqualcell{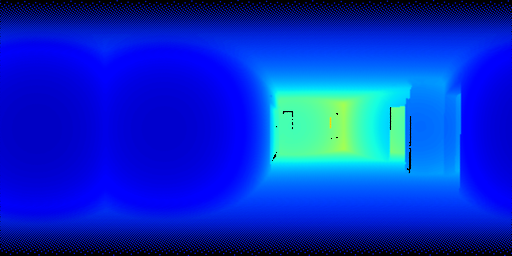} &
\nebulaexpqualcell{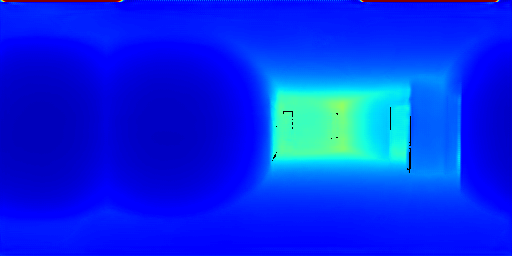} &
\nebulaexpqualcell{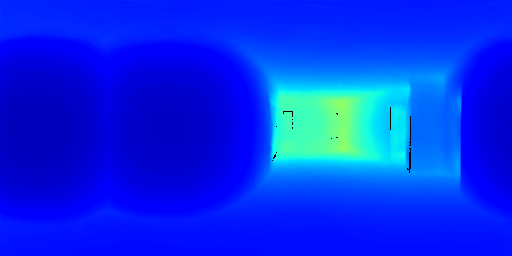} &
\nebulaexpqualcell{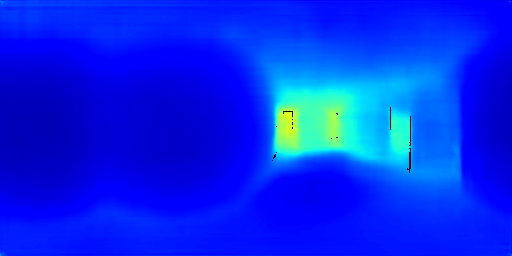} &
\nebulaexpqualcell{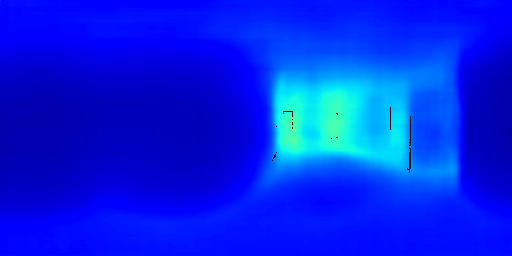} &
\nebulaexpqualcell{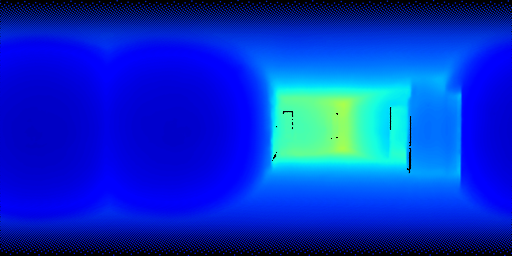} &
\nebulaexpqualcell{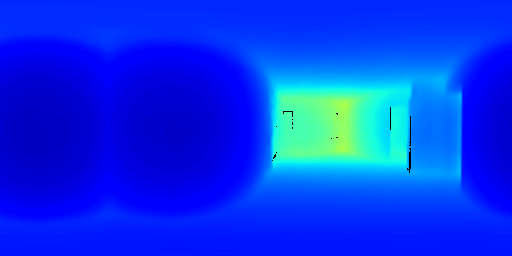}\\[3mm]
 & \nebulaexpqualcell{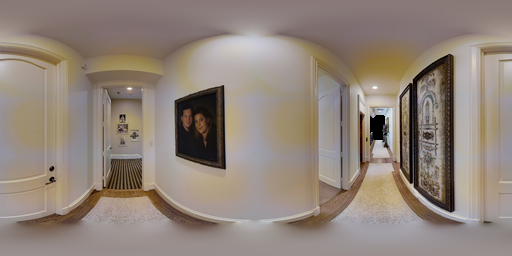} &
\nebulaexpqualcell{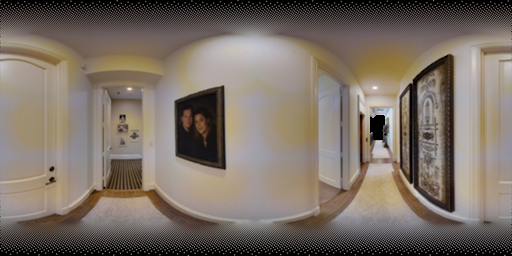} &
\nebulaexpqualcell{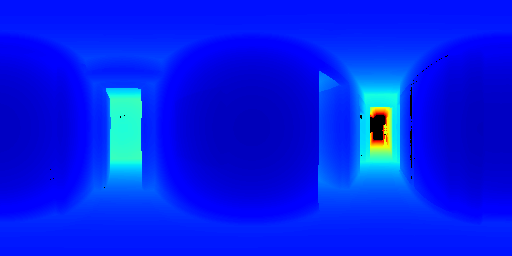} &
\nebulaexpqualcell{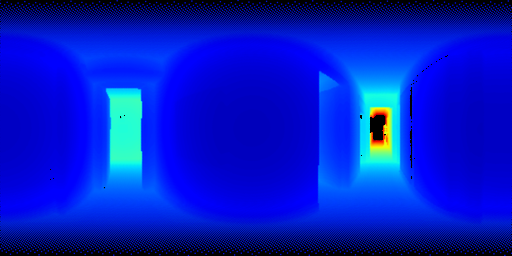} &
\nebulaexpqualcell{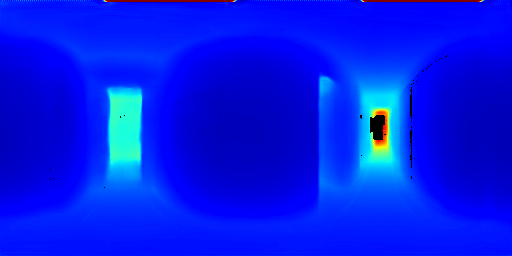} &
\nebulaexpqualcell{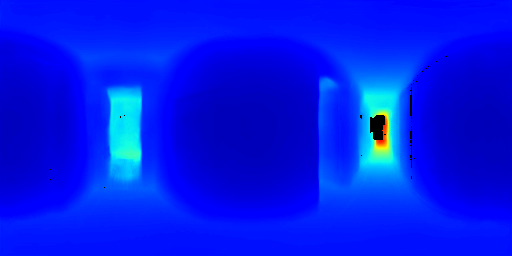} &
\nebulaexpqualcell{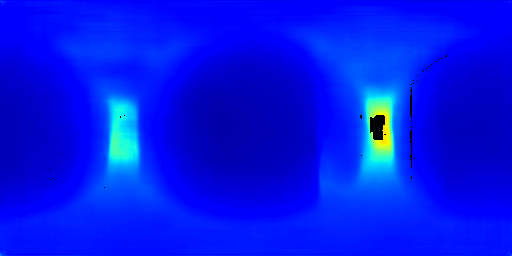} &
\nebulaexpqualcell{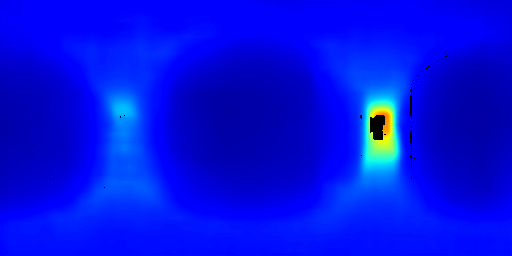} &
\nebulaexpqualcell{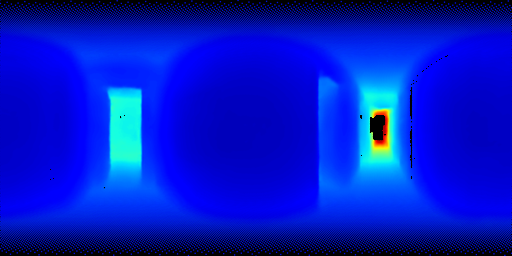} &
\nebulaexpqualcell{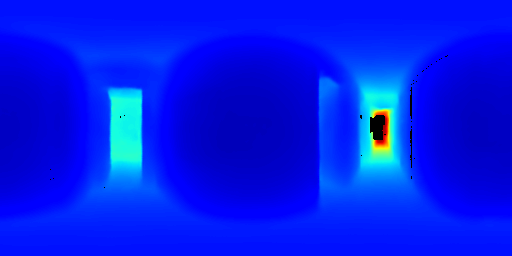}\\[3mm]
\bottomrule
\end{tabular}
\endgroup
\caption{Three scenes each from
(a) Structured3D, (b) Stanford 2D-3D-S, and (c) Matterport3D.
$^{\dagger}$ and $^{\ddagger}$ denote Fibonacci- and ERP-domain depth
supervision, respectively. RGB observations and depth ground truth are shown on the ERP grid and
at the Fibonacci sampled points. Subscripts $\mathrm{P}$ and $\mathrm{I}$ denote sampled points and their ERP interpolation, respectively.}
\label{fig:matched_qualitative_comparison}
\end{figure*}

%\paragraph{Protocol-sensitive comparisons.}
%
%Published results are reported separately in
%Appendix~\ref{sec:appendix_benchmarks}, since differences in
%pretraining, test splits, depth ranges, masking, resolution, and
%test-time alignment prevent direct matched comparisons. Unlike \nebula, these methods generally operate on ERP representations.

% ----------------------------------------------------------------------
% ABLATION STUDIES
% ---------------------------------------------------------------------- 

\subsection{Ablation Studies}
\label{sec:experiments_ablations}

We ablate hierarchical pooling, spherical neighborhood size, dataset size, and predictive uncertainty here.  Additional ablations on
positional encoding, coordinate parameterization,
and the metric-depth objective are in Appendix~\ref{sec:appendix_ablations}.
Unless otherwise stated, ablations use Stanford 2D-3D-S.
%We separately examine local depth-variance
%matching and rotation consistency in the Stanford objective.
%

% ----------------------------------------------------------------------
% HIERARCHICAL POOLING
% ----------------------------------------------------------------------

{\bf Hierarchical Pooling:}
\label{sec:appendix_ablation_pooling}
The current hierarchy combines residual-max prefiltering with learned
child-slot pooling, as defined in
Appendix~\ref{sec:appendix_hierarchy_topology}.
We ablate these components separately and jointly and observe that the combined operator gives the lowest AbsRel, while child-slot pooling without the prefilter gives lower RMSE.

\begin{table}[!t]
\centering
\caption{Ablation of hierarchical spherical pooling on Stanford~2D-3D-S.
All variants use the same spherical \textit{Slot Convolution}
backbone and differ only in the downsampling operator.}
\label{tab:ablation_pooling}
\scriptsize
\setlength{\tabcolsep}{3pt}
\renewcommand{\arraystretch}{1.12}
\begin{adjustbox}{max width=\columnwidth,center}
\begin{tabular}{@{}lccc@{}}
\toprule
Pooling design & AbsRel$\downarrow$ & RMSE$\downarrow$ & $\delta_1\uparrow$ \\
\midrule
Unordered child max & 0.1517 & 0.5742 & 0.7856 \\
\shortstack[l]{Residual-max + unordered child max} & 0.1532 & 0.5875 & 0.7849 \\
Child-slot pooling & 0.1446 & \textbf{0.5549} & 0.8084 \\
\shortstack[l]{Residual-max + child-slot pooling} & \textbf{0.1404} & 0.5606 & \textbf{0.8099} \\
\bottomrule
\end{tabular}
\end{adjustbox}
\end{table}

% ----------------------------------------------------------------------
% SPHERICAL NEIGHBORHOOD SIZE
% ----------------------------------------------------------------------

{\bf Spherical Neighborhood Size:}
\label{sec:appendix_ablation_neighborhood}
We ablate the number of directional slots $S$ used by the local
\textit{Slot Convolution} operator in Table~\ref{tab:ablation_neighborhood}.
In the main configuration the local operator uses $S=16$.

\begin{table}[!t]
\centering
\caption{Effect of local SlotConv neighborhood size on Stanford~2D-3D-S.}
\label{tab:ablation_neighborhood}
\scriptsize
\setlength{\tabcolsep}{3pt}
\renewcommand{\arraystretch}{1.12}
\begin{adjustbox}{max width=\columnwidth,center}
\begin{tabular}{@{}lccc@{}}
\toprule
Slots $S$ & AbsRel$\downarrow$ & RMSE$\downarrow$ & $\delta_1\uparrow$ \\
\midrule
$S=9$ & 0.1675 & 0.6258 & 0.7503 \\
$S=16$ & \textbf{0.1404} & \textbf{0.5606} & \textbf{0.8099} \\
$S=32$ & 0.1487 & 0.5846 & 0.7874 \\
\bottomrule
\end{tabular}
\end{adjustbox}
\end{table}

Changing $S$ also changes learned capacity with the three variants containing 38.70\text{M}, 57.72\text{M}, and 101.18\text{M} parameters, respectively. The residual-max prefilter uses the corresponding local spherical neighborhood. Despite having $43\%$ fewer parameters than the $S=32$ variant, $S=16$ achieves the best results across all three metrics.

{\bf Data Size:} Figure~\ref{fig:scaling_nebula} evaluates training-data efficiency
across all three datasets using nested, stratified subsets of
$25\%$, $50\%$, $75\%$, and $100\%$ of the training images under
the same dataset-specific recipes. Increasing training data
consistently improves \nebula's depth accuracy in both evaluation
domains. 

% (Note ERP-domain evaluation yields lower AbsRel than
% Fibonacci-domain evaluation due to having a larger fraction of samples in the easier polar regions).

{\bf Semantic Segmentation:} We additionally evaluate the transferability of the learned spherical representation to semantic segmentation on Stanford 2D-3D-S by jointly fine-tuning the encoder--decoder and
a linear classification head. Depth initialization modestly improves Fibonacci-domain mIoU from $43.61\%$ to $43.95\%$ over random initialization. Masked RGB pretraining (sMAE16) alone achieves $45.33\%$, while subsequent depth training further improves mIoU
to $47.14\%$, a gain of $3.53$ percentage points over random initialization. These results suggest that masked reconstruction and depth supervision provide complementary benefits for semantic transfer (Appendix~\ref{sec:appendix_segmentation}).

% ----------------------------------------------------------------------
% PREDICTIVE UNCERTAINTY
% ----------------------------------------------------------------------

% %\subsection{Predictive Uncertainty}
% {\bf Predictive Uncertainty}
% \label{sec:experiments_uncertainty}
% We evaluate aleatoric, epistemic, and total predictive uncertainty on all three datasets. Aleatoric uncertainty is obtained from the trained log-variance head. Epistemic uncertainty is estimated using $T=10$ Monte Carlo dropout passes (Appendix~\ref{sec:appendix_prediction_heads}). Results, including selective prediction where retaining the 50\% of points with lowest epistemic uncertainty reduces Stanford AbsRel, are in Appendix~\ref{sec:appendix_additional_uncertainty}.

\begin{table}[t]
\centering
\scriptsize
\setlength{\tabcolsep}{2.5pt}
% \caption{Uncertainty at Fibonacci points (A: aleatoric, E: epistemic).
% AUROC is the detection of relative error for $>0.1$. AUSE is the normalized
% sparsification error. Cov. is the coverage of nominal 90\% intervals.
% S3D/S2D3D/MP3D are used for Structured3D/Stanford/Matterport3D respectively.}
\caption{Uncertainty at Fibonacci points (A: aleatoric, E: epistemic).
AUROC measures detection of points with relative error $>0.1$, AUSE is the
normalized sparsification error, and Cov.\,90 is the coverage of nominal 90\%
intervals. S3D, S2D3DS, and MP3D denote Structured3D, Stanford 2D-3D-S, and
Matterport3D.}
\label{tab:unc_main}
\begin{tabular}{@{}l ccc ccc ccc@{}}
\toprule
 & \multicolumn{3}{c}{AUROC $\uparrow$} & \multicolumn{3}{c}{AUSE $\downarrow$}
 & \multicolumn{3}{c}{Cov.\,90} \\
\cmidrule(lr){2-4}\cmidrule(lr){5-7}\cmidrule(l){8-10}
 & S3D & S2D3DS & MP3D & S3D & S2D3DS & MP3D & S3D & S2D3DS & MP3D \\
\midrule
A   & .786 & .511 & .496 & .398 & .465 & .511 & .898 & .900 & .932 \\
E   & .880 & .652 & .690 & .304 & .293 & .286 & .188 & .080 & .122 \\
A+E & .796 & .513 & .501 & .392 & .462 & .501 & .901 & .901 & .933 \\
\bottomrule
\end{tabular}
\end{table}

% \noindent\textbf{Predictive Uncertainty}
{\bf Predictive Uncertainty:}
\label{sec:experiments_uncertainty}
We evaluate aleatoric, epistemic, and total uncertainty across all three datasets (Table~\ref{tab:unc_main}). Epistemic uncertainty consistently achieves the highest
AUROC and lowest AUSE. On Stanford, retaining the 50\% of Fibonacci points with the lowest epistemic uncertainty reduces AbsRel from $0.1404$ to $0.1116$ ($20.5\%$).
Epistemic-only intervals, however, severely under-cover. Combined uncertainty yields coverage similar to aleatoric uncertainty alone but weaker error ranking than epistemic uncertainty alone. Further results are provided in Appendix~\ref{sec:appendix_additional_uncertainty}.

% However, epistemic-only intervals severely under-cover.
% Combining both components brings coverage closer to
% nominal but weakens error ranking.

% Further results are provided in
% Appendix~\ref{sec:appendix_additional_uncertainty}.

% ======================================================================
% CONCLUSION
% ======================================================================

\section{Conclusion}
\label{sec:conclusion}

We introduced \nebula, a points-to-points formulation for panoramic
depth estimation that replaces the distorted ERP grid with a
near-uniform Fibonacci sphere. A hierarchical point-native
encoder--decoder with directional spherical convolutions and
compact face-global attention predicts metric depth and supports
aleatoric and epistemic uncertainty estimation.

Trained from random initialization without external data or pretrained
backbones, \nebula demonstrates competitive metric-depth estimation
across Structured3D, Stanford 2D-3D-S, and Matterport3D, with
controlled comparisons against parameter-matched U-Net and ViT--DPT
architectures. We further investigate training-data efficiency,
cross-resolution behavior, and transfer to semantic segmentation.

More broadly, our findings motivate treating panoramic perception
as learning directly on the sphere rather than compensating for
projection distortion. Beyond depth estimation, this representation
provides a natural foundation for learning geometric and semantic information jointly on spherical point sets. The observed data-scaling behavior motivates exploring point-native foundation models, hierarchical transformers
with efficient spherical attention, and diffusion-based
super-resolution directly in the point domain.

% ======================================================================
% LLM USAGE STATEMENT
% ======================================================================

\section{LLM Usage Statement}
\label{sec:llm_usage_statement}
Large language models were used to refine writing and grammar of the manuscript text, and for portions of the code implementation. All technical ideas, experiments, core implementations, and scientific claims were conceived and verified by the authors.

\clearpage
{
    \small
    \bibliographystyle{ieeenat_fullname}
    \bibliography{main}

\begin{thebibliography}{57}
\providecommand{\natexlab}[1]{#1}
\providecommand{\url}[1]{\texttt{#1}}
\expandafter\ifx\csname urlstyle\endcsname\relax
  \providecommand{\doi}[1]{doi: #1}\else
  \providecommand{\doi}{doi: \begingroup \urlstyle{rm}\Url}\fi

\bibitem[Ai and Wang(2024{\natexlab{a}})]{ai2024elite360d}
Hao Ai and Lin Wang.
\newblock Elite360d: Towards efficient 360 depth estimation via semantic-and distance-aware bi-projection fusion.
\newblock In \emph{2024 IEEE/CVF Conference on Computer Vision and Pattern Recognition (CVPR)}, pages 9926--9935. IEEE, 2024{\natexlab{a}}.

\bibitem[Ai and Wang(2024{\natexlab{b}})]{ai2024elite360m}
Hao Ai and Lin Wang.
\newblock Elite360m: Efficient 360 multi-task learning via bi-projection fusion and cross-task collaboration.
\newblock \emph{arXiv preprint arXiv:2408.09336}, 2024{\natexlab{b}}.

\bibitem[Ai et~al.(2023)Ai, Cao, Cao, Shan, and Wang]{ai2023hrdfuse}
Hao Ai, Zidong Cao, Yan-Pei Cao, Ying Shan, and Lin Wang.
\newblock {HRDFuse}: Monocular 360$^\circ$ depth estimation by collaboratively learning holistic-with-regional depth distributions.
\newblock In \emph{Proceedings of the IEEE/CVF Conference on Computer Vision and Pattern Recognition (CVPR)}, pages 13273--13282, 2023.

\bibitem[Armeni et~al.(2017)Armeni, Sax, Zamir, and Savarese]{armeni2017joint}
Iro Armeni, Sasha Sax, Amir~R Zamir, and Silvio Savarese.
\newblock Joint 2d-3d-semantic data for indoor scene understanding.
\newblock \emph{arXiv preprint arXiv:1702.01105}, 2017.

\bibitem[Benny and Wolf(2025)]{benny2025sphereuformer}
Yaniv Benny and Lior Wolf.
\newblock Sphereuformer: A u-shaped transformer for spherical 360 perception.
\newblock In \emph{Proceedings of the IEEE/CVF Conference on Computer Vision and Pattern Recognition (CVPR)}, 2025.

\bibitem[Berenguel-Baeta et~al.(2023)Berenguel-Baeta, Bermudez-Cameo, and Guerrero]{berenguel2023fredsnet}
Bruno Berenguel-Baeta, Jesus Bermudez-Cameo, and Jose~J Guerrero.
\newblock Fredsnet: Joint monocular depth and semantic segmentation with fast fourier convolutions from single panoramas.
\newblock In \emph{2023 IEEE International Conference on Robotics and Automation (ICRA)}, pages 6080--6086. IEEE, 2023.

\bibitem[Bhat et~al.(2023)Bhat, Birkl, Wofk, Wonka, and M{\"u}ller]{bhat2023zoedepth}
Shariq~Farooq Bhat, Reiner Birkl, Diana Wofk, Peter Wonka, and Matthias M{\"u}ller.
\newblock Zoedepth: Zero-shot transfer by combining relative and metric depth.
\newblock \emph{arXiv preprint arXiv:2302.12288}, 2023.

\bibitem[Cao and Wang(2024)]{cao2024monocular}
Zidong Cao and Lin Wang.
\newblock Monocular 360 depth estimation via spherical fully-connected crfs.
\newblock \emph{IEEE Robotics and Automation Letters}, 10\penalty0 (2):\penalty0 1409--1416, 2024.

\bibitem[Cao et~al.(2025)Cao, Zhu, Zhang, Ai, Bai, Zhao, and Wang]{cao2025panda}
Zidong Cao, Jinjing Zhu, Weiming Zhang, Hao Ai, Haotian Bai, Hengshuang Zhao, and Lin Wang.
\newblock Panda: Towards panoramic depth anything with unlabeled panoramas and m{\"o}bius spatial augmentation.
\newblock In \emph{2025 IEEE/CVF Conference on Computer Vision and Pattern Recognition (CVPR)}, pages 982--992. IEEE, 2025.

\bibitem[Chang et~al.(2017)Chang, Dai, Funkhouser, Halber, Niessner, Savva, Song, Zeng, and Zhang]{chang2017matterport3d}
Angel Chang, Angela Dai, Thomas Funkhouser, Maciej Halber, Matthias Niessner, Manolis Savva, Shuran Song, Andy Zeng, and Yinda Zhang.
\newblock Matterport3d: Learning from rgb-d data in indoor environments.
\newblock \emph{arXiv preprint arXiv:1709.06158}, 2017.

\bibitem[Cohen et~al.(2018)Cohen, Geiger, K{\"o}hler, and Welling]{cohen2018spherical}
Taco~S Cohen, Mario Geiger, Jonas K{\"o}hler, and Max Welling.
\newblock Spherical cnns.
\newblock \emph{arXiv preprint arXiv:1801.10130}, 2018.

\bibitem[Coors et~al.(2018)Coors, Condurache, and Geiger]{coors2018spherenet}
Benjamin Coors, Alexandru~Paul Condurache, and Andreas Geiger.
\newblock Spherenet: Learning spherical representations for detection and classification in omnidirectional images.
\newblock In \emph{European conference on computer vision}, pages 525--541. Springer, 2018.

\bibitem[Defferrard et~al.(2020)Defferrard, Milani, Gusset, and Perraudin]{defferrard2020deepsphere}
Micha{\"e}l Defferrard, Martino Milani, Fr{\'e}d{\'e}rick Gusset, and Nathana{\"e}l Perraudin.
\newblock Deepsphere: a graph-based spherical cnn.
\newblock \emph{arXiv preprint arXiv:2012.15000}, 2020.

\bibitem[Eigen et~al.(2014)Eigen, Puhrsch, and Fergus]{eigen2014depth}
David Eigen, Christian Puhrsch, and Rob Fergus.
\newblock Depth map prediction from a single image using a multi-scale deep network.
\newblock \emph{Advances in neural information processing systems}, 27, 2014.

\bibitem[Esteves et~al.(2023)Esteves, Slotine, and Makadia]{esteves2023scaling}
Carlos Esteves, Jean-Jacques Slotine, and Ameesh Makadia.
\newblock Scaling spherical cnns.
\newblock \emph{arXiv preprint arXiv:2306.05420}, 2023.

\bibitem[Gal and Ghahramani(2016)]{gal2016dropout}
Yarin Gal and Zoubin Ghahramani.
\newblock Dropout as a bayesian approximation: Representing model uncertainty in deep learning.
\newblock In \emph{international conference on machine learning}, pages 1050--1059. PMLR, 2016.

\bibitem[Gonz{\'a}lez(2010)]{gonzalez2010measurement}
{\'A}lvaro Gonz{\'a}lez.
\newblock Measurement of areas on a sphere using fibonacci and latitude--longitude lattices.
\newblock \emph{Mathematical geosciences}, 42\penalty0 (1):\penalty0 49--64, 2010.

\bibitem[He et~al.(2022)He, Chen, Xie, Li, Doll{\'a}r, and Girshick]{he2022masked}
Kaiming He, Xinlei Chen, Saining Xie, Yanghao Li, Piotr Doll{\'a}r, and Ross Girshick.
\newblock Masked autoencoders are scalable vision learners.
\newblock In \emph{2022 IEEE/CVF conference on computer vision and pattern recognition (CVPR)}, pages 15979--15988. IEEE, 2022.

\bibitem[Huang et~al.(2026)Huang, Zhang, Zhang, Lai, Rosin, and Dodgson]{huang2026multi}
Kun Huang, Fang-Lue Zhang, Fangfang Zhang, Yu-Kun Lai, Paul~L Rosin, and Neil~A Dodgson.
\newblock Multi-task geometric estimation of depth and surface normal from monocular 360° images.
\newblock \emph{Computational Visual Media}, 2026.

\bibitem[Jiang et~al.(2021)Jiang, Sheng, Zhu, Dong, and Huang]{jiang2021unifuse}
Hualie Jiang, Zhe Sheng, Siyu Zhu, Zilong Dong, and Rui Huang.
\newblock Unifuse: Unidirectional fusion for 360 panorama depth estimation.
\newblock \emph{IEEE Robotics and Automation Letters}, 6\penalty0 (2):\penalty0 1519--1526, 2021.

\bibitem[Junayed et~al.(2022)Junayed, Sadeghzadeh, Islam, Wong, and Ayd{\i}n]{junayed2022himode}
Masum~Shah Junayed, Arezoo Sadeghzadeh, Md~Baharul Islam, Lai-Kuan Wong, and Tarkan Ayd{\i}n.
\newblock Himode: A hybrid monocular omnidirectional depth estimation model.
\newblock In \emph{2022 IEEE/CVF Conference on Computer Vision and Pattern Recognition Workshops (CVPRW)}, pages 5208--5217. IEEE, 2022.

\bibitem[Kendall and Gal(2017)]{kendall2017uncertainties}
Alex Kendall and Yarin Gal.
\newblock What uncertainties do we need in bayesian deep learning for computer vision?
\newblock \emph{Advances in neural information processing systems}, 30, 2017.

\bibitem[Laina et~al.(2016)Laina, Rupprecht, Belagiannis, Tombari, and Navab]{laina2016deeper}
Iro Laina, Christian Rupprecht, Vasileios Belagiannis, Federico Tombari, and Nassir Navab.
\newblock Deeper depth prediction with fully convolutional residual networks.
\newblock In \emph{2016 Fourth international conference on 3D vision (3DV)}, pages 239--248. IEEE, 2016.

\bibitem[Lee et~al.(2025)Lee, Park, Lee, and Joo]{lee2025hush}
Jongsung Lee, Harin Park, Byeong-Uk Lee, and Kyungdon Joo.
\newblock Hush: Holistic panoramic 3d scene understanding using spherical harmonics.
\newblock In \emph{Proceedings of the Computer Vision and Pattern Recognition Conference}, pages 16599--16608, 2025.

\bibitem[Li et~al.(2025)Li, Zheng, He, Liu, Lin, Yang, Chen, and Guo]{li20252}
Haodong Li, Wangguangdong Zheng, Jing He, Yuhao Liu, Xin Lin, Xin Yang, Ying-Cong Chen, and Chunchao Guo.
\newblock Da$^{2}$: Depth anything in any direction.
\newblock \emph{arXiv preprint arXiv:2509.26618}, 2025.

\bibitem[Li et~al.(2021)Li, Yan, Duan, and Ren]{li2021panodepth}
Yuyan Li, Zhixin Yan, Ye Duan, and Liu Ren.
\newblock Panodepth: A two-stage approach for monocular omnidirectional depth estimation.
\newblock In \emph{2021 International Conference on 3D Vision (3DV)}, pages 648--658. IEEE, 2021.

\bibitem[Li et~al.(2022)Li, Guo, Yan, Huang, Duan, and Ren]{li2022omnifusion}
Yuyan Li, Yuliang Guo, Zhixin Yan, Xinyu Huang, Ye Duan, and Liu Ren.
\newblock Omnifusion: 360 monocular depth estimation via geometry-aware fusion.
\newblock In \emph{2022 IEEE/CVF Conference on Computer Vision and Pattern Recognition (CVPR)}, pages 2791--2800. IEEE, 2022.

\bibitem[Lin et~al.(2026)Lin, Song, Zhang, Lu, Li, Du, Yang, Nguyen, and Qi]{lin2026depth}
Xin Lin, Meixi Song, Dizhe Zhang, Wenxuan Lu, Haodong Li, Bo Du, Ming-Hsuan Yang, Truong Nguyen, and Lu Qi.
\newblock Depth any panoramas: A foundation model for panoramic depth estimation.
\newblock In \emph{Proceedings of the IEEE/CVF Conference on Computer Vision and Pattern Recognition}, pages 26835--26844, 2026.

\bibitem[Loshchilov and Hutter(2017)]{loshchilov2017decoupled}
Ilya Loshchilov and Frank Hutter.
\newblock Decoupled weight decay regularization.
\newblock \emph{arXiv preprint arXiv:1711.05101}, 2017.

\bibitem[Mohadikar and Duan(2025{\natexlab{a}})]{mohadikar2025omnidiffusion}
Payal Mohadikar and Ye Duan.
\newblock Omnidiffusion: Reformulating 360 monocular depth estimation using semantic and surface normal conditioned diffusion.
\newblock In \emph{2025 IEEE/CVF Winter Conference on Applications of Computer Vision (WACV)}, pages 8068--8078. IEEE, 2025{\natexlab{a}}.

\bibitem[Mohadikar and Duan(2025{\natexlab{b}})]{mohadikar2025sn360}
Payal Mohadikar and Ye Duan.
\newblock Sn360: semantic and surface normal cascaded multi-task 360 monocular depth estimation.
\newblock \emph{IEEE Access}, 13:\penalty0 127599--127613, 2025{\natexlab{b}}.

\bibitem[Pintore et~al.(2021)Pintore, Agus, Almansa, Schneider, and Gobbetti]{pintore2021slicenet}
Giovanni Pintore, Marco Agus, Eva Almansa, Jens Schneider, and Enrico Gobbetti.
\newblock Slicenet: deep dense depth estimation from a single indoor panorama using a slice-based representation.
\newblock In \emph{2021 IEEE/CVF Conference on Computer Vision and Pattern Recognition (CVPR)}, pages 11531--11540. IEEE, 2021.

\bibitem[Qi et~al.(2017{\natexlab{a}})Qi, Su, Mo, and Guibas]{qi2017pointnet}
Charles~R Qi, Hao Su, Kaichun Mo, and Leonidas~J Guibas.
\newblock Pointnet: Deep learning on point sets for 3d classification and segmentation.
\newblock In \emph{Proceedings of the IEEE conference on computer vision and pattern recognition}, pages 652--660, 2017{\natexlab{a}}.

\bibitem[Qi et~al.(2017{\natexlab{b}})Qi, Yi, Su, and Guibas]{qi2017pointnet++}
Charles~Ruizhongtai Qi, Li Yi, Hao Su, and Leonidas~J Guibas.
\newblock Pointnet++: Deep hierarchical feature learning on point sets in a metric space.
\newblock \emph{Advances in neural information processing systems}, 30, 2017{\natexlab{b}}.

\bibitem[Ranftl et~al.(2020)Ranftl, Lasinger, Hafner, Schindler, and Koltun]{ranftl2020towards}
Ren{\'e} Ranftl, Katrin Lasinger, David Hafner, Konrad Schindler, and Vladlen Koltun.
\newblock Towards robust monocular depth estimation: Mixing datasets for zero-shot cross-dataset transfer.
\newblock \emph{IEEE transactions on pattern analysis and machine intelligence}, 44\penalty0 (3):\penalty0 1623--1637, 2020.

\bibitem[Ranftl et~al.(2021)Ranftl, Bochkovskiy, and Koltun]{ranftl2021vision}
Ren{\'e} Ranftl, Alexey Bochkovskiy, and Vladlen Koltun.
\newblock Vision transformers for dense prediction.
\newblock In \emph{2021 IEEE/CVF International Conference on Computer Vision (ICCV)}, pages 12159--12168. IEEE, 2021.

\bibitem[Rey-Area et~al.(2022)Rey-Area, Yuan, and Richardt]{rey2022360monodepth}
Manuel Rey-Area, Mingze Yuan, and Christian Richardt.
\newblock 360monodepth: High-resolution 360 monocular depth estimation.
\newblock In \emph{2022 IEEE/CVF Conference on Computer Vision and Pattern Recognition (CVPR)}, pages 3752--3762. IEEE, 2022.

\bibitem[Ronneberger et~al.(2015)Ronneberger, Fischer, and Brox]{ronneberger2015u}
Olaf Ronneberger, Philipp Fischer, and Thomas Brox.
\newblock U-net: Convolutional networks for biomedical image segmentation.
\newblock In \emph{International Conference on Medical image computing and computer-assisted intervention}, pages 234--241. Springer, 2015.

\bibitem[Seitzer et~al.(2022)Seitzer, Tavakoli, Antic, and Martius]{seitzer2022pitfalls}
Maximilian Seitzer, Arash Tavakoli, Dimitrije Antic, and Georg Martius.
\newblock On the pitfalls of heteroscedastic uncertainty estimation with probabilistic neural networks.
\newblock \emph{arXiv preprint arXiv:2203.09168}, 2022.

\bibitem[Shen et~al.(2022)Shen, Lin, Liao, Nie, Zheng, and Zhao]{shen2022panoformer}
Zhijie Shen, Chunyu Lin, Kang Liao, Lang Nie, Zishuo Zheng, and Yao Zhao.
\newblock Panoformer: panorama transformer for indoor 360$^\circ$ depth estimation.
\newblock In \emph{European Conference on Computer Vision}, pages 195--211. Springer, 2022.

\bibitem[Shen et~al.(2026{\natexlab{a}})Shen, Lin, Nie, Liao, Lin, and Zhao]{shen2026revisiting}
Zhijie Shen, Chunyu Lin, Lang Nie, Kang Liao, Weisi Lin, and Yao Zhao.
\newblock Revisiting 360 depth estimation with {PanoGabor}: A new fusion perspective.
\newblock \emph{IEEE Transactions on Pattern Analysis and Machine Intelligence}, 48\penalty0 (5):\penalty0 5979--5991, 2026{\natexlab{a}}.

\bibitem[Shen et~al.(2026{\natexlab{b}})Shen, Lin, Zheng, Li, Cong, Bai, and Zhao]{shen2026fsg}
Zhijie Shen, Chunyu Lin, Shuai Zheng, Feng Li, Runmin Cong, Huihui Bai, and Yao Zhao.
\newblock Decoupling spherical reasoning from dense prediction for 360$^\circ$ depth estimation.
\newblock \emph{arXiv preprint arXiv:2609.38856}, 2026{\natexlab{b}}.

\bibitem[Su and Grauman(2017)]{su2017learning}
Yu-Chuan Su and Kristen Grauman.
\newblock Learning spherical convolution for fast features from 360 imagery.
\newblock \emph{Advances in neural information processing systems}, 30, 2017.

\bibitem[Sun et~al.(2021)Sun, Sun, and Chen]{sun2021hohonet}
Cheng Sun, Min Sun, and Hwann-Tzong Chen.
\newblock Hohonet: 360 indoor holistic understanding with latent horizontal features.
\newblock In \emph{2021 IEEE/CVF Conference on Computer Vision and Pattern Recognition (CVPR)}, pages 2573--2582. IEEE, 2021.

\bibitem[Thomas et~al.(2019)Thomas, Qi, Deschaud, Marcotegui, Goulette, and Guibas]{thomas2019kpconv}
Hugues Thomas, Charles~R Qi, Jean-Emmanuel Deschaud, Beatriz Marcotegui, Fran{\c{c}}ois Goulette, and Leonidas~J Guibas.
\newblock Kpconv: Flexible and deformable convolution for point clouds.
\newblock In \emph{Proceedings of the IEEE/CVF international conference on computer vision}, pages 6411--6420, 2019.

\bibitem[Vaswani et~al.(2017)Vaswani, Shazeer, Parmar, Uszkoreit, Jones, Gomez, Kaiser, and Polosukhin]{vaswani2017attention}
Ashish Vaswani, Noam Shazeer, Niki Parmar, Jakob Uszkoreit, Llion Jones, Aidan~N Gomez, {\L}ukasz Kaiser, and Illia Polosukhin.
\newblock Attention is all you need.
\newblock \emph{Advances in neural information processing systems}, 30, 2017.

\bibitem[Wang et~al.(2020)Wang, Yeh, Sun, Chiu, and Tsai]{wang2020bifuse}
Fu-En Wang, Yu-Hsuan Yeh, Min Sun, Wei-Chen Chiu, and Yi-Hsuan Tsai.
\newblock Bifuse: Monocular 360 depth estimation via bi-projection fusion.
\newblock In \emph{2020 IEEE/CVF Conference on Computer Vision and Pattern Recognition (CVPR)}, pages 459--468. IEEE, 2020.

\bibitem[Wang et~al.(2022)Wang, Yeh, Tsai, Chiu, and Sun]{wang2022bifuse++}
Fu-En Wang, Yu-Hsuan Yeh, Yi-Hsuan Tsai, Wei-Chen Chiu, and Min Sun.
\newblock Bifuse++: Self-supervised and efficient bi-projection fusion for 360 depth estimation.
\newblock \emph{IEEE transactions on pattern analysis and machine intelligence}, 45\penalty0 (5):\penalty0 5448--5460, 2022.

\bibitem[Wang et~al.(2019)Wang, Sun, Liu, Sarma, Bronstein, and Solomon]{wang2019dynamic}
Yue Wang, Yongbin Sun, Ziwei Liu, Sanjay~E Sarma, Michael~M Bronstein, and Justin~M Solomon.
\newblock Dynamic graph cnn for learning on point clouds.
\newblock \emph{ACM Transactions on Graphics (tog)}, 38\penalty0 (5):\penalty0 1--12, 2019.

\bibitem[Yang et~al.(2024{\natexlab{a}})Yang, Kang, Huang, Xu, Feng, and Zhao]{yang2024depth}
Lihe Yang, Bingyi Kang, Zilong Huang, Xiaogang Xu, Jiashi Feng, and Hengshuang Zhao.
\newblock Depth anything: Unleashing the power of large-scale unlabeled data.
\newblock In \emph{2024 IEEE/CVF Conference on Computer Vision and Pattern Recognition (CVPR)}, pages 10371--10381. IEEE, 2024{\natexlab{a}}.

\bibitem[Yang et~al.(2024{\natexlab{b}})Yang, Kang, Huang, Zhao, Xu, Feng, and Zhao]{yang2024depthv2}
Lihe Yang, Bingyi Kang, Zilong Huang, Zhen Zhao, Xiaogang Xu, Jiashi Feng, and Hengshuang Zhao.
\newblock Depth anything v2.
\newblock \emph{Advances in neural information processing systems}, 37:\penalty0 21875--21911, 2024{\natexlab{b}}.

\bibitem[Yin et~al.(2023)Yin, Zhang, Chen, Cai, Yu, Wang, Chen, and Shen]{yin2023metric3d}
Wei Yin, Chi Zhang, Hao Chen, Zhipeng Cai, Gang Yu, Kaixuan Wang, Xiaozhi Chen, and Chunhua Shen.
\newblock Metric3d: Towards zero-shot metric 3d prediction from a single image.
\newblock In \emph{2023 IEEE/CVF International Conference on Computer Vision (ICCV)}, pages 9009--9019. IEEE, 2023.

\bibitem[Yun et~al.(2022)Yun, Lee, and Rhee]{yun2022improving}
Ilwi Yun, Hyuk-Jae Lee, and Chae~Eun Rhee.
\newblock Improving 360 monocular depth estimation via non-local dense prediction transformer and joint supervised and self-supervised learning.
\newblock In \emph{Proceedings of the AAAI Conference on Artificial Intelligence}, pages 3224--3233, 2022.

\bibitem[Yun et~al.(2023)Yun, Shin, Lee, Lee, and Rhee]{yun2023egformer}
Ilwi Yun, Chanyong Shin, Hyunku Lee, Hyuk-Jae Lee, and Chae~Eun Rhee.
\newblock Egformer: Equirectangular geometry-biased transformer for 360 depth estimation.
\newblock In \emph{Proceedings of the IEEE/CVF International Conference on Computer Vision (ICCV)}, pages 6078--6089, 2023.

\bibitem[Zhao et~al.(2021)Zhao, Jiang, Jia, Torr, and Koltun]{zhao2021point}
Hengshuang Zhao, Li Jiang, Jiaya Jia, Philip~HS Torr, and Vladlen Koltun.
\newblock Point transformer.
\newblock In \emph{Proceedings of the IEEE/CVF international conference on computer vision}, pages 16259--16268, 2021.

\bibitem[Zheng et~al.(2020)Zheng, Zhang, Li, Tang, Gao, and Zhou]{zheng2020structured3d}
Jia Zheng, Junfei Zhang, Jing Li, Rui Tang, Shenghua Gao, and Zihan Zhou.
\newblock Structured3d: A large photo-realistic dataset for structured 3d modeling.
\newblock In \emph{European Conference on Computer Vision}, pages 519--535. Springer, 2020.

\bibitem[Zioulis et~al.(2018)Zioulis, Karakottas, Zarpalas, and Daras]{zioulis2018omnidepth}
Nikolaos Zioulis, Antonis Karakottas, Dimitrios Zarpalas, and Petros Daras.
\newblock Omnidepth: Dense depth estimation for indoors spherical panoramas.
\newblock In \emph{European conference on computer vision}, pages 453--471. Springer, 2018.

\end{thebibliography}
}


\appendix
% ======================================================================
% APPENDIX
% ======================================================================

\clearpage

\section*{Appendix Overview}

The appendix is organized as follows.
\begin{itemize}
    \item Appendix~\ref{sec:appendix_code_release} details the code release, including links to the codebases and datasets used in this project.
    \item Appendix~\ref{sec:appendix_related_work} provides a discussion of related work.
    \item Appendix~\ref{sec:appendix_additional_method_details} provides additional architectural, geometric, loss, and prediction details.
    \item Appendix~\ref{sec:appendix_dataset_details} documents the complete dataset inventory and supervision ranges.
    \item Appendix~\ref{sec:appendix_training_details} provides training, optimization, augmentation, initialization, and implementation details.
    \item Appendix~\ref{sec:appendix_benchmarks} reports expanded benchmark comparisons, metric definitions, and evaluation-protocol details.
    \item Appendix~\ref{sec:appendix_ablations} provides additional ablation studies.
    \item Appendix~\ref{sec:appendix_segmentation} evaluates transfer of the learned representation to segmentation tasks.
    \item Appendix~\ref{sec:appendix_additional_uncertainty} reports additional uncertainty evaluation.
    \item Appendix~\ref{sec:appendix_limitations} discusses limitations.
    \item Appendix~\ref{sec:appendix_impact_statement} discusses broader impact.
    \item Appendix~\ref{sec:appendix_qualitative_results} shows some qualitative results.
\end{itemize}

% ======================================================================
% A. CODE RELEASE
% ======================================================================

\section{Code Release}
\label{sec:appendix_code_release}
% Code and preprocessed datasets are available at {\tt https://anonymous-url}. 
Information about code, pretrained models, datasets, and additional resources is available at \url{https://representation-learning.github.io/nebula/}.

% ======================================================================
% B. EXTENDED RELATED WORK
% ======================================================================

\section{Extended Related Work}
\label{sec:appendix_related_work}

% ----------------------------------------------------------------------
% PERSPECTIVE MONOCULAR DEPTH ESTIMATION
% ----------------------------------------------------------------------

\subsection{Perspective Monocular Depth Estimation}
\label{sec:appendix_related_perspective}

Monocular depth estimation has traditionally been formulated as dense
prediction from a single perspective RGB image. Early supervised approaches
demonstrated that convolutional networks could recover both global scene
structure and local depth from monocular cues
\citep{eigen2014depth, laina2016deeper}. Subsequent methods improved
generalization through stronger architectures and increasingly diverse
training data.

MiDaS~\citep{ranftl2020towards} introduced mixed-dataset training with
scale- and shift-invariant objectives to improve cross-dataset relative-depth
estimation, while DPT~\citep{ranftl2021vision} leveraged vision transformers to
capture global context for dense prediction. Later approaches extended this
direction toward metric depth. ZoeDepth~\citep{bhat2023zoedepth} combines
relative-depth representations with metric-depth estimation, while
Metric3D~\citep{yin2023metric3d} addresses metric ambiguity across cameras
through canonical camera transformations.

More recently, large-scale depth foundation models have demonstrated the
importance of data scale and pseudo-label supervision for robust monocular
depth estimation for rectilinear images. Depth Anything~\citep{yang2024depth} scales training to large collections of unlabeled images using teacher-generated pseudo-depth supervision. Depth Anything V2~\citep{yang2024depthv2}
further develops this paradigm through high-quality synthetic supervision,
larger teacher models, and pseudo-labeled real imagery.

\nebula studies a complementary setting by learning panoramic metric depth
from the target dataset's native annotations without external images,
pretrained backbones, or depth teachers in the primary experiments.

% ----------------------------------------------------------------------
% MONOCULAR PANORAMIC DEPTH ESTIMATION
% ----------------------------------------------------------------------

\subsection{Monocular Panoramic Depth Estimation}
\label{sec:appendix_related_panorama}

Prior approaches to monocular panoramic depth estimation largely retain the
equirectangular image as the primary representation and modify conventional
image architectures to account for its projection geometry.
OmniDepth~\citep{zioulis2018omnidepth} applies distortion-aware convolutional
operators for equirectangular inputs, while
HoHoNet~\citep{sun2021hohonet} and SliceNet~\citep{pintore2021slicenet} exploit
the characteristic horizontal structure of indoor panoramas to aggregate
scene context efficiently.

Other methods mitigate equirectangular distortion through complementary
projections. BiFuse~\citep{wang2020bifuse, wang2022bifuse++} jointly processes equirectangular
and cubemap representations, and UniFuse~\citep{jiang2021unifuse} improves this
paradigm through unidirectional fusion of cubemap features into an ERP
representation.

A second family of approaches reduces distortion by processing locally
perspective or tangent representations.
PanoFormer~\citep{shen2022panoformer} introduces panorama-specific transformer
processing over tangent-domain patches, while
OmniFusion~\citep{li2022omnifusion} extracts features from tangent views and
combines them through geometry-aware fusion and global context modeling.
PanoDepth~\citep{li2021panodepth} instead formulates monocular panoramic
depth through view synthesis followed by spherical stereo matching.

Related approaches such as NLDPT~\citep{yun2022improving} combine 
local feature extraction with attention or global-context mechanisms. 
HiMODE~\citep{junayed2022himode} combines multi-scale convolutional 
features with a transformer-based encoder-decoder and context refinement,
FreDSNet~\citep{berenguel2023fredsnet} uses frequency-domain processing and joint
depth--semantic prediction, SN360~\citep{mohadikar2025sn360} incorporates semantic
and surface-normal cues, and CRF360D~\citep{cao2024monocular} models 
long-range dependencies through spherical conditional random fields.

More recently, panoramic depth estimation has begun to benefit from
large-scale pretrained perspective models. PanDA~\citep{cao2025panda} adapts
pretrained depth representations to panoramic imagery using semi-supervised
learning, pseudo-label supervision, and panorama-specific augmentation. DA$^2$~\citep{li20252} combines
large-scale panoramic data curation with spherical geometric processing, while
DAP~\citep{lin2026depth} further scales panoramic pseudo-label curation and
optimization using a large pretrained visual backbone.

\nebula differs from these ERP- and projection-based approaches at the level of representation.
Rather than compensating for ERP distortion within a two-dimensional network,
transforming the panorama into multiple perspective views, or adapting a
pretrained perspective backbone as the deployed panoramic architecture,
\nebula removes the projection grid from the learned representation.

% ----------------------------------------------------------------------
% SPHERICAL REPRESENTATION LEARNING
% ----------------------------------------------------------------------

\subsection{Spherical Representation Learning}
\label{sec:appendix_related_spherical}

% Spherical convolutional networks provide a natural geometric foundation for
% processing signals defined on the sphere. SPHConv~\citep{su2017learning}
% learns distortion-aware filters that allow convolution over equirectangular
% inputs to approximate perspective convolution on corresponding tangent views.

Spherical convolutional networks provide a natural geometric foundation for processing signals defined on the sphere. SPHConv~\citep{su2017learning} learns distortion-aware filters that allow convolution over equirectangular inputs to approximate perspective convolution on corresponding tangent views. SphereNet~\citep{coors2018spherenet} incorporates spherical projection
geometry into convolutional sampling for omnidirectional images, while retaining an image-based representation. S$^2$CNN~\citep{cohen2018spherical} defines spherical convolution through correlations on the sphere and rotation group, using spectral representations to obtain rotation-equivariant features. Subsequent work improves the computational scalability of spherical CNNs for higher-resolution spherical signals \citep{esteves2023scaling}.

% S$^2$CNN~\citep{cohen2018spherical} instead defines spherical convolution through
% correlations on the sphere and rotation group, using spectral representations
% to obtain rotation-equivariant features. Related work develops spherical and
% $\mathrm{SO}(3)$-equivariant convolutional architectures and improves their computational scalability for high-resolution spherical signals \citep{esteves2023scaling}.

Alternative discretizations avoid the latitude--longitude grid altogether. Geodesic and approximately equal-area grids provide more spatially uniform spherical sampling than latitude--longitude grids, as exploited by icosahedral spherical architectures~\citep{benny2025sphereuformer}. DeepSphere~\citep{defferrard2020deepsphere} instead formulates spherical signal processing as graph convolution over a discretized sphere.

% Alternative discretizations avoid the latitude--longitude grid altogether.
% Geodesic and approximately equal-area grids provide more spatially uniform
% spherical sampling than latitude--longitude grids \citep{defferrard2020deepsphere, benny2025sphereuformer}, while DeepSphere~\citep{defferrard2020deepsphere} formulates
% spherical signal processing as graph convolution over a discretized sphere.

Fibonacci lattices provide a simple, deterministic construction with approximately uniform coverage of the sphere and have been studied as an alternative to conventional latitude--longitude discretizations for spherical sampling and numerical integration~\citep{gonzalez2010measurement}. SphereUFormer~\citep{benny2025sphereuformer} uses a U-shaped spherical transformer with local self-attention over an icosphere hierarchy for depth estimation and semantic segmentation. Rather than relying on SphereUFormer's spherical self-attention over an icosphere hierarchy, \nebula uses deterministic directional \textit{Slot Convolutions} over a Fibonacci lattice with learned child-slot pooling and deconvolution.

\citet{shen2026fsg} leverages a Fibonacci Spherical Graph for intermediate contextual reasoning, lifting ERP features onto Fibonacci nodes and using the resulting spherical context to condition dense ERP depth prediction. In contrast, \nebula uses Fibonacci points as both its input and output domains, predicting metric depth directly on the sphere.

% SphereUFormer~\citep{benny2025sphereuformer} uses a U-shaped spherical transformer with local self-attention over an icosphere hierarchy for depth estimation and semantic segmentation. Shen et al.~\citep{shen2026fsg} leverage a Fibonacci Spherical Graph for intermediate contextual reasoning where ERP features are lifted onto Fibonacci nodes, and the resulting spherical context is used to condition dense ERP depth prediction.

Distinct from spectral spherical CNNs, \nebula does not perform convolution through spherical harmonics or correlations over \(\mathrm{SO}(3)\), nor does it define learned filters over ERP rows and columns. Instead, its local operators use fixed, directionally ordered neighborhoods on a Fibonacci-sampled sphere.

% \nebula uses Fibonacci samples as both its RGB input domain and depth output domain, with a hierarchical, point-native encoder--decoder built from \textit{Slot Convolution}, child-slot pooling, and \textit{Slot Deconvolution}. It differs from prior spherical CNNs in both its discretization and local operators. Specifically, it does not perform convolution through spherical harmonics or correlations over $\mathrm{SO}(3)$, nor does it define learned filters over ERP rows and columns. Instead, it constructs local neighborhoods directly on a Fibonacci-sampled sphere and organizes them into fixed spherical slots.

% ----------------------------------------------------------------------
% POINT BASED GEOMETRY
% ----------------------------------------------------------------------

\subsection{Point-Based Geometric Learning}
\label{sec:appendix_related_points}

Point-based neural networks provide an alternative to rasterized
representations by operating directly on samples in geometric space.
PointNet~\citep{qi2017pointnet} introduced permutation-invariant aggregation
for unordered point sets, while PointNet++~\citep{qi2017pointnet++} extended
this formulation with hierarchical sampling and local neighborhood
aggregation.

Subsequent approaches incorporate stronger geometric inductive biases.
DGCNN~\citep{wang2019dynamic} dynamically constructs local graphs and aggregates
edge features, KPConv~\citep{thomas2019kpconv} defines learnable convolutional
kernels over local point neighborhoods, and Point
Transformer~\citep{zhao2021point} uses position-aware
self-attention to model interactions between neighboring points.

% \nebula shares the principle of operating directly on points but exploits
% additional structure specific to panoramic imagery. As such, its samples lie on a known spherical manifold rather than an arbitrary three-dimensional point cloud. This allows local neighbors to be organized into geometrically consistent slots with deterministic, image-independent topology precomputed for the
% canonical spherical canvas.

\nebula shares the principle of operating directly on points but exploits additional structure specific to panoramic imagery. Its samples lie on a
known spherical manifold rather than forming an arbitrary three-dimensional
point cloud. This allows local neighbors to be organized into geometrically
consistent slots with deterministic, image-independent topology precomputed
for the canonical spherical canvas.

% ----------------------------------------------------------------------
% LARGE SCALE SUPERVISION FOR DEPTH ESTIMATION
% ----------------------------------------------------------------------

\subsection{Large-Scale Supervision for Depth Estimation}
\label{sec:appendix_related_supervision}

The limited availability of dense metric-depth annotations has motivated
depth-estimation methods to exploit supervision beyond manually labeled
datasets. Large-scale monocular models such as Depth Anything~\citep{yang2024depth} 
and Depth Anything V2~\citep{yang2024depthv2} demonstrate that teacher-generated
pseudo-labels on unlabeled imagery can substantially improve representation
quality and cross-dataset generalization.

Recent panoramic approaches, including PanDA~\citep{cao2025panda} and
DAP~\citep{lin2026depth}, extend this paradigm to $360^\circ$ imagery, while
methods such as NLDPT~\citep{yun2022improving} combine supervised and
self-supervised objectives to exploit additional unlabeled panoramic
observations.

% Complementary work has explored auxiliary geometric supervision beyond depth
% alone. Surface normals, semantic structure, consistency objectives, and
% multi-task predictions can provide additional constraints on scene geometry,
% particularly around object boundaries and geometrically ambiguous regions
% \citep{bozic2026unified, mohadikar2025sn360, huang2026multi, feng2022360, mohadikar2025omnidiffusion, jung2026rpg360}.

Complementary work has explored auxiliary geometric supervision beyond depth
alone. SN360~\citep{mohadikar2025sn360} incorporates semantic and surface-normal
information, while OmniDiffusion~\citep{mohadikar2025omnidiffusion}
uses semantic and surface-normal conditioning for diffusion-based
panoramic depth estimation. Multi-task geometric estimation further explores joint depth and surface-normal prediction~\citep{huang2026multi}.

% ----------------------------------------------------------------------
% PREDICTIVE UNCERTAINTY FOR DENSE PREDICTION
% ----------------------------------------------------------------------

\subsection{Predictive Uncertainty for Dense Prediction}
\label{sec:appendix_related_uncertainty}

Predictive uncertainty is commonly decomposed into \emph{aleatoric}
uncertainty, which captures ambiguity or noise inherent in the observations,
and \emph{epistemic} uncertainty, which captures uncertainty in the learned
model. \citet{kendall2017uncertainties} develop a Bayesian deep
learning framework that combines input-dependent heteroscedastic aleatoric
uncertainty with epistemic uncertainty and demonstrate the formulation on
dense vision tasks including monocular depth regression.

\nebula adopts this distinction for panoramic depth estimation. A learned
per-point heteroscedastic variance head models aleatoric uncertainty, while
Monte Carlo dropout~\citep{gal2016dropout} estimates epistemic uncertainty. After depth training, we freeze the backbone and depth head and fit only the variance head using a Gaussian negative log-likelihood with the squared depth residual. This separates variance fitting from depth optimization, motivated
by reported optimization pitfalls in heteroscedastic regression
\citep{seitzer2022pitfalls}. Complete
objectives and inference details are given in
Appendix~\ref{sec:appendix_prediction_heads}.
% ======================================================================
% C. ADDITIONAL METHOD DETAILS
% ======================================================================

\section{Additional Method Details}
\label{sec:appendix_additional_method_details}

We express feature tensors over the $N_\ell$ Fibonacci samples at each
hierarchy level. Normalization and feature aggregation use the points
retained by the dataset-specific input processing. Depth-target validity
masks are applied separately to losses and metrics.

% Storage and masking details are given in
% Appendix~\ref{sec:appendix_method_architecture}.

% ----------------------------------------------------------------------
% FIBONACCI SAMPLING GEOMETRY
% ----------------------------------------------------------------------

\subsection{Fibonacci Sampling Geometry}
\label{sec:appendix_spherical_geometry}

The Fibonacci construction used in
Section~\ref{sec:proposed_method_fibonacci_lattice_point_representation}
provides an approximately uniform distribution over spherical solid angle
\cite{gonzalez2010measurement}. This property allows each sampling point to
represent approximately the same portion of the spherical surface. If
$V_i$ denotes the spherical Voronoi region associated with Fibonacci sample
$\mathbf{p}_i$, an ideal equal-area discretization would satisfy
\begin{equation}
\operatorname{area}(V_i)
=
\frac{4\pi}{N}.
\label{eq:appendix_fibonacci_equal_area}
\end{equation}
Consequently, the expected number of samples falling within a
region of the sphere is approximately proportional to the spherical area
of that region.

%%%%%%%%%

For a unit sphere, the surface-area element at latitude $\alpha$ and
longitude $\phi$ is
\begin{equation}
dA = \cos\alpha\,d\alpha\,d\phi.
\end{equation}
Integrating over the full longitude range gives the area of an
infinitesimal latitude band,
\begin{equation}
dA = \int_0^{2\pi}\cos\alpha\,d\phi\,d\alpha
= 2\pi\cos\alpha\,d\alpha.
\end{equation}

Therefore, the area of a latitude band $[\alpha_1,\alpha_2]$ is
\begin{equation}
\begin{aligned}
A_{[\alpha_1,\alpha_2]}
&=
\int_{\alpha_1}^{\alpha_2}
2\pi\cos\alpha\,d\alpha
\\
&=
2\pi
\left(
\sin\alpha_2-\sin\alpha_1
\right).
\end{aligned}
\end{equation}

Since the unit sphere has surface area $4\pi$, the fraction of
the spherical surface contained within this latitude band is
\begin{equation}
f(\alpha_1,\alpha_2)
=
\frac{A_{[\alpha_1,\alpha_2]}}{4\pi}
=
\frac{\sin\alpha_2-\sin\alpha_1}{2}.
\label{eq:appendix_latitude_fraction}
\end{equation}

Under the approximately equal-area Fibonacci sampling, this area fraction
corresponds to the expected fraction of samples:
\begin{equation}
\frac{N_{[\alpha_1,\alpha_2]}}{N}
\approx
\frac{\sin\alpha_2-\sin\alpha_1}{2}.
\label{eq:appendix_fibonacci_latitude_fraction}
\end{equation}

For example, for the latitude range $[-30^\circ,30^\circ]$,
\begin{equation}
\begin{aligned}
\frac{N_{[-30^\circ,30^\circ]}}{N}
&\approx
\frac{\sin30^\circ-\sin(-30^\circ)}{2}
\\
&=
\frac{0.5-(-0.5)}{2}
\\
&=0.5.
\end{aligned}
\end{equation}

Thus, approximately $50\%$ of uniformly distributed spherical samples
are expected to lie within $\pm30^\circ$ latitude.

Similarly, for the latitude range $[-60^\circ,60^\circ]$,
%
% \begin{equation}
% \frac{N_{[-60^\circ,60^\circ]}}{N}
% \approx
% \frac{\sin60^\circ-\sin(-60^\circ)}{2}
% =
% \frac{0.8660-(-0.8660)}{2}
% \approx
% 0.8660.
% \end{equation}

\begin{equation}
\begin{aligned}
\frac{N_{[-60^\circ,60^\circ]}}{N}
&\approx
\frac{\sin60^\circ-\sin(-60^\circ)}{2}
\\
&=
\frac{0.8660-(-0.8660)}{2}
\\
&\approx 0.8660.
\end{aligned}
\end{equation}

Thus, approximately $86.6\%$ of uniformly distributed spherical samples
are expected to lie within $\pm60^\circ$ latitude.

We use this construction to generate the Fibonacci point set independently at each resolution of the \nebula hierarchy. Consequently, changing the number of points changes the spherical sampling density while preserving the same approximately uniform solid-angle sampling principle.

Separately, for face-based grouping and global aggregation, we partition the sphere into $K=32$ fixed macro-regions corresponding to the 20 hexagonal and 12 pentagonal faces of a truncated icosahedron. These regions do not define the underlying point sampling: the observations remain Fibonacci samples. Instead, the partition provides fixed spatial groups for batching and face-global feature aggregation. The spherical masking partitions are specified separately in Appendix~\ref{sec:appendix_ablation_pretraining}.

% ----------------------------------------------------------------------
% ERP SAMPLING CONVENTION
% ----------------------------------------------------------------------

\subsection{ERP Sampling Convention}
\label{sec:appendix_erp_sampling}

The spherical-to-ERP mapping used to associate each Fibonacci direction with
its RGB observation is defined in Eq.~\ref{eq:erp_mapping}. Under this
coordinate convention, azimuth is measured using
$\operatorname{atan2}(x,z)$, and the vertical coordinate increases with
$\arcsin(y)$. Consequently, the north pole $y=+1$ maps to $v=1$, while the
south pole $y=-1$ maps to $v=0$.

The resulting normalized coordinate $(u_i,v_i)$ is generally not located
exactly at an ERP pixel center. Let
$\mathcal{B}(u_i,v_i)$ denote the four ERP pixels surrounding the continuous
sampling coordinate. When bilinear sampling is used, the RGB feature assigned
to Fibonacci point $i$ is obtained by
\begin{equation}
\mathbf{f}_i
=
\sum_{q\in\mathcal{B}(u_i,v_i)}
w_{iq}\mathbf{I}_q,
\qquad
\sum_{q\in\mathcal{B}(u_i,v_i)}
w_{iq}
=
1.
\label{eq:appendix_fibonacci_bilinear_sampling}
\end{equation}
Depth targets are sampled analogously while respecting the validity mask of
the source depth map. Stanford uses bilinear RGB sampling in training, validation, and testing. Structured3D and Matterport3D retain nearest-sampled RGB features during training and use bilinear RGB sampling for validation and testing. These choices affect the sampled observations, while the Fibonacci coordinates, ordering, and hierarchy remain fixed.

This bilinear interpolation is distinct from the nearest-unused assignment
used to construct the \textit{Slot Convolution} topology. It determines the
RGB or depth value associated with an already-defined Fibonacci point, whereas
nearest-unused assignment determines which Fibonacci point is associated with
a \textit{Slot Convolution} support slot.

The ERP mapping is therefore used only to associate spherical directions with
their corresponding image observations. The resulting local point feature is
the sampled RGB value; absolute Cartesian or angular coordinates are not
concatenated to the learned local point feature.

% ----------------------------------------------------------------------
% SPHERICAL SLOT TOPOLOGY
% ----------------------------------------------------------------------

\subsection{Spherical Slot Topology}
\label{sec:appendix_slot_topology}

% ++++++++++++++++++++++++++++++++++++++++++++++++++++++++++++++++++++++
% CANONICAL SPHERICAL ORIENTATION
% ++++++++++++++++++++++++++++++++++++++++++++++++++++++++++++++++++++++

\paragraph{Canonical spherical orientation.}

For a center Fibonacci point
$\mathbf{p}_{\text{center}}\in\mathbb{S}^{2}$, let
\[
\mathbf{p}_{\text{global up}}
=
\begin{bmatrix}
0 & 1 & 0
\end{bmatrix}^{\top}
\]
be the \textit{global north pole} also referred to as the \textit{global up} point.

The unnormalized local east direction is
\begin{equation}
\mathbf{p}_{\text{local east, unnormalized}}
=
\mathbf{p}_{\text{global up}}
\times
\mathbf{p}_{\text{center}},
\label{eq:appendix_local_east_unnormalized}
\end{equation}
and
\begin{equation}
\mathbf{p}_{\text{local east}}
=
\frac{
\mathbf{p}_{\text{local east, unnormalized}}
}{
\left\|
\mathbf{p}_{\text{local east, unnormalized}}
\right\|_2
}.
\label{eq:appendix_local_east}
\end{equation}

The unnormalized local north direction is
\begin{equation}
\mathbf{p}_{\text{local north, unnormalized}}
=
\mathbf{p}_{\text{global up}}
-
\left(
\mathbf{p}_{\text{global up}}^{\top}
\mathbf{p}_{\text{center}}
\right)
\mathbf{p}_{\text{center}},
\label{eq:appendix_local_north_unnormalized}
\end{equation}
followed by
\begin{equation}
\mathbf{p}_{\text{local north}}
=
\frac{
\mathbf{p}_{\text{local north, unnormalized}}
}{
\left\|
\mathbf{p}_{\text{local north, unnormalized}}
\right\|_2
}.
\label{eq:appendix_local_north}
\end{equation}

A deterministic fallback reference axis is used near the poles, where the
cross-product construction becomes degenerate. Specifically, when the norm
of the tangent direction falls below $10^{-6}$, the local east direction is
set to $\left[1,0,0\right]^{\mathsf T}$. The local north direction is then
set to $\left[0,0,-1\right]^{\mathsf T}$ near the north pole and to
$\left[0,0,1\right]^{\mathsf T}$ near the south pole.

These vectors determine topology only and are not concatenated to the learned
per-point features.

% ++++++++++++++++++++++++++++++++++++++++++++++++++++++++++++++++++++++
% SLOT CONSTRUCCTION
% ++++++++++++++++++++++++++++++++++++++++++++++++++++++++++++++++++++++

\paragraph{Slot construction.}

The slots are defined in a local tangent plane reference frame at each
Fibonacci sample and subsequently mapped back to the spherical surface.
The construction uses the approximately equal-area property of the
Fibonacci sampling to define a resolution-dependent spatial scale.

At hierarchy level $\ell$, let $N_\ell$ denote the number of Fibonacci
samples on the unit sphere. The average sampling density is therefore
\begin{equation}
\rho_\ell
=
\frac{N_\ell}{4\pi},
\label{eq:appendix_sampling_density}
\end{equation}
where $4\pi$ is the surface area of the unit sphere. Equivalently, the
average spherical area represented by one sample is
\begin{equation}
A_\ell
=
\frac{1}{\rho_\ell}
=
\frac{4\pi}{N_\ell}.
\label{eq:appendix_fibonacci_sample_area}
\end{equation}
This is consistent with the approximately equal-area interpretation of
the Fibonacci lattice discussed in Section~\ref{sec:appendix_spherical_geometry} where the spherical Voronoi region $V_i$ associated with every sample would satisfy Eq.~\ref{eq:appendix_fibonacci_equal_area}.

The quantity $A_\ell$ is an area, whereas the slots require a
length-like angular scale. For a locally two-dimensional point
distribution, a characteristic inter-sample length scales with the
inverse square root of the sampling density. Thus,
\begin{equation}
d_\ell
\propto
\rho_\ell^{-1/2}
=
\sqrt{\frac{4\pi}{N_\ell}}.
\label{eq:appendix_density_length_scale}
\end{equation}
The proportionality reflects the fact that there is no unique distance
associated with an arbitrary Voronoi cell, and the Fibonacci lattice does
not have exactly constant nearest-neighbor distances. We adopt unit
proportionality as the normalization of the slot coordinate system and
define the characteristic angular scale
\begin{equation}
\delta_\ell
\approx
\sqrt{\frac{4\pi}{N_\ell}}.
\label{eq:appendix_fibonacci_spacing}
\end{equation}
This implies that $\delta_\ell$ should be interpreted as a density-derived
characteristic angular scale, not as an exact nearest-neighbor distance.
Since the sphere has unit radius, a length measured locally on the
surface is numerically equal to the corresponding angular displacement
in radians. The scale $\delta_\ell$ therefore provides a convenient
resolution-dependent conversion from dimensionless local slot
coordinates to angular displacements on the sphere.

Each slot $s$ is specified by a fixed two-dimensional offset
$(\Delta e_s,\Delta n_s)$ in the local tangent plane:
\begin{equation}
\mathbf{t}_s
=
\Delta e_s\mathbf{p}_{\text{local east}}
+
\Delta n_s\mathbf{p}_{\text{local north}}.
\label{eq:appendix_tangent_offset}
\end{equation}
Here,
$\mathbf{p}_{\text{local east}}$ and
$\mathbf{p}_{\text{local north}}$ form an orthonormal basis for the tangent
plane at $\mathbf{p}_{\text{center}}$. Consequently,
$\mathbf{t}_s$ specifies the direction and relative magnitude of the
slot displacement in local spherical coordinates.

The magnitude of the local offset is converted to an angular
displacement according to
\begin{equation}
\alpha_s
=
\delta_\ell
\left\|\mathbf{t}_s\right\|_2.
\label{eq:appendix_slot_angular_displacement}
\end{equation}
For a non-center slot, its direction is obtained by normalizing the
tangent displacement:
\begin{equation}
\hat{\mathbf{t}}_s
=
\frac{\mathbf{t}_s}
{\left\|\mathbf{t}_s\right\|_2}.
\label{eq:appendix_normalized_tangent}
\end{equation}
Because $\mathbf{p}_{\text{local east}}$ and
$\mathbf{p}_{\text{local north}}$ lie in the tangent plane,
$\hat{\mathbf{t}}_s$ is orthogonal to the radial vector:
\begin{equation}
\mathbf{p}_{\text{center}}^{\mathsf T}
\hat{\mathbf{t}}_s
=
0,
\qquad
\left\|\mathbf{p}_{\text{center}}\right\|_2
=
\left\|\hat{\mathbf{t}}_s\right\|_2
=
1.
\label{eq:appendix_tangent_properties}
\end{equation}

To map the local tangent-plane reference frame displacement onto the sphere, we follow the great-circle passing through $\mathbf{p}_{\text{center}}$ in the
direction $\hat{\mathbf{t}}_s$. A great circle is the intersection of the
sphere with a plane passing through the sphere center. Since
$\hat{\mathbf{t}}_s$ is tangent to the sphere at
$\mathbf{p}_{\text{center}}$, the two vectors span the plane containing
this great circle.

Parameterizing the great-circle motion by angular distance $\alpha$, the
point on the sphere can be written as
\begin{equation}
\mathbf{p}(\alpha)
=
a(\alpha)\mathbf{p}_{\text{center}}
+
b(\alpha)\hat{\mathbf{t}}_s.
\label{eq:appendix_gc_linear_combination}
\end{equation}
At $\alpha=0$, the curve must begin at
$\mathbf{p}_{\text{center}}$, and its initial direction must be
$\hat{\mathbf{t}}_s$. Thus,
\begin{equation}
\mathbf{p}(0)
=
\mathbf{p}_{\text{center}},
\qquad
\left.
\frac{d\mathbf{p}}{d\alpha}
\right|_{\alpha=0}
=
\hat{\mathbf{t}}_s.
\label{eq:appendix_gc_initial_conditions}
\end{equation}
Because the motion is along a unit sphere, the resulting point must also
satisfy
$\|\mathbf{p}(\alpha)\|_2=1$. Using the orthogonality in
Eq.~\ref{eq:appendix_tangent_properties}, this gives
\begin{equation}
\left\|
a(\alpha)\mathbf{p}_{\text{center}}
+
b(\alpha)\hat{\mathbf{t}}_s
\right\|_2^2
=
a(\alpha)^2+b(\alpha)^2
=
1.
\end{equation}
%
% The coefficients satisfying these conditions are
% %
% \begin{equation}
% a(\alpha)=\cos\alpha,
% \qquad
% b(\alpha)=\sin\alpha.
% \end{equation}
Since $\alpha$ parameterizes the great circle by angular
arc length on the unit sphere, the corresponding coefficients are
\begin{equation}
a(\alpha)=\cos\alpha,
\qquad
b(\alpha)=\sin\alpha.
\end{equation}

Hence, the great-circle parameterization is
\begin{equation}
\mathbf{p}(\alpha)
=
\mathbf{p}_{\text{center}}\cos\alpha
+
\hat{\mathbf{t}}_s\sin\alpha.
\label{eq:appendix_great_circle_parameterization}
\end{equation}
Evaluating this expression at the slot-specific angular displacement
$\alpha_s$ gives the target position
\begin{equation}
\mathbf{p}_{\text{target},s}
=
\mathbf{p}_{\text{center}}\cos\alpha_s
+
\hat{\mathbf{t}}_s\sin\alpha_s.
\label{eq:appendix_slot_target}
\end{equation}

The construction preserves the spherical constraint because
\begin{equation}
\begin{aligned}
\left\|\mathbf{p}_{\text{target},s}\right\|_2^2
&=
\cos^2\alpha_s
+
\sin^2\alpha_s
+
2\cos\alpha_s\sin\alpha_s
\mathbf{p}_{\text{center}}^{\mathsf T}\hat{\mathbf{t}}_s \\
&=
\cos^2\alpha_s+\sin^2\alpha_s
=
1.
\end{aligned}
\label{eq:appendix_slot_unit_norm}
\end{equation}
Moreover, when $\alpha_s=0$, the target reduces to
$\mathbf{p}_{\text{center}}$, while the initial direction of motion is
$\hat{\mathbf{t}}_s$. The resulting construction therefore maps the
fixed local slot pattern onto the spherical surface while preserving the
intended direction and angular displacement without treating
latitude--longitude coordinates as Euclidean coordinates.

% ++++++++++++++++++++++++++++++++++++++++++++++++++++++++++++++++++++++
% DISCRETE NEIGHBORHOOD ASSIGNMENT
% ++++++++++++++++++++++++++++++++++++++++++++++++++++++++++++++++++++++

\paragraph{Discrete neighborhood assignment.}

Because the Fibonacci lattice is discrete, the continuous target direction
$\mathbf{p}_{\text{target},s}$ from
Eq.~\ref{eq:appendix_slot_target} does not generally coincide exactly with an
available Fibonacci sample. For center point $i$, let
$\mathcal{C}_{\ell,i}$ denote the local candidate set of Fibonacci
samples at hierarchy level $\ell$. These candidate points are ranked by cosine
similarity to the continuous target direction.

Slots are processed in deterministic order. Let
$\mathcal{P}_{\ell,i,s}$ denote the set of Fibonacci samples already assigned
to earlier slots around center point $i$. The sample assigned to slot $s$ is
\begin{equation}
\mathcal{N}_{\ell}(i,s)
=
\arg\max_{
j\in
\mathcal{C}_{\ell,i}
\setminus
\mathcal{P}_{\ell,i,s}
}
\mathbf{p}_{\text{target},s}^{\top}
\mathbf{p}_{j}.
\label{eq:appendix_slotconv_nearest_unused}
\end{equation}
After assignment, the selected sample is inserted into the used set,
\begin{equation}
\mathcal{P}_{\ell,i,s+1}
=
\mathcal{P}_{\ell,i,s}
\cup
\left\{
\mathcal{N}_{\ell}(i,s)
\right\}.
\label{eq:appendix_slotconv_used_set}
\end{equation}
This nearest-unused rule prevents multiple slots around the same
center from collapsing onto the same Fibonacci point.

All neighborhood indices are precomputed from the fixed Fibonacci topology.
No image-dependent nearest-neighbor search is performed during the model
forward pass.

% ++++++++++++++++++++++++++++++++++++++++++++++++++++++++++++++++++++++
% ILLLUSTRATIVE S=9 NEIGHBORHHOOD
% ++++++++++++++++++++++++++++++++++++++++++++++++++++++++++++++++++++++

\paragraph{Illustrative $S=9$ neighborhood.}

A nine-slot neighborhood illustrates the correspondence with a conventional
$3\times3$ stencil,
\[
\begin{array}{ccc}
\mathrm{NW} & \mathrm{N} & \mathrm{NE} \\
\mathrm{W} & \mathrm{Center} & \mathrm{E} \\
\mathrm{SW} & \mathrm{S} & \mathrm{SE}
\end{array}
\]
with
\[
\begin{array}{ccl}
\text{Slot} & \text{Direction} & (\Delta e,\Delta n) \\
\hline
0 & \text{Center}     & (0,0) \\
1 & \text{East}       & (1,0) \\
2 & \text{West}       & (-1,0) \\
3 & \text{North}      & (0,1) \\
4 & \text{South}      & (0,-1) \\
5 & \text{North-East} & (1,1) \\
6 & \text{North-West} & (-1,1) \\
7 & \text{South-East} & (1,-1) \\
8 & \text{South-West} & (-1,-1).
\end{array}
\]

The current model uses $S=16$ slots by adding deterministic outward directions
while preserving the same canonical spherical orientation.

\begin{figure*}[ht]
    \centering
    \makebox[\linewidth][c]{%
        \includegraphics[width=\linewidth]{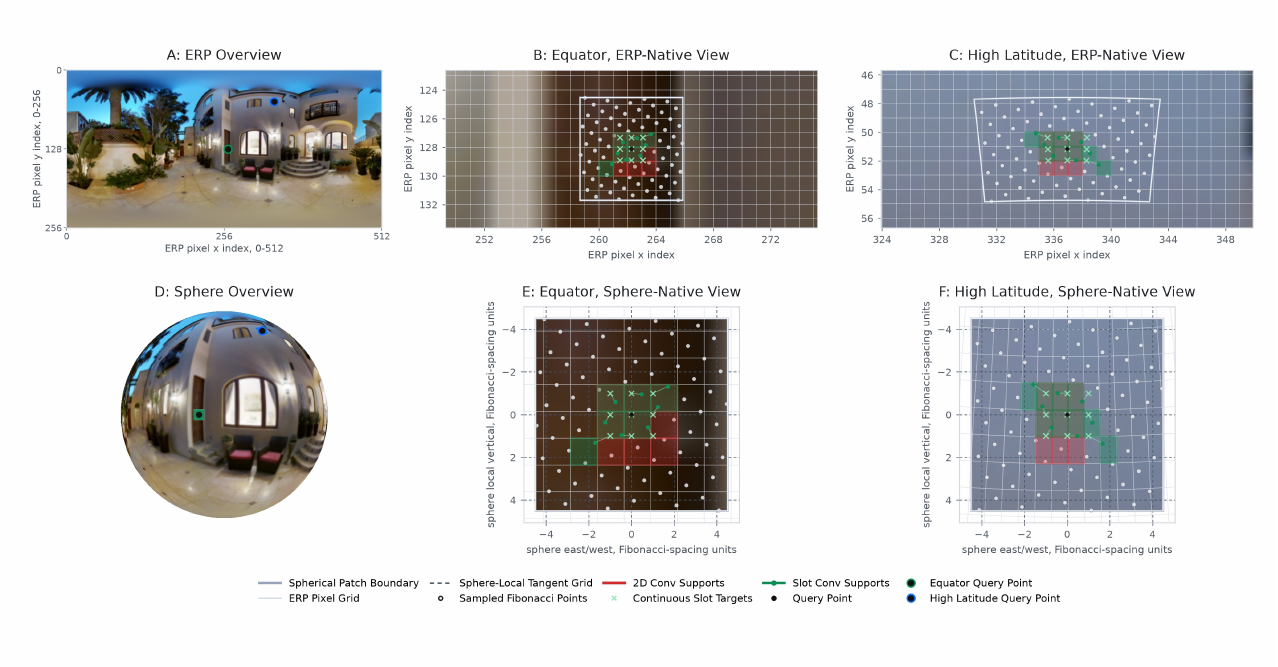}%
    }
    \caption{
Geometry-only comparison between a conventional ERP $3\times3$ convolution
footprint and the proposed spherical \textit{Slot Convolution} support using
the illustrative $S=9$ neighborhood. Panels A and D show the
$N=131{,}072$ Fibonacci samples on the $256\times512$ ERP canvas and sphere,
respectively. Panels B--C show ERP-native views at equatorial and high-latitude
query points, and Panels E--F show the corresponding sphere-native tangent
views. Red cells denote the fixed ERP $3\times3$ support, pale green crosses
denote continuous slot targets, and green dots denote Fibonacci samples
selected by nearest-unused assignment. Green ERP cells indicate only the
projected sample locations for visualization; the bilinear sampling illustrated here associates RGB and depth values with continuous ERP coordinates. The current \nebula model uses the same construction with $S=16$ slots.
}
    \label{fig:appendix_additional_method_details_slot_conv_kernel}
\end{figure*}

Figure~\ref{fig:appendix_additional_method_details_slot_conv_kernel} illustrates the geometric
choice made by the local \textit{Slot Convolution} operator. The comparison uses two actual
Fibonacci query points from the same Matterport panorama, one near the equator
and one at high latitude. Each column shows the same query point in two
coordinate systems. The ERP-native view uses absolute pixel coordinates on the
$256\times512$ model input canvas. The sphere-native view uses the local
tangent plane at the query point, with distances measured in final-model
Fibonacci-spacing units.

A conventional ERP convolution applies the same raster stencil at every image
location. For a $3\times3$ kernel, the red support therefore occupies the same
three-by-three block of ERP pixels in both columns of
Figure~\ref{fig:appendix_additional_method_details_slot_conv_kernel}. This constancy is only true
in image coordinates. Because equirectangular pixels do not subtend equal
surface area on the sphere, the spherical footprint induced by the same raster
kernel changes with latitude. Near the equator, one horizontal ERP pixel step corresponds to a larger
surface displacement on the sphere than it does at high latitude; therefore
the same $3\times3$ ERP stencil represents a latitude-dependent local
neighborhood on the viewing sphere.

\textit{Slot Convolution} makes the opposite design choice. Its support is defined first in the
local spherical tangent frame and only then associated with available
Fibonacci samples. For a query point
$\mathbf{p}_{\text{center}}\in\mathbb{S}^{2}$, the implementation constructs a
stable east--north tangent frame and a fixed ordered set of slot offsets. The
figure uses the illustrative $S=9$ stencil, while the final model uses the same
construction with $S=16$ slots. 

The continuous slot targets shown as pale green crosses are constructed using
the tangent reference frame geometry defined in
Eqs.~\ref{eq:appendix_tangent_offset}--\ref{eq:appendix_slot_target}.
Specifically, the same fixed local offsets are scaled according to the
level-dependent Fibonacci spacing and mapped from the tangent plane onto the
sphere.

Because these continuous targets generally do not coincide exactly with
Fibonacci samples, the topology applies the nearest-unused assignment defined
in Eqs.~\ref{eq:appendix_slotconv_nearest_unused}
and~\ref{eq:appendix_slotconv_used_set}. The green dots in
Figure~\ref{fig:appendix_additional_method_details_slot_conv_kernel} are the
actual Fibonacci samples selected by this procedure.

In the bilinear canvas mode illustrated by Figure~\ref{fig:appendix_additional_method_details_slot_conv_kernel}, each
Fibonacci point first receives its RGB or depth value from the continuous ERP
sampling coordinate using the bilinear interpolation defined in
Eq.~\ref{eq:appendix_fibonacci_bilinear_sampling}.

This nearest-unused assignment should not be confused with bilinear image
sampling. The two operations serve different purposes. Bilinear interpolation,
defined in Eq.~\ref{eq:appendix_fibonacci_bilinear_sampling}, assigns RGB or
depth values to Fibonacci samples from continuous ERP coordinates.
Nearest-unused assignment, defined in
Eq.~\ref{eq:appendix_slotconv_nearest_unused}, determines which already
sampled Fibonacci point is gathered by each slot.

Once slot $s$ is associated with Fibonacci point
$\mathcal{N}_{\ell}(i,s)$, the \textit{Slot Convolution} forward pass simply gathers the feature
stored at that point,
\begin{equation}
\mathbf{x}_{\mathcal{N}_{\ell}(i,s)}.
\label{eq:appendix_slotconv_gathered_value}
\end{equation}
Thus, bilinear interpolation assigns values to points, whereas nearest-unused
snapping assigns points to slots.

% This distinction is important for interpreting the figure. The pale green
% crosses are ideal continuous slot targets and do not themselves carry gathered
% features. The green dots are the actual Fibonacci samples used by the model.
% If a green dot lies between ERP pixel centers, its displayed image value was
% already obtained by bilinear sampling from the surrounding ERP pixels. The
% operator then gathers that point feature by index during the \textit{Slot Convolution} forward
% pass.

% ----------------------------------------------------------------------
% SLOT CONVOLUTION
% ----------------------------------------------------------------------

\subsection{Slot Convolution}
\label{sec:appendix_slotconv}

The \textit{Slot Convolution} operator itself is defined in
Eq.~\ref{eq:proposed_method_slotconv}. At hierarchy level $\ell$, the
precomputed topology provides one Fibonacci neighbor
$\mathcal{N}_{\ell}(i,s)$ for each slot
$s\in\{0,\ldots,S-1\}$ of point $i$.

Each slot has its own learned channel-mixing matrix,
\begin{equation}
\mathbf{W}_{\ell,s}
\in
\mathbb{R}^{C_{\mathrm{in}}\times C_{\mathrm{out}}}.
\label{eq:appendix_slotconv_weights}
\end{equation}

Because the slot ordering is fixed by the spherical construction in
Appendix~\ref{sec:appendix_slot_topology}, the matrix
$\mathbf{W}_{\ell,s}$ is consistently associated with the same local
spherical direction across all points at a given hierarchy level. The
parameters are therefore shared across spherical locations but not across
slot directions.

In the network described in Appendix~\ref{sec:appendix_slotconv_block}, each \textit{Slot Convolution} is
followed by normalization and a pointwise nonlinearity. The encoder applies two \textit{Slot Convolution} blocks at each hierarchy level, with each block containing two consecutive \textit{Slot Convolution} layers. The decoder likewise applies local \textit{Slot Convolution} processing after \textit{Slot Deconvolution} and skip-feature fusion (four layers per stage), followed by a final refinement stage comprising two \textit{Slot Convolution} layers at the highest spherical resolution.

The operator can therefore be interpreted as a learned spherical stencil:
the deterministic topology specifies \emph{where} features are gathered,
while the slot-specific matrices
\[
\left\{
\mathbf{W}_{\ell,s}
\right\}_{s=0}^{S-1}
\]
specify how information arriving from each local spherical direction is
transformed and combined.

% ----------------------------------------------------------------------
% SLOT CONVOLUTION BLOCK
% ----------------------------------------------------------------------

\subsection{Slot Convolution Block}
\label{sec:appendix_slotconv_block}

This section gives the implementation details of one local
\textit{Slot Convolution} block. The same block form is used throughout the encoder,
decoder, and final refinement stages.

At pyramid level $\ell$, the input feature tensor is
\[
\mathbf{X}_{\ell}
\in
\mathbb{R}^{B\times N_{\ell}\times C_{\mathrm{in}}},
\]
%
% where $B$ is the batch size, $N_{\ell}$ is the padded number of points, and
% $C_{\mathrm{in}}$ is the input feature dimension. A binary validity mask marks
% true Fibonacci samples and excludes padded entries from masked normalization
% and subsequent valid-point computation.

where $B$ is the batch size, $N_{\ell}$ is the number of Fibonacci samples,
and $C_{\mathrm{in}}$ is the input feature dimension.

For each center point, the precomputed topology gathers one feature for each
of the $S$ slots,
\[
\mathbf{X}_{\mathrm{slots}}
=
\operatorname{GatherSlots}
\left(
\mathbf{X}_{\ell}
\right)
\in
\mathbb{R}^{B\times N_{\ell}\times S\times C_{\mathrm{in}}}.
\]
For point $i$, the gathered features are:
\[
\mathbf{X}_{\mathrm{slots}}[:,i,:,:]
=
\left[
\mathbf{x}_{\mathcal{N}_{\ell}(i,0)},
\mathbf{x}_{\mathcal{N}_{\ell}(i,1)},
\ldots,
\mathbf{x}_{\mathcal{N}_{\ell}(i,S-1)}
\right],
\]
where $\mathcal{N}_{\ell}(i,s)$ denotes the Fibonacci point assigned to slot $s$ of center point $i$.

The gathered features are transformed using the \textit{Slot Convolution} operator
defined in Eq.~\ref{eq:proposed_method_slotconv}. Thus, each slot applies its
own $C_{\mathrm{in}}\times C_{\mathrm{out}}$ channel-mixing matrix before the
contributions are summed.

A \textit{Slot Convolution} block applies two consecutive local \textit{Slot Convolutions}. At
pyramid level $\ell$, the block maps
\[
\mathbf{X}_{\ell}
\in
\mathbb{R}^{B\times N_{\ell}\times C_{\mathrm{in}}}
\]
to
\[
\mathbf{Y}_{\ell}
\in
\mathbb{R}^{B\times N_{\ell}\times C_{\mathrm{out}}}.
\]
Using $S=16$ spherical slots in the final model, the first stage is
\begin{equation}
\mathbf{H}_{\ell}
=
\operatorname{ReLU}
\left[
\operatorname{BN}
\left(
\operatorname{SlotConv}_{S=16}^{C_{\mathrm{in}}\rightarrow C_{\mathrm{out}}}
\left(
\mathbf{X}_{\ell}
\right)
\right)
\right],
\label{eq:appendix_slotconv_block_first_stage}
\end{equation}
followed by
\begin{equation}
\mathbf{Y}_{\ell}
=
\operatorname{ReLU}
\left[
\operatorname{BN}
\left(
\operatorname{SlotConv}_{S=16}^{C_{\mathrm{out}}\rightarrow C_{\mathrm{out}}}
\left(
\mathbf{H}_{\ell}
\right)
\right)
\right].
\label{eq:appendix_slotconv_block_second_stage}
\end{equation}
The second slot convolution gathers from the intermediate features
$\mathbf{H}_{\ell}$ using the same fixed spherical slot topology.

Equivalently, the complete block can be summarized as
\[
\begin{aligned}
\mathbb{R}^{B\times N_{\ell}\times C_{\mathrm{in}}}
&\xrightarrow{\operatorname{SlotConv}(S=16,\,
C_{\mathrm{in}}\rightarrow C_{\mathrm{out}})}
\mathbb{R}^{B\times N_{\ell}\times C_{\mathrm{out}}}
\\
&\xrightarrow{\operatorname{BN}}
\xrightarrow{\operatorname{ReLU}}
\\
&\xrightarrow{\operatorname{SlotConv}(S=16,\,
C_{\mathrm{out}}\rightarrow C_{\mathrm{out}})}
\mathbb{R}^{B\times N_{\ell}\times C_{\mathrm{out}}}
\\
&\xrightarrow{\operatorname{BN}}
\xrightarrow{\operatorname{ReLU}}
\mathbb{R}^{B\times N_{\ell}\times C_{\mathrm{out}}}.
\end{aligned}
\]
During training, batch normalization (BN) computes channel-wise statistics
over the retained point features across the microbatch. Evaluation uses
fixed running statistics. The block has no additional residual connection or shared post-summation projection; weighting and channel mixing are
carried directly by the per-slot matrices $\mathbf{W}_{\ell,s}$.

The \textit{Slot Convolution} kernels use center-identity-smooth initialization. When the
input and output dimensions match, the center slot is initialized to the
identity map and the non-center slots receive small identity-scaled weights.
When the dimensions differ, the center slot receives the dominant random
initialization and neighboring slots receive smaller random weights. This
initialization makes an untrained block begin close to a stable center-feature
mapping while still allowing neighboring spherical directions to contribute. We provide additional initialization details in Appendix~\ref{sec:appendix_initialization}.

% ----------------------------------------------------------------------
% HIERATICAL SPHERICAL TOPOLOGY
% ----------------------------------------------------------------------

\subsection{Hierarchical Spherical Topology}
\label{sec:appendix_hierarchy_topology}

% ++++++++++++++++++++++++++++++++++++++++++++++++++++++++++++++++++++++
% BALANCED FINE TO COARSE PARENT ASSIGNMENT
% ++++++++++++++++++++++++++++++++++++++++++++++++++++++++++++++++++++++

\paragraph{Fine-to-coarse parent assignment.}

For fine point $\mathbf{p}_{\text{fine},i}$ and coarse candidate
$\mathbf{p}_{\text{coarse},p}$,
\begin{equation}
\operatorname{sim}(i,p)
=
\mathbf{p}_{\text{fine},i}^{\top}
\mathbf{p}_{\text{coarse},p}.
\label{eq:appendix_parent_similarity}
\end{equation}

Assignments obey
\begin{equation}
c_{\max}
=
\max
\left(
\left\lceil
\frac{N_{\mathrm{fine}}}{N_{\mathrm{coarse}}}
\right\rceil,
F
\right).
\label{eq:appendix_parent_capacity}
\end{equation}

Each fine point is assigned to its nearest available coarse parent subject to
this capacity constraint. Let $\mathcal{C}_{\ell}(p)$ denote the resulting
children of coarse parent $p$. The hierarchy is precomputed once and reused
for every panorama.

% ++++++++++++++++++++++++++++++++++++++++++++++++++++++++++++++++++++++
% REESIDUAL MAX POOLING PREEFILTER
% ++++++++++++++++++++++++++++++++++++++++++++++++++++++++++++++++++++++

\paragraph{Residual-max pooling prefilter.}

Before each fine-to-coarse transition, features are locally prefiltered using
the same $S=16$ spherical slot neighborhood used by the local spherical
operator. Let $\mathcal{V}_{\ell}(i)$ denote the valid slots for
point $i$. The channel-wise local maximum is
\begin{equation}
\mathbf{x}_{\text{local max},i}
=
\max_{s\in\mathcal{V}_{\ell}(i)}
\mathbf{x}_{\mathcal{N}_{\ell}(i,s)}.
\label{eq:appendix_local_max}
\end{equation}
Neighbors outside the active support are excluded. The local maximum is combined with the
original point feature using the residual-max prefilter defined in
Eq.~\ref{eq:proposed_method_residual_max}.

% ++++++++++++++++++++++++++++++++++++++++++++++++++++++++++++++++++++++
% CHILD SLOT ASSIGNMENT
% ++++++++++++++++++++++++++++++++++++++++++++++++++++++++++++++++++++++

\paragraph{Child-slot assignment.}

In our final $F=4$ hierarchy, each fine child receives $k_c\in\{0,1,2,3\}$.

For child $c$ of parent $\mathbf{p}_{\text{parent}}$,
\begin{equation}
\mathbf{d}_c
=
\mathbf{p}_{\text{child}, c}
-
\mathbf{p}_{\text{parent}}.
\label{eq:appendix_child_chord}
\end{equation}

Its angular position in the parent tangent frame is
\begin{equation}
\beta_c
=
\operatorname{atan2}
\left(
\mathbf{d}_c^\top\mathbf{p}_{\text{local north}},
\mathbf{d}_c^\top\mathbf{p}_{\text{local east}}
\right).
\label{eq:appendix_child_angle}
\end{equation}

The initial sector is
\begin{equation}
k_c^{\mathrm{raw}}
=
\left\lfloor
\frac{\beta_c+\pi}{2\pi}
K_{\mathrm{pool}}
\right\rfloor,
\qquad
K_{\mathrm{pool}}=4.
\label{eq:appendix_child_raw_slot}
\end{equation}

Children are processed in angular order. If the raw sector is already occupied
while an unused sector remains, assignment advances circularly to the next
unused sector. Once all four sectors are occupied, duplicate labels are
allowed.

% ++++++++++++++++++++++++++++++++++++++++++++++++++++++++++++++++++++++
% DIRECTIOONNAL CHILD SLOT POOLING
% ++++++++++++++++++++++++++++++++++++++++++++++++++++++++++++++++++++++

\paragraph{Child-slot pooling.}

Before child aggregation, the prefiltered fine features are normalized
over the active samples,
\begin{equation}
\widetilde{\mathbf{x}}_{\text{prefiltered},i}
=
\operatorname{Norm}
\left(
\mathbf{x}_{\text{prefiltered},i}
\right).
\label{eq:appendix_prefiltered_normalization}
\end{equation}
Norm denotes batch normalization over active point features in the final
configuration.

For this aggregation, $\mathcal{C}_{\ell}(p)$ includes only children
retained for feature processing. For parent $p$,

\begin{equation}
\mathcal{C}_{\ell}^{(k)}(p)
=
\left\{
c\in\mathcal{C}_{\ell}(p):k_c=k
\right\}.
\label{eq:appendix_child_slot_set}
\end{equation}

For each non-empty child slot, the normalized prefiltered child
features are averaged,
\begin{equation}
\mathbf{v}_{\text{parent},k}
=
\frac{1}{
\left|
\mathcal{C}_{\ell}^{(k)}(p)
\right|
}
\sum_{c\in\mathcal{C}_{\ell}^{(k)}(p)}
\widetilde{\mathbf{x}}_{\text{prefiltered},c}.
\label{eq:appendix_child_slot_mean}
\end{equation}

Empty slots are represented by zero vectors. The four summaries are
concatenated,
\begin{equation}
\mathbf{f}_{\text{parent}}^{\mathrm{pool}}
=
\left[
\mathbf{v}_{\text{parent},0}
\middle\|
\mathbf{v}_{\text{parent},1}
\middle\|
\mathbf{v}_{\text{parent},2}
\middle\|
\mathbf{v}_{\text{parent},3}
\right],
\label{eq:appendix_child_pool_concat}
\end{equation}
and processed by
\begin{equation}
\mathbf{z}_{\text{coarse},p}
=
\mathbf{W}_{2}^{\mathrm{pool}}
\operatorname{Dropout}
\left[
\phi
\left(
\mathbf{W}_{1}^{\mathrm{pool}}
\mathbf{f}_{\text{parent}}^{\mathrm{pool}}
+
\mathbf{b}_{1}^{\mathrm{pool}}
\right)
\right]
+
\mathbf{b}_{2}^{\mathrm{pool}}.
\label{eq:appendix_child_pool}
\end{equation}

Finally,
\begin{equation}
\mathbf{y}_{\text{coarse},p}
=
\operatorname{Norm}
\left(
\mathbf{z}_{\text{coarse},p}
\right).
\label{eq:appendix_child_pool_norm}
\end{equation}

% ----------------------------------------------------------------------
% SLOT DECONVOLUTION
% ----------------------------------------------------------------------

\subsection{Slot Deconvolution}
\label{sec:appendix_slot_deconvolution}

Each fine point has a precomputed coarse parent
$\operatorname{parent}_{\ell}(i)$ and child-slot index
$\operatorname{childslot}_{\ell}(i)\in\{0,1,2,3\}$, as defined by the
hierarchical topology in
Appendix~\ref{sec:appendix_hierarchy_topology}.

The learned decoder weights are
\[
\mathbf{U}_{\ell}
\in
\mathbb{R}^{4\times C_{\mathrm{coarse}}\times C_{\mathrm{fine}}},
\qquad
\mathbf{b}_{\ell}
\in
\mathbb{R}^{C_{\mathrm{fine}}}.
\]
The upsampling operation is defined in
Eq.~\ref{eq:proposed_method_slotdeconv}. The child-slot index selects one of
the four learned projections in $\mathbf{U}_{\ell}$, so children sharing the
same coarse parent can receive different transformed features according to
their spherical direction.

The upsampled representation is concatenated with the corresponding encoder skip feature and processed by the decoder \textit{Slot Convolution} stack.

% ----------------------------------------------------------------------
% FACE-GLOBAL ATTENTION DETAILS
% ----------------------------------------------------------------------

\subsection{Face-Global Attention Details}
\label{sec:appendix_global_attention}

At the coarsest hierarchy level, bottleneck points are grouped into the
$K=32$ truncated-icosahedron regions. The face feature token is obtained by mean pooling over them as defined in Eq.~\ref{eq:proposed_method_face_summary}. Here, $\mathcal{F}_k$ contains the bottleneck points retained for feature processing within face $k$.

The same averaging is used to construct the geometric coordinate
summary associated with each face. Let $\mathbf{c}_i$ denote the geometric
coordinate representation of valid bottleneck point $i$. Then, analogously to Eq.~\ref{eq:proposed_method_face_summary}, we have:
\begin{equation}
\mathbf{c}_{\text{face},k}
=
\frac{1}{|\mathcal{F}_k|}
\sum_{i\in\mathcal{F}_k}
\mathbf{c}_i.
\label{eq:appendix_face_coordinate_summary}
\end{equation}

The final face-coordinate representation is
\[
\mathbf{c}_{\text{face},k}
=
(x_k,y_k,z_k,\rho_k,\theta_k,\phi_k)
\in
\mathbb{R}^{6},
\]
as introduced in
Section~\ref{sec:proposed_method_global_bottleneck}.
Its components are the point-coordinate means defined in
Eq.~\ref{eq:appendix_face_coordinate_summary}.
This six-dimensional summary is used by the relative-attention bias.

For absolute positional encoding, we derive spherical angles from
the Cartesian centroid $(x_k,y_k,z_k)$ rather than directly using
the averaged angular components. Define
\begin{equation}
\widetilde{\rho}_k
=
\sqrt{x_k^2+y_k^2+z_k^2},
\label{eq:appendix_face_radius}
\end{equation}
and
\[
\widetilde{\theta}_k
=
\arccos(z_k/\widetilde{\rho}_k),
\qquad
\widetilde{\phi}_k
=
\operatorname{atan2}(y_k,x_k).
\]
These centroid-derived angles avoid directly averaging azimuths
across their wrap boundary. The implementation applies numerical
stabilization when computing the radius and inverse cosine.
This ISO $z$-polar convention is distinct from the $+y$-up
geographic convention used for ERP sampling in
Eq.~\ref{eq:erp_mapping}; it does not alter the Fibonacci
sampling geometry or local RGB features.

These face-level coordinates are used only at the global bottleneck and
are not concatenated to the local per-point RGB features. In this version of \nebula, the face-global bottleneck contains three self-attention layers. 

Only the $K=32$ face tokens participate in global self-attention. Consequently,
global interaction is quadratic in the number of face regions rather than in
the number of high-resolution spherical points.

% ++++++++++++++++++++++++++++++++++++++++++++++++++++++++++++++++++++++
% ABSOLUTE FACE POSITIONAL ENCODING
% ++++++++++++++++++++++++++++++++++++++++++++++++++++++++++++++++++++++

\paragraph{Absolute face positional encoding.}

As described in
Section~\ref{sec:proposed_method_global_bottleneck}, absolute spherical
position is introduced only at the face-global bottleneck. The eight
sinusoidal harmonics of the centroid-derived face angles are collected into
\begin{equation}
\resizebox{\columnwidth}{!}{$
\boldsymbol{\gamma}_{\text{face},k}
=
\left[
\sin(m\widetilde{\theta}_k),
\cos(m\widetilde{\theta}_k),
\sin(m\widetilde{\phi}_k),
\cos(m\widetilde{\phi}_k)
\right]_{m=1}^{8}
\in \mathbb{R}^{32}
$}
\label{eq:appendix_face_harmonics}
\end{equation}

% Here, $\widetilde{\theta}_k$ and $\widetilde{\phi}_k$ are the
% angles of the mean direction, recomputed from the face's mean
% Cartesian coordinates $(x_k,y_k,z_k)$ rather than obtained by
% averaging individual point angles.

A learned linear projection maps this representation to the transformer
embedding dimension,
\begin{equation}
\mathbf{e}_{\text{pos},k}
=
\mathbf{W}_{\mathrm{pos}}
\boldsymbol{\gamma}_{\text{face},k}
+
\mathbf{b}_{\mathrm{pos}},
\label{eq:appendix_face_position}
\end{equation}
and the resulting positional embedding is added to the corresponding face
token before global self-attention. We refer to this final configuration as
\emph{angular sinusoidal positional encoding}. Despite the use of multiple
angular frequencies, this encoding is not a spherical-harmonic basis
$Y_{\ell}^{m}(\theta,\phi)$.

% ++++++++++++++++++++++++++++++++++++++++++++++++++++++++++++++++++++++
% RELATIVE SPHERICAL ATTENTION BIAS
% ++++++++++++++++++++++++++++++++++++++++++++++++++++++++++++++++++++++

\paragraph{Relative spherical attention bias.}

The pairwise spherical feature
$\mathbf{r}_{\text{face},ij}$ is defined in
Eq.~\ref{eq:proposed_method_relative_face_feature}. 

The azimuthal component of the coordinate difference is wrapped to $[-\pi,\pi]$, selecting the shortest signed angular difference between the stored face azimuths. With the six-dimensional face coordinate representation and the additional Euclidean norm, the resulting pairwise feature satisfies
\[
\mathbf{r}_{\text{face},ij}
\in
\mathbb{R}^{7}.
\]

The relative-bias multilayer perceptron (MLP) maps this geometric feature to
one additive scalar bias per attention head. Specifically, we use a two-layer
MLP with dimensions
\[
7
\rightarrow
256
\rightarrow
8,
\]
with a GELU nonlinearity between the two linear layers:
\begin{equation}
\mathbf{b}_{\text{face},ij}^{\mathrm{rel}}
=
\mathbf{W}_{2}^{\mathrm{rel}}
\operatorname{GELU}
\left(
\mathbf{W}_{1}^{\mathrm{rel}}
\mathbf{r}_{\text{face},ij}
+
\mathbf{b}_{1}^{\mathrm{rel}}
\right)
+
\mathbf{b}_{2}^{\mathrm{rel}}.
\label{eq:appendix_relative_face_bias}
\end{equation}

Since
\[
d_{\mathrm{head}}
=
\frac{
C_{\mathrm{bottleneck}}
}{
H_{\mathrm{attn}}
}
\]
the attention logit for head $h$ is
\begin{equation}
a_{\text{face},ij}^{(h)}
=
\frac{
\mathbf{q}_{\text{face},i}^{(h)\top}
\mathbf{k}_{\text{face},j}^{(h)}
}{
\sqrt{d_{\mathrm{head}}}
}
+
b_{\text{face},ij,h}^{\mathrm{rel}}.
\label{eq:appendix_attention_logit}
\end{equation}

  In this version of \nebula, we used $C_{\mathrm{bottleneck}} = 512$,
  $H_{\mathrm{attn}}=8$, and
  $d_{\mathrm{head}}=C_{\mathrm{bottleneck}}/H_{\mathrm{attn}}=64$.

% ++++++++++++++++++++++++++++++++++++++++++++++++++++++++++++++++++++++
% BROADCAST TO BOTTLENECK POINTS
% ++++++++++++++++++++++++++++++++++++++++++++++++++++++++++++++++++++++

\paragraph{Broadcast to bottleneck points.}

After global transformer processing, the difference between the transformer
output and its positional-embedding-augmented input is scaled element-wise
by a learned 512-dimensional vector shared across faces. The resulting
face residual is broadcast to its constituent bottleneck points and added
to their original local features. Thus, global context augments the
existing point representation while preserving the fixed spherical
hierarchy; the 32 face tokens are a temporary communication bottleneck
rather than a replacement for the point representation.

% ----------------------------------------------------------------------
% DEPTH TRAINING OBJECTIVE
% ----------------------------------------------------------------------

\subsection{Depth Training Objective}
\label{sec:appendix_depth_objective}

The metric-depth objectives use the dataset-specific recipes described in
Section~\ref{sec:experiments_setup}. Structured3D and Matterport3D use
\begin{equation}
\mathcal{L}_{\mathrm{depth}}
=
\mathcal{L}_{\mathrm{Charb}}
+
0.1\,\mathcal{L}_{\mathrm{edge}},
\label{eq:appendix_depth_objective_s3d_matterport}
\end{equation}
while Stanford 2D-3D-S uses
\begin{equation}
\begin{aligned}
\mathcal{L}_{\mathrm{depth}}
&=
\mathcal{L}_{\mathrm{Charb}}
+0.1\,\mathcal{L}_{\mathrm{gvar}}+0.05\,\mathcal{L}_{\mathrm{rotc}}.
\end{aligned}
\label{eq:appendix_depth_objective_stanford}
\end{equation}
Here, we provide the detailed definitions of these components for Fibonacci-domain supervision. All primary targets are native metric depths from the corresponding training partition. ERP-supervised counterparts retain the same loss components and coefficients, using pixel-domain neighborhoods and observation resampling in place of
their Fibonacci-domain counterparts. The supervision mask excludes invalid and pole-masked targets; valid depths satisfy $0.1<d_i^{\mathrm{target}}\leq10$\,m.

% ++++++++++++++++++++++++++++++++++++++++++++++++++++++++++++++++++++++
% ROBUST POINTWISE DEPTH LOSS
% ++++++++++++++++++++++++++++++++++++++++++++++++++++++++++++++++++++++

\paragraph{Robust pointwise depth loss.}

For
\[
e_{\text{depth},i}
=
\hat d_i-d_i^{\mathrm{target}},
\]
where $d_i^{\mathrm{target}}$ denotes native metric-depth supervision, the
Charbonnier distance is
\begin{equation}
\rho_{\mathrm{Charb},i}
=
\sqrt{
e_{\text{depth},i}^{2}
+
\epsilon^{2}
}
-
\epsilon.
\label{eq:appendix_charbonnier_point}
\end{equation}

Thus
\begin{equation}
\mathcal{L}_{\mathrm{Charb}}
=
\frac{1}{N_{\mathrm{valid}}}
\sum_{i=1}^{N_{\mathrm{valid}}}
\rho_{\mathrm{Charb},i}.
\label{eq:appendix_charbonnier}
\end{equation}

We use $\epsilon=10^{-3}$\,m. Here, $N_{\mathrm{valid}}$ counts the
locations retained by the depth-target validity mask across the training
microbatch. An empty valid set contributes zero.

\paragraph{Balanced spherical edge loss.}

Structured3D and Matterport3D use the fixed undirected canonical-point edge
graph. For an edge $(i,j)$ whose two target depths are valid, we proceed as follows.

First, we define the per-point log-depth residual as
\[
e_{\log, i}=\log(\hat d_i+\epsilon_d)
-\log(d_i^{\mathrm{target}}+\epsilon_d).
\]
The signed edge residual and its robust penalty are then given by
\begin{equation}
\begin{aligned}
z_{ij}&=e_{\log, j}-e_{\log, i},\\
q_{ij}&=\sqrt{z_{ij}^2+\epsilon_e^2}-\epsilon_e.
\end{aligned}
\label{eq:appendix_signed_log_edge_residual}
\end{equation}

%
% \begin{equation}
%% \begin{aligned}
% z_{ij}
% &=\log(\hat d_j+\epsilon_d)-\log(\hat d_i+\epsilon_d)\\
%% &\quad-\log(d_j^{\mathrm{target}}+\epsilon_d)
% +\log(d_i^{\mathrm{target}}+\epsilon_d),\\
% q_{ij}
% &=\sqrt{z_{ij}^2+\epsilon_e^2}-\epsilon_e.
% \end{aligned}
% \label{eq:appendix_signed_log_edge_residual}
% \end{equation}
%
Here $\epsilon_d=10^{-3}$\,m and $\epsilon_e=10^{-3}$. A valid edge is a
boundary edge if
$|d_i^{\mathrm{target}}-d_j^{\mathrm{target}}|/
\max(d_i^{\mathrm{target}},d_j^{\mathrm{target}})\geq0.05$;
otherwise it is a non-boundary edge. Let $\mathcal{E}_{b,c}$ contain the
valid edges of class $c\in\{0,1\}$ in image $b$, and let
$\mathcal{C}_b$ contain the nonempty classes. Then

\begin{equation}
\mathcal{L}_{\mathrm{edge}}
=\frac{1}{|\mathcal{B}_{\mathrm{edge}}|}
\sum_{b\in\mathcal{B}_{\mathrm{edge}}}
\sum_{c\in\mathcal{C}_b}
\frac{\sum_{(i,j)\in\mathcal{E}_{b,c}}q_{ij}}
{|\mathcal{C}_b|\,|\mathcal{E}_{b,c}|}.
\label{eq:appendix_balanced_spherical_edge_loss}
\end{equation}

%
%% \begin{equation}
% \begin{aligned}
% \mathcal{L}_{\mathrm{edge}}
% &=\frac{1}{|\mathcal{B}_{\mathrm{edge}}|}
% \sum_{b\in\mathcal{B}_{\mathrm{edge}}}
% \frac{1}{|\mathcal{C}_b|}\\
% &\quad\times\sum_{c\in\mathcal{C}_b}
% \frac{1}{|\mathcal{E}_{b,c}|}
% \sum_{(i,j)\in\mathcal{E}_{b,c}}q_{ij},
% \end{aligned}
% \label{eq:appendix_balanced_spherical_edge_loss}
% \end{equation}
%
where $\mathcal{B}_{\mathrm{edge}}$ contains images with at least one valid
edge. Each nonempty class has equal weight within its image. Images with no
valid edges are omitted, and the loss is zero when no image has a valid
edge. The coefficient $0.1$ is applied once in
Eq.~\ref{eq:appendix_depth_objective_s3d_matterport}.

% ++++++++++++++++++++++++++++++++++++++++++++++++++++++++++++++++++++++
% LOCAL DEPTH VARIANCE MATCHING
% ++++++++++++++++++++++++++++++++++++++++++++++++++++++++++++++++++++++

\paragraph{Local depth-variance matching.}

For Stanford 2D-3D-S, local depth variance is computed at the finest level
($\ell=0$) over the same fixed $S=16$ spherical neighborhood used by the
local operator. For this computation, the
center slot is excluded, leaving up to 15 neighboring samples for each center
point. Let
\[
\mathcal{N}_{\ell}^{-}(i)
=
\left\{
\mathcal{N}_{\ell}(i,s)
:
s=1,\ldots,S-1
\right\}
\]
denote these non-center neighbors, and let
$m_{ij}\in\{0,1\}$ indicate whether neighbor $j$ has a valid depth target.
The number of valid neighbors is
\begin{equation}
n_i
=
\sum_{j\in\mathcal{N}_{\ell}^{-}(i)}
m_{ij}.
\label{eq:appendix_gvar_neighbor_count}
\end{equation}

The masked local means are
\begin{equation}
\begin{aligned}
\mu_i^{\mathrm{pred}}
&=\frac{1}{n_i}\sum_{j\in\mathcal{N}_{\ell}^{-}(i)}m_{ij}\hat d_j,\\
\mu_i^{\mathrm{target}}
&=\frac{1}{n_i}\sum_{j\in\mathcal{N}_{\ell}^{-}(i)}m_{ij}d_j^{\mathrm{target}}.
\end{aligned}
\label{eq:appendix_gvar_local_mean}
\end{equation}
The corresponding masked population variances are
\begin{equation}
V_{\text{depth},i}^{\mathrm{pred}}
=
\frac{1}{n_i}
\sum_{j\in\mathcal{N}_{\ell}^{-}(i)}
m_{ij}
\left(
\hat d_j-\mu_i^{\mathrm{pred}}
\right)^2,
\label{eq:appendix_gvar_pred_variance}
\end{equation}
and
\begin{equation}
V_{\text{depth},i}^{\mathrm{target}}
=
\frac{1}{n_i}
\sum_{j\in\mathcal{N}_{\ell}^{-}(i)}
m_{ij}
\left(
d_j^{\mathrm{target}}-\mu_i^{\mathrm{target}}
\right)^2.
\label{eq:appendix_gvar_target_variance}
\end{equation}

The local depth-variance matching loss is
\begin{equation}
\mathcal{L}_{\mathrm{gvar}}
=
\frac{1}{N_{\mathrm{valid}}}
\sum_{i=1}^{N_{\mathrm{valid}}}
\left|
V_{\text{depth},i}^{\mathrm{pred}}
-
V_{\text{depth},i}^{\mathrm{target}}
\right|.
\label{eq:appendix_gvar}
\end{equation}
Neighbors excluded by the supervision mask do not contribute. The local means and variances above apply when $n_i>0$; empty neighborhoods have zero variance in the implementation. Only valid
center points contribute to the final loss average.

No explicit boundary threshold is used in
$\mathcal{L}_{\mathrm{gvar}}$. Instead, the loss is evaluated over all valid
supervised points. It acts as an anti-blur sharpness constraint because depth
discontinuities naturally produce larger target neighborhood variance;
oversmoothing such regions reduces the predicted local variance and therefore
increases the variance mismatch.

% ++++++++++++++++++++++++++++++++++++++++++++++++++++++++++++++++++++++
% ROTATION CONSISTENCY
% ++++++++++++++++++++++++++++++++++++++++++++++++++++++++++++++++++++++

\paragraph{Rotation consistency.}

Let
\[
\mathbf{P}
=
\left\{
\mathbf{p}_i
\right\}_{i=1}^{N}
\]
denote the Fibonacci coordinates and let $\mathbf{X}$ denote the
corresponding point features. For each training sample, we draw independent
small rotations
\begin{equation}
\alpha_{\mathrm{rot}},
\beta_{\mathrm{rot}}
\overset{\mathrm{i.i.d.}}{\sim}
\mathcal{U}(-10^\circ,10^\circ),
\label{eq:appendix_rotation_angles}
\end{equation}
and form the rotated coordinate set
\begin{equation}
\mathbf{P}_{\mathrm{rot}}
=
\mathcal{R}_{y}(\beta_{\mathrm{rot}})
\mathcal{R}_{x}(\alpha_{\mathrm{rot}})
\mathbf{P}.
\label{eq:appendix_rotation}
\end{equation}

For the selected Stanford recipe, $\mathbf{P}_{\mathrm{rot}}$ is used only
to define an observation pullback; it is not passed to the model. Define
\begin{equation}
\tau_{\mathcal{R}}(i)
=
\arg\min_j
\left\|\mathbf{p}_j-\mathcal{R}^{-1}\mathbf{p}_i\right\|_2,
\label{eq:appendix_consistency_pullback}
\end{equation}
where $\mathcal{R}=\mathcal{R}_{y}(\beta_{\mathrm{rot}})
\mathcal{R}_{x}(\alpha_{\mathrm{rot}})$. The nearest-neighbor search uses
all real canonical points, independently of target validity. Sampled RGB is
resampled through this map, while the model coordinates, hierarchy, and
slot topology remain fixed. Writing
$\mathbf{X}_{\mathcal{R},i}=\mathbf{X}_{\tau_{\mathcal{R}}(i)}$, the resampled
reference prediction is
\begin{equation}
\widetilde d_i
=
\operatorname{sg}\!\left[
f_\theta(\mathbf{X},\mathbf{P})_{\tau_{\mathcal{R}}(i)}
\right].
\label{eq:appendix_consistency_teacher}
\end{equation}
The consistency loss is
\begin{equation}
\begin{aligned}
e_{\mathrm{rotc},i}
&=f_\theta(\mathbf{X}_{\mathcal{R}},\mathbf{P})_i-\widetilde d_i,\\
\mathcal{L}_{\mathrm{rotc}}
&=\frac{1}{|\mathcal{M}_{\mathcal{R}}|}
\sum_{i\in\mathcal{M}_{\mathcal{R}}}
\left[
\sqrt{e_{\mathrm{rotc},i}^2+\epsilon_{\mathrm{rotc}}^2}
-\epsilon_{\mathrm{rotc}}
\right].
\end{aligned}
\label{eq:appendix_rotation_consistency}
\end{equation}

%
% \begin{equation}
% \begin{aligned}
% r_{\mathrm{rotc},i}
% &=f_\theta(\mathbf{X}_{\mathcal{R}},\mathbf{P})_i-\widetilde d_i,\\
% \mathcal{L}_{\mathrm{rotc}}
% &=\frac{1}{N_{\mathrm{valid}}}
% \sum_{i=1}^{N_{\mathrm{valid}}}
% \left[
% \sqrt{r_{\mathrm{rotc},i}^2+\epsilon_{\mathrm{rotc}}^2}
% -\epsilon_{\mathrm{rotc}}
% \right],
% \end{aligned}
%% \label{eq:appendix_rotation_consistency}
% \end{equation}
%

with
\[
\epsilon_{\mathrm{rotc}}=10^{-3}.
\]
The stop-gradient operator $\operatorname{sg}[\cdot]$ is applied to the
reference prediction. Let $\mathcal{M}_{\mathcal{R}}$ contain points valid
under both the original supervision mask and the supervision and point-validity
masks resampled through $\tau_{\mathcal{R}}$. Here, resampling assigns each
point $i$ the mask values at its source point $\tau_{\mathcal{R}}(i)$.
An empty intersection contributes zero to the loss.

This term therefore encourages consistency under resampling of spherical
observations on the fixed canonical lattice. It does not regenerate the
model topology or impose exact $\mathrm{SO}(3)$ equivariance.

% ----------------------------------------------------------------------
% DEPTH AND UNCERTTAINTY PREDICTION
% ----------------------------------------------------------------------

\subsection{Depth and Uncertainty Prediction}
\label{sec:appendix_prediction_heads}

The metric-depth prediction head is defined in
Eq.~\ref{eq:proposed_method_depth_head}. Here we provide additional details
for uncertainty calibration and Monte Carlo inference.

% ++++++++++++++++++++++++++++++++++++++++++++++++++++++++++++++++++++++
% ALEATORRIC UNCERTAINNTY
% ++++++++++++++++++++++++++++++++++++++++++++++++++++++++++++++++++++++

\paragraph{Aleatoric uncertainty.}

The per-point aleatoric log variance
$s_{\text{alea},i}$ is defined in
Eq.~\ref{eq:proposed_method_log_variance}.

Following heteroscedastic uncertainty modeling for depth
regression~\citep{kendall2017uncertainties}, we use the trained depth model
after metric-depth training to initialize the uncertainty model. The backbone
and depth predictor are then frozen, and only the log-variance head is
calibrated using the heteroscedastic calibration objective defined in
Eq.~\ref{eq:proposed_method_heteroscedastic}.

We keep the normalization statistics fixed and use a linear map from detached
features at the input to the final depth-output linear layer as the added
head. We clamp its output to $[-12,8]$ before exponentiation and initialize
its weights and bias to zero. We use AdamW with an initial learning rate of
$10^{-3}$, zero weight decay, and gradient clipping at a norm of one. During variance-head fitting, checkpoint selection and learning-rate reduction are
based solely on validation Gaussian negative log-likelihood.

We use the squared residual
$\rho_{\text{depth},i}=(\hat d_i-d_i^{\mathrm{target}})^2$
of the fixed depth predictor in the Gaussian negative log-likelihood
of Eq.~\ref{eq:proposed_method_heteroscedastic}. This likelihood models
metric-depth residual variance and is distinct from the robust objective
used to train the depth predictor.

Because the backbone and depth predictor are frozen during this stage, the
uncertainty head cannot reduce the objective by changing the underlying depth
predictions. Instead, it must learn a per-point variance that explains the
residuals produced by the fixed metric-depth model.

% ++++++++++++++++++++++++++++++++++++++++++++++++++++++++++++++++++++++
% EPISTEMIC UNCERTAINTY
% ++++++++++++++++++++++++++++++++++++++++++++++++++++++++++++++++++++++

\paragraph{Epistemic uncertainty.}
At uncertainty inference time, we estimate epistemic uncertainty using Monte Carlo dropout~\citep{gal2016dropout,kendall2017uncertainties} with $T=10$ stochastic forward passes. Let $\hat d_i^{(t)}$ denote the depth prediction from stochastic pass $t$. The predictive mean and epistemic variance are
\begin{equation}
\begin{aligned}
\bar d_i &= \frac{1}{T} \sum_{t=1}^{T} \hat d_i^{(t)},\\
\sigma_{\mathrm{epis},i}^{2}
&=\frac{1}{T}\sum_{t=1}^{T}
\left(\hat d_i^{(t)}-\bar d_i\right)^2.
\end{aligned}
\label{eq:proposed_method_epistemic}
\end{equation}
We use the population variance estimator with denominator $T$ and only the dropout modules are stochastic in implementation; normalization layers remain in evaluation
mode. The reported depth estimate remains the original deterministic
prediction $\hat d_i$ and the Monte Carlo mean $\bar d_i$ is used to compute
epistemic variance and does not replace the depth estimator.

% ++++++++++++++++++++++++++++++++++++++++++++++++++++++++++++++++++++++
% ALEAATORIC VARIANCE UNDER MONTE CARLO DROPOUT
% ++++++++++++++++++++++++++++++++++++++++++++++++++++++++++++++++++++++

\paragraph{Aleatoric variance and total uncertainty.}
For the reported fixed-depth uncertainty evaluation, aleatoric variance is
predicted with dropout disabled. Let $s_{\mathrm{alea},i}^{\mathrm{det}}$
denote this deterministic head output. The reported variances are
\begin{equation}
\begin{aligned}
\sigma_{\mathrm{alea},i}^{2}
&=\exp\!\left(s_{\mathrm{alea},i}^{\mathrm{det}}\right),\\
\sigma_{\mathrm{total},i}^{2}
&=\sigma_{\mathrm{alea},i}^{2}+\sigma_{\mathrm{epis},i}^{2}.
\end{aligned}
\label{eq:proposed_method_total_uncertainty}
\end{equation}
Both components are evaluated against the residual of the unchanged
deterministic depth predictor.

% ++++++++++++++++++++++++++++++++++++++++++++++++++++++++++++++++++++++
% TOTAL PREDICTIVE UNCERTAINTY
% ++++++++++++++++++++++++++++++++++++++++++++++++++++++++++++++++++++++

% \paragraph{Total predictive uncertainty.}

% The total predictive variance is defined as the sum of the aleatoric and
% epistemic components in
% Eq.~\ref{eq:proposed_method_total_uncertainty}. Thus, metric depth, aleatoric
% uncertainty, epistemic uncertainty, and total predictive uncertainty are all
% defined directly at the same Fibonacci sample locations.

Quantitative calibration, error-association, and sparsification evaluations are provided in Appendix~\ref{sec:appendix_additional_uncertainty}.

% ----------------------------------------------------------------------
% ARCHITECTURE CONFIGURATION
% ----------------------------------------------------------------------

\subsection{\textbf{\nebula} Architecture Configuration}
\label{sec:appendix_method_architecture}

The \nebula model used in this work was trained on $N=131{,}072$ Fibonacci samples per
panorama and uses six encoder resolutions. The hierarchy is summarized in
Table~\ref{tab:appendix_architecture}.

\begin{table}[t]
\centering
\caption{Fibonacci sampling resolutions and channel widths used by the current
\nebula configuration.}
\label{tab:appendix_architecture}
\small
\setlength{\tabcolsep}{5pt}
\renewcommand{\arraystretch}{1.1}
\begin{tabular}{ccc}
\toprule
\textbf{Level} & \textbf{Fibonacci points} & \textbf{Channels} \\
\midrule
$L_0$ & 131,072 & 40 \\
$L_1$ & 32,768 & 64 \\
$L_2$ & 8,192 & 128 \\
$L_3$ & 2,048 & 224 \\
$L_4$ & 512 & 336 \\
$L_5$ & 128 & 512 \\
\bottomrule
\end{tabular}
\end{table}

% \begin{table}[t]
% \centering
% \caption{
% Spherical hierarchy used by the final \nebula configuration.
% Valid points denote actual Fibonacci samples. Points are partitioned into
% $K=32$ truncated-icosahedron regions and padded to the maximum per-face
% occupancy at each level, yielding a fixed per-level tensor shape for batched
% computation. Padded entries are masked and do not correspond to additional
% spherical samples.
% }
% \label{tab:appendix_architecture}

% \small
% \setlength{\tabcolsep}{3pt}
% \renewcommand{\arraystretch}{1.1}

% \resizebox{\columnwidth}{!}{%
% \begin{tabular}{ccccc}
% \toprule
% \textbf{Level}
% & \textbf{Valid points}
% & \textbf{Max/face}
% & \textbf{Padded points}
% & \textbf{Channels} \\
% \midrule
% $L_0$ & 131,072 & 4,196 & 134,272 & 40  \\
% $L_1$ & 32,768  & 1,052 & 33,664  & 64  \\
% $L_2$ & 8,192   & 264   & 8,448   & 128 \\
% $L_3$ & 2,048   & 67    & 2,144   & 224 \\
% $L_4$ & 512     & 19    & 608     & 336 \\
% $L_5$ & 128     & 5     & 160     & 512 \\
% \bottomrule
% \end{tabular}%
% }
% \end{table}

All adjacent hierarchy levels use downsampling factor $F=4$, as described in
Section~\ref{sec:proposed_method_fibonacci_hierarchy}. At the bottleneck, point features are summarized into $K=32$ truncated-icosahedron face tokens. 

% For batched computation, each region is padded
% to the maximum per-face occupancy at that level, producing the tensor
% capacities reported in Table~\ref{tab:appendix_architecture}. A binary
% validity mask distinguishes Fibonacci samples from padding and excludes padded
% entries from valid-point computation. Thus, ``valid points'' denotes the
% spherical sampling resolution, whereas ``padded points'' denotes the
% implementation-level tensor capacity.

\textit{Slot Convolution} uses $S=16$ slots. In the final
residual-max child-pooling path, the residual-max prefilter is computed over
the same $S=16$ local spherical slot neighborhood, rather than a separate
pooling stencil. Learned child-slot pooling then uses four deterministic child slots.

The encoder applies two \textit{Slot Convolution} blocks per hierarchy level.
Each block contains two consecutive \textit{Slot Convolution} layers, yielding
four local \textit{Slot Convolution} layers per encoder level.   The decoder applies two \textit{Slot Convolution} blocks per decoding stage after \textit{Slot Deconvolution} and skip-feature fusion; each block contains two consecutive \textit{Slot Convolution} layers, yielding four local \textit{Slot Convolution} layers per decoding stage. The final refinement at the highest spherical resolution applies one \textit{Slot Convolution} block, i.e.\ two \textit{Slot Convolution} layers. Batch normalization, implemented as described above, and ReLU are used throughout the local hierarchy.

% ----------------------------------------------------------------------
% MATCHED U-NET ARCHITECTURE
% ----------------------------------------------------------------------

\subsection{U-Net Architecture Configuration}
\label{sec:appendix_unet_architecture}

The U-Net control operates on the $256\times512$ ERP RGB image and predicts
a dense ERP depth map. Its channel widths are chosen to match the
$57{,}718{,}197$-parameter \nebula model. Both depth-supervision variants use
the same setup. Fibonacci-domain supervision samples the predicted
ERP map at the canonical points, whereas ERP-domain supervision evaluates
the losses on the pixel grid.

The encoder contains six stages with output widths
$(56,80,164,280,424,648)$. Each stage applies two $3\times3$ convolutions
with stride one and padding one, each followed by batch normalization and
ReLU, then a $2\times2$ max-pooling operation with stride two. The
bottleneck applies the same two-convolution block at width $1296$.

Each decoder stage upsamples with a $2\times2$ transposed convolution of
stride two, concatenates the corresponding encoder skip feature, and
applies another two-convolution block. A $1\times1$ convolution maps the
last $56$-channel feature map to depth logits. The bounded sigmoid mapping
in Eq.~\ref{eq:proposed_method_depth_head} produces metric depth in
$[0.1,10]$\,m. Table~\ref{tab:appendix_unet_architecture} gives the
stage dimensions and parameter counts.

\begin{table}[t]
\centering
\caption{U-Net control architecture. Spatial sizes are output feature-map
sizes before any following encoder pooling.}
\label{tab:appendix_unet_architecture}

\small
\setlength{\tabcolsep}{5pt}
\renewcommand{\arraystretch}{1.1}

\begin{tabular}{lcc}
\toprule
\textbf{Stage} & \textbf{ERP size} & \textbf{Channels}\\
\midrule
$E_0$ & $256\times512$ & 56 \\
$E_1$ & $128\times256$ & 80 \\
$E_2$ & $64\times128$ & 164 \\
$E_3$ & $32\times64$ & 280 \\
$E_4$ & $16\times32$ & 424 \\
$E_5$ & $8\times16$ & 648 \\
Bottleneck & $4\times8$ & 1296 \\
\midrule
$D_5$ & $8\times16$ & 648 \\
$D_4$ & $16\times32$ & 424 \\
$D_3$ & $32\times64$ & 280 \\
$D_2$ & $64\times128$ & 164 \\
$D_1$ & $128\times256$ & 80 \\
$D_0$ & $256\times512$ & 56 \\
Depth head & $256\times512$ & 1 \\
\bottomrule
\end{tabular}
\end{table}

% ----------------------------------------------------------------------
% MATCHED VIT-DPT ARCHITECTURE
% ----------------------------------------------------------------------

\subsection{ViT--DPT Architecture Configuration}
\label{sec:appendix_vit_dpt_architecture}

The ViT--DPT control uses a plain vision-transformer encoder with a
DPT reassembly and fusion decoder~\citep{ranftl2021vision}, implemented with
\texttt{DPTForDepthEstimation} from Transformers version 5.9.0.
Its widths are chosen to match \nebula's parameter budget, yielding
$57{,}718{,}853$ depth-model parameters. We initialize all weights randomly.
The two supervision-domain variants share this architecture and predict
ERP depth maps, with their losses evaluated in the corresponding domain.

A $16\times16$ patch projection with stride $16$ maps the
$256\times512$ RGB image to a $16\times32$ grid of $512$ patch tokens.
Each token has width $512$; a class token gives a sequence length of $513$.
Learned positional embeddings are interpolated to the square/rectangular patch
grid. The encoder contains $12$ transformer blocks, each with $8$ attention
heads, head dimension $64$, and a GELU feed-forward network of hidden width
$2135$. Layer normalization is used in the transformer blocks.

Features from blocks $3$, $6$, $9$, and $12$ are passed to the DPT decoder.
At each tapped block, the class-token feature is concatenated with each
patch feature and projected from $1024$ to $512$ dimensions with GELU.
The four spatial reassembly stages use channel widths
$(96,192,384,768)$ and spatial factors $(4,2,1,1/2)$ relative to the patch
grid. Their spatial operators are, respectively, a $4\times4$ transposed
convolution of stride four, a $2\times2$ transposed convolution of stride
two, an identity, and a $3\times3$ convolution of stride two with padding
one. A $1\times1$ projection precedes each spatial operator, and a
$3\times3$ convolution then maps each scale to $224$ channels.

Four fusion blocks combine these features from coarse to fine. Each uses
residual $3\times3$ convolutions with ReLU, bilinear upsampling by a factor
of two, and a $1\times1$ output projection. The coarsest block has no skip
input. Fusion produces a $128\times256$ feature map with $224$ channels.
The prediction head applies a $3\times3$ convolution from $224$ to $112$
channels, bilinear upsampling by two, a $3\times3$ convolution from $112$
to $32$ channels followed by ReLU, and a $1\times1$ scalar-output
convolution. The final logits use the bounded sigmoid depth mapping in
Eq.~\ref{eq:proposed_method_depth_head}, with range $[0.1,10]$\,m.

\begin{table}[t]
\centering
\caption{ViT--DPT control architecture. Spatial sizes exclude the class
token. Each reassembly row includes class-token readout, channel projection,
spatial resizing, and the $3\times3$ projection to $224$ channels.
Fusion rows are listed in coarse-to-fine execution order.}
\label{tab:appendix_vit_dpt_architecture}

\small
\setlength{\tabcolsep}{5pt}
\renewcommand{\arraystretch}{1.1}

\begin{tabular}{lcc}
\toprule
\textbf{Stage} & \textbf{ERP size} & \textbf{Width}\\
\midrule
Embedding & $16\times32$ & 512 \\
12 ViT blocks & $16\times32$ & 512 \\
\midrule
Reassembly (3) & $64\times128$ & $96\to224$ \\
Reassembly (6) & $32\times64$ & $192\to224$ \\
Reassembly (9) & $16\times32$ & $384\to224$ \\
Reassembly (12) & $8\times16$ & $768\to224$ \\
\midrule
Fusion 1 & $16\times32$ & 224 \\
Fusion 2 & $32\times64$ & 224 \\
Fusion 3 & $64\times128$ & 224 \\
Fusion 4 & $128\times256$ & 224 \\
Depth head & $256\times512$ & 1 \\
\bottomrule
\end{tabular}
\end{table}

The unused final encoder-output normalization and the skip-residual branch
of the coarsest fusion block are omitted; neither contributes to the tapped
features or the executed depth-decoding path. The DPT output head uses the
bounded metric-depth mapping above in place of its default final ReLU.

% ======================================================================
% D. DATASET DETAILS
% ======================================================================

\section{Dataset Details}
\label{sec:appendix_dataset_details}

Table~\ref{tab:appendix_dataset_details} provides the complete dataset
inventory used for target-dataset depth training and uncertainty calibration.
All three datasets provide native metric ground-truth depth supervision.
Each model is trained independently on the corresponding dataset's training
partition; the datasets are not pooled into a large-scale pretraining corpus for this work.

\begin{table*}[t]
\centering
\caption{Dataset inventory for native metric-depth training and uncertainty calibration in \nebula. Counts denote panoramic RGB-depth observations, including available lighting and furnishing variants for Structured3D.}
\label{tab:appendix_dataset_details}
\small
\setlength{\tabcolsep}{5pt}
\renewcommand{\arraystretch}{1.1}
\begin{tabular}{@{}clcccc@{}}
\toprule
\textbf{\#} & \textbf{Dataset} & \textbf{Stage(s)} &
\textbf{Train} & \textbf{Val} & \textbf{Test}\\
\midrule
1 & Structured3D ($\times$3 lighting) & Depth / Uncertainty
& 163,534 & 15,984 & 15,273\\
\midrule
2 & Stanford 2D-3D-S & Depth / Uncertainty
& 832 & 208 & 373\\
\midrule
3 & Matterport3D & Depth / Uncertainty
& 6,946 & 888 & 1,850\\
\bottomrule
\end{tabular}
\end{table*}

% ----------------------------------------------------------------------
% DATA SOURCE
% ----------------------------------------------------------------------

\subsection{Data Sources}
\label{sec:appendix_data_source}

We describe the origin and construction of RGB panoramas and native depth
for each target dataset below.

\paragraph{Structured3D.}
Structured3D~\citep{zheng2020structured3d} provides synthetic RGB panoramas rendered from 3D scene models derived from real interior design floor plans created by professional designers on the Kujiale cloud platform. Equirectangular images are rendered from fixed viewpoints using a physically based renderer under three official lighting variants: rawlight, coldlight, and warmlight. We include the available RGB variants from the empty, simple, and full furnishing configurations. Within each furnishing configuration, depth is shared across lighting variants: the geometry is identical, and only RGB appearance differs. Furnishing configurations may change the visible geometry and have their own depth maps. Depth is obtained by rendering the distance from the virtual camera to visible scene surfaces. We respect the official scene-based train/val/test partition, using scenes 00000--02999 for training, 03000--03249 for validation, and 03250--03499 for testing. Including the available furnishing and lighting variants yields
$163{,}534$ / $15{,}984$ / $15{,}273$ panoramic observations for
training, validation, and testing, respectively.

\paragraph{Stanford 2D-3D-S.}
\citet{armeni2017joint} provide RGB panoramas acquired using a Matterport camera with three structured-light sensors. The released depth maps were rendered from reconstructed 3D meshes using Blender. We use areas 1--4 for training (832 panoramas), area~6 for validation
(208 panoramas), and area~5 (5a and 5b) for held-out testing (373 panoramas).

\paragraph{Matterport3D.}
Matterport3D~\citep{chang2017matterport3d} contains RGB-D observations captured in 90 real-world indoor environments using a Matterport camera. The original acquisition includes structured-light depth measurements. We use the equirectangular version provided by the 360MonoDepth data
release~\citep{rey2022360monodepth}, which estimated accurate camera poses for the real skybox images relative to the scene mesh using 360$^\circ$ structure-from-motion and rendered aligned ground-truth depth maps at $2048\times1024$. For native metric-depth training on this dataset, we follow the official scene-based split: 6,946 training, 888 validation, and 1,850 held-out test panoramas.

\subsection{Training Supervision}
\label{sec:appendix_training_supervision}

\paragraph{Native metric-depth training.}
\nebula is trained independently on each target dataset using its training
split and native metric ground truth. The primary models are initialized
randomly without external images, pretrained backbones, or depth teachers.
The validation partition is used for recipe and checkpoint selection; the
held-out test partition is never used during optimization or model selection.
The separate Stanford masked-reconstruction ablation uses only the same
training RGB images before native-depth training
(Appendix~\ref{sec:appendix_ablation_pretraining}).

\paragraph{Uncertainty calibration.}
Following native-depth training, the depth predictor
and backbone are frozen, including normalization statistics. Only the log-variance head is fitted on the same target dataset's training partition. We use validation Gaussian negative log-likelihood for checkpoint selection and the held-out test partition for final uncertainty evaluation.

% ----------------------------------------------------------------------
% DEPTH RANGE
% ----------------------------------------------------------------------

\subsection{Depth Ranges}
\label{sec:appendix_pretraining_depth_ranges}

All three indoor datasets use metric-depth supervision, with native depths
decoded into meters before training. Locations with invalid source depths and masked polar regions are excluded from depth supervision and evaluation. Across both ERP and Fibonacci domains, training losses and evaluation metrics use only valid, finite targets satisfying
$0.1<d_i^{\mathrm{target}}\leq10$~m. Sampling and evaluation-mask definitions are provided in Appendices~\ref{sec:appendix_erp_sampling} and~\ref{sec:appendix_protocol}.

% ======================================================================
% E. TRAINING AND IMPLEMENTATION DETAILS
% ======================================================================

\section{Training and Implementation Details}
\label{sec:appendix_training_details}

Within each dataset, ERP- and Fibonacci-supervised models use the same loss components and coefficients, effective batch size, and validation-based selection protocol. Loss neighborhoods are defined in the corresponding
supervision domain.

% ----------------------------------------------------------------------
% TRAINING CURICULUM
% ----------------------------------------------------------------------

\subsection{Training Curriculum}
\label{sec:appendix_curriculum}

% ++++++++++++++++++++++++++++++++++++++++++++++++++++++++++++++++++++++
% SPHEREICAL MASKED AUTO ENCODER
% ++++++++++++++++++++++++++++++++++++++++++++++++++++++++++++++++++++++

\paragraph{Spherical masked autoencoding.}

The Stanford 2D-3D-S ablation in Appendix~\ref{sec:appendix_ablation_pretraining} pretrains \nebula using masked RGB reconstruction on the spherical representation before
introducing depth supervision. In addition to conventional masked autoencoding~\citep{he2022masked}, which partitions a planar image into square patches, we explored
masking units that are spherical regions defined by the $K=32$ truncated-icosahedron partition or a finer partition into 512 spherical cells. A subset of spherical regions is
masked, and the model reconstructs the RGB observations associated with the
masked spherical regions from the visible regions. We refer to this scheme as
\emph{Spherical MAE}.

The truncated-icosahedron partition defines the masking units only; the
underlying observations remain Fibonacci sphere points. Masked autoencoding
therefore does not introduce a learned ERP feature grid or planar patch
representation.

The Spherical MAE configuration is as follows:
\begin{itemize}
\item \textbf{Masking granularity.}
  The $K=32$ truncated-icosahedron faces or 512 finer spherical cells
  serve as masking units. RGB values within a masked region are replaced
  by zero; the Fibonacci points, coordinates, and topology are retained.
\item \textbf{Masking ratio.}
  The coarse spherical mask selects 24 of the 32 faces, corresponding to
  $75\%$ of regions rather than exactly $75\%$ of valid points. The fine
  spherical and rectangular controls match the coarse mask's valid-point
  coverage to within one percentage point. Training masks vary by image
  and epoch; validation masks are fixed.

  \item \textbf{Reconstruction target.}
  RGB values at Fibonacci points belonging to masked regions.
  Both raw and channel-normalized RGB reconstruction are evaluated.
\item \textbf{Objective.}
  We use the uncentered Charbonnier reconstruction loss
\[
\begin{aligned}
\mathcal{L}_{\mathrm{MAE}}
&=
\frac{1}{|\mathcal{M}_{\mathrm{face}}|}
\sum_{i\in\mathcal{M}_{\mathrm{face}}}
\sqrt{(\hat c_i-c_i)^2+\varepsilon},
\\[-2pt]
&\quad
\qquad \varepsilon=10^{-6}.
\end{aligned}
\]
where $\mathcal{M}_{\mathrm{face}}$ indexes the masked RGB scalar values across points and channels. In the normalized variant, the residual $\hat c_i-c_i$ in the expression above is divided by the target
channel's standard deviation over masked samples in the training microbatch, clamped below at $10^{-4}$. The raw variant uses unnormalized residuals.
\item \textbf{RGB sampling.}
  Bilinear interpolation is used to resample RGB values from the input equirectangular image at the corresponding spherical sample locations.

\end{itemize}

The Spherical MAE uses the same hierarchical slot-convolution backbone as the depth model; no separate MAE decoder network is introduced. A lightweight two-layer MLP reconstruction head
(Linear\,$\to$\,GELU\,$\to$\,Linear) maps the 128-dimensional features immediately preceding the final depth-output linear layer to RGB reconstruction targets. The depth head remains at its initial state during RGB reconstruction, and a fresh optimizer is used for subsequent depth training.

% ----------------------------------------------------------------------
% HARDWARE AND BATCHING
% ----------------------------------------------------------------------

\subsection{Hardware and Batching}
\label{sec:appendix_batching}

All experiments use NVIDIA H200 GPUs. Within each dataset, the architectural comparisons use the same training, validation, and test partitions, effective batch sizes, dataset-specific loss functions and corresponding weights, and data augmentation policies. Training follows the dataset-specific recipes and validation-based checkpoint-selection protocol described below. The models' hardware allocations and batching configurations are reported explicitly.

Structured3D uses an effective batch size of 64, whereas Stanford 2D-3D-S and Matterport3D use an effective batch size of 16. For the main Structured3D depth runs, we use eight GPUs with two
panoramas per GPU and four gradient-accumulation steps. Stanford and Matterport3D use one GPU with four panoramas per microbatch and four accumulation steps. The corresponding numbers of optimizer updates per epoch are 2,555 for Structured3D, 52 for Stanford, and 434 for Matterport3D. All models use the same dataset-specific effective batch sizes. Training duration is determined by validation-based convergence, as detailed in Appendix~\ref{sec:appendix_optimization}.

The Stanford RGB-reconstruction ablations use four GPUs with four panoramas per GPU and no gradient accumulation, giving an effective batch size of 16. Uncertainty-head fitting is a separate training stage with its own batching configuration. For corresponding experiments, we use the same dataset-specific random seeds: 101 for Stanford and 404 for Structured3D and Matterport3D.

% ----------------------------------------------------------------------
% OPTIMIZATION
% ----------------------------------------------------------------------

\subsection{Optimization}
\label{sec:appendix_optimization}

All training stages use AdamW~\citep{loshchilov2017decoupled},
with $\beta_1=0.9$, $\beta_2=0.999$, and optimizer
$\epsilon=10^{-8}$. Unless otherwise specified, gradients are clipped
to a norm of $1.0$.

For depth training, the initial learning rate $\eta_0$ and weight decay
$\lambda_{\mathrm{wd}}$ are dataset-specific:
Structured3D uses $\eta_0=10^{-4}$ and
$\lambda_{\mathrm{wd}}=10^{-6}$;
Matterport3D uses $\eta_0=10^{-4}$ and
$\lambda_{\mathrm{wd}}=0.1$;
and Stanford uses $\eta_0=3\times10^{-4}$ and
$\lambda_{\mathrm{wd}}=0.1$.
Structured3D and Matterport3D apply weight decay to all trainable
parameters. 

For Stanford, bias terms, normalization-layer parameters,
and one-dimensional parameters, including the layer-scale vectors
$\gamma$ described in Eq.~\ref{eq:layer_scale}, are excluded from
weight decay. The position-MLP and named gain/scale parameters are
also excluded. Stanford uses five epochs of linear learning-rate
warm-up, whereas Structured3D and Matterport3D start directly at
their initial learning rates.

For depth and RGB reconstruction training, validation-based
learning-rate scheduling uses a patience of five epochs and a
reduction factor of $0.5$. The learning-rate floor is $10^{-6}$,
and training terminates after ten additional non-improving validation
epochs at this floor.

For depth training, a relative AbsRel improvement
exceeding $0.1\%$ resets the plateau counter, and the checkpoint with
the lowest validation AbsRel is retained. We set training to be convergence-driven,
with a sufficiently large nominal epoch ceiling to allow the
learning-rate schedule and stopping criteria to determine termination.

Stanford masked RGB reconstruction uses an initial learning rate of
$3\times10^{-4}$ and filtered weight decay of $0.1$, with five
warm-up epochs. Its validation RGB reconstruction loss replaces
AbsRel for learning-rate scheduling and checkpoint selection.
The selected checkpoint initializes native-depth training with a
fresh optimizer.

Uncertainty calibration uses an initial learning rate of $10^{-3}$
and zero weight decay. Checkpoint selection and learning-rate
scheduling are based exclusively on validation Gaussian negative
log-likelihood (NLL). An NLL improvement exceeding
$\max(10^{-4},0.001|\mathcal{L}_{\mathrm{NLL}}^{\mathrm{best}}|)$
resets the plateau counter. The learning rate is halved after five
non-improving epochs, with a floor of $10^{-6}$, and training
terminates after ten additional non-improving epochs at this floor.

% ----------------------------------------------------------------------
% DATA AUGMENTATION
% ----------------------------------------------------------------------

\subsection{Data Augmentation}
\label{sec:appendix_augmentation}

For Stanford, we augment each training sample as follows. Geometric
augmentation resamples RGB, depth, and masks while retaining the canonical
model coordinates, hierarchy, and slot topology:
\begin{enumerate}
\item \textbf{Azimuthal rotation.}
  A random horizontal circular shift is applied jointly to the ERP RGB,
  depth, and masks. This corresponds to a full panoramic azimuthal shift
  distributed uniformly over $[0^{\circ},360^{\circ})$ at ERP-column resolution.
\item \textbf{Horizontal reflection.}
  With probability $0.5$, the observations are reflected about
  the $y$-$z$ plane ($x\mapsto{-x}$), corresponding to a left--right
  flip of the panoramic field of view.
\item \textbf{Elevation rotation.}
  A random rotation about the $x$-axis by angle
  $\alpha_{x}\sim\mathcal{U}(-\pi/6,\,{+}\pi/6)$ ($\pm30^{\circ}$)
  is implemented by ERP observation resampling after the azimuthal shift,
  jointly with reflection. RGB and depth are sampled at the unchanged
  canonical directions. The canonical coordinates and precomputed slot topology remain fixed.
\item \textbf{Supervision dropout.}
  Each valid supervised location is independently excluded from the
  training loss with probability $p_{\mathrm{drop}}=0.05$. This is applied at Fibonacci points for Fibonacci-domain supervision and at ERP pixels for ERP-domain supervision. RGB observations and model coordinates remain unchanged. 
\item \textbf{RGB jitter.}
  RGB values are multiplied by a per-image scale
  $s\sim\mathcal{U}(1-\delta,\,1{+}\delta)$ and shifted by a
  per-image offset $\Delta\sim\mathcal{U}(-\delta,\,{+}\delta)$,
  with $\delta=0.15$, then clamped to $[-1,1]$. Scale and shift are
  drawn once per panorama and applied uniformly to all channels.
\end{enumerate}
Structured3D and Matterport3D use only the full-range azimuthal shift,
starting from the first depth-training epoch. The Stanford RGB-reconstruction
ablation retains its observation augmentation while excluding depth labels
from the reconstruction objective.

Augmentation is applied only during training. At evaluation time, no random coordinate or photometric transformations are applied.

The rotation-consistency objective additionally resamples observations under small-angle rotations as a separate geometric regularization step, while retaining the canonical coordinates (Appendix~\ref{sec:appendix_depth_objective}).

% ----------------------------------------------------------------------
% INITIALIZATION
% ----------------------------------------------------------------------

\subsection{Initialization}
\label{sec:appendix_initialization}

\paragraph{Slot convolution initialization.}

The \textit{Slot Convolution} operator uses a
\emph{center-identity-smooth} initialization scheme. The center directional response begins approximately as an identity mapping, while neighboring directional responses begin with small contributions. This preserves the center signal during the initial optimization steps while allowing directional filtering to emerge during training.

Specifically, for \emph{center-identity-smooth} initialization with matching input and output channel dimensions ($C_{\mathrm{in}}=C_{\mathrm{out}}=C$):
\begin{align}
\mathbf{W}_{0}
&=
\mathbf{I}_{C},
\label{eq:appendix_slot_init_center}
\\[4pt]
\mathbf{W}_{s}
&=
\frac{0.02}{S-1}\,\mathbf{I}_{C},
\qquad s=1,\ldots,S-1,
\label{eq:appendix_slot_init_neighbor}
\end{align}
where $\mathbf{I}_{C}\in\mathbb{R}^{C\times C}$ is the identity matrix,
$S=16$ is the slot count, and the non-center scale factor is
$0.02/(S-1)=0.02/15\approx1.33\times10^{-3}$.
When $C_{\mathrm{in}}\neq C_{\mathrm{out}}$, the center slot receives
fan-in uniform initialization
$\mathcal{U}(-1/\!\sqrt{C_{\mathrm{in}}},\,1/\!\sqrt{C_{\mathrm{in}}})$
and each non-center slot is initialized with the same distribution scaled
by $0.05$.

% ++++++++++++++++++++++++++++++++++++++++++++++++++++++++++++++++++++++
% TRANSFORMER RESIDUAL SCALING
% ++++++++++++++++++++++++++++++++++++++++++++++++++++++++++++++++++++++

\paragraph{Transformer residual scaling.}

Transformer residual projections use scaled-residual initialization. For a transformer subnetwork containing $L$ transformer layers, each with attention and feed-forward residual branches, the attention output projection and the final feed-forward projection are initialized from
$\mathcal{N}(0,\,\sigma^{2})$ with
\begin{equation}
\sigma
=
\frac{0.02}{\sqrt{2L}}.
\label{eq:appendix_residual_scaling}
\end{equation}
All other linear projections in the transformer use $\sigma=0.02$
normal initialization. This residual-stream scaling strategy helped
limit growth of the residual-stream variance as network depth increases.

% ++++++++++++++++++++++++++++++++++++++++++++++++++++++++++++++++++++++
% DEPTH HEAD INITIALIZATION 
% ++++++++++++++++++++++++++++++++++++++++++++++++++++++++++++++++++++++

\paragraph{Depth-head initialization.}

Depth training starts from random initialization in the main experiments.
In the separate MAE ablation, the depth head remains unused during RGB
reconstruction and retains its initialized state for subsequent depth training.
The \nebula depth head predicts one scalar logit $z_i$ per Fibonacci sample as in
Eq.~\ref{eq:proposed_method_depth_head}.
Two complementary choices are made at this point.

\textit{Bias.}
The final-layer bias is set so that the unconditional sigmoid output
corresponds to an initial nominal depth $\mu_{\mathrm{init}}$.
Stanford uses $\mu_{\mathrm{init}}=2.0974$\,m; the randomly initialized
Structured3D and Matterport3D models use $\mu_{\mathrm{init}}=1.5574$\,m:
\begin{equation}
b_{\mathrm{init}}
=
\operatorname{logit}
\!\left(
\frac{
\mu_{\mathrm{init}}-d_{\min}
}{
d_{\max}-d_{\min}
}
\right).
\label{eq:appendix_pretraining_depth_prior}
\end{equation}
This sets the nominal depth when the output logit contribution from the features is zero.

\textit{Weight.}
The output weight is kept at its default Kaiming initialization and is \emph{not} set to zero. A non-zero output weight allows gradients to propagate into the backbone from the first optimization step, rather than requiring the output weight to move away from zero before the encoder can receive a learning signal.

% A non-zero weight ensures backbone gradients
% $\partial\mathcal{L}/\partial\theta_{\mathrm{enc}}
% \propto W_{\mathrm{head}}^{\top}\partial\mathcal{L}/\partial\hat{z}$
% are non-zero from step one, so the encoder begins learning immediately
% rather than waiting for the weight to drift away from zero.

% ++++++++++++++++++++++++++++++++++++++++++++++++++++++++++++++++++++++
% LOG VARIANCE INITIALIZATION
% ++++++++++++++++++++++++++++++++++++++++++++++++++++++++++++++++++++++

\paragraph{Log-variance initialization.}

The added log-variance head is initialized with zero weights and zero bias.
Its initial prediction is $s_{\text{alea},i}=\log\sigma_{\mathrm{alea},i}^{2}=0$,
corresponding to $\sigma_{\mathrm{alea},i}^{2}=1$. Its output is clamped to
$[-12,8]$ before exponentiation.

The backbone and metric-depth predictor remain frozen throughout uncertainty
calibration.

% ++++++++++++++++++++++++++++++++++++++++++++++++++++++++++++++++++++++
% RELATIVE FACE BIAS INITIALIZATION
% ++++++++++++++++++++++++++++++++++++++++++++++++++++++++++++++++++++++

\paragraph{Relative face-bias initialization.}

The final linear layer of the relative face-position bias MLP is initialized
with zero weights and zero bias. Consequently,
\[
b_{\text{face},ij,h}^{\mathrm{rel}}
=
0
\]
for every face pair and attention head at initialization. Because the relative face-bias is an additive residual, zeroing the MLP's final layer means that the model starts with no relative face-position bias, and the bias is learned as a deviation from the neutral baseline.

% ++++++++++++++++++++++++++++++++++++++++++++++++++++++++++++++++++++++
% LAYER SCALE INITIALIZATION 
% ++++++++++++++++++++++++++++++++++++++++++++++++++++++++++++++++++++++

\paragraph{Layer-scale initialization.}

The face-global residual broadcast uses a learned layer-scale vector $\boldsymbol{\gamma}\in\mathbb{R}^{512}$, initialized to $0.1$, to scale its residual update before the skip-add:
\begin{equation}
\mathbf{x}
\;\leftarrow\;
\mathbf{x}
+
\boldsymbol{\gamma}
\odot
\boldsymbol{\delta},
\label{eq:layer_scale}
\end{equation}
where $\boldsymbol{\delta}=\mathbf{f}_{\mathrm{out}}-\mathbf{f}_{\mathrm{in}}$
is the net change computed by the transformer over the pooled face
tokens, broadcast back to all points on each face,
and $\odot$ denotes element-wise multiplication.
The local \textit{Slot Convolution} blocks do not use layer-scale.
Within the face-level transformer, the attention and feed-forward residual
updates also have learned channel-wise scales initialized to $0.1$.

The broadcast scale $\boldsymbol{\gamma}$ starts at $0.1$ and is learned during training. Stochastic depth is disabled.
% ======================================================================
% F. EXPANDED BENCHMARKS AND EVALUATION
% ======================================================================

\section{Evaluation Configurations}
\label{sec:appendix_benchmarks}

% ----------------------------------------------------------------------
% EVALUATION PROTOCOL
% ----------------------------------------------------------------------

\subsection{Evaluation Protocol}
\label{sec:appendix_protocol}

For held-out reporting, each metric is computed per panorama over locations
retained by the dataset's depth-target validity and pole masks, then averaged over panoramas.
Valid finite ground-truth depths satisfy $0.1<d_i\leq10$~m in the Fibonacci and ERP domains.

For Fibonacci-domain evaluation, all models use the same canonical
$N=131{,}072$ Fibonacci samples. ERP predictions from image-based controls
are sampled at these locations. For ERP-domain evaluation, image-based
controls retain their native ERP predictions, while \nebula point
predictions are interpolated onto the ERP grid. Sampling details are
provided in Appendix~\ref{sec:appendix_erp_sampling}. The two domains
weight viewing directions differently and are reported separately.

% ++++++++++++++++++++++++++++++++++++++++++++++++++++++++++++++++++++++
% IN DOMAIN METRIC DEPTH
% ++++++++++++++++++++++++++++++++++++++++++++++++++++++++++++++++++++++

\paragraph{In-domain metric depth.}

The selected dataset-specific checkpoint is evaluated directly in metric
depth, without per-image scale or shift alignment.

% ----------------------------------------------------------------------
% EVALUATION METRICS
% ----------------------------------------------------------------------

\subsection{Evaluation Metrics}
\label{sec:appendix_metrics}

For a panorama's valid evaluation set $\mathcal{M}$ containing $N_{\mathrm{valid}}=|\mathcal{M}|$
locations, absolute relative error is
\begin{equation}
\operatorname{AbsRel}
=
\frac{1}{N_{\mathrm{valid}}}
\sum_{i\in\mathcal{M}}
\frac{
|\hat d_i-d_i|
}{
d_i
}.
\label{eq:appendix_absrel}
\end{equation}

Squared relative error is
\begin{equation}
\operatorname{SqRel}
=
\frac{1}{N_{\mathrm{valid}}}
\sum_{i\in\mathcal{M}}
\frac{
(\hat d_i-d_i)^2
}{
d_i
}.
\label{eq:appendix_sqrel}
\end{equation}

Root-mean-square error is
\begin{equation}
\operatorname{RMSE}
=
\sqrt{
\frac{1}{N_{\mathrm{valid}}}
\sum_{i\in\mathcal{M}}
(\hat d_i-d_i)^2
}.
\label{eq:appendix_rmse}
\end{equation}

Logarithmic RMSE is
\begin{equation}
\operatorname{RMSE}_{\log}
=
\sqrt{
\frac{1}{N_{\mathrm{valid}}}
\sum_{i\in\mathcal{M}}
\left(
\log\hat d_i-\log d_i
\right)^2
}.
\label{eq:appendix_rmse_log}
\end{equation}

Mean absolute error is
\begin{equation}
\operatorname{MAE}
=
\frac{1}{N_{\mathrm{valid}}}
\sum_{i\in\mathcal{M}}
|\hat d_i-d_i|.
\label{eq:appendix_mae}
\end{equation}

Threshold accuracy is
%

% \begin{equation}
% \begin{aligned}
% \delta_k = \frac{1}{N_{\mathrm{valid}}}
% \sum_{i\in\mathcal{M}}
% \mathbf{1}\Bigg[
% &\max\left(
% \frac{\hat d_i}{d_i},
% \frac{d_i}{\hat d_i}
% \right) \\
% &< 1.25^k
% \Bigg],
% \quad k\in\{1,2,3\}.
% \end{aligned}
% \label{eq:appendix_delta}
% \end{equation}

\begin{equation}
\begin{aligned}
\delta_k = \frac{1}{N_{\mathrm{valid}}}
\sum_{i\in\mathcal{M}}
\mathbf{1}\left[
\max\left(\frac{\hat d_i}{d_i},\frac{d_i}{\hat d_i}\right)
< 1.25^k
\right],\\[-2pt]
k\in\{1,2,3\}.
\end{aligned}
\label{eq:appendix_delta}
\end{equation}

Logarithms in RMSE$_{\log}$ are natural logarithms.

% ----------------------------------------------------------------------
% AREA-WEIGHTED ERP EVALUATION
% ----------------------------------------------------------------------

\subsection{Area-Weighted ERP Evaluation}
\label{sec:appendix_area_weighted_erp}

Fibonacci samples are approximately uniform in spherical area, whereas ERP
pixels are uniform in latitude and longitude. Their unweighted averages
therefore measure error under different distributions of viewing directions,
and an apparent ERP--Fibonacci improvement can arise partly from evaluation
weighting rather than from the model. We use an area-weighted ERP diagnostic
to quantify this effect on the same checkpoint and predictions, separately
from changes in architecture or training.

With latitude $\alpha$, longitude $\phi$, and area element
$dA=\cos\alpha\,d\alpha\,d\phi$
(Appendix~\ref{sec:appendix_spherical_geometry}), an unweighted ERP average
omits the cosine factor and so gives greater weight per unit spherical area
to directions near the poles. Under the ERP convention in
Appendix~\ref{sec:appendix_erp_sampling}, row $r\in\{0,\ldots,H-1\}$ has
latitude $\alpha_r=\pi\big((r+\tfrac12)/H-\tfrac12\big)$, and pixel area is
proportional to $\cos\alpha_r$. We therefore use
\begin{equation}
w_{r,c}^{\mathrm{area}}=\cos\alpha_r,
\label{eq:appendix_erp_area_weights}
\end{equation}
which are distinct from the bilinear interpolation weights $w_{iq}$ in
Eq.~\ref{eq:appendix_fibonacci_bilinear_sampling}. For per-pixel quantities
$g_i$ on the valid ERP evaluation set $\mathcal{M}$,
\begin{equation}
\langle g\rangle_{\mathrm{area}}
=
\frac{\sum_{i\in\mathcal{M}}w_i^{\mathrm{area}}g_i}
{\sum_{i\in\mathcal{M}}w_i^{\mathrm{area}}}
\label{eq:appendix_erp_weighted_average}
\end{equation}
approximates the spherical-area average of $g$ over the valid support. For
Fibonacci evaluation, the approximately equal Voronoi areas in
Eq.~\ref{eq:appendix_fibonacci_equal_area} make the area factors cancel,
yielding the ordinary average $N_{\mathrm{valid}}^{-1}\sum_{i\in\mathcal{M}}g_i$;
no latitude weighting is applied at Fibonacci points. The two averages
estimate the same quantity when the underlying error field and valid support
agree, though interpolation and target sampling can still make their scores
differ.

The weighted metrics follow
Eqs.~\ref{eq:appendix_absrel}--\ref{eq:appendix_delta}, with each unweighted
valid-location average replaced by
Eq.~\ref{eq:appendix_erp_weighted_average}. We prefix weighted error metrics
with $w$ (e.g., wAbsRel) and denote weighted threshold accuracy by
$\delta_{k,\mathrm{area}}$. For RMSE and RMSE$_{\log}$, the weighted mean of
the squared residual is taken before the square root. Weights are normalized
over each panorama's valid pixels, metrics are averaged over panoramas, and
clipping and validity handling match unweighted ERP evaluation. Cosine
weights apply to every architecture's ERP predictions, including interpolated
\nebula outputs. Fibonacci-loss ($^{\dagger}$) and ERP-loss ($^{\ddagger}$)
checkpoints are compared within their own supervision groups, and native
Fibonacci metrics receive no inverse-cosine weights.

Table~\ref{tab:appendix_erp_area_diagnostic} compares the selected U-Net, ViT--DPT, and \nebula checkpoints within each supervision group. For the primary Fibonacci-supervised \nebula checkpoints, area weighting substantially reduces the discrepancy between ERP and Fibonacci AbsRel on Stanford and Matterport3D, while producing a slightly larger discrepancy on Structured3D. These results demonstrate the influence of spherical-area weighting on reported accuracy, while remaining differences may arise from interpolation, target sampling, and validity masks. 

% We therefore report area-weighted ERP evaluation as an additional architectural
% comparison alongside the primary Fibonacci- and ERP-domain results.

\begin{table}[t]
\centering
\caption{Matched architectural comparison using area-weighted ERP AbsRel.
Models are grouped by dataset and supervision domain
($^{\dagger}$: Fibonacci loss; $^{\ddagger}$: ERP loss).
Fibonacci and standard ERP scores are included for reference.
The same test partition, ERP support, cosine weights, and per-image
aggregation apply to all models.}
\label{tab:appendix_erp_area_diagnostic}
\small
\setlength{\tabcolsep}{3pt}
\begin{adjustbox}{max width=\columnwidth}
\begin{tabular}{@{}lccc@{}}
\toprule
\textbf{Method} & \shortstack{Fibonacci\\AbsRel$\downarrow$}
& \shortstack{ERP\\AbsRel$\downarrow$}
& \shortstack{ERP\\wAbsRel$\downarrow$}\\
\midrule
\multicolumn{4}{c}{\textbf{Structured3D}}\\
\midrule
U-Net$^{\dagger}$ & 0.0471 & 0.0497 & 0.0479 \\
ViT--DPT$^{\dagger}$ & 0.0599 & 0.0569 & 0.0607 \\
\nebula$^{\dagger}$ & 0.0363 & 0.0356 & \textbf{0.0386} \\
\midrule
U-Net$^{\ddagger}$ & 0.0525 & 0.0508 & 0.0533 \\
ViT--DPT$^{\ddagger}$ & 0.0574 & 0.0537 & 0.0581 \\
\nebula$^{\ddagger}$ & 0.0417 & 0.0361 & \textbf{0.0407} \\
\midrule
\multicolumn{4}{c}{\textbf{Stanford 2D-3D-S}}\\
\midrule
U-Net$^{\dagger}$ & 0.1554 & 0.1537 & 0.1560 \\
ViT--DPT$^{\dagger}$ & 0.2619 & 0.2513 & 0.2628 \\
\nebula$^{\dagger}$ & 0.1404 & 0.1364 & \textbf{0.1403} \\
\midrule
U-Net$^{\ddagger}$ & 0.1596 & 0.1553 & 0.1601 \\
ViT--DPT$^{\ddagger}$ & 0.2474 & 0.2374 & 0.2482 \\
\nebula$^{\ddagger}$ & 0.1446 & 0.1406 & \textbf{0.1440} \\
\midrule
\multicolumn{4}{c}{\textbf{Matterport3D}}\\
\midrule
U-Net$^{\dagger}$ & 0.1500 & 0.1582 & 0.1510 \\
ViT--DPT$^{\dagger}$ & 0.2318 & 0.2117 & 0.2325 \\
\nebula$^{\dagger}$ & 0.1387 & 0.1269 & \textbf{0.1398} \\
\midrule
U-Net$^{\ddagger}$ & 0.1474 & 0.1345 & 0.1482 \\
ViT--DPT$^{\ddagger}$ & 0.2424 & 0.2184 & 0.2430 \\
\nebula$^{\ddagger}$ & 0.1475 & 0.1318 & \textbf{0.1475} \\
\bottomrule
\end{tabular}
\end{adjustbox}
\end{table}

% ----------------------------------------------------------------------
% PUBLISHED PANORAMIC DEPTH REFERENCES
% ----------------------------------------------------------------------

\subsection{Published Panoramic Depth References}
\label{sec:appendix_published_erp}

Tables~\ref{tab:published_erp_protocols} and~\ref{tab:published_erp_references} contextualize \nebula against representative panoramic depth estimation methods reported in the FSG study~\citep{shen2026fsg} across Structured3D~\citep{zheng2020structured3d}, Stanford~2D-3D-S~\citep{armeni2017joint}, and Matterport3D~\citep{chang2017matterport3d}. This comparison is informative because FSG also investigates Fibonacci spherical sampling, although it uses Fibonacci nodes as an intermediate graph-reasoning space within a dual-projection pipeline rather than as the native input, intermediate feature, and output domains.

\paragraph{Architectural and optimization differences.} The published methods differ substantially from our controlled experimental setting in architectural design, backbone initialization, supervision objectives, and optimization procedures. Specifically, FSG builds on the UniFuse architecture~\citep{jiang2021unifuse}, retaining its dual ERP and cubemap encoders, cross-projection fusion modules, and ERP decoder. It uses an ImageNet-1K pretrained ResNet-34 backbone, multi-scale spherical graph reasoning, and spherical context conditioning.
Its training objective combines BerHu depth regression with the spherical gradient supervision introduced by PGFuse~\citep{shen2026revisiting}, using a gradient-loss coefficient of $0.5$. The training recipe uses Adam optimization with an initial learning rate of $10^{-4}$, a batch size of eight, horizontal reflection, circular azimuthal rotation, and luminance augmentation.

Within the FSG comparison, HUSH$^{\star}$~\citep{lee2025hush} is retrained with a ResNet-34 backbone, and the Stanford~2D-3D-S result for PGFuse$^{*}$ is reevaluated under the Elite360D
protocol~\citep{ai2024elite360d}. The remaining baseline results are inherited from
PGFuse~\citep{shen2026revisiting} rather than obtained by uniformly retraining every architecture within the FSG study. In contrast, the primary \nebula models are trained from random initialization using only the native metric-depth annotations of each target dataset, without external training images, pretrained visual backbones, or teacher-generated depth supervision.

\paragraph{Dataset preparation and partition differences.} The referenced studies also differ from our experiments in dataset preparation, observation inventories, training and validation
partitions, and evaluation procedures. Consequently, sharing the same dataset name does not necessarily imply that models are trained or evaluated on identical panoramic observations
(Table~\ref{tab:published_erp_protocols}):
\begin{itemize}
    \item \textbf{Structured3D.}
    Following the scene-based partition
    (scenes 00000--02999 for training, 03000--03249 for validation,
    and 03250--03499 for testing),
    Elite360M~\citep{ai2024elite360m} reports $18{,}343$ training,
    $1{,}776$ validation, and $1{,}697$ test panoramas using the
    \texttt{rawlight}, \texttt{full}-furnishing configuration.
    These counts provide a reference inventory for the scene-based
    partition, rather than independently verified counts for every
    published result in Table~\ref{tab:published_erp_references}.
    PGFuse~\citep{shen2026revisiting} additionally describes depth
    normalization and rescaling to a $10$\,m maximum.
    In contrast, \nebula includes all available lighting and furnishing
    variants across the same scene partition
    ($163{,}534 / 15{,}984 / 15{,}273$ observations) and uses native
    metric-depth supervision.
    Our inventory contains approximately nine times as many panoramic
    observations as the documented Elite360M reference inventory,
    but not nine times as many independent scenes: lighting variants
    within the same furnishing configuration share depth geometry,
    whereas different furnishing configurations may change the visible
    geometry.

    \item \textbf{Stanford~2D-3D-S.}
    The UniFuse reference protocol~\citep{jiang2021unifuse}
    reports $1{,}040$ training and $373$ test panoramas, with
    Area~5 held out for testing, though other studies report different
    test observation counts despite using the same held-out area.
    Our experiments reserve Area~6 for validation, yielding
    $832$ training, $208$ validation, and $373$ test panoramas
    ($20\%$ fewer training observations than the referenced
    $1{,}040$-panorama training partition). Although both protocols hold
    out Area~5, identical test observation inventories cannot be assumed
    for every published result.

    \item \textbf{Matterport3D.}
    The UniFuse reference protocol~\citep{jiang2021unifuse}
    reports $7{,}829$ training and $2{,}014$ test panoramas.
    Our experiments instead use the mesh-aligned panoramic RGB-depth
    release of 360MonoDepth~\citep{rey2022360monodepth}, yielding
    $6{,}946$ training, $888$ validation, and $1{,}850$ test
    panoramas. The two protocols therefore differ in their documented
    observation inventories and depth-map preparation.
\end{itemize}
Full details of our dataset construction are provided in
Appendix~\ref{sec:appendix_dataset_details}
(Table~\ref{tab:appendix_dataset_details}).
Across all three datasets, all \nebula metric-depth evaluations use
native metric targets satisfying $0.1 < d_i \leq 10$\,m.

\begin{table*}[t]
\centering
\caption{
Documented dataset protocols and selected original-study
configurations associated with the methods in
Table~\ref{tab:published_erp_references}.
Dataset counts denote panoramic observations
(\textit{Train / Val / Test}, where available).
Reference counts characterize the protocols described in
UniFuse~\citep{jiang2021unifuse} and
Elite360D/Elite360M~\citep{ai2024elite360d,ai2024elite360m};
they are not independently verified observation inventories for
every reproduced result in FSG~\citep{shen2026fsg}.
Original-study configurations are identified separately and
should not be assumed to describe subsequent retraining or
reevaluation experiments.
}
\label{tab:published_erp_protocols}

\scriptsize
\setlength{\tabcolsep}{4pt}
\renewcommand{\arraystretch}{1.18}

\begin{adjustbox}{max width=\textwidth,center}
\begin{tabular}{@{}l@{\hspace{10pt}}l@{\hspace{10pt}}l@{\hspace{10pt}}l@{\hspace{10pt}}l@{}}

\toprule

\textbf{Method}
&
\textbf{Structured3D}
&
\textbf{Stanford 2D-3D-S}
&
\textbf{Matterport3D}
&
\textbf{Protocol Notes}
\\

\midrule

\multicolumn{5}{c}{
\textbf{Some Dataset Inventories}
}\\

\midrule

Elite360M~\citep{ai2024elite360m}
&
18,343 / 1,776 / 1,697
&
--
&
--
&
Rawlight, full furnishing
\\

UniFuse~\citep{jiang2021unifuse}
&
--
&
1,040 / -- / 373
&
7,829 / -- / 2,014
&
Building-based and area-based splits
\\

\midrule

\multicolumn{5}{c}{
\textbf{Published Methods in the FSG Dataset Inventories}
}\\

\midrule

EGFormer~\citep{yun2023egformer}
&
$\checkmark^{\diamond}$
&
$\checkmark^{\diamond}$
&
$\checkmark^{\diamond}$
&
Results inherited from PGFuse
\\

PanoFormer~\citep{shen2022panoformer}
&
$\checkmark^{\text{\S}}$
&
$\checkmark^{\text{\P}}$
&
$\checkmark^{\text{\P}}$
&
Results inherited from PGFuse
\\

BiFuse~\citep{wang2020bifuse}
&
$\checkmark^{\diamond}$
&
$\times$
&
$\checkmark^{\diamond}$
&
ERP and cubemap fusion
\\

BiFuse++~\citep{wang2022bifuse++}
&
$\times$
&
$\times$
&
$\checkmark^{\diamond}$
&
ERP and cubemap fusion
\\

UniFuse~\citep{jiang2021unifuse}
&
$\checkmark^{\diamond}$
&
$\checkmark^{\diamond}$
&
$\checkmark^{\diamond}$
&
Unidirectional projection fusion
\\

OmniFusion~\citep{li2022omnifusion}
&
$\times$
&
$\checkmark^{\diamond}$
&
$\checkmark^{\diamond}$
&
Geometry-aware tangent fusion
\\

HRDFuse~\citep{ai2023hrdfuse}
&
$\times$
&
$\times$
&
$\checkmark^{\diamond}$
&
ERP and tangent fusion
\\

Elite360D~\citep{ai2024elite360d}
&
$\checkmark^{\diamond}$
&
$\checkmark^{\diamond}$
&
$\checkmark^{\diamond}$
&
Semantic and distance-aware fusion
\\

PGFuse~\citep{shen2026revisiting}
&
$\checkmark^{\diamond}$
&
Elite360D protocol$^{*}$
&
$\checkmark^{\diamond}$
&
Spherical gradient supervision
\\

HUSH$^{\star}$~\citep{lee2025hush}
&
$\checkmark^{\diamond}$
&
$\checkmark^{\diamond}$
&
$\checkmark^{\diamond}$
&
ResNet-34 retraining in FSG
\\

FSG~\citep{shen2026fsg}
&
$\checkmark^{\diamond}$
&
$\checkmark^{\diamond}$
&
$\checkmark^{\diamond}$
&
ImageNet-1K ResNet-34; Fib.\ graph
\\

\midrule

\multicolumn{5}{c}{
\textbf{\nebula's Dataset Inventories}
}\\

\midrule

\textbf{\nebula}
&
163,534 / 15,984 / 15,273
&
832 / 208 / 373
&
6,946 / 888 / 1,850
&
Random initialization; native metric depth; official data split
\\

\bottomrule

\end{tabular}
\end{adjustbox}

\par\smallskip
\begin{minipage}{\textwidth}
\scriptsize

$\checkmark$ indicates that a numerical result is available for the
corresponding dataset in FSG Table~1.
$^{\diamond}$ The exact training, validation, and test observation
inventories associated with each reproduced result are not independently
established here.
$^{\text{\S}}$ The original PanoFormer study reports an 8:1:1 Structured3D
partition of $21{,}835$ rawlight panoramas~\citep{shen2022panoformer}.
$^{\text{\P}}$ The original PanoFormer study reports $343$
Stanford~2D-3D-S test panoramas and $1{,}296$ Matterport3D test
panoramas~\citep{shen2022panoformer}.
These original-study counts are not necessarily the inventories associated
with the results inherited by FSG from PGFuse.
$^{*}$ PGFuse Stanford~2D-3D-S results are reevaluated under the
Elite360D protocol in FSG.
$^{\star}$ HUSH configurations are retrained with a ResNet-34 backbone
in FSG.
$\times$ indicates that the corresponding numerical result is absent
from FSG Table~1, rather than establishing that the method has never
been evaluated on that dataset.
A dash denotes an unavailable count or a dataset outside the stated
reference protocol.

\end{minipage}

\end{table*}

\begin{table*}[t]
\centering
\caption{
Quantitative comparison with selected published panoramic depth estimation methods on Structured3D, Stanford~2D-3D-S, and Matterport3D. Published results are reproduced from Table~1 of FSG~\citep{shen2026fsg} under their respective reported protocols. Documented dataset configurations and known protocol differences are summarized in Table~\ref{tab:published_erp_protocols}. \nebula results are taken from Table~\ref{tab:main_comparison} using our native metric-depth protocol;
Appendix~\ref{sec:appendix_dataset_details}). Published threshold accuracies are converted from percentages to fractions. No cross-study best-result highlighting is applied because the training and evaluation protocols are not matched.
}
\label{tab:published_erp_references}

\scriptsize
\setlength{\tabcolsep}{4pt}
\renewcommand{\arraystretch}{1.15}

\begin{adjustbox}{max width=\textwidth,center}
\begin{tabular}{@{}l@{\hspace{14pt}}cccc@{\hspace{14pt}}ccc@{\hspace{14pt}}ccc@{}}
\toprule

\multirow{2}{*}{\textbf{Method}}
&
\multirow{2}{*}{\textbf{Eval. domain}}
&
\multicolumn{3}{c}{\textbf{Structured3D}}
&
\multicolumn{3}{c}{\textbf{Stanford 2D-3D-S}}
&
\multicolumn{3}{c}{\textbf{Matterport3D}}
\\

\cmidrule(lr){3-5}
\cmidrule(lr){6-8}
\cmidrule(lr){9-11}

&
&
AbsRel$\downarrow$
&
RMSE$\downarrow$
&
$\delta_1\uparrow$
&
AbsRel$\downarrow$
&
RMSE$\downarrow$
&
$\delta_1\uparrow$
&
AbsRel$\downarrow$
&
RMSE$\downarrow$
&
$\delta_1\uparrow$
\\

\midrule
\multicolumn{11}{c}{
\textbf{Published Results under Source-Study Protocols}
}\\
\midrule

EGFormer~\citep{yun2023egformer}
& ERP
& 0.2205 & 0.6841 & 0.7979
& 0.1528 & 0.4974 & 0.8185
& 0.1473 & 0.6025 & 0.8158
\\

PanoFormer~\citep{shen2022panoformer}
& ERP
& 0.2549 & 0.7937 & 0.7470
& 0.1122 & 0.3945 & 0.8874
& 0.1051 & 0.4929 & 0.8908
\\

BiFuse~\citep{wang2020bifuse}
& ERP
& 0.1573 & 0.5213 & 0.8591
& -- & -- & --
& 0.1126 & 0.5027 & 0.8800
\\

BiFuse++~\citep{wang2022bifuse++}
& ERP
& -- & -- & --
& -- & -- & --
& 0.1123 & 0.4853 & 0.8812
\\

UniFuse~\citep{jiang2021unifuse}
& ERP
& 0.1506 & 0.5016 & 0.8542
& 0.1124 & 0.3555 & 0.8706
& 0.1144 & 0.4835 & 0.8785
\\

OmniFusion~\citep{li2022omnifusion}
& ERP
& -- & -- & --
& 0.1154 & 0.3809 & 0.8674
& 0.1161 & 0.4931 & 0.8772
\\

HRDFuse~\citep{ai2023hrdfuse}
& ERP
& -- & -- & --
& -- & -- & --
& 0.1172 & 0.5025 & 0.8674
\\

Elite360D~\citep{ai2024elite360d}
& ERP
& 0.1480 & 0.4961 & 0.8741
& 0.1182 & 0.3756 & 0.8872
& 0.1115 & 0.4875 & 0.8815
\\

PGFuse~\citep{shen2026revisiting}
& ERP
& 0.1401 & 0.4394 & 0.8778
& $0.1035^{*}$ & $0.3680^{*}$ & $0.8898^{*}$
& 0.1067 & 0.4624 & 0.8906
\\

HUSH$^{\star}$~\citep{lee2025hush}
& ERP
& 0.1427 & 0.4571 & 0.8845
& 0.0982 & 0.3446 & 0.8915
& 0.0957 & 0.4556 & 0.9091
\\

FSG~\citep{shen2026fsg}
& ERP
& 0.1289 & 0.4046 & 0.8912
& 0.0949 & 0.3420 & 0.8953
& 0.0949 & 0.4455 & 0.9116
\\

\midrule
\multicolumn{11}{c}{
\textbf{\nebula: Native Metric-Depth Training from Scratch}
}\\
\midrule

\nebula$^{\dagger}$
& Fib.
& 0.0363 & 0.1154 & 0.9844
& 0.1404 & 0.5606 & 0.8099
& 0.1387 & 0.6219 & 0.8442
\\

\nebula$^{\dagger}$
& ERP
& 0.0356 & 0.1063 & 0.9854
& 0.1364 & 0.5285 & 0.8211
& 0.1269 & 0.5598 & 0.8589
\\

\nebula$^{\ddagger}$
& Fib.
& 0.0417 & 0.1304 & 0.9789
& 0.1446 & 0.5560 & 0.8163
& 0.1475 & 0.6560 & 0.8262
\\

\nebula$^{\ddagger}$
& ERP
& 0.0361 & 0.1050 & 0.9834
& 0.1406 & 0.5244 & 0.8272
& 0.1318 & 0.5832 & 0.8493
\\

\bottomrule
\end{tabular}
\end{adjustbox}

\par\smallskip
\begin{minipage}{\textwidth}
\scriptsize
$^{\dagger}$ and $^{\ddagger}$ denote Fibonacci- and ERP-domain depth supervision, respectively, for \nebula, each evaluated at native Fibonacci sample locations (Fib.) and on the equirectangular grid (ERP). $^{*}$ indicates that Stanford~2D-3D-S results for PGFuse were
reevaluated under the Elite360D protocol in the source study. $^{\star}$ denotes HUSH retrained with a ResNet-34 backbone in the source study. The remaining published baseline results, excluding FSG itself, are reproduced by FSG~\citep{shen2026fsg} from PGFuse~\citep{shen2026revisiting}. A dash indicates that the result was not reported in FSG Table~1. 
\end{minipage}

\end{table*}

\paragraph{Interpretation.}
Under their respective protocols (Table~\ref{tab:published_erp_references}), \nebula reports substantially lower numerical errors on Structured3D than the referenced methods, whereas several published approaches report lower numerical errors on Stanford~2D-3D-S and Matterport3D.

% Importantly, the Structured3D discrepancy is not specific to \nebula. Under our experimental protocol, the randomly initialized, parameter-matched U-Net and ViT--DPT controls also report substantially lower ERP-domain AbsRel than the published references. Specifically, under Fibonacci-domain supervision, U-Net, ViT--DPT, and \nebula achieve ERP-domain AbsRel values of $0.0497$, $0.0569$, and $0.0356$, respectively (Table~\ref{tab:main_comparison}).

Importantly, the Structured3D discrepancy is not specific to \nebula. Under our experimental protocol, the randomly initialized, parameter-matched U-Net and ViT--DPT controls also report substantially lower ERP-domain AbsRel than the published references. Specifically, under Fibonacci-domain supervision, U-Net, ViT--DPT, and \nebula achieve ERP-domain AbsRel values of $0.0497$, $0.0569$, and $0.0356$, respectively (Table~\ref{tab:main_comparison}). This discrepancy may be partly attributable to our substantially larger Structured3D training inventory, which contains approximately nine times as many panoramic observations as the documented Elite360M~\citep{ai2024elite360m} reference configuration ($163{,}534$ versus $18{,}343$). Although these additional observations do not represent nine times as many independent scenes, the inclusion of multiple lighting and furnishing configurations provides greater photometric and geometric diversity during training. Differences in depth preparation, test observation inventories, and evaluation procedures may also contribute to the observed
numerical discrepancy.

This observation highlights the importance of accounting for differences in dataset preparation, observation inventories, depth scaling, architectural capacity, initialization, training objectives, and evaluation protocols when interpreting cross-study results. The individual contributions of these factors cannot be isolated from the available results.

Nevertheless, within our controlled experimental setting, the Fibonacci-supervised \nebula models achieve lower AbsRel than the corresponding parameter-matched U-Net and ViT--DPT controls across all three datasets and both evaluation domains. This consistent improvement supports the effectiveness of the proposed point-native spherical representation and architecture under matched experimental conditions, without relying on cross-study numerical comparisons.

We therefore include Table~\ref{tab:published_erp_references} as broader literature context rather than a protocol-matched benchmark or a claim of state-of-the-art performance. Our architectural conclusions instead rely on the parameter-matched U-Net and ViT--DPT comparisons in Table~\ref{tab:main_comparison}, together with the spherical area-weighting diagnostics in
Table~\ref{tab:appendix_erp_area_diagnostic}.

\section{Additional Ablation Studies}
\label{sec:appendix_ablations}

Unless otherwise stated, all ablations are performed on Stanford~2D-3D-S with the same training configuration used for the final model. Stanford~2D-3D-S provides a common benchmark for controlled comparisons, while its smaller training partition makes the extensive ablation sweep computationally manageable. Each subsection varies the stated design axis while retaining the remaining training settings. Depth training uses only the dataset's native metric labels. Checkpoints are selected by validation AbsRel; tables report Fibonacci-domain metrics on the full held-out test partition following Appendix~\ref{sec:appendix_protocol}.

% ----------------------------------------------------------------------
% REPRESENTATION PRETRAINING
% ----------------------------------------------------------------------

\subsection{Representation Pretraining}
\label{sec:appendix_ablation_pretraining}

We compare three initialisation strategies before otherwise identical
Stanford native metric-depth training.

\begin{itemize}
  \item \emph{Random (No MAE)}: all encoder--decoder weights drawn from their
        initialisation as specified in Appendix~\ref{sec:appendix_initialization} when no masked pretraining is used.
  \item \emph{Square MAE (\textit{sqMAE})}: masked RGB reconstruction using axis-aligned square masking regions defined on the ERP grid and applied to the corresponding Fibonacci observations, while retaining the same spherical encoder--decoder architecture.
  \item \emph{Spherical MAE (\textit{sMAE})}: masked autoencoder pretraining
        using spatially coherent spherical masks at the specified scale so that each masked unit
        corresponds to a spatially coherent region on the sphere.
\end{itemize}

Pretraining uses only target-dataset training RGB images, with reconstruction
checkpoints selected by RGB validation. The downstream optimizer is reset
before metric-depth training. Mask scales 16 and 64 use 512 and 32 regions,
respectively. Table~\ref{tab:ablation_pretraining} separates scale and
RGB normalization.

\begin{table}[!t]
\centering
\caption{Effect of representation pretraining initialisation on Stanford~2D-3D-S. \textit{Norm} indicates channel normalization of masked RGB residuals. A checkmark denotes channel-normalized reconstruction where
each RGB residual is divided by the target channel's standard deviation over valid masked samples in the training microbatch, with a minimum standard deviation of $10^{-4}$. A cross denotes raw RGB residuals; this scales the reconstruction loss and does not
normalize metric-depth labels.}
\label{tab:ablation_pretraining}
\scriptsize
\setlength{\tabcolsep}{3pt}
\renewcommand{\arraystretch}{1.12}
\begin{adjustbox}{max width=\columnwidth,center}
\begin{tabular}{@{}lccccc@{}}
\toprule
Initialisation & Scale & Norm. & AbsRel$\downarrow$ & RMSE$\downarrow$ & $\delta_1\uparrow$ \\
\midrule
Random & -- & -- & 0.1404 & 0.5606 & 0.8099 \\
sqMAE & 16 & $\times$ & \textbf{0.1348} & \textbf{0.5290} & \textbf{0.8248} \\
sMAE & 16 & $\times$ & 0.1376 & 0.5408 & 0.8225 \\
sqMAE & 16 & $\checkmark$ & 0.1376 & 0.5295 & 0.8184 \\
sMAE & 16 & $\checkmark$ & 0.1479 & 0.5572 & 0.7904 \\
sqMAE & 64 & $\times$ & 0.1594 & 0.5883 & 0.7614 \\
sMAE & 64 & $\times$ & 0.1547 & 0.5879 & 0.7667 \\
sqMAE & 64 & $\checkmark$ & 0.1528 & 0.5971 & 0.7698 \\
sMAE & 64 & $\checkmark$ & 0.1548 & 0.5880 & 0.7687 \\

\bottomrule
\end{tabular}
\end{adjustbox}
\end{table}

\begin{figure*}[t]
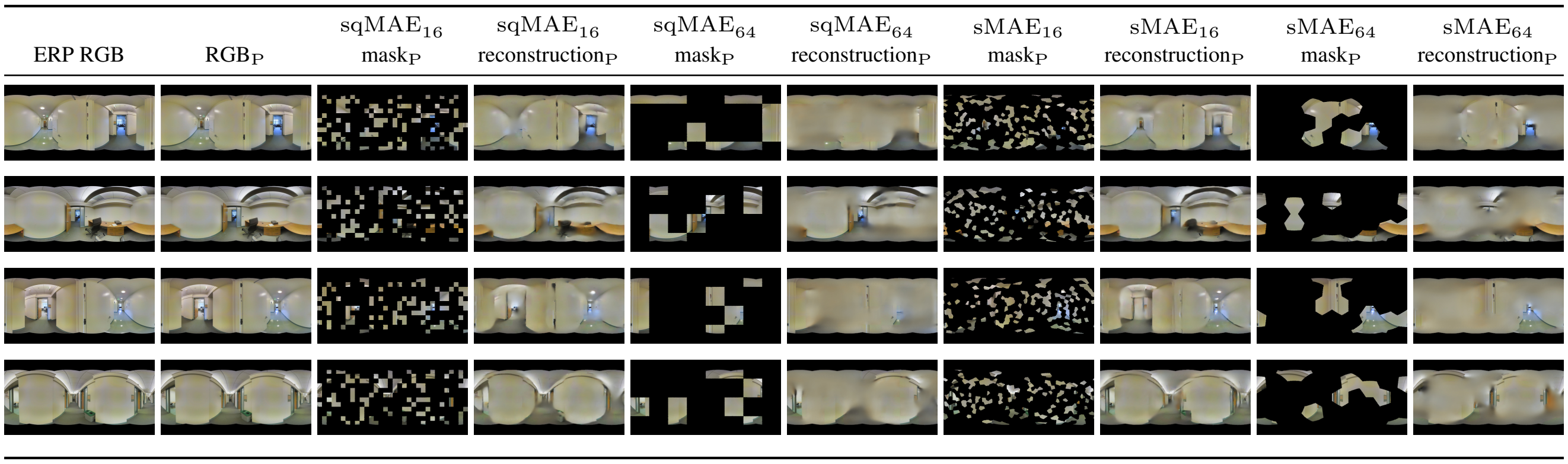

\centering
\begingroup
\setlength{\tabcolsep}{1pt}
\scriptsize
\begin{tabular}{@{}*{10}{c}@{}}
\toprule
ERP RGB & RGB$_{\mathrm{P}}$ & \shortstack{$\mathrm{sqMAE}_{16}$\\mask$_{\mathrm{P}}$} & \shortstack{$\mathrm{sqMAE}_{16}$\\reconstruction$_{\mathrm{P}}$} & \shortstack{$\mathrm{sqMAE}_{64}$\\mask$_{\mathrm{P}}$} & \shortstack{$\mathrm{sqMAE}_{64}$\\reconstruction$_{\mathrm{P}}$} & \shortstack{$\mathrm{sMAE}_{16}$\\mask$_{\mathrm{P}}$} & \shortstack{$\mathrm{sMAE}_{16}$\\reconstruction$_{\mathrm{P}}$} & \shortstack{$\mathrm{sMAE}_{64}$\\mask$_{\mathrm{P}}$} & \shortstack{$\mathrm{sMAE}_{64}$\\reconstruction$_{\mathrm{P}}$}\\
\midrule
\includegraphics[width=0.096\textwidth,page=25]{panels1.pdf} &
\includegraphics[width=0.096\textwidth,page=25]{panels2.pdf} &
\includegraphics[width=0.096\textwidth,page=25]{panels3.pdf} &
\includegraphics[width=0.096\textwidth,page=25]{panels4.pdf} &
\includegraphics[width=0.096\textwidth,page=25]{panels5.pdf} &
\includegraphics[width=0.096\textwidth,page=25]{panels6.pdf} &
\includegraphics[width=0.096\textwidth,page=26]{panels1.pdf} &
\includegraphics[width=0.096\textwidth,page=26]{panels2.pdf} &
\includegraphics[width=0.096\textwidth,page=26]{panels3.pdf} &
\includegraphics[width=0.096\textwidth,page=26]{panels4.pdf}\\[1mm]

\includegraphics[width=0.096\textwidth,page=28]{panels3.pdf} &
\includegraphics[width=0.096\textwidth,page=28]{panels4.pdf} &
\includegraphics[width=0.096\textwidth,page=28]{panels5.pdf} &
\includegraphics[width=0.096\textwidth,page=28]{panels6.pdf} &
\includegraphics[width=0.096\textwidth,page=29]{panels1.pdf} &
\includegraphics[width=0.096\textwidth,page=29]{panels2.pdf} &
\includegraphics[width=0.096\textwidth,page=29]{panels3.pdf} &
\includegraphics[width=0.096\textwidth,page=29]{panels4.pdf} &
\includegraphics[width=0.096\textwidth,page=29]{panels5.pdf} &
\includegraphics[width=0.096\textwidth,page=29]{panels6.pdf}\\[1mm]

\includegraphics[width=0.096\textwidth,page=26]{panels5.pdf} &
\includegraphics[width=0.096\textwidth,page=26]{panels6.pdf} &
\includegraphics[width=0.096\textwidth,page=27]{panels1.pdf} &
\includegraphics[width=0.096\textwidth,page=27]{panels2.pdf} &
\includegraphics[width=0.096\textwidth,page=27]{panels3.pdf} &
\includegraphics[width=0.096\textwidth,page=27]{panels4.pdf} &
\includegraphics[width=0.096\textwidth,page=27]{panels5.pdf} &
\includegraphics[width=0.096\textwidth,page=27]{panels6.pdf} &
\includegraphics[width=0.096\textwidth,page=28]{panels1.pdf} &
\includegraphics[width=0.096\textwidth,page=28]{panels2.pdf}\\[1mm]

\includegraphics[width=0.096\textwidth,page=30]{panels1.pdf} &
\includegraphics[width=0.096\textwidth,page=30]{panels2.pdf} &
\includegraphics[width=0.096\textwidth,page=30]{panels3.pdf} &
\includegraphics[width=0.096\textwidth,page=30]{panels4.pdf} &
\includegraphics[width=0.096\textwidth,page=30]{panels5.pdf} &
\includegraphics[width=0.096\textwidth,page=30]{panels6.pdf} &
\includegraphics[width=0.096\textwidth,page=31]{panels1.pdf} &
\includegraphics[width=0.096\textwidth,page=31]{panels2.pdf} &
\includegraphics[width=0.096\textwidth,page=31]{panels3.pdf} &
\includegraphics[width=0.096\textwidth,page=31]{panels4.pdf}\\[1mm]
\bottomrule
\end{tabular}
\endgroup
\caption{Stanford masked RGB reconstruction at scales 16 and 64.
All four
configurations use raw RGB residuals and the same scenes. Scales 16 and
64 use 512 and 32 mask regions, respectively. Subscript $\mathrm{P}$
marks point-domain RGB, displayed in ERP projection; black regions denote hidden inputs or excluded display locations. These examples illustrate masking geometry and scale, not average performance.}
\label{fig:appendix_mae_reconstruction}
\end{figure*}

At scale 16 with raw targets, both masking strategies improve AbsRel over
random initialization, with sqMAE giving the lower error. This does not
establish a consistent advantage for spherical masking.
Figure~\ref{fig:appendix_mae_reconstruction} illustrates the masks and RGB
completion at scales 16 and 64 on the same selected validation panoramas.

% ----------------------------------------------------------------------
% GLOBAL POSITIONAL ENCODING
% ----------------------------------------------------------------------

\subsection{Global Positional Encoding}
\label{sec:appendix_ablation_positional_encoding}

We compare four positional encoding configurations in the face-global bottleneck, including no positional encoding, learned positional encoding, standard sinusoidal positional encoding following \citep{vaswani2017attention}, and the angular sinusoidal positional encoding with eight integer frequencies ($m=1,\ldots,8$). In all configurations, the local \textit{Slot Convolution} encoder--decoder and relative-coordinate bias remain unchanged. The no-PE variant removes the configured global and face-window positional embeddings together, while absolute positional features are not introduced as per-point inputs to the local encoder. The angular encoding follows the formulation described in Section~\ref{sec:proposed_method_global_bottleneck}.

\begin{table}[t]
\centering
\caption{Effect of positional encoding in the face-global bottleneck
on Stanford~2D-3D-S.}
\label{tab:ablation_positional_encoding}
\scriptsize
\setlength{\tabcolsep}{3pt}
\renewcommand{\arraystretch}{1.12}
\begin{adjustbox}{max width=\columnwidth,center}
\begin{tabular}{@{}lccc@{}}
\toprule
Positional encoding & AbsRel$\downarrow$ & RMSE$\downarrow$ & $\delta_1\uparrow$ \\
\midrule
None & 0.1576 & 0.5830 & 0.7675 \\
Learned & 0.1590 & 0.6065 & 0.7677 \\
Standard Sinusoidal & 0.1503 & \textbf{0.5566} & 0.7902 \\
\shortstack[l]{Angular Sinusoidal $m=1,\ldots,8$} & \textbf{0.1404} & 0.5606 & \textbf{0.8099} \\
\bottomrule
\end{tabular}
\end{adjustbox}
\end{table}

% ----------------------------------------------------------------------
% COORDINATE PARAMETERIZATION
% ----------------------------------------------------------------------

\subsection{Coordinate Parameterization}
\label{sec:appendix_ablation_coordinates}

We ablate the coordinate representation used to construct pairwise features for the face-global relative-attention bias. The angular sinusoidal positional encoding with eight frequencies ($m=1,\ldots,8$), local RGB features, spherical topology, and remaining training settings
are unchanged. The six-coordinate face summaries used by the absolute positional encoding are retained; only the inputs to the relative-bias MLP vary. The full Cartesian--spherical representation achieves the lowest AbsRel, closely followed by normalized angular coordinates.

Coordinates follow the ISO $z$-polar convention ($\theta=\arccos(z/\rho)$, $\phi=\operatorname{atan2}(y,x)$). We select the stated coordinate components from each face summary, wrap azimuthal differences to $[-\pi,\pi]$, and divide angular differences by $\pi$ for the normalized variants. Each pairwise feature concatenates the resulting coordinate difference and its Euclidean norm, computed after component selection and normalization.

\begin{table}[!t]
\centering
\caption{Effect of coordinate parameterization for the face-global
relative-attention bias on Stanford 2D-3D-S. ``+'' denotes concatenation.}
\label{tab:ablation_coordinates}
\scriptsize
\setlength{\tabcolsep}{3pt}
\renewcommand{\arraystretch}{1.12}
\begin{adjustbox}{max width=\columnwidth,center}
\begin{tabular}{@{}lccc@{}}
\toprule
Relative-bias coordinates & AbsRel$\downarrow$ & RMSE$\downarrow$ & $\delta_1\uparrow$ \\
\midrule
\shortstack[l]{Cartesian $(x,y,z)$}
& 0.1501 & 0.5764 & 0.7893 \\
\shortstack[l]{Spherical $(\rho,\theta,\phi)$}
& 0.1418 & 0.5718 & 0.8052 \\
\shortstack[l]{Normalized Angular $(\theta/\pi,\phi/\pi)$}
& 0.1405 & 0.5616 & 0.8090 \\
\shortstack[l]{Cartesian + Spherical $(x,y,z,\rho,\theta,\phi)$}
& \textbf{0.1404} & \textbf{0.5606} & \textbf{0.8099} \\
\shortstack[l]{Cartesian + Normalized Angular $(x,y,z,\theta/\pi,\phi/\pi)$}
& 0.1454 & 0.5816 & 0.8025 \\
\bottomrule
\end{tabular}
\end{adjustbox}
\end{table}

\subsection{Local Depth-Variance Matching and Rotation Consistency}
\label{sec:appendix_ablation_gvar}

The Stanford objective includes local depth-variance matching and rotation
consistency, defined in Eqs.~\ref{eq:appendix_gvar} and
\ref{eq:appendix_rotation_consistency}, respectively. We evaluate each term
separately and jointly using the coefficients in
Eq.~\ref{eq:appendix_depth_objective_stanford}. Rotation consistency
resamples observations while retaining canonical model coordinates.

\begin{table}[!t]
\centering
\caption{Contribution of local depth-variance matching and rotation consistency on Stanford~2D-3D-S.}
\label{tab:ablation_gvar}
\scriptsize
\setlength{\tabcolsep}{3pt}
\renewcommand{\arraystretch}{1.12}
\begin{adjustbox}{max width=\columnwidth,center}
\begin{tabular}{@{}lccc@{}}
\toprule
Objective & AbsRel$\downarrow$ & RMSE$\downarrow$ & $\delta_1\uparrow$ \\
\midrule
$\mathcal{L}_{\mathrm{Charb}}$ & 0.1449 & \textbf{0.5603} & 0.8048 \\
$\mathcal{L}_{\mathrm{Charb}}+0.1\mathcal{L}_{\mathrm{gvar}}$ & 0.1405 & 0.5724 & 0.8055 \\
$\mathcal{L}_{\mathrm{Charb}}+0.05\mathcal{L}_{\mathrm{rotc}}$ & 0.1460 & 0.6056 & 0.7900 \\
\shortstack[l]{$\mathcal{L}_{\mathrm{Charb}}+0.1\mathcal{L}_{\mathrm{gvar}}+0.05\mathcal{L}_{\mathrm{rotc}}$} & \textbf{0.1404} & 0.5606 & \textbf{0.8099} \\
\bottomrule
\end{tabular}
\end{adjustbox}
\end{table}

% ----------------------------------------------------------------------
% FINE-TUNING DATA EFFICIENCY
% ----------------------------------------------------------------------
\subsection{Training-Data Efficiency}
\label{sec:appendix_ablation_data_efficiency}

We train from random initialization using progressively smaller fractions
of native metric supervision. Training subsets are nested and stratified;
all other optimisation settings and the validation/test partitions remain
unchanged. Table~\ref{tab:ablation_data_efficiency} gives the Stanford
results; Figure~\ref{fig:scaling_nebula} reports all three datasets.

\begin{table}[!t]
\centering
\caption{Training-data efficiency on Stanford~2D-3D-S. Each row trains from scratch on a nested subset of the training partition.}
\label{tab:ablation_data_efficiency}
\scriptsize
\setlength{\tabcolsep}{3pt}
\renewcommand{\arraystretch}{1.12}
\begin{adjustbox}{max width=\columnwidth,center}
\begin{tabular}{@{}lccc@{}}
\toprule
Training fraction & AbsRel$\downarrow$ & RMSE$\downarrow$ & $\delta_1\uparrow$ \\
\midrule
25\% & 0.1966 & 0.7399 & 0.6861 \\
50\% & 0.1703 & 0.6601 & 0.7329 \\
75\% & 0.1436 & 0.5675 & 0.8094 \\
100\% & \textbf{0.1404} & \textbf{0.5606} & \textbf{0.8099} \\
\bottomrule
\end{tabular}
\end{adjustbox}
\end{table}

% ----------------------------------------------------------------------
% CROSS DATASET TRANSFER AND SOURCE DOMAIN INITIALIZATION
% ----------------------------------------------------------------------

\subsection{Cross-Dataset Transfer and Source-Domain Initialization}
\label{sec:appendix_cross_dataset_transfer}

\paragraph{Cross-dataset transfer.}
We evaluate source-only transfer between Stanford 2D-3D-S and
Matterport3D using the No-MAE checkpoints from
Table~\ref{tab:main_comparison}. The source training partitions contain
832 and 6,946 panoramas, respectively as logged in Table~\ref{tab:appendix_dataset_details}. Each checkpoint is selected using
only its source dataset's validation partition and is evaluated on the
other dataset without fine-tuning or updating normalization statistics.
We report deterministic metric-depth predictions on the canonical
$N=131{,}072$ Fibonacci lattice, following
Appendix~\ref{sec:appendix_protocol}, without depth-scale alignment or
target-domain checkpoint selection.

\begin{table}[!t]
\centering
\caption{Cross-dataset depth transfer and source-domain initialization.
Entries are Fibonacci-domain AbsRel on each target's full held-out test
partition. In the source-only rows, diagonal entries are the in-domain
references from Table~\ref{tab:main_comparison}, and off-diagonal entries
evaluate the same frozen source checkpoints without target adaptation.
Fine-tuning updates the source-initialized model using target training
labels and selects checkpoints by target validation AbsRel.}
\label{tab:appendix_cross_dataset_transfer}
\scriptsize
\setlength{\tabcolsep}{4pt}
\renewcommand{\arraystretch}{1.12}
\begin{adjustbox}{max width=\columnwidth,center}
\begin{tabular}{@{}lcc@{}}
\toprule
\multirow{2}{*}{Training configuration} &
\multicolumn{2}{c}{Test AbsRel$\downarrow$} \\
\cmidrule(lr){2-3}
 & Stanford 2D-3D-S & Matterport3D \\
\midrule
\multicolumn{3}{c}{\textit{Source-only evaluation}}\\
\midrule
Stanford 2D-3D-S only & 0.1404 & 0.4107 \\
Matterport3D only & 0.1199 & 0.1387 \\
\midrule
\multicolumn{3}{c}{\textit{Source-initialized fine-tuning evaluation}}\\
\midrule
Matterport3D $\rightarrow$ Stanford 2D-3D-S
& \textbf{0.1113} & -- \\
Stanford 2D-3D-S $\rightarrow$ Matterport3D
& -- & \textbf{0.1303} \\
\bottomrule
\end{tabular}
\end{adjustbox}
\end{table}

Source-only transfer is asymmetric. The Matterport3D-trained model achieves Stanford AbsRel of 0.1199, compared with 0.1404 for Stanford-only training, whereas the Stanford-trained model yields Matterport3D AbsRel of 0.4107. This asymmetry motivates examining the role of source training data and complements the training-data efficiency results in
Appendix~\ref{sec:appendix_ablation_data_efficiency}. However, source training-set size, scene content, annotation
characteristics, and dataset-specific training recipes differ; this comparison therefore does not isolate their individual effects.

\paragraph{Source-domain initialization.}
We additionally ask whether source-domain initialization improves \nebula compared with training the same architecture on the target dataset alone in Table~\ref{tab:appendix_cross_dataset_transfer}. For each transfer direction, we initialize the original 57.72M-parameter model from the source depth checkpoint and fine-tune all weights using the target dataset's native depth labels and its unchanged training recipe. The optimizer and learning-rate schedule are restarted; normalization statistics are updated using only target training data. Checkpoints are selected by target validation AbsRel,
and evaluation uses the full target test partition in the Fibonacci domain. This comparison separates source-only transfer from adaptation with target labels; the latter uses additional source data and training compute.

% ----------------------------------------------------------------------
% DECODER UPSAMPLING
% ----------------------------------------------------------------------

\subsection{Decoder Upsampling}
\label{sec:appendix_ablation_upsampling}

We compare the child-slot-specific projections of \textit{Slot Deconvolution}
in Eq.~\ref{eq:proposed_method_slotdeconv} with a projection shared across
child slots. Both configurations use the same fixed parent hierarchy
(Appendix~\ref{sec:appendix_hierarchy_topology}), encoder skip connections,
and subsequent decoder \textit{Slot Convolutions}.

The alternative uses the implementation's inverse-distance-weighted (IDW)
interpolation mode. Each fine point in this hierarchy has only
one assigned coarse parent, with interpolation weight one. Consequently,
this mode copies the parent feature before applying a learned channel
projection. In Eq.~\ref{eq:proposed_method_slotdeconv}, this amounts to
replacing
$\mathbf{U}_{\ell,\operatorname{childslot}_{\ell}(i)}$
with a shared matrix
$\mathbf{U}_{\ell}^{\mathrm{shared}}\in
\mathbb{R}^{C_{\mathrm{coarse}}\times C_{\mathrm{fine}}}$,
while retaining a learned bias. Thus, the experiment compares shared and
child-slot-specific projections rather than multi-parent distance-weighted
interpolation.

Table~\ref{tab:ablation_upsampling} reports the Stanford~2D-3D-S comparison.
Parent interpolation gives slightly lower errors and higher threshold
accuracy in this single-seed experiment, with AbsRel decreasing from
0.1404 to 0.1399. These results show that the decoder also supports a
simpler upsampling operator. All main-paper results use \textit{Slot Deconvolution}.

\begin{table}[!t]
\centering
\caption{Decoder upsampling on Stanford~2D-3D-S. Both models use
Fibonacci-domain depth supervision, validation AbsRel for checkpoint
selection, and Fibonacci-domain evaluation on all 373 test panoramas.}
\label{tab:ablation_upsampling}
\scriptsize
\setlength{\tabcolsep}{3pt}
\renewcommand{\arraystretch}{1.12}
\begin{adjustbox}{max width=\columnwidth,center}
\begin{tabular}{@{}lccc@{}}
\toprule
Upsampling & AbsRel$\downarrow$ & RMSE$\downarrow$ & $\delta_1\uparrow$ \\
\midrule
Slot Deconvolution & 0.1404 & 0.5606 & 0.8099 \\
Parent interpolation (IDW) & \textbf{0.1399} & \textbf{0.5500} & \textbf{0.8173} \\
\bottomrule
\end{tabular}
\end{adjustbox}
\end{table}

% ----------------------------------------------------------------------
% RESOLUTION-AGNOSTIC INFERENCE
% ----------------------------------------------------------------------

\subsection{Cross-Resolution Inference}
\label{sec:appendix_ablation_resolution}

A central property of the point-native formulation is that the learned
local operator is defined by directional spherical slots rather than
fixed ERP pixel offsets, and the learned point features do not contain a
resolution-specific positional-embedding table. We evaluate a single
checkpoint trained at $N_0=131{,}072$ Fibonacci samples at lower and
higher point densities without retraining or parameter adaptation.

\paragraph{Fixed reference geometry.}
Let $\mathcal{P}_{N}=\{\mathbf{p}^{(N)}_i\}_{i=1}^{N}$ denote the
ordered Fibonacci lattice at density $N$. The reference lattice
$\mathcal{P}_{N_0}$ has the same coordinates, ordering and region
assignments used in training, validation, uncertainty fitting, held-out depth and uncertainty evaluation. It is reused when
$N_{\mathrm{test}}=N_0$ or $N_{\mathrm{eval}}=N_0$; it is not jittered or
resampled. For $N\neq N_0$, we generate a separate deterministic lattice using the same Fibonacci construction
(Appendix~\ref{sec:appendix_spherical_geometry}) and construct its
hierarchy and directional slot assignments. Each lattice is fixed across
panoramas and uses the same spherical orientation. These lattices are not
assumed to be nested subsets or supersets of $\mathcal{P}_{N_0}$.

\paragraph{Prediction and evaluation densities.}
$N_{\mathrm{test}}$ is the number of points on which the frozen model runs;
$N_{\mathrm{eval}}$ is the number of directions used to score its output.
The native ERP depth source is unchanged. Ground-truth targets and validity
masks at each evaluation lattice are obtained using the same validity-aware
sampling protocol as the main evaluation
(Appendix~\ref{sec:appendix_erp_sampling}). They remain identical across
all prediction densities within that evaluation block.

For evaluation direction $\mathbf{p}^{(N_{\mathrm{eval}})}_j$, we
interpolate the prediction as
\begin{equation}
\begin{aligned}
\hat d_j^{\mathrm{eval}}
&=\sum_{i\in\mathcal{T}_j}
 w_{ji}^{\mathrm{interp}}\hat d_i^{\mathrm{test}},\\
w_{ji}^{\mathrm{interp}}&\geq0,
\qquad\sum_{i\in\mathcal{T}_j}w_{ji}^{\mathrm{interp}}=1.
\end{aligned}
\label{eq:appendix_density_interpolation}
\end{equation}
Here, $\mathcal{T}_j$ contains the vertices of the enclosing triangle in
the longitude-wrapped ERP-coordinate triangulation of
$\mathcal{P}_{N_{\mathrm{test}}}$, and
$w_{ji}^{\mathrm{interp}}$ are barycentric weights. Outside the
triangulation we use the nearest prediction with weight one. When
$N_{\mathrm{test}}=N_{\mathrm{eval}}$, the lattices coincide and the
mapping is the identity. Metrics from Appendix~\ref{sec:appendix_metrics}
compare $\hat d_j^{\mathrm{eval}}$ with the ground truth at that same
evaluation direction, using the evaluation lattice's validity mask.

Table~\ref{tab:ablation_resolution} reports the three inference densities
under each evaluation density. Comparisons within a block share scoring
locations and targets; cross-block differences also reflect changes in
target sampling and valid support. The $N_{\mathrm{eval}}=N_0$ block
retains the canonical comparison with the main results. Off-diagonal
entries include interpolation effects as well as changes in the model's
predictions. The checkpoint executes at all three densities, but accuracy
degrades away from its training density; this does not establish
resolution-invariant accuracy.

\begin{table}[!t]
\centering
\caption{Frozen-checkpoint inference and evaluation density sweep on
Stanford 2D-3D-S (373 test panoramas). Training always uses
$N_0=131{,}072$. Latency is the previously measured single-H200 native forward time at
batch size~1, excluding setup and interpolation; it repeats across
scoring grids because the model execution is unchanged.}
\label{tab:ablation_resolution}
\scriptsize
\setlength{\tabcolsep}{3pt}
\renewcommand{\arraystretch}{1.12}
\begin{adjustbox}{max width=\columnwidth,center}
\begin{tabular}{@{}lcccc@{}}
\toprule
$N_{\mathrm{test}}$ & AbsRel$\downarrow$ & RMSE$\downarrow$ & $\delta_1\uparrow$ & \shortstack{Time\\(ms/image)$\downarrow$}\\
\midrule
\multicolumn{5}{c}{Evaluation lattice: $N_{\mathrm{eval}}=32{,}768$}\\
\midrule
32,768 & 0.4015 & 1.5160 & 0.2770 & \textbf{24.84} \\
131,072 & \textbf{0.1402} & \textbf{0.5605} & \textbf{0.8101} & 52.52 \\
262,144 & 0.4686 & 1.5438 & 0.1236 & 94.32 \\
\midrule
\multicolumn{5}{c}{Evaluation lattice: $N_{\mathrm{eval}}=131{,}072$}\\
\midrule
32,768 & 0.4009 & 1.5157 & 0.2786 & \textbf{24.84} \\
131,072 & \textbf{0.1404} & \textbf{0.5606} & \textbf{0.8099} & 52.52 \\
262,144 & 0.4685 & 1.5438 & 0.1239 & 94.32 \\
\midrule
\multicolumn{5}{c}{Evaluation lattice: $N_{\mathrm{eval}}=262{,}144$}\\
\midrule
32,768 & 0.4009 & 1.5157 & 0.2786 & \textbf{24.84} \\
131,072 & \textbf{0.1401} & \textbf{0.5604} & \textbf{0.8103} & 52.52 \\
262,144 & 0.4690 & 1.5441 & 0.1226 & 94.32 \\
\bottomrule
\end{tabular}
\end{adjustbox}
\end{table}

\subsection{Single-GPU Inference Cost}
\label{sec:appendix_inference_cost}

We time the original Fibonacci-supervised Stanford checkpoints on one
NVIDIA H200 with batch size~1, FP32 arithmetic, TF32 disabled, and dropout
disabled. After 30 warm-up forwards,
we report the median of 200 synchronized model forwards over four
test panoramas. \nebula uses its point-native output, while U-Net and
ViT--DPT use their ERP outputs. Data loading, input sampling, topology
construction, and point-to-ERP interpolation are excluded. All models are measured sequentially on the same otherwise idle GPU. Equal sample count and parameter count do not imply equal computational cost.

\begin{table}[!t]
\centering
\caption{Single-H200 native depth inference. Each row processes one panorama; resolution denotes Fibonacci points for \nebula and ERP pixels for the image-based controls.}
\label{tab:ablation_inference_cost}
\scriptsize
\setlength{\tabcolsep}{3pt}
\renewcommand{\arraystretch}{1.12}
\begin{adjustbox}{max width=\columnwidth,center}
\begin{tabular}{@{}lcc@{}}
\toprule
Model & \shortstack{Resolution /\\point count} & \shortstack{Time\\(ms/image)$\downarrow$} \\
\midrule
U-Net & $H\times W = 256\times512$ & \textbf{7.27} \\
ViT--DPT & $H\times W = 256\times512$ & 44.31 \\
\nebula & $N=131{,}072$ & 52.52 \\
\bottomrule
\end{tabular}
\end{adjustbox}
\end{table}

% ======================================================================
% H. REPRESENTATION TRANSFER TO SEGMENTATION
% ======================================================================

\section{Representation Transfer to Segmentation}
\label{sec:appendix_segmentation}

Although our primary focus is panoramic depth estimation, the spherical
encoder--decoder is not intrinsically depth-specific. As a
representation-transfer experiment, we attach a linear semantic
classification head at the finest hierarchy level and evaluate dense
semantic prediction on Stanford~2D-3D-S. The encoder--decoder and
classification head are fine-tuned jointly.

We compare six initializations:
\begin{itemize}
    \item \emph{Random}: encoder--decoder weights initialized from scratch.
    \item \emph{Depth}: weights from the selected native metric-depth
          checkpoint trained without masked pretraining.
    \item \emph{sMAE $\rightarrow$ depth}: weights from the spherical-MAE
          configuration with the lowest downstream depth validation AbsRel,
          after native-depth training. This is the raw-RGB sMAE$_{16}$
          configuration in Appendix~\ref{sec:appendix_ablation_pretraining}.
    \item \emph{sMAE (no depth)}: weights from the same raw-RGB sMAE$_{16}$ reconstruction checkpoint used to initialize the preceding arm, before any depth training. The masking configuration is selected using downstream depth validation AbsRel, without semantic validation.
    \item \emph{sqMAE $\rightarrow$ depth}: weights from the raw-RGB
          sqMAE$_{16}$ configuration in
          Appendix~\ref{sec:appendix_ablation_pretraining}, after native-depth
          training, using its validation-selected depth checkpoint.
    \item \emph{sqMAE (no depth)}: weights from the same raw-RGB
          sqMAE$_{16}$ reconstruction checkpoint that initialized the
          preceding arm, before any depth training.
\end{itemize}

All paths use the same 832/208/373 training/validation/test partition,
canonical $N=131{,}072$ Fibonacci lattice, 13-class label mapping, and
semantic-head initialization. The semantic recipe is selected using
validation mIoU in the direct-depth path and reused for the other
initializations. We use cross-entropy plus $0.5$ times soft Dice loss, AdamW
with learning rate $3\times10^{-4}$ and weight decay $0.01$, effective
batch size~16. Checkpoints are selected by validation mIoU
with validation-based learning-rate reduction and stopping.
These experiments test initialization transfer under semantic fine-tuning.

Categorical targets are sampled by nearest neighbor; void and pole-masked
labels are ignored independently of depth validity. All panoramas retain
their full $360^\circ$ field of view at $256\times512$ ERP resolution.
For ERP evaluation, pointwise class probabilities are interpolated before
argmax. We accumulate a confusion matrix over valid locations across the
full test partition, then compute mean class IoU and overall pixel
accuracy. This semantic aggregation is distinct from the per-panorama
averaging used for the depth metrics.

Table~\ref{tab:segmentation_transfer} reports the initialization comparison
in both domains. Direct-depth initialization provides a modest improvement over random initialization, increasing Fibonacci-domain mIoU from 43.61\% to 43.95\%. Masked RGB pretraining yields larger gains even without intermediate depth supervision, with sMAE$_{16}$ and sqMAE$_{16}$ achieving 45.33\% and 44.37\% mIoU, respectively.

Intermediate depth training further improves segmentation performance within both masking families. The sMAE$_{16}$-to-depth initialization achieves the best results across all four reported metrics, reaching 47.14\% Fibonacci-domain mIoU and 47.24\% ERP-domain mIoU. Notably, although sqMAE$_{16}$ achieves lower downstream depth error in Appendix~\ref{sec:appendix_ablation_pretraining}, sMAE$_{16}$ provides stronger initialization for semantic segmentation. This suggests that depth-estimation accuracy alone does not fully characterize the transferability of the learned representation.

\begin{table}[t]
\centering
\caption{Semantic initialization transfer on Stanford~2D-3D-S (373 test panoramas). Scores are percentages; the encoder--decoder and semantic head are fine-tuned.}
\label{tab:segmentation_transfer}
\scriptsize
\setlength{\tabcolsep}{3pt}
\renewcommand{\arraystretch}{1.12}
\begin{adjustbox}{max width=\columnwidth,center}
\begin{tabular}{@{}lcccc@{}}
\toprule
\multirow{2}{*}{Initialization} & \multicolumn{2}{c}{Fibonacci domain} & \multicolumn{2}{c}{ERP domain}\\
\cmidrule(lr){2-3}\cmidrule(lr){4-5}
 & mIoU$\uparrow$ & Acc.$\uparrow$ & mIoU$\uparrow$ & Acc.$\uparrow$\\
\midrule
Random & 43.61 & 74.68 & 43.62 & 75.94 \\
Depth & 43.95 & 74.86 & 44.06 & 76.15 \\
sMAE$_{16}$ $\rightarrow$ depth & \textbf{47.14} & \textbf{76.91} & \textbf{47.24} & \textbf{78.12} \\
sMAE$_{16}$ (no depth) & 45.33 & 76.15 & 45.41 & 77.34 \\

sqMAE$_{16}$ $\rightarrow$ depth & 45.70 & 76.00 & 45.68 & 77.19 \\
sqMAE$_{16}$ (no depth) & 44.37 & 75.69 & 44.41 & 76.94 \\
\bottomrule
\end{tabular}
\end{adjustbox}
\end{table}

\begin{figure*}[p]
\centering
\begingroup
\def\nebulaqualwidth{0.119\textwidth}
\setlength{\tabcolsep}{1pt}
\scriptsize
\begin{adjustbox}{max totalsize={\textwidth}{0.79\textheight},center}
\begin{tabular}{@{}*{8}{c}@{}}
\toprule
\parbox[c]{\nebulaqualwidth}{\centering Original RGB\\ERP} &
\parbox[c]{\nebulaqualwidth}{\centering RGB$_{\mathrm P}$} &
\parbox[c]{\nebulaqualwidth}{\centering Predicted\\Semantic$_{\mathrm P}$} &
\parbox[c]{\nebulaqualwidth}{\centering GT\\Semantic$_{\mathrm P}$} &
\parbox[c]{\nebulaqualwidth}{\centering Aleatoric\\uncertainty$_{\mathrm P}$} &
\parbox[c]{\nebulaqualwidth}{\centering Epistemic\\uncertainty$_{\mathrm P}$} &
\parbox[c]{\nebulaqualwidth}{\centering Predicted\\Semantic$_{\mathrm I}$} &
\parbox[c]{\nebulaqualwidth}{\centering GT semantic\\ERP}\\
\midrule
\includegraphics[width=\nebulaqualwidth,page=1]{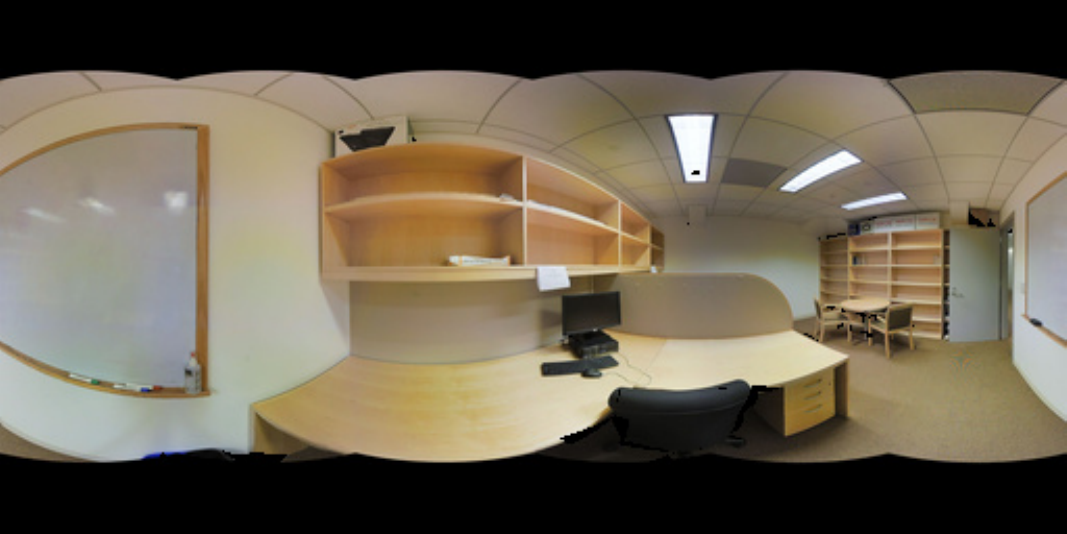} &
\includegraphics[width=\nebulaqualwidth,page=1]{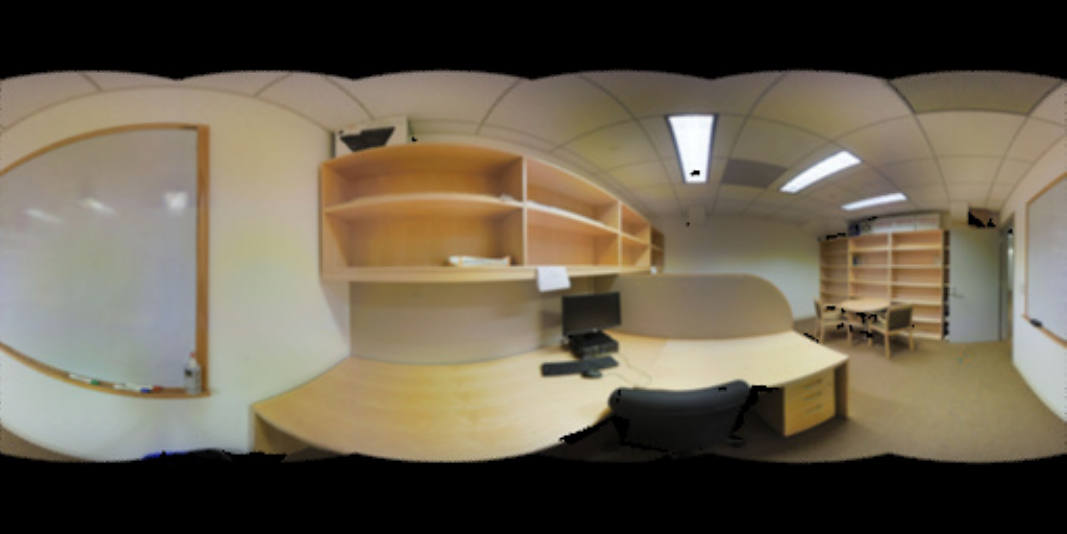} &
\includegraphics[width=\nebulaqualwidth,page=2]{panels2.pdf} &
\includegraphics[width=\nebulaqualwidth,page=1]{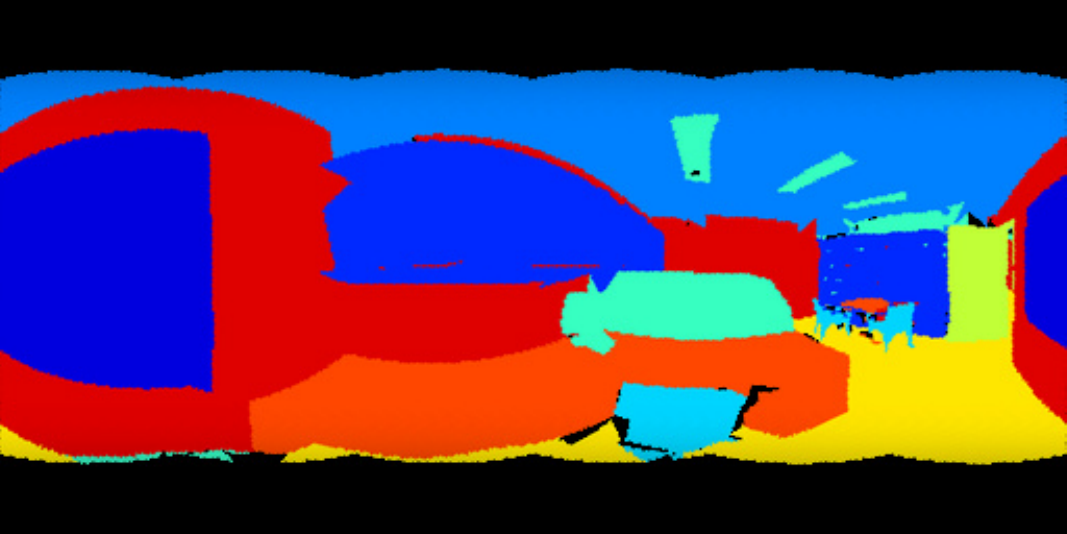} &
\includegraphics[width=\nebulaqualwidth,page=1]{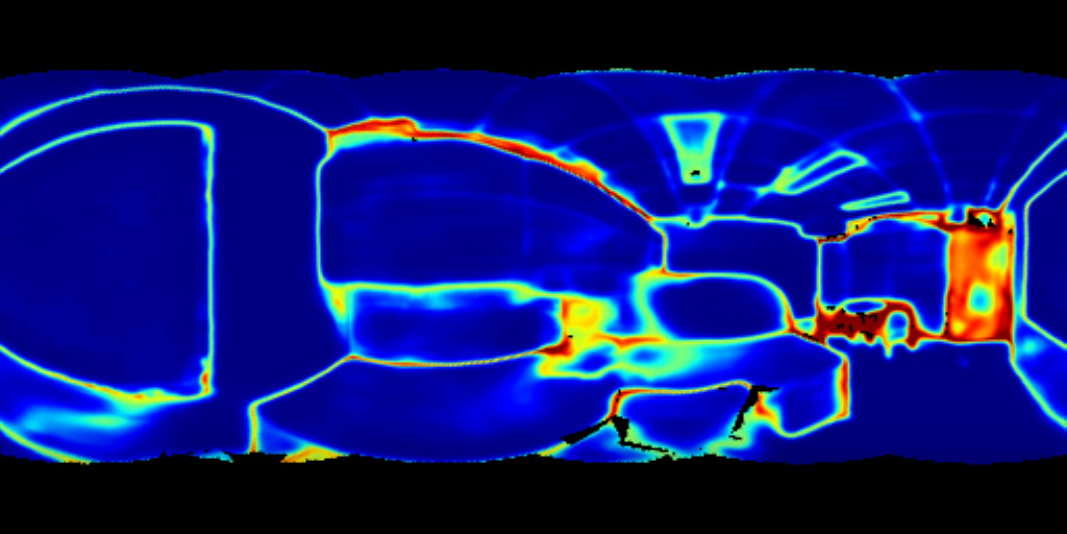} &
\includegraphics[width=\nebulaqualwidth,page=1]{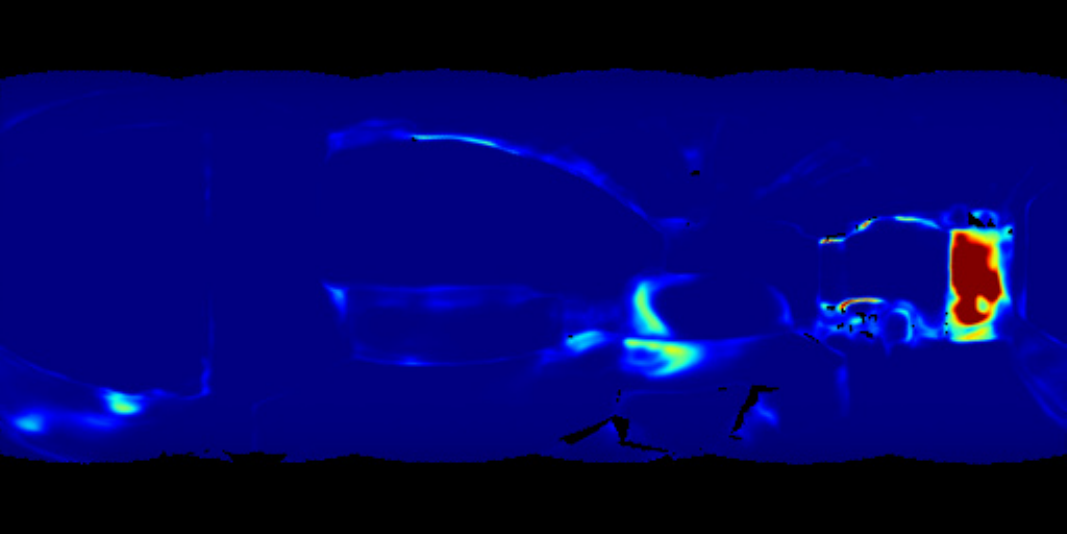} &
\includegraphics[width=\nebulaqualwidth,page=2]{panels1.pdf} &
\includegraphics[width=\nebulaqualwidth,page=1]{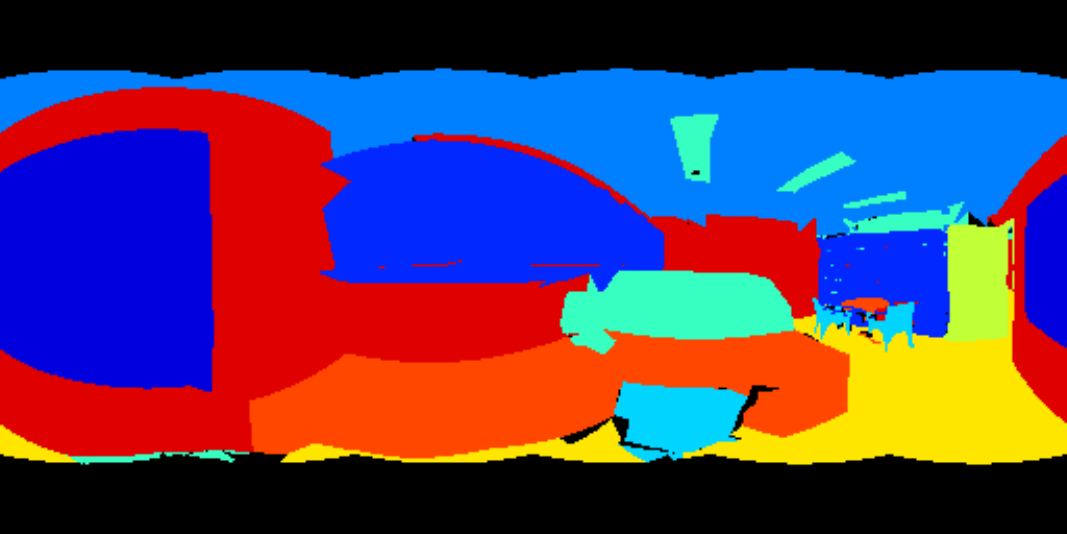}\\[1pt]
\includegraphics[width=\nebulaqualwidth,page=2]{panels5.pdf} &
\includegraphics[width=\nebulaqualwidth,page=2]{panels6.pdf} &
\includegraphics[width=\nebulaqualwidth,page=3]{panels4.pdf} &
\includegraphics[width=\nebulaqualwidth,page=3]{panels2.pdf} &
\includegraphics[width=\nebulaqualwidth,page=2]{panels3.pdf} &
\includegraphics[width=\nebulaqualwidth,page=2]{panels4.pdf} &
\includegraphics[width=\nebulaqualwidth,page=3]{panels3.pdf} &
\includegraphics[width=\nebulaqualwidth,page=3]{panels1.pdf}\\[1pt]
\includegraphics[width=\nebulaqualwidth,page=4]{panels1.pdf} &
\includegraphics[width=\nebulaqualwidth,page=4]{panels2.pdf} &
\includegraphics[width=\nebulaqualwidth,page=4]{panels6.pdf} &
\includegraphics[width=\nebulaqualwidth,page=4]{panels4.pdf} &
\includegraphics[width=\nebulaqualwidth,page=3]{panels5.pdf} &
\includegraphics[width=\nebulaqualwidth,page=3]{panels6.pdf} &
\includegraphics[width=\nebulaqualwidth,page=4]{panels5.pdf} &
\includegraphics[width=\nebulaqualwidth,page=4]{panels3.pdf}\\[1pt]
\includegraphics[width=\nebulaqualwidth,page=5]{panels3.pdf} &
\includegraphics[width=\nebulaqualwidth,page=5]{panels4.pdf} &
\includegraphics[width=\nebulaqualwidth,page=6]{panels2.pdf} &
\includegraphics[width=\nebulaqualwidth,page=5]{panels6.pdf} &
\includegraphics[width=\nebulaqualwidth,page=5]{panels1.pdf} &
\includegraphics[width=\nebulaqualwidth,page=5]{panels2.pdf} &
\includegraphics[width=\nebulaqualwidth,page=6]{panels1.pdf} &
\includegraphics[width=\nebulaqualwidth,page=5]{panels5.pdf}\\[1pt]
\includegraphics[width=\nebulaqualwidth,page=6]{panels5.pdf} &
\includegraphics[width=\nebulaqualwidth,page=6]{panels6.pdf} &
\includegraphics[width=\nebulaqualwidth,page=7]{panels4.pdf} &
\includegraphics[width=\nebulaqualwidth,page=7]{panels2.pdf} &
\includegraphics[width=\nebulaqualwidth,page=6]{panels3.pdf} &
\includegraphics[width=\nebulaqualwidth,page=6]{panels4.pdf} &
\includegraphics[width=\nebulaqualwidth,page=7]{panels3.pdf} &
\includegraphics[width=\nebulaqualwidth,page=7]{panels1.pdf}\\[1pt]
\includegraphics[width=\nebulaqualwidth,page=8]{panels1.pdf} &
\includegraphics[width=\nebulaqualwidth,page=8]{panels2.pdf} &
\includegraphics[width=\nebulaqualwidth,page=8]{panels6.pdf} &
\includegraphics[width=\nebulaqualwidth,page=8]{panels4.pdf} &
\includegraphics[width=\nebulaqualwidth,page=7]{panels5.pdf} &
\includegraphics[width=\nebulaqualwidth,page=7]{panels6.pdf} &
\includegraphics[width=\nebulaqualwidth,page=8]{panels5.pdf} &
\includegraphics[width=\nebulaqualwidth,page=8]{panels3.pdf}\\[1pt]
\includegraphics[width=\nebulaqualwidth,page=9]{panels3.pdf} &
\includegraphics[width=\nebulaqualwidth,page=9]{panels4.pdf} &
\includegraphics[width=\nebulaqualwidth,page=10]{panels2.pdf} &
\includegraphics[width=\nebulaqualwidth,page=9]{panels6.pdf} &
\includegraphics[width=\nebulaqualwidth,page=9]{panels1.pdf} &
\includegraphics[width=\nebulaqualwidth,page=9]{panels2.pdf} &
\includegraphics[width=\nebulaqualwidth,page=10]{panels1.pdf} &
\includegraphics[width=\nebulaqualwidth,page=9]{panels5.pdf}\\[1pt]
\includegraphics[width=\nebulaqualwidth,page=10]{panels5.pdf} &
\includegraphics[width=\nebulaqualwidth,page=10]{panels6.pdf} &
\includegraphics[width=\nebulaqualwidth,page=11]{panels4.pdf} &
\includegraphics[width=\nebulaqualwidth,page=11]{panels2.pdf} &
\includegraphics[width=\nebulaqualwidth,page=10]{panels3.pdf} &
\includegraphics[width=\nebulaqualwidth,page=10]{panels4.pdf} &
\includegraphics[width=\nebulaqualwidth,page=11]{panels3.pdf} &
\includegraphics[width=\nebulaqualwidth,page=11]{panels1.pdf}\\[1pt]
\includegraphics[width=\nebulaqualwidth,page=12]{panels1.pdf} &
\includegraphics[width=\nebulaqualwidth,page=12]{panels2.pdf} &
\includegraphics[width=\nebulaqualwidth,page=12]{panels6.pdf} &
\includegraphics[width=\nebulaqualwidth,page=12]{panels4.pdf} &
\includegraphics[width=\nebulaqualwidth,page=11]{panels5.pdf} &
\includegraphics[width=\nebulaqualwidth,page=11]{panels6.pdf} &
\includegraphics[width=\nebulaqualwidth,page=12]{panels5.pdf} &
\includegraphics[width=\nebulaqualwidth,page=12]{panels3.pdf}\\[1pt]
\includegraphics[width=\nebulaqualwidth,page=13]{panels3.pdf} &
\includegraphics[width=\nebulaqualwidth,page=13]{panels4.pdf} &
\includegraphics[width=\nebulaqualwidth,page=14]{panels2.pdf} &
\includegraphics[width=\nebulaqualwidth,page=13]{panels6.pdf} &
\includegraphics[width=\nebulaqualwidth,page=13]{panels1.pdf} &
\includegraphics[width=\nebulaqualwidth,page=13]{panels2.pdf} &
\includegraphics[width=\nebulaqualwidth,page=14]{panels1.pdf} &
\includegraphics[width=\nebulaqualwidth,page=13]{panels5.pdf}\\[1pt]
\includegraphics[width=\nebulaqualwidth,page=14]{panels5.pdf} &
\includegraphics[width=\nebulaqualwidth,page=14]{panels6.pdf} &
\includegraphics[width=\nebulaqualwidth,page=15]{panels4.pdf} &
\includegraphics[width=\nebulaqualwidth,page=15]{panels2.pdf} &
\includegraphics[width=\nebulaqualwidth,page=14]{panels3.pdf} &
\includegraphics[width=\nebulaqualwidth,page=14]{panels4.pdf} &
\includegraphics[width=\nebulaqualwidth,page=15]{panels3.pdf} &
\includegraphics[width=\nebulaqualwidth,page=15]{panels1.pdf}\\[1pt]
\includegraphics[width=\nebulaqualwidth,page=16]{panels1.pdf} &
\includegraphics[width=\nebulaqualwidth,page=16]{panels2.pdf} &
\includegraphics[width=\nebulaqualwidth,page=16]{panels6.pdf} &
\includegraphics[width=\nebulaqualwidth,page=16]{panels4.pdf} &
\includegraphics[width=\nebulaqualwidth,page=15]{panels5.pdf} &
\includegraphics[width=\nebulaqualwidth,page=15]{panels6.pdf} &
\includegraphics[width=\nebulaqualwidth,page=16]{panels5.pdf} &
\includegraphics[width=\nebulaqualwidth,page=16]{panels3.pdf}\\[1pt]
\includegraphics[width=\nebulaqualwidth,page=17]{panels3.pdf} &
\includegraphics[width=\nebulaqualwidth,page=17]{panels4.pdf} &
\includegraphics[width=\nebulaqualwidth,page=18]{panels2.pdf} &
\includegraphics[width=\nebulaqualwidth,page=17]{panels6.pdf} &
\includegraphics[width=\nebulaqualwidth,page=17]{panels1.pdf} &
\includegraphics[width=\nebulaqualwidth,page=17]{panels2.pdf} &
\includegraphics[width=\nebulaqualwidth,page=18]{panels1.pdf} &
\includegraphics[width=\nebulaqualwidth,page=17]{panels5.pdf}\\[1pt]
\includegraphics[width=\nebulaqualwidth,page=18]{panels5.pdf} &
\includegraphics[width=\nebulaqualwidth,page=18]{panels6.pdf} &
\includegraphics[width=\nebulaqualwidth,page=19]{panels4.pdf} &
\includegraphics[width=\nebulaqualwidth,page=19]{panels2.pdf} &
\includegraphics[width=\nebulaqualwidth,page=18]{panels3.pdf} &
\includegraphics[width=\nebulaqualwidth,page=18]{panels4.pdf} &
\includegraphics[width=\nebulaqualwidth,page=19]{panels3.pdf} &
\includegraphics[width=\nebulaqualwidth,page=19]{panels1.pdf}\\[1pt]
\includegraphics[width=\nebulaqualwidth,page=20]{panels1.pdf} &
\includegraphics[width=\nebulaqualwidth,page=20]{panels2.pdf} &
\includegraphics[width=\nebulaqualwidth,page=20]{panels6.pdf} &
\includegraphics[width=\nebulaqualwidth,page=20]{panels4.pdf} &
\includegraphics[width=\nebulaqualwidth,page=19]{panels5.pdf} &
\includegraphics[width=\nebulaqualwidth,page=19]{panels6.pdf} &
\includegraphics[width=\nebulaqualwidth,page=20]{panels5.pdf} &
\includegraphics[width=\nebulaqualwidth,page=20]{panels3.pdf}\\[1pt]
\includegraphics[width=\nebulaqualwidth,page=21]{panels3.pdf} &
\includegraphics[width=\nebulaqualwidth,page=21]{panels4.pdf} &
\includegraphics[width=\nebulaqualwidth,page=22]{panels2.pdf} &
\includegraphics[width=\nebulaqualwidth,page=21]{panels6.pdf} &
\includegraphics[width=\nebulaqualwidth,page=21]{panels1.pdf} &
\includegraphics[width=\nebulaqualwidth,page=21]{panels2.pdf} &
\includegraphics[width=\nebulaqualwidth,page=22]{panels1.pdf} &
\includegraphics[width=\nebulaqualwidth,page=21]{panels5.pdf}\\[1pt]
\includegraphics[width=\nebulaqualwidth,page=22]{panels5.pdf} &
\includegraphics[width=\nebulaqualwidth,page=22]{panels6.pdf} &
\includegraphics[width=\nebulaqualwidth,page=23]{panels4.pdf} &
\includegraphics[width=\nebulaqualwidth,page=23]{panels2.pdf} &
\includegraphics[width=\nebulaqualwidth,page=22]{panels3.pdf} &
\includegraphics[width=\nebulaqualwidth,page=22]{panels4.pdf} &
\includegraphics[width=\nebulaqualwidth,page=23]{panels3.pdf} &
\includegraphics[width=\nebulaqualwidth,page=23]{panels1.pdf}\\[1pt]
\includegraphics[width=\nebulaqualwidth,page=24]{panels1.pdf} &
\includegraphics[width=\nebulaqualwidth,page=24]{panels2.pdf} &
\includegraphics[width=\nebulaqualwidth,page=24]{panels6.pdf} &
\includegraphics[width=\nebulaqualwidth,page=24]{panels4.pdf} &
\includegraphics[width=\nebulaqualwidth,page=23]{panels5.pdf} &
\includegraphics[width=\nebulaqualwidth,page=23]{panels6.pdf} &
\includegraphics[width=\nebulaqualwidth,page=24]{panels5.pdf} &
\includegraphics[width=\nebulaqualwidth,page=24]{panels3.pdf}\\[1pt]
\bottomrule
\end{tabular}
\end{adjustbox}
\endgroup
\par\smallskip
\includegraphics[width=0.85\textwidth]{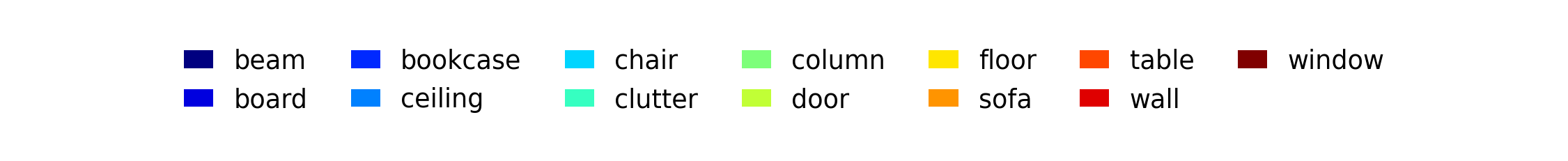}
\par\smallskip
\caption{Qualitative semantic predictions and uncertainty on Stanford~2D-3D-S
from \nebula initialized with sMAE$_{16}$ followed by native-depth training
and semantic fine-tuning. Subscript $\mathrm P$ denotes canonical Fibonacci
points displayed in ERP projection; $\mathrm I$ denotes semantic predictions
obtained by interpolating pointwise class probabilities onto the ERP grid
before argmax. Semantic colors identify classes.}
\label{fig:appendix_segmentation_qualitative}
\end{figure*}

For semantic uncertainty, let $\mathbf{p}_i^{(t)}$ denote the class
probabilities from MC-dropout pass $t$ and
$\bar{\mathbf{p}}_i=T^{-1}\sum_t\mathbf{p}_i^{(t)}$, with $T=10$.
Using entropy $H(\mathbf{p})=-\sum_c p_c\log p_c$, we report
\begin{equation}
\begin{aligned}
u_i^{\mathrm A}&=\frac{1}{T}\sum_{t=1}^{T}H(\mathbf{p}_i^{(t)}),\\
u_i^{\mathrm E}&=H(\bar{\mathbf{p}}_i)-u_i^{\mathrm A}.
\end{aligned}
\label{eq:appendix_semantic_uncertainty}
\end{equation}
The expected predictive entropy $u_i^{\mathrm A}$ serves as an aleatoric uncertainty proxy, while the mutual-information term $u_i^{\mathrm E}$ approximates epistemic uncertainty under
MC dropout. Both quantities are measured in nats and are distinct from the learned heteroscedastic depth-variance head. Normalization buffers remain fixed during MC inference,
and the original deterministic semantic predictions are retained.
Figure~\ref{fig:appendix_segmentation_qualitative} shows these quantities alongside semantic predictions and ground truth for the sMAE$_{16}$-to-depth initialization after semantic fine-tuning.

\providecommand{\nebulasemcell}[1]{\includegraphics[width=0.119\textwidth]{#1}}

%%%%%%%%%%%% 18

\section{Additional Uncertainty Evaluation}
\label{sec:appendix_additional_uncertainty}

We evaluate aleatoric, epistemic, and total uncertainty from the
validation-selected, Fibonacci-supervised No-MAE depth checkpoints.
The variance head is fitted with Gaussian negative log-likelihood while
the depth predictor and normalization statistics remain frozen, as described
in Appendix~\ref{sec:appendix_prediction_heads}. All components are evaluated
against the original deterministic depth prediction $\hat d_i$.
Aleatoric variance is evaluated with dropout disabled. Epistemic variance
uses ten MC-dropout predictions with denominator $T=10$, following
Eq.~\ref{eq:proposed_method_epistemic}; their mean does not replace
$\hat d_i$. Total variance is defined in
Eq.~\ref{eq:proposed_method_total_uncertainty}.
The component names describe the estimation procedures; these experiments
do not establish an identifiable physical decomposition of prediction error.

Table~\ref{tab:unc_main} summarizes the Fibonacci-domain results for error detection, sparsification, and interval coverage. We provide the complete evaluation below, including ERP results, calibration diagnostics, and
architectural controls.

We use $\hat\sigma_i$ for the standard deviation of the estimate being
evaluated. We assess error association, interval coverage, selective
prediction, and the effect of combining the components on these metrics.
Statistics are computed within each panorama over valid locations and
then averaged over the full held-out partition. Panoramas with undefined
correlation or AUROC are excluded from that statistic. Fibonacci and ERP
results use their respective evaluation supports in
Appendix~\ref{sec:appendix_protocol}. ERP uncertainty metrics here use
uniform pixel weights, rather than the area-weighted diagnostic in
Appendix~\ref{sec:appendix_benchmarks}.

\paragraph{ERP uncertainty propagation.}
Let $w_{qi}^{\mathrm{interp}}$ denote the interpolation weight from
Fibonacci point $i$ to ERP pixel $q$, with
$\sum_i w_{qi}^{\mathrm{interp}}=1$. Under an independent point-noise
approximation, aleatoric variance propagates as
\begin{equation}
\sigma_{\mathrm{alea},q}^{2}
=\sum_i\bigl(w_{qi}^{\mathrm{interp}}\bigr)^2
\sigma_{\mathrm{alea},i}^{2}.
\label{eq:appendix_erp_aleatoric_propagation}
\end{equation}
Epistemic variance is computed by interpolating each stochastic depth
prediction before applying Eq.~\ref{eq:proposed_method_epistemic} on the ERP
grid, preserving the cross-point dependence represented by the draws.
The independent-noise approximation for aleatoric propagation does not
model spatial covariance and can affect ERP interval coverage. For numerical evaluation, the final variances used to compute uncertainty
metrics are floored at $10^{-6}\,\mathrm{m}^2$.

% ----------------------------------------------------------------------
% UNCERTAINTY--ERROR ASSOCIATION
% ----------------------------------------------------------------------

\subsection{Uncertainty--Error Association}
\label{sec:appendix_uncertainty_quality}

A useful uncertainty estimate should assign higher $\hat\sigma_i$ to
locations where the depth prediction is likely to be wrong. We measure
this association in two complementary ways.

\paragraph{Error correlation.}
We compute Pearson correlation between $\hat\sigma_i$ and absolute
metric-depth error $|\hat d_i-d_i|$ within each test panorama.
Positive correlation indicates that larger errors tend to receive greater
uncertainty. Correlation near zero indicates weak linear association,
without excluding nonlinear dependence.

\paragraph{Error-detection AUROC.}
We label a location high-error when
$|\hat d_i-d_i|/d_i>0.1$, and use $\hat\sigma_i$ as its ranking score.
AUROC measures the separation of high-error and low-error locations;
$1$ indicates perfect separation and $0.5$ indicates chance-level ranking.
Correlation uses absolute error in meters, whereas AUROC uses a threshold
on relative error. Neither measures probabilistic calibration.

\begin{table}[!t]
\centering
\caption{Uncertainty--error association for the frozen No-MAE depth predictors. Statistics are averaged per panorama.}
\label{tab:uncertainty_results}
\scriptsize
\setlength{\tabcolsep}{3pt}
\renewcommand{\arraystretch}{1.10}
\begin{adjustbox}{max width=\columnwidth,center}
\begin{tabular}{@{}lccc@{}}
\toprule
Metric & Aleatoric & Epistemic & Total \\
\midrule
\multicolumn{4}{c}{\textbf{Structured3D --- Fibonacci}}\\
Error correlation $\uparrow$ & 0.2472 & \textbf{0.5295} & 0.2644 \\
Error-detection AUROC $\uparrow$ & 0.7859 & \textbf{0.8802} & 0.7960 \\
\midrule
\multicolumn{4}{c}{\textbf{Structured3D --- ERP}}\\
Error correlation $\uparrow$ & 0.2058 & \textbf{0.5062} & 0.2287 \\
Error-detection AUROC $\uparrow$ & 0.7811 & \textbf{0.8903} & 0.7967 \\
\midrule
\multicolumn{4}{c}{\textbf{Stanford 2D-3D-S --- Fibonacci}}\\
Error correlation $\uparrow$ & 0.3853 & \textbf{0.5156} & 0.3943 \\
Error-detection AUROC $\uparrow$ & 0.5108 & \textbf{0.6519} & 0.5126 \\
\midrule
\multicolumn{4}{c}{\textbf{Stanford 2D-3D-S --- ERP}}\\
Error correlation $\uparrow$ & 0.3544 & \textbf{0.5109} & 0.3704 \\
Error-detection AUROC $\uparrow$ & 0.5010 & \textbf{0.6696} & 0.5044 \\
\midrule
\multicolumn{4}{c}{\textbf{Matterport3D --- Fibonacci}}\\
Error correlation $\uparrow$ & 0.2938 & \textbf{0.5202} & 0.3118 \\
Error-detection AUROC $\uparrow$ & 0.4955 & \textbf{0.6895} & 0.5013 \\
\midrule
\multicolumn{4}{c}{\textbf{Matterport3D --- ERP}}\\
Error correlation $\uparrow$ & 0.2593 & \textbf{0.5315} & 0.2851 \\
Error-detection AUROC $\uparrow$ & 0.4878 & \textbf{0.7136} & 0.4950 \\
\bottomrule
\end{tabular}
\end{adjustbox}
\end{table}

Epistemic uncertainty provides the strongest error-ranking signal across
all three datasets and both evaluation domains. Aleatoric uncertainty is
positively associated with absolute error, but its AUROC is close to
chance on Stanford and Matterport3D. Combining the components does not
improve ranking over epistemic uncertainty alone in these experiments.

% ----------------------------------------------------------------------
% CALIBRATION AND PREDICTIVE COVERAGE
% ----------------------------------------------------------------------

\subsection{Calibration and Predictive Coverage}
\label{sec:appendix_uncertainty_calibration}

A calibrated prediction interval contains ground truth at approximately
its stated probability. For example, a nominal $95\%$ interval should
contain the target at roughly $95\%$ of valid locations. Lower coverage
indicates overconfidence; higher coverage indicates conservative intervals
at that nominal level.

\paragraph{Regression calibration error.}
Within each panorama, valid locations are sorted by predicted variance
and divided into ten approximately equal-count bins $B_b$.
We compare the root-mean predicted variance in each bin with its empirical
root-mean-square depth error:
\begin{equation}
\begin{aligned}
\operatorname{RCE}
&=\sum_{b=1}^{10}\frac{|B_b|}{N_{\mathrm{valid}}}
\left|\operatorname{RMV}_b-\operatorname{RMSE}_b\right|,\\
\operatorname{RMV}_b
&=\sqrt{\frac{1}{|B_b|}\sum_{i\in B_b}\hat\sigma_i^2},\\
\operatorname{RMSE}_b
&=\sqrt{\frac{1}{|B_b|}\sum_{i\in B_b}(\hat d_i-d_i)^2}.
\end{aligned}
\label{eq:appendix_ece}
\end{equation}
Lower RCE is better; its units are meters. This is a binned regression
calibration statistic, rather than classification ECE. Low RCE alone does
not establish calibration for every scene property.

\paragraph{Predictive interval coverage.}
Using a Gaussian approximation centered on the deterministic prediction,
the nominal central interval with probability $p$ is
$[\hat d_i-z_p\hat\sigma_i,\hat d_i+z_p\hat\sigma_i]$, where
% $z_{0.50}=0.6745$, $z_{0.80}=1.2816$, and $z_{0.95}=1.9600$.
$z_{0.50}=0.6745$, $z_{0.80}=1.2816$,
$z_{0.90}=1.6449$, and $z_{0.95}=1.9600$.
Coverage is the fraction of valid locations for which the interval contains
$d_i$, averaged over panoramas. The intervals are not clipped to the depth
range. Gaussian coverage is an empirical diagnostic, rather than a
guarantee. Epistemic-only intervals are included as a reference; MC-dropout
dispersion alone does not model observation noise.

\begin{table}[!t]
\centering
\caption{Calibration and predictive coverage on Stanford. Coverage is reported as a fraction.}
\label{tab:uncertainty_calibration}
\scriptsize
\setlength{\tabcolsep}{3pt}
\renewcommand{\arraystretch}{1.10}
\begin{adjustbox}{max width=\columnwidth,center}
\begin{tabular}{@{}lccc@{}}
\toprule
Metric & Aleatoric & Epistemic & Total \\
\midrule
\multicolumn{4}{c}{\textbf{Fibonacci}}\\
RCE (m) $\downarrow$ & \textbf{0.2302} & 0.4236 & 0.2303 \\
Coverage @ $50\%$ & \textbf{0.6752} & 0.0325 & 0.6764 \\
Coverage @ $80\%$ & \textbf{0.8551} & 0.0622 & 0.8564 \\
Coverage @ $95\%$ & 0.9251 & 0.0953 & \textbf{0.9263} \\
\midrule
\multicolumn{4}{c}{\textbf{ERP}}\\
RCE (m) $\downarrow$ & 0.2156 & 0.3981 & \textbf{0.2132} \\
Coverage @ $50\%$ & \textbf{0.5393} & 0.0318 & 0.5410 \\
Coverage @ $80\%$ & 0.7803 & 0.0606 & \textbf{0.7829} \\
Coverage @ $95\%$ & 0.8758 & 0.0931 & \textbf{0.8784} \\
\bottomrule
\end{tabular}
\end{adjustbox}
\end{table}

The learned aleatoric component supplies most of the interval width.
Epistemic-only intervals severely under-cover despite their stronger
error ranking. Adding epistemic variance widens the intervals and moves
nominal $95\%$ coverage closer to its target, but does not improve
calibration uniformly across nominal levels. Stanford ERP intervals
still under-cover at $95\%$.

% ----------------------------------------------------------------------
% SPARSIFICATION AND SELECTIVE PREDICTION
% ----------------------------------------------------------------------

\subsection{Sparsification and Selective Prediction}
\label{sec:appendix_uncertainty_sparsification}

Sparsification tests whether uncertainty can identify predictions to
withhold. Within each panorama, we sort valid locations by
$\hat\sigma_i$ and retain the least-uncertain fraction. AbsRel is then
computed on the retained subset using Eq.~\ref{eq:appendix_absrel},
and averaged over panoramas. The $100\%$ row is the full-evaluation AbsRel
and is identical across all uncertainty components. 

% Useful uncertainty should reduce retained-set error, although monotonic
% improvement is not guaranteed. We also report normalized area under the
% sparsification-error curve (AUSE). If $R(f)$ is retained-set AbsRel at
% fraction $f$ and $R_{\mathrm{oracle}}(f)$ retains the same number of
% locations ranked by actual relative error, then
% \begin{equation}
% \operatorname{AUSE}
% =\int_{0.1}^{1}
% \frac{R(f)-R_{\mathrm{oracle}}(f)}{R(1)}\,df.
% \label{eq:appendix_ause}
% \end{equation}
% We approximate this integral by the trapezoidal rule on 19 equally spaced
% retained fractions, separately for each panorama. Lower AUSE is better.

Useful uncertainty should reduce retained-set error, although monotonic improvement is not guaranteed. We also report normalized area under the sparsification-error difference curve (AUSE). If $R(f)$ is retained-set AbsRel at fraction $f$ and $R_{\mathrm{oracle}}(f)$ retains the same number of locations ranked by actual relative error, then

\begin{equation}
\operatorname{AUSE}
=\int_{0.1}^{1}
\frac{R(f)-R_{\mathrm{oracle}}(f)}{R(1)}\,df.
\label{eq:appendix_ause}
\end{equation}
We approximate this integral by the trapezoidal rule on 19 equally spaced
retained fractions, separately for each panorama. Lower AUSE is better.

\begin{table}[!t]
\centering
\caption{Stanford retained-set AbsRel after uncertainty ranking.}
\label{tab:uncertainty_sparsification}
\scriptsize
\setlength{\tabcolsep}{3pt}
\renewcommand{\arraystretch}{1.10}
\begin{adjustbox}{max width=\columnwidth,center}
\begin{tabular}{@{}rccc@{}}
\toprule
Points retained & Aleatoric & Epistemic & Total \\
\midrule
\multicolumn{4}{c}{\textbf{Fibonacci}}\\
100\% & 0.1404 & 0.1404 & 0.1404 \\
75\% & 0.1329 & \textbf{0.1201} & 0.1325 \\
50\% & 0.1374 & \textbf{0.1116} & 0.1369 \\
25\% & 0.1458 & \textbf{0.1027} & 0.1452 \\
\midrule
\multicolumn{4}{c}{\textbf{ERP}}\\
100\% & 0.1364 & 0.1364 & 0.1364 \\
75\% & 0.1299 & \textbf{0.1163} & 0.1291 \\
50\% & 0.1345 & \textbf{0.1070} & 0.1335 \\
25\% & 0.1427 & \textbf{0.0957} & 0.1414 \\
\bottomrule
\end{tabular}
\end{adjustbox}
\end{table}

On Stanford, retaining the least-uncertain half according to epistemic
uncertainty reduces AbsRel from $0.1404$ to $0.1116$ at Fibonacci points
and from $0.1364$ to $0.1070$ on ERP. Aleatoric ranking is non-monotonic;
the combined estimate does not outperform epistemic ranking alone.

Table~\ref{tab:uncertainty_all_datasets} summarizes the calibration--ranking
trade-off across all three datasets. Gaussian NLL uses the same deterministic
residual and predicted variance as the coverage evaluation, including the
Gaussian normalization constant; lower values are better. Negative Gaussian NLL values are possible for continuous densities.
Width$_{90}$ is the mean full width of the nominal $90\%$ interval, in meters.

\begin{table}[!t]
\centering
\caption{Fibonacci-domain uncertainty across all three datasets. A, E, and A+E denote aleatoric, epistemic, and total uncertainty. Coverage$_{90}$ targets 0.90; width is reported alongside coverage.}
\label{tab:uncertainty_all_datasets}
\scriptsize
\setlength{\tabcolsep}{3pt}
\renewcommand{\arraystretch}{1.10}
\begin{adjustbox}{max width=\columnwidth,center}
\begin{tabular}{@{}lcccc@{}}
\toprule
Estimate & NLL$\downarrow$ & Cov.$_{90}$ & Width$_{90}$ & AUSE$\downarrow$ \\
\midrule
\multicolumn{5}{c}{\textbf{Structured3D}}\\
A & 2.6725 & 0.8979 & 0.6261 & 0.3976 \\
E & 250.2596 & 0.1877 & 0.0232 & \textbf{0.3035} \\
A+E & \textbf{2.3158} & 0.9013 & 0.6289 & 0.3921 \\
\midrule
\multicolumn{5}{c}{\textbf{Stanford 2D-3D-S}}\\
A & 1.2490 & 0.8995 & 1.4357 & 0.4649 \\
E & 566.4069 & 0.0799 & 0.0883 & \textbf{0.2928} \\
A+E & \textbf{1.2169} & 0.9008 & 1.4415 & 0.4616 \\
\midrule
\multicolumn{5}{c}{\textbf{Matterport3D}}\\
A & 1.1679 & 0.9320 & 2.1193 & 0.5112 \\
E & 236.3513 & 0.1217 & 0.1180 & \textbf{0.2855} \\
A+E & \textbf{1.1225} & 0.9334 & 2.1305 & 0.5006 \\
\bottomrule
\end{tabular}
\end{adjustbox}
\end{table}

% ----------------------------------------------------------------------
% MATCHED ARCHITECTURAL CONTROLS
% ----------------------------------------------------------------------

\subsection{Matched Architectural Controls}
\label{sec:appendix_uncertainty_controls}

We additionally fit Gaussian variance heads to the final Fibonacci-supervised
Stanford U-Net and ViT--DPT controls in Table~\ref{tab:main_comparison}.
Each head uses its predictor's frozen final features, with the backbone,
depth output, and normalization statistics fixed. Head checkpoints are
selected by validation Gaussian NLL. Table~\ref{tab:matched_uncertainty_stanford}
uses the same canonical test points, metric definitions, and per-panorama
aggregation for all three models. The predictors have different depth
errors, so this comparison evaluates each complete predictor--uncertainty
pair rather than isolating uncertainty quality at equal depth accuracy.

\begin{table}[!t]
\centering
\caption{Uncertainty for the final Stanford architectural controls at Fibonacci points. A, E, and A+E denote the three estimates. RCE is in meters; coverage targets 0.95. Ret.$_{50}$ is retained-half AbsRel; coverage is compared by distance to 0.95.}
\label{tab:matched_uncertainty_stanford}
\scriptsize
\setlength{\tabcolsep}{3pt}
\renewcommand{\arraystretch}{1.10}
\begin{adjustbox}{max width=\columnwidth,center}
\begin{tabular}{@{}llccccc@{}}
\toprule
Model & Est. & $r\uparrow$ & AUROC$\uparrow$ & RCE$\downarrow$ & Cov.$_{95}$ & Ret.$_{50}\downarrow$ \\
\midrule
U-Net & A & 0.3408 & 0.4417 & 0.2323 & 0.9195 & 0.1536 \\
U-Net & E & 0.2921 & 0.5515 & 0.5212 & 0.0093 & 0.1324 \\
U-Net & A+E & 0.3410 & 0.4418 & 0.2323 & 0.9195 & 0.1536 \\
\midrule
ViT--DPT & A & \textbf{0.3957} & 0.4554 & 0.2865 & 0.8879 & 0.2456 \\
ViT--DPT & E & 0.4517 & 0.5343 & 0.6903 & 0.0811 & 0.2106 \\
ViT--DPT & A+E & \textbf{0.4006} & 0.4569 & 0.2844 & 0.8894 & 0.2443 \\
\midrule
\nebula & A & 0.3853 & \textbf{0.5108} & \textbf{0.2302} & \textbf{0.9251} & \textbf{0.1374} \\
\nebula & E & \textbf{0.5156} & \textbf{0.6519} & \textbf{0.4236} & \textbf{0.0953} & \textbf{0.1116} \\
\nebula & A+E & 0.3943 & \textbf{0.5126} & \textbf{0.2303} & \textbf{0.9263} & \textbf{0.1369} \\
\bottomrule
\end{tabular}
\end{adjustbox}
\end{table}

For epistemic ranking, retaining half the Fibonacci points reduces each
model's own full-retention AbsRel by $14.8\%$, $19.6\%$, and $20.5\%$ for U-Net,
ViT--DPT, and \nebula, respectively, relative to the full-retention errors reported in Table~\ref{tab:main_comparison}. Their normalized AUSE values are
$0.3549$, $0.3231$, and $0.2928$. These normalized comparisons account for
the different starting error levels, while the predictors' error
patterns and dropout configurations still differ.

Across these controls, epistemic ranking reduces retained-set AbsRel,
but epistemic-only intervals under-cover. This distinction between ranking
and probabilistic coverage is therefore not specific to \nebula.

Depth and uncertainty maps for the same frozen No-MAE checkpoints are
shown in Appendix~\ref{sec:appendix_qualitative_results}. The selected
examples complement the full-test evaluation; visual patterns alone do
not establish probabilistic calibration.
% ======================================================================
% J. LIMITATIONS
% ======================================================================

\section{Limitations}
\label{sec:appendix_limitations}

Although \nebula avoids learning directly on the non-uniform ERP grid, its spherical representation introduces some limitations. The Fibonacci lattice and directional neighborhood assignments are deterministic and precomputed, enabling efficient indexed feature
gathering but preventing the local topology from adapting to image content or scene geometry. Discrete point assignments also approximate continuous spherical neighborhoods, potentially introducing sampling errors.

The architecture primarily relies on local \textit{Slot Convolutions}, with global communication restricted to a compact face-level transformer. While computationally efficient, this design may limit fine-grained interactions between distant spherical regions. Extending global reasoning to high-resolution point sets through dense self-attention would incur quadratic complexity in the number of points, motivating hierarchical, sparse, or local-global spherical attention mechanisms.

Our qualitative analysis of challenging scenes in Section~\ref{sec:appendix_challenging_cases} provides additional insight into these limitations, showing that while \nebula recovers overall scene geometry, fine-grained depth accuracy and boundary localization leave room for improvement. We hypothesize that increasing model capacity and training-data diversity and scale may improve these predictions, highlighting model and data scaling as promising directions for future work.

Our main experiments use dataset-specific training from random initialization and therefore do not establish large-scale foundation-model pretraining or broad zero-shot generalization.
Although the observed training-data scaling suggests potential benefits from additional data, the behavior of substantially larger models and more diverse training corpora remains unexplored.

We also note that our current implementation of \nebula uses custom spherical
neighborhood gathering, \textit{Slot Convolutions}, and \textit{Slot Deconvolutions}, which have not undergone the same degree of kernel-level optimization as conventional convolution and attention operators. Consequently, the measured inference latency reflects both architectural computation and implementation efficiency. While \nebula achieves inference times comparable
to the ViT--DPT control, further optimization of memory access, feature gathering, and custom kernels may improve runtime performance. We leave these engineering optimizations to future work.
% ======================================================================
% K. BROADER IMPACT
% ======================================================================

\section{Impact Statement}
\label{sec:appendix_impact_statement}

This work advances panoramic scene understanding by introducing a point-native spherical representation for depth and uncertainty estimation. Reliable geometric perception across a complete field of view is relevant to numerous applications, including robotics, autonomous navigation, mapping, 3D reconstruction, augmented and virtual reality, and spatial intelligence. By processing spherical observations directly rather than relying on distorted image projections, \nebula offers an alternative representation for developing geometric perception systems.

The ability to estimate aleatoric and epistemic uncertainty may also help downstream systems identify regions where geometric predictions are less reliable. However, these estimates do not
guarantee correctness, and inaccurate depth predictions can have serious consequences in applications involving physical interaction or autonomous decision-making.

Panoramic imaging can also support surveillance and other privacy-sensitive applications. Our work focuses on geometric scene understanding using established research datasets rather than identifying or tracking individuals. We encourage responsible deployment, particularly in safety-critical and privacy-sensitive settings, where appropriate validation, safeguards, and consideration of broader societal implications remain essential.
% ======================================================================
% QUALITATIVE RESULTS
% ======================================================================

\section{Qualitative Results}
\label{sec:appendix_qualitative_results}

We provide qualitative architectural comparisons and \nebula depth and
uncertainty results across all three target datasets. The comparison in
Section~\ref{sec:appendix_qualitative_comparison} shows additional scenes
for U-Net, ViT--DPT, and \nebula. We further examine \nebula's predictions on challenging scenes in Section~\ref{sec:appendix_challenging_cases}.

In the subsequent dataset-specific \nebula visualization, columns show the
original ERP RGB image, sampled RGB points, predicted and ground-truth
point depths, aleatoric and epistemic point uncertainties, depth predictions
interpolated onto the ERP grid, and the original ERP depth ground truth.
Subscript $\mathrm P$ denotes canonical Fibonacci points displayed in ERP
projection; $\mathrm I$ denotes depth predictions interpolated from Fibonacci
points onto the ERP grid. Depth values share a common color scale ranging
from 0.1 to 10\,m. Each dataset-specific illustration uses one validation-selected
No-MAE depth checkpoint, as shown in Sections~\ref{stanford_nebula},
\ref{matterport_nebula}, and~\ref{structured_nebula}.

% ======================================================================
% SWITCH TO FULL-WIDTH CVPR LAYOUT
% ======================================================================

\onecolumn

\subsection{Qualitative Comparison Across Datasets}
\label{sec:appendix_qualitative_comparison}

\noindent
We compare U-Net, ViT--DPT, and \nebula on six additional scenes from
each dataset. The two \nebula columns show the same Fibonacci-supervised
predictions at their native point locations and after interpolation onto
the ERP grid.

\begin{figure}[!ht]
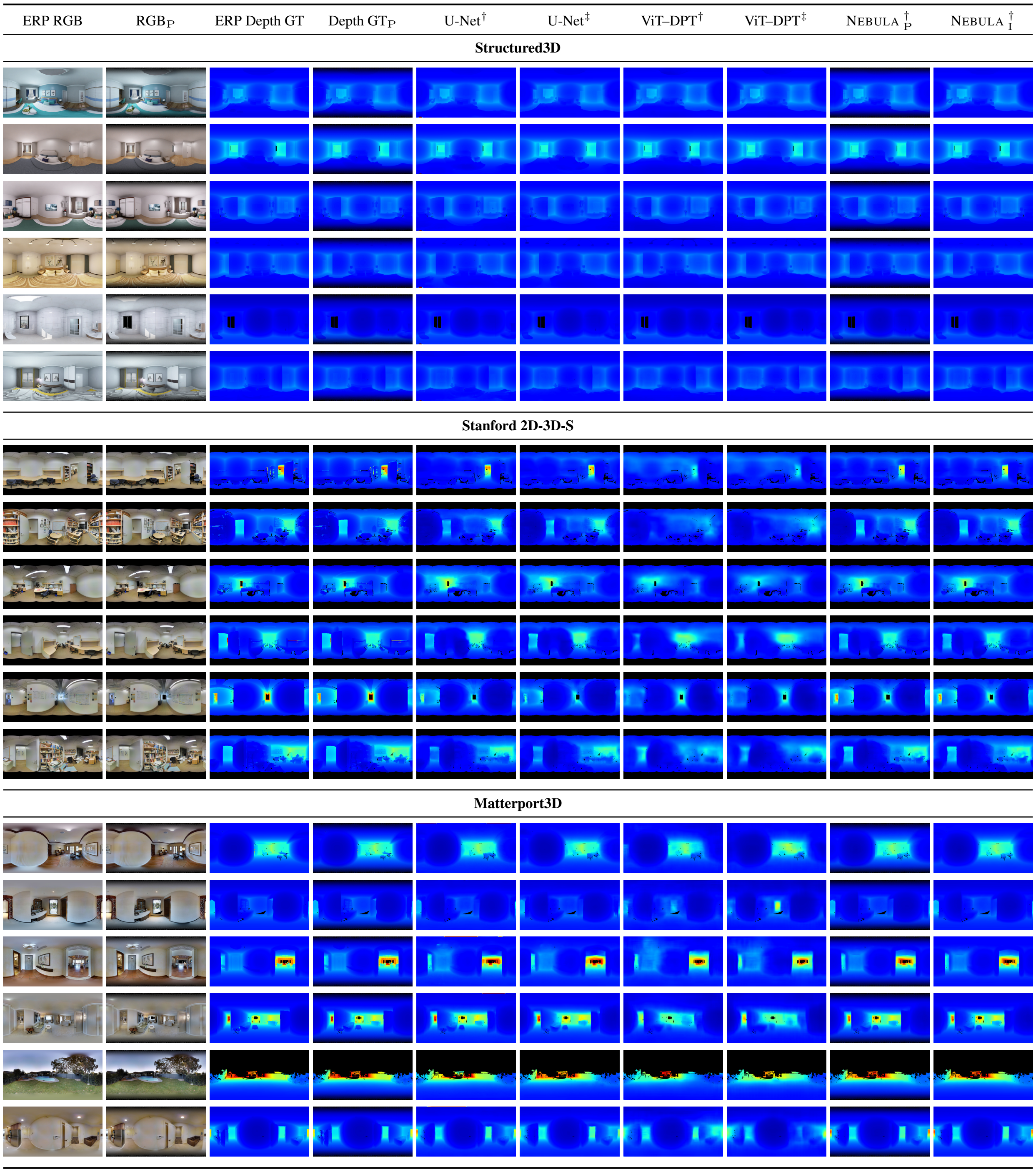

\centering
\begingroup
\setlength{\tabcolsep}{1pt}
\scriptsize
\def\nebulaappcellwidth{0.096\textwidth}
\begin{adjustbox}{max totalsize={\textwidth}{0.82\textheight},center}
\begin{tabular}{@{}*{10}{c}@{}}
\toprule
\shortstack{ERP RGB} & \shortstack{RGB$_{\mathrm P}$} &
\shortstack{ERP Depth GT} & \shortstack{Depth GT$_{\mathrm P}$} &
U-Net$^{\dagger}$ & U-Net$^{\ddagger}$ &
ViT--DPT$^{\dagger}$ & ViT--DPT$^{\ddagger}$ &
\nebula$_{\mathrm P}^{\dagger}$ & \nebula$_{\mathrm I}^{\dagger}$\\
\midrule
\multicolumn{10}{c}{\textbf{Structured3D}}\\
\midrule
\includegraphics[width=\nebulaappcellwidth,page=47]{panels3.pdf} &
\includegraphics[width=\nebulaappcellwidth,page=47]{panels4.pdf} &
\includegraphics[width=\nebulaappcellwidth,page=46]{panels5.pdf} &
\includegraphics[width=\nebulaappcellwidth,page=46]{panels6.pdf} &
\includegraphics[width=\nebulaappcellwidth,page=47]{panels6.pdf} &
\includegraphics[width=\nebulaappcellwidth,page=47]{panels5.pdf} &
\includegraphics[width=\nebulaappcellwidth,page=48]{panels2.pdf} &
\includegraphics[width=\nebulaappcellwidth,page=48]{panels1.pdf} &
\includegraphics[width=\nebulaappcellwidth,page=47]{panels2.pdf} &
\includegraphics[width=\nebulaappcellwidth,page=47]{panels1.pdf}\\[1pt]
\includegraphics[width=\nebulaappcellwidth,page=50]{panels5.pdf} &
\includegraphics[width=\nebulaappcellwidth,page=50]{panels6.pdf} &
\includegraphics[width=\nebulaappcellwidth,page=50]{panels1.pdf} &
\includegraphics[width=\nebulaappcellwidth,page=50]{panels2.pdf} &
\includegraphics[width=\nebulaappcellwidth,page=51]{panels2.pdf} &
\includegraphics[width=\nebulaappcellwidth,page=51]{panels1.pdf} &
\includegraphics[width=\nebulaappcellwidth,page=51]{panels4.pdf} &
\includegraphics[width=\nebulaappcellwidth,page=51]{panels3.pdf} &
\includegraphics[width=\nebulaappcellwidth,page=50]{panels4.pdf} &
\includegraphics[width=\nebulaappcellwidth,page=50]{panels3.pdf}\\[1pt]
\includegraphics[width=\nebulaappcellwidth,page=45]{panels5.pdf} &
\includegraphics[width=\nebulaappcellwidth,page=45]{panels6.pdf} &
\includegraphics[width=\nebulaappcellwidth,page=45]{panels1.pdf} &
\includegraphics[width=\nebulaappcellwidth,page=45]{panels2.pdf} &
\includegraphics[width=\nebulaappcellwidth,page=46]{panels2.pdf} &
\includegraphics[width=\nebulaappcellwidth,page=46]{panels1.pdf} &
\includegraphics[width=\nebulaappcellwidth,page=46]{panels4.pdf} &
\includegraphics[width=\nebulaappcellwidth,page=46]{panels3.pdf} &
\includegraphics[width=\nebulaappcellwidth,page=45]{panels4.pdf} &
\includegraphics[width=\nebulaappcellwidth,page=45]{panels3.pdf}\\[1pt]
\includegraphics[width=\nebulaappcellwidth,page=42]{panels3.pdf} &
\includegraphics[width=\nebulaappcellwidth,page=42]{panels4.pdf} &
\includegraphics[width=\nebulaappcellwidth,page=41]{panels5.pdf} &
\includegraphics[width=\nebulaappcellwidth,page=41]{panels6.pdf} &
\includegraphics[width=\nebulaappcellwidth,page=42]{panels6.pdf} &
\includegraphics[width=\nebulaappcellwidth,page=42]{panels5.pdf} &
\includegraphics[width=\nebulaappcellwidth,page=43]{panels2.pdf} &
\includegraphics[width=\nebulaappcellwidth,page=43]{panels1.pdf} &
\includegraphics[width=\nebulaappcellwidth,page=42]{panels2.pdf} &
\includegraphics[width=\nebulaappcellwidth,page=42]{panels1.pdf}\\[1pt]
\includegraphics[width=\nebulaappcellwidth,page=44]{panels1.pdf} &
\includegraphics[width=\nebulaappcellwidth,page=44]{panels2.pdf} &
\includegraphics[width=\nebulaappcellwidth,page=43]{panels3.pdf} &
\includegraphics[width=\nebulaappcellwidth,page=43]{panels4.pdf} &
\includegraphics[width=\nebulaappcellwidth,page=44]{panels4.pdf} &
\includegraphics[width=\nebulaappcellwidth,page=44]{panels3.pdf} &
\includegraphics[width=\nebulaappcellwidth,page=44]{panels6.pdf} &
\includegraphics[width=\nebulaappcellwidth,page=44]{panels5.pdf} &
\includegraphics[width=\nebulaappcellwidth,page=43]{panels6.pdf} &
\includegraphics[width=\nebulaappcellwidth,page=43]{panels5.pdf}\\[1pt]
\includegraphics[width=\nebulaappcellwidth,page=49]{panels1.pdf} &
\includegraphics[width=\nebulaappcellwidth,page=49]{panels2.pdf} &
\includegraphics[width=\nebulaappcellwidth,page=48]{panels3.pdf} &
\includegraphics[width=\nebulaappcellwidth,page=48]{panels4.pdf} &
\includegraphics[width=\nebulaappcellwidth,page=49]{panels4.pdf} &
\includegraphics[width=\nebulaappcellwidth,page=49]{panels3.pdf} &
\includegraphics[width=\nebulaappcellwidth,page=49]{panels6.pdf} &
\includegraphics[width=\nebulaappcellwidth,page=49]{panels5.pdf} &
\includegraphics[width=\nebulaappcellwidth,page=48]{panels6.pdf} &
\includegraphics[width=\nebulaappcellwidth,page=48]{panels5.pdf}\\[1pt]
\midrule
\multicolumn{10}{c}{\textbf{Stanford 2D-3D-S}}\\
\midrule
\includegraphics[width=\nebulaappcellwidth,page=54]{panels1.pdf} &
\includegraphics[width=\nebulaappcellwidth,page=54]{panels2.pdf} &
\includegraphics[width=\nebulaappcellwidth,page=53]{panels3.pdf} &
\includegraphics[width=\nebulaappcellwidth,page=53]{panels4.pdf} &
\includegraphics[width=\nebulaappcellwidth,page=54]{panels4.pdf} &
\includegraphics[width=\nebulaappcellwidth,page=54]{panels3.pdf} &
\includegraphics[width=\nebulaappcellwidth,page=54]{panels6.pdf} &
\includegraphics[width=\nebulaappcellwidth,page=54]{panels5.pdf} &
\includegraphics[width=\nebulaappcellwidth,page=53]{panels6.pdf} &
\includegraphics[width=\nebulaappcellwidth,page=53]{panels5.pdf}\\[1pt]
\includegraphics[width=\nebulaappcellwidth,page=57]{panels3.pdf} &
\includegraphics[width=\nebulaappcellwidth,page=57]{panels4.pdf} &
\includegraphics[width=\nebulaappcellwidth,page=56]{panels5.pdf} &
\includegraphics[width=\nebulaappcellwidth,page=56]{panels6.pdf} &
\includegraphics[width=\nebulaappcellwidth,page=57]{panels6.pdf} &
\includegraphics[width=\nebulaappcellwidth,page=57]{panels5.pdf} &
\includegraphics[width=\nebulaappcellwidth,page=58]{panels2.pdf} &
\includegraphics[width=\nebulaappcellwidth,page=58]{panels1.pdf} &
\includegraphics[width=\nebulaappcellwidth,page=57]{panels2.pdf} &
\includegraphics[width=\nebulaappcellwidth,page=57]{panels1.pdf}\\[1pt]
\includegraphics[width=\nebulaappcellwidth,page=55]{panels5.pdf} &
\includegraphics[width=\nebulaappcellwidth,page=55]{panels6.pdf} &
\includegraphics[width=\nebulaappcellwidth,page=55]{panels1.pdf} &
\includegraphics[width=\nebulaappcellwidth,page=55]{panels2.pdf} &
\includegraphics[width=\nebulaappcellwidth,page=56]{panels2.pdf} &
\includegraphics[width=\nebulaappcellwidth,page=56]{panels1.pdf} &
\includegraphics[width=\nebulaappcellwidth,page=56]{panels4.pdf} &
\includegraphics[width=\nebulaappcellwidth,page=56]{panels3.pdf} &
\includegraphics[width=\nebulaappcellwidth,page=55]{panels4.pdf} &
\includegraphics[width=\nebulaappcellwidth,page=55]{panels3.pdf}\\[1pt]
\includegraphics[width=\nebulaappcellwidth,page=60]{panels5.pdf} &
\includegraphics[width=\nebulaappcellwidth,page=60]{panels6.pdf} &
\includegraphics[width=\nebulaappcellwidth,page=60]{panels1.pdf} &
\includegraphics[width=\nebulaappcellwidth,page=60]{panels2.pdf} &
\includegraphics[width=\nebulaappcellwidth,page=61]{panels2.pdf} &
\includegraphics[width=\nebulaappcellwidth,page=61]{panels1.pdf} &
\includegraphics[width=\nebulaappcellwidth,page=61]{panels4.pdf} &
\includegraphics[width=\nebulaappcellwidth,page=61]{panels3.pdf} &
\includegraphics[width=\nebulaappcellwidth,page=60]{panels4.pdf} &
\includegraphics[width=\nebulaappcellwidth,page=60]{panels3.pdf}\\[1pt]
\includegraphics[width=\nebulaappcellwidth,page=59]{panels1.pdf} &
\includegraphics[width=\nebulaappcellwidth,page=59]{panels2.pdf} &
\includegraphics[width=\nebulaappcellwidth,page=58]{panels3.pdf} &
\includegraphics[width=\nebulaappcellwidth,page=58]{panels4.pdf} &
\includegraphics[width=\nebulaappcellwidth,page=59]{panels4.pdf} &
\includegraphics[width=\nebulaappcellwidth,page=59]{panels3.pdf} &
\includegraphics[width=\nebulaappcellwidth,page=59]{panels6.pdf} &
\includegraphics[width=\nebulaappcellwidth,page=59]{panels5.pdf} &
\includegraphics[width=\nebulaappcellwidth,page=58]{panels6.pdf} &
\includegraphics[width=\nebulaappcellwidth,page=58]{panels5.pdf}\\[1pt]
\includegraphics[width=\nebulaappcellwidth,page=52]{panels3.pdf} &
\includegraphics[width=\nebulaappcellwidth,page=52]{panels4.pdf} &
\includegraphics[width=\nebulaappcellwidth,page=51]{panels5.pdf} &
\includegraphics[width=\nebulaappcellwidth,page=51]{panels6.pdf} &
\includegraphics[width=\nebulaappcellwidth,page=52]{panels6.pdf} &
\includegraphics[width=\nebulaappcellwidth,page=52]{panels5.pdf} &
\includegraphics[width=\nebulaappcellwidth,page=53]{panels2.pdf} &
\includegraphics[width=\nebulaappcellwidth,page=53]{panels1.pdf} &
\includegraphics[width=\nebulaappcellwidth,page=52]{panels2.pdf} &
\includegraphics[width=\nebulaappcellwidth,page=52]{panels1.pdf}\\[1pt]
\midrule
\multicolumn{10}{c}{\textbf{Matterport3D}}\\
\midrule
\includegraphics[width=\nebulaappcellwidth,page=40]{panels5.pdf} &
\includegraphics[width=\nebulaappcellwidth,page=40]{panels6.pdf} &
\includegraphics[width=\nebulaappcellwidth,page=40]{panels1.pdf} &
\includegraphics[width=\nebulaappcellwidth,page=40]{panels2.pdf} &
\includegraphics[width=\nebulaappcellwidth,page=41]{panels2.pdf} &
\includegraphics[width=\nebulaappcellwidth,page=41]{panels1.pdf} &
\includegraphics[width=\nebulaappcellwidth,page=41]{panels4.pdf} &
\includegraphics[width=\nebulaappcellwidth,page=41]{panels3.pdf} &
\includegraphics[width=\nebulaappcellwidth,page=40]{panels4.pdf} &
\includegraphics[width=\nebulaappcellwidth,page=40]{panels3.pdf}\\[1pt]
\includegraphics[width=\nebulaappcellwidth,page=34]{panels1.pdf} &
\includegraphics[width=\nebulaappcellwidth,page=34]{panels2.pdf} &
\includegraphics[width=\nebulaappcellwidth,page=33]{panels3.pdf} &
\includegraphics[width=\nebulaappcellwidth,page=33]{panels4.pdf} &
\includegraphics[width=\nebulaappcellwidth,page=34]{panels4.pdf} &
\includegraphics[width=\nebulaappcellwidth,page=34]{panels3.pdf} &
\includegraphics[width=\nebulaappcellwidth,page=34]{panels6.pdf} &
\includegraphics[width=\nebulaappcellwidth,page=34]{panels5.pdf} &
\includegraphics[width=\nebulaappcellwidth,page=33]{panels6.pdf} &
\includegraphics[width=\nebulaappcellwidth,page=33]{panels5.pdf}\\[1pt]
\includegraphics[width=\nebulaappcellwidth,page=39]{panels1.pdf} &
\includegraphics[width=\nebulaappcellwidth,page=39]{panels2.pdf} &
\includegraphics[width=\nebulaappcellwidth,page=38]{panels3.pdf} &
\includegraphics[width=\nebulaappcellwidth,page=38]{panels4.pdf} &
\includegraphics[width=\nebulaappcellwidth,page=39]{panels4.pdf} &
\includegraphics[width=\nebulaappcellwidth,page=39]{panels3.pdf} &
\includegraphics[width=\nebulaappcellwidth,page=39]{panels6.pdf} &
\includegraphics[width=\nebulaappcellwidth,page=39]{panels5.pdf} &
\includegraphics[width=\nebulaappcellwidth,page=38]{panels6.pdf} &
\includegraphics[width=\nebulaappcellwidth,page=38]{panels5.pdf}\\[1pt]
\includegraphics[width=\nebulaappcellwidth,page=35]{panels5.pdf} &
\includegraphics[width=\nebulaappcellwidth,page=35]{panels6.pdf} &
\includegraphics[width=\nebulaappcellwidth,page=35]{panels1.pdf} &
\includegraphics[width=\nebulaappcellwidth,page=35]{panels2.pdf} &
\includegraphics[width=\nebulaappcellwidth,page=36]{panels2.pdf} &
\includegraphics[width=\nebulaappcellwidth,page=36]{panels1.pdf} &
\includegraphics[width=\nebulaappcellwidth,page=36]{panels4.pdf} &
\includegraphics[width=\nebulaappcellwidth,page=36]{panels3.pdf} &
\includegraphics[width=\nebulaappcellwidth,page=35]{panels4.pdf} &
\includegraphics[width=\nebulaappcellwidth,page=35]{panels3.pdf}\\[1pt]
\includegraphics[width=\nebulaappcellwidth,page=32]{panels3.pdf} &
\includegraphics[width=\nebulaappcellwidth,page=32]{panels4.pdf} &
\includegraphics[width=\nebulaappcellwidth,page=31]{panels5.pdf} &
\includegraphics[width=\nebulaappcellwidth,page=31]{panels6.pdf} &
\includegraphics[width=\nebulaappcellwidth,page=32]{panels6.pdf} &
\includegraphics[width=\nebulaappcellwidth,page=32]{panels5.pdf} &
\includegraphics[width=\nebulaappcellwidth,page=33]{panels2.pdf} &
\includegraphics[width=\nebulaappcellwidth,page=33]{panels1.pdf} &
\includegraphics[width=\nebulaappcellwidth,page=32]{panels2.pdf} &
\includegraphics[width=\nebulaappcellwidth,page=32]{panels1.pdf}\\[1pt]
\includegraphics[width=\nebulaappcellwidth,page=37]{panels3.pdf} &
\includegraphics[width=\nebulaappcellwidth,page=37]{panels4.pdf} &
\includegraphics[width=\nebulaappcellwidth,page=36]{panels5.pdf} &
\includegraphics[width=\nebulaappcellwidth,page=36]{panels6.pdf} &
\includegraphics[width=\nebulaappcellwidth,page=37]{panels6.pdf} &
\includegraphics[width=\nebulaappcellwidth,page=37]{panels5.pdf} &
\includegraphics[width=\nebulaappcellwidth,page=38]{panels2.pdf} &
\includegraphics[width=\nebulaappcellwidth,page=38]{panels1.pdf} &
\includegraphics[width=\nebulaappcellwidth,page=37]{panels2.pdf} &
\includegraphics[width=\nebulaappcellwidth,page=37]{panels1.pdf}\\[1pt]
\bottomrule
\end{tabular}
\end{adjustbox}
% \par\smallskip
% \includegraphics[width=0.55\textwidth]{figures/examples/appendix/appendix_comparison/depth_scale.png}
\endgroup
\caption{Additional qualitative depth examples per dataset from Structured3D,
Stanford~2D-3D-S, and Matterport3D; aggregate performance of the models
is reported in Table~\ref{tab:main_comparison}.
$^{\dagger}$ and $^{\ddagger}$ denote Fibonacci- and ERP-domain depth
supervision, respectively. Subscript $\mathrm P$ denotes canonical Fibonacci
points displayed in ERP projection; $\mathrm I$ denotes ERP depth
interpolated from the same Fibonacci-supervised \nebula point predictions.
Depth maps share a common 0.1--10\,m color scale.}
\label{fig:appendix_matched_qualitative_comparison}
\end{figure}

\clearpage

%%%%%%%%%%%%%

% ======================================================================
% SHARED QUALITATIVE FIGURE SETTINGS
% ======================================================================

% Eight equally sized columns.
\newlength{\nebulaqualwidth}
\setlength{\nebulaqualwidth}{0.122\textwidth}

% Space reserved at the bottom of each page.
\newlength{\nebulaqualbottommargin}
\setlength{\nebulaqualbottommargin}{3mm}

% Space between the descriptive paragraph and the figure.
\newlength{\nebulaqualtopgap}
\setlength{\nebulaqualtopgap}{2mm}

% Remaining height available to the figure.
\newlength{\nebulaqualavailableheight}

% Adjustable spacing between rows.
\newlength{\nebulaqualrowgap}
\setlength{\nebulaqualrowgap}{1pt}

% Image cell.
\newcommand{\nebulaqualcell}[1]{%
  \includegraphics[width=\nebulaqualwidth]{#1}%
}

% Column headers.
\newcommand{\nebulaqualheader}{%
\toprule
\parbox[c]{\nebulaqualwidth}{\centering ERP RGB} &
\parbox[c]{\nebulaqualwidth}{\centering RGB$_{\mathrm P}$} &
\parbox[c]{\nebulaqualwidth}{\centering Predicted\\Depth$_{\mathrm P}$} &
\parbox[c]{\nebulaqualwidth}{\centering Depth GT$_{\mathrm P}$} &
\parbox[c]{\nebulaqualwidth}{\centering Aleatoric\\uncertainty$_{\mathrm P}$} &
\parbox[c]{\nebulaqualwidth}{\centering Epistemic\\uncertainty$_{\mathrm P}$} &
\parbox[c]{\nebulaqualwidth}{\centering Predicted\\Depth$_{\mathrm I}$} &
\parbox[c]{\nebulaqualwidth}{\centering ERP Depth GT}\\
\midrule
}

% Generate one row of eight images.
% #1 = dataset folder
% #2 = example identifier

% ======================================================================
% SHARED TABLE FORMATTING
% ======================================================================

\newenvironment{nebulaqualtable}{%
  \begingroup
  \setlength{\tabcolsep}{1pt}
  \renewcommand{\arraystretch}{1.0}
  \scriptsize
  \begin{tabular}{@{}*{8}{c}@{}}
  \nebulaqualheader
}{%
  \bottomrule
  \end{tabular}
  \endgroup
}

% ======================================================================
% FULL-PAGE CENTERED FIGURE
% ======================================================================

% Measures the remaining page height and centers the complete figure.
% Keeps all 18 examples together while preserving image aspect ratios.
\newsavebox{\nebulaqualbox}

\newenvironment{nebulacenteredfigure}{%
  \par
  \vspace{\nebulaqualtopgap}%
  \par
  \setlength{\nebulaqualavailableheight}{%
    \dimexpr
      \pagegoal
      -\pagetotal
      -\nebulaqualbottommargin
    \relax
  }%
  \begin{lrbox}{\nebulaqualbox}%
  \begin{minipage}{\textwidth}%
  \centering
}{%
  \end{minipage}%
  \end{lrbox}%
  \noindent
  \makebox[\textwidth][c]{%
    \begin{adjustbox}{
      max width=\textwidth,
      max totalheight=\nebulaqualavailableheight,
      keepaspectratio
    }%
      \usebox{\nebulaqualbox}%
    \end{adjustbox}%
  }%
  \par
}

% ======================================================================
% STANFORD 2D-3D-S
% ======================================================================

\clearpage

\subsection{\nebula on Stanford 2D-3D-S}
\label{stanford_nebula}

\noindent
We show qualitative depth and uncertainty predictions on Stanford
2D-3D-S. The examples illustrate spherical RGB point samples, predicted
and ground-truth depths, and the corresponding aleatoric and epistemic
uncertainty estimates.

\begin{nebulacenteredfigure}
\begin{nebulaqualtable}

\includegraphics[width=\nebulaqualwidth,page=127]{panels3.pdf} &
\includegraphics[width=\nebulaqualwidth,page=128]{panels2.pdf} &
\includegraphics[width=\nebulaqualwidth,page=127]{panels6.pdf} &
\includegraphics[width=\nebulaqualwidth,page=127]{panels5.pdf} &
\includegraphics[width=\nebulaqualwidth,page=127]{panels4.pdf} &
\includegraphics[width=\nebulaqualwidth,page=128]{panels1.pdf} &
\includegraphics[width=\nebulaqualwidth,page=127]{panels2.pdf} &
\includegraphics[width=\nebulaqualwidth,page=127]{panels1.pdf}\\[\nebulaqualrowgap]
\includegraphics[width=\nebulaqualwidth,page=119]{panels3.pdf} &
\includegraphics[width=\nebulaqualwidth,page=120]{panels2.pdf} &
\includegraphics[width=\nebulaqualwidth,page=119]{panels6.pdf} &
\includegraphics[width=\nebulaqualwidth,page=119]{panels5.pdf} &
\includegraphics[width=\nebulaqualwidth,page=119]{panels4.pdf} &
\includegraphics[width=\nebulaqualwidth,page=120]{panels1.pdf} &
\includegraphics[width=\nebulaqualwidth,page=119]{panels2.pdf} &
\includegraphics[width=\nebulaqualwidth,page=119]{panels1.pdf}\\[\nebulaqualrowgap]
\includegraphics[width=\nebulaqualwidth,page=114]{panels1.pdf} &
\includegraphics[width=\nebulaqualwidth,page=114]{panels6.pdf} &
\includegraphics[width=\nebulaqualwidth,page=114]{panels4.pdf} &
\includegraphics[width=\nebulaqualwidth,page=114]{panels3.pdf} &
\includegraphics[width=\nebulaqualwidth,page=114]{panels2.pdf} &
\includegraphics[width=\nebulaqualwidth,page=114]{panels5.pdf} &
\includegraphics[width=\nebulaqualwidth,page=113]{panels6.pdf} &
\includegraphics[width=\nebulaqualwidth,page=113]{panels5.pdf}\\[\nebulaqualrowgap]
\includegraphics[width=\nebulaqualwidth,page=123]{panels3.pdf} &
\includegraphics[width=\nebulaqualwidth,page=124]{panels2.pdf} &
\includegraphics[width=\nebulaqualwidth,page=123]{panels6.pdf} &
\includegraphics[width=\nebulaqualwidth,page=123]{panels5.pdf} &
\includegraphics[width=\nebulaqualwidth,page=123]{panels4.pdf} &
\includegraphics[width=\nebulaqualwidth,page=124]{panels1.pdf} &
\includegraphics[width=\nebulaqualwidth,page=123]{panels2.pdf} &
\includegraphics[width=\nebulaqualwidth,page=123]{panels1.pdf}\\[\nebulaqualrowgap]
\includegraphics[width=\nebulaqualwidth,page=124]{panels5.pdf} &
\includegraphics[width=\nebulaqualwidth,page=125]{panels4.pdf} &
\includegraphics[width=\nebulaqualwidth,page=125]{panels2.pdf} &
\includegraphics[width=\nebulaqualwidth,page=125]{panels1.pdf} &
\includegraphics[width=\nebulaqualwidth,page=124]{panels6.pdf} &
\includegraphics[width=\nebulaqualwidth,page=125]{panels3.pdf} &
\includegraphics[width=\nebulaqualwidth,page=124]{panels4.pdf} &
\includegraphics[width=\nebulaqualwidth,page=124]{panels3.pdf}\\[\nebulaqualrowgap]
\includegraphics[width=\nebulaqualwidth,page=118]{panels1.pdf} &
\includegraphics[width=\nebulaqualwidth,page=118]{panels6.pdf} &
\includegraphics[width=\nebulaqualwidth,page=118]{panels4.pdf} &
\includegraphics[width=\nebulaqualwidth,page=118]{panels3.pdf} &
\includegraphics[width=\nebulaqualwidth,page=118]{panels2.pdf} &
\includegraphics[width=\nebulaqualwidth,page=118]{panels5.pdf} &
\includegraphics[width=\nebulaqualwidth,page=117]{panels6.pdf} &
\includegraphics[width=\nebulaqualwidth,page=117]{panels5.pdf}\\[\nebulaqualrowgap]
\includegraphics[width=\nebulaqualwidth,page=122]{panels1.pdf} &
\includegraphics[width=\nebulaqualwidth,page=122]{panels6.pdf} &
\includegraphics[width=\nebulaqualwidth,page=122]{panels4.pdf} &
\includegraphics[width=\nebulaqualwidth,page=122]{panels3.pdf} &
\includegraphics[width=\nebulaqualwidth,page=122]{panels2.pdf} &
\includegraphics[width=\nebulaqualwidth,page=122]{panels5.pdf} &
\includegraphics[width=\nebulaqualwidth,page=121]{panels6.pdf} &
\includegraphics[width=\nebulaqualwidth,page=121]{panels5.pdf}\\[\nebulaqualrowgap]
\includegraphics[width=\nebulaqualwidth,page=110]{panels1.pdf} &
\includegraphics[width=\nebulaqualwidth,page=110]{panels6.pdf} &
\includegraphics[width=\nebulaqualwidth,page=110]{panels4.pdf} &
\includegraphics[width=\nebulaqualwidth,page=110]{panels3.pdf} &
\includegraphics[width=\nebulaqualwidth,page=110]{panels2.pdf} &
\includegraphics[width=\nebulaqualwidth,page=110]{panels5.pdf} &
\includegraphics[width=\nebulaqualwidth,page=109]{panels6.pdf} &
\includegraphics[width=\nebulaqualwidth,page=109]{panels5.pdf}\\[\nebulaqualrowgap]
\includegraphics[width=\nebulaqualwidth,page=111]{panels3.pdf} &
\includegraphics[width=\nebulaqualwidth,page=112]{panels2.pdf} &
\includegraphics[width=\nebulaqualwidth,page=111]{panels6.pdf} &
\includegraphics[width=\nebulaqualwidth,page=111]{panels5.pdf} &
\includegraphics[width=\nebulaqualwidth,page=111]{panels4.pdf} &
\includegraphics[width=\nebulaqualwidth,page=112]{panels1.pdf} &
\includegraphics[width=\nebulaqualwidth,page=111]{panels2.pdf} &
\includegraphics[width=\nebulaqualwidth,page=111]{panels1.pdf}\\[\nebulaqualrowgap]
\includegraphics[width=\nebulaqualwidth,page=128]{panels5.pdf} &
\includegraphics[width=\nebulaqualwidth,page=129]{panels4.pdf} &
\includegraphics[width=\nebulaqualwidth,page=129]{panels2.pdf} &
\includegraphics[width=\nebulaqualwidth,page=129]{panels1.pdf} &
\includegraphics[width=\nebulaqualwidth,page=128]{panels6.pdf} &
\includegraphics[width=\nebulaqualwidth,page=129]{panels3.pdf} &
\includegraphics[width=\nebulaqualwidth,page=128]{panels4.pdf} &
\includegraphics[width=\nebulaqualwidth,page=128]{panels3.pdf}\\[\nebulaqualrowgap]
\includegraphics[width=\nebulaqualwidth,page=126]{panels1.pdf} &
\includegraphics[width=\nebulaqualwidth,page=126]{panels6.pdf} &
\includegraphics[width=\nebulaqualwidth,page=126]{panels4.pdf} &
\includegraphics[width=\nebulaqualwidth,page=126]{panels3.pdf} &
\includegraphics[width=\nebulaqualwidth,page=126]{panels2.pdf} &
\includegraphics[width=\nebulaqualwidth,page=126]{panels5.pdf} &
\includegraphics[width=\nebulaqualwidth,page=125]{panels6.pdf} &
\includegraphics[width=\nebulaqualwidth,page=125]{panels5.pdf}\\[\nebulaqualrowgap]
\includegraphics[width=\nebulaqualwidth,page=115]{panels3.pdf} &
\includegraphics[width=\nebulaqualwidth,page=116]{panels2.pdf} &
\includegraphics[width=\nebulaqualwidth,page=115]{panels6.pdf} &
\includegraphics[width=\nebulaqualwidth,page=115]{panels5.pdf} &
\includegraphics[width=\nebulaqualwidth,page=115]{panels4.pdf} &
\includegraphics[width=\nebulaqualwidth,page=116]{panels1.pdf} &
\includegraphics[width=\nebulaqualwidth,page=115]{panels2.pdf} &
\includegraphics[width=\nebulaqualwidth,page=115]{panels1.pdf}\\[\nebulaqualrowgap]
\includegraphics[width=\nebulaqualwidth,page=131]{panels3.pdf} &
\includegraphics[width=\nebulaqualwidth,page=132]{panels2.pdf} &
\includegraphics[width=\nebulaqualwidth,page=131]{panels6.pdf} &
\includegraphics[width=\nebulaqualwidth,page=131]{panels5.pdf} &
\includegraphics[width=\nebulaqualwidth,page=131]{panels4.pdf} &
\includegraphics[width=\nebulaqualwidth,page=132]{panels1.pdf} &
\includegraphics[width=\nebulaqualwidth,page=131]{panels2.pdf} &
\includegraphics[width=\nebulaqualwidth,page=131]{panels1.pdf}\\[\nebulaqualrowgap]
\includegraphics[width=\nebulaqualwidth,page=132]{panels5.pdf} &
\includegraphics[width=\nebulaqualwidth,page=133]{panels4.pdf} &
\includegraphics[width=\nebulaqualwidth,page=133]{panels2.pdf} &
\includegraphics[width=\nebulaqualwidth,page=133]{panels1.pdf} &
\includegraphics[width=\nebulaqualwidth,page=132]{panels6.pdf} &
\includegraphics[width=\nebulaqualwidth,page=133]{panels3.pdf} &
\includegraphics[width=\nebulaqualwidth,page=132]{panels4.pdf} &
\includegraphics[width=\nebulaqualwidth,page=132]{panels3.pdf}\\[\nebulaqualrowgap]
\includegraphics[width=\nebulaqualwidth,page=112]{panels5.pdf} &
\includegraphics[width=\nebulaqualwidth,page=113]{panels4.pdf} &
\includegraphics[width=\nebulaqualwidth,page=113]{panels2.pdf} &
\includegraphics[width=\nebulaqualwidth,page=113]{panels1.pdf} &
\includegraphics[width=\nebulaqualwidth,page=112]{panels6.pdf} &
\includegraphics[width=\nebulaqualwidth,page=113]{panels3.pdf} &
\includegraphics[width=\nebulaqualwidth,page=112]{panels4.pdf} &
\includegraphics[width=\nebulaqualwidth,page=112]{panels3.pdf}\\[\nebulaqualrowgap]
\includegraphics[width=\nebulaqualwidth,page=120]{panels5.pdf} &
\includegraphics[width=\nebulaqualwidth,page=121]{panels4.pdf} &
\includegraphics[width=\nebulaqualwidth,page=121]{panels2.pdf} &
\includegraphics[width=\nebulaqualwidth,page=121]{panels1.pdf} &
\includegraphics[width=\nebulaqualwidth,page=120]{panels6.pdf} &
\includegraphics[width=\nebulaqualwidth,page=121]{panels3.pdf} &
\includegraphics[width=\nebulaqualwidth,page=120]{panels4.pdf} &
\includegraphics[width=\nebulaqualwidth,page=120]{panels3.pdf}\\[\nebulaqualrowgap]
\includegraphics[width=\nebulaqualwidth,page=130]{panels1.pdf} &
\includegraphics[width=\nebulaqualwidth,page=130]{panels6.pdf} &
\includegraphics[width=\nebulaqualwidth,page=130]{panels4.pdf} &
\includegraphics[width=\nebulaqualwidth,page=130]{panels3.pdf} &
\includegraphics[width=\nebulaqualwidth,page=130]{panels2.pdf} &
\includegraphics[width=\nebulaqualwidth,page=130]{panels5.pdf} &
\includegraphics[width=\nebulaqualwidth,page=129]{panels6.pdf} &
\includegraphics[width=\nebulaqualwidth,page=129]{panels5.pdf}\\[\nebulaqualrowgap]
\includegraphics[width=\nebulaqualwidth,page=116]{panels5.pdf} &
\includegraphics[width=\nebulaqualwidth,page=117]{panels4.pdf} &
\includegraphics[width=\nebulaqualwidth,page=117]{panels2.pdf} &
\includegraphics[width=\nebulaqualwidth,page=117]{panels1.pdf} &
\includegraphics[width=\nebulaqualwidth,page=116]{panels6.pdf} &
\includegraphics[width=\nebulaqualwidth,page=117]{panels3.pdf} &
\includegraphics[width=\nebulaqualwidth,page=116]{panels4.pdf} &
\includegraphics[width=\nebulaqualwidth,page=116]{panels3.pdf}\\[\nebulaqualrowgap]

\end{nebulaqualtable}
\end{nebulacenteredfigure}

% ======================================================================
% MATTERPORT3D
% ======================================================================

\clearpage

\subsection{\nebula on Matterport3D}
\label{matterport_nebula}

\noindent
We present qualitative depth and uncertainty predictions on
Matterport3D. The examples show predictions across diverse indoor
environments, comparing point-level depth estimates with ground truth
and their interpolated ERP representations.

\begin{nebulacenteredfigure}
\begin{nebulaqualtable}

\includegraphics[width=\nebulaqualwidth,page=76]{panels5.pdf} &
\includegraphics[width=\nebulaqualwidth,page=77]{panels4.pdf} &
\includegraphics[width=\nebulaqualwidth,page=77]{panels2.pdf} &
\includegraphics[width=\nebulaqualwidth,page=77]{panels1.pdf} &
\includegraphics[width=\nebulaqualwidth,page=76]{panels6.pdf} &
\includegraphics[width=\nebulaqualwidth,page=77]{panels3.pdf} &
\includegraphics[width=\nebulaqualwidth,page=76]{panels4.pdf} &
\includegraphics[width=\nebulaqualwidth,page=76]{panels3.pdf}\\[\nebulaqualrowgap]
\includegraphics[width=\nebulaqualwidth,page=62]{panels1.pdf} &
\includegraphics[width=\nebulaqualwidth,page=62]{panels6.pdf} &
\includegraphics[width=\nebulaqualwidth,page=62]{panels4.pdf} &
\includegraphics[width=\nebulaqualwidth,page=62]{panels3.pdf} &
\includegraphics[width=\nebulaqualwidth,page=62]{panels2.pdf} &
\includegraphics[width=\nebulaqualwidth,page=62]{panels5.pdf} &
\includegraphics[width=\nebulaqualwidth,page=61]{panels6.pdf} &
\includegraphics[width=\nebulaqualwidth,page=61]{panels5.pdf}\\[\nebulaqualrowgap]
\includegraphics[width=\nebulaqualwidth,page=72]{panels5.pdf} &
\includegraphics[width=\nebulaqualwidth,page=73]{panels4.pdf} &
\includegraphics[width=\nebulaqualwidth,page=73]{panels2.pdf} &
\includegraphics[width=\nebulaqualwidth,page=73]{panels1.pdf} &
\includegraphics[width=\nebulaqualwidth,page=72]{panels6.pdf} &
\includegraphics[width=\nebulaqualwidth,page=73]{panels3.pdf} &
\includegraphics[width=\nebulaqualwidth,page=72]{panels4.pdf} &
\includegraphics[width=\nebulaqualwidth,page=72]{panels3.pdf}\\[\nebulaqualrowgap]
\includegraphics[width=\nebulaqualwidth,page=84]{panels5.pdf} &
\includegraphics[width=\nebulaqualwidth,page=85]{panels4.pdf} &
\includegraphics[width=\nebulaqualwidth,page=85]{panels2.pdf} &
\includegraphics[width=\nebulaqualwidth,page=85]{panels1.pdf} &
\includegraphics[width=\nebulaqualwidth,page=84]{panels6.pdf} &
\includegraphics[width=\nebulaqualwidth,page=85]{panels3.pdf} &
\includegraphics[width=\nebulaqualwidth,page=84]{panels4.pdf} &
\includegraphics[width=\nebulaqualwidth,page=84]{panels3.pdf}\\[\nebulaqualrowgap]
\includegraphics[width=\nebulaqualwidth,page=80]{panels5.pdf} &
\includegraphics[width=\nebulaqualwidth,page=81]{panels4.pdf} &
\includegraphics[width=\nebulaqualwidth,page=81]{panels2.pdf} &
\includegraphics[width=\nebulaqualwidth,page=81]{panels1.pdf} &
\includegraphics[width=\nebulaqualwidth,page=80]{panels6.pdf} &
\includegraphics[width=\nebulaqualwidth,page=81]{panels3.pdf} &
\includegraphics[width=\nebulaqualwidth,page=80]{panels4.pdf} &
\includegraphics[width=\nebulaqualwidth,page=80]{panels3.pdf}\\[\nebulaqualrowgap]
\includegraphics[width=\nebulaqualwidth,page=63]{panels3.pdf} &
\includegraphics[width=\nebulaqualwidth,page=64]{panels2.pdf} &
\includegraphics[width=\nebulaqualwidth,page=63]{panels6.pdf} &
\includegraphics[width=\nebulaqualwidth,page=63]{panels5.pdf} &
\includegraphics[width=\nebulaqualwidth,page=63]{panels4.pdf} &
\includegraphics[width=\nebulaqualwidth,page=64]{panels1.pdf} &
\includegraphics[width=\nebulaqualwidth,page=63]{panels2.pdf} &
\includegraphics[width=\nebulaqualwidth,page=63]{panels1.pdf}\\[\nebulaqualrowgap]
\includegraphics[width=\nebulaqualwidth,page=79]{panels3.pdf} &
\includegraphics[width=\nebulaqualwidth,page=80]{panels2.pdf} &
\includegraphics[width=\nebulaqualwidth,page=79]{panels6.pdf} &
\includegraphics[width=\nebulaqualwidth,page=79]{panels5.pdf} &
\includegraphics[width=\nebulaqualwidth,page=79]{panels4.pdf} &
\includegraphics[width=\nebulaqualwidth,page=80]{panels1.pdf} &
\includegraphics[width=\nebulaqualwidth,page=79]{panels2.pdf} &
\includegraphics[width=\nebulaqualwidth,page=79]{panels1.pdf}\\[\nebulaqualrowgap]
\includegraphics[width=\nebulaqualwidth,page=75]{panels3.pdf} &
\includegraphics[width=\nebulaqualwidth,page=76]{panels2.pdf} &
\includegraphics[width=\nebulaqualwidth,page=75]{panels6.pdf} &
\includegraphics[width=\nebulaqualwidth,page=75]{panels5.pdf} &
\includegraphics[width=\nebulaqualwidth,page=75]{panels4.pdf} &
\includegraphics[width=\nebulaqualwidth,page=76]{panels1.pdf} &
\includegraphics[width=\nebulaqualwidth,page=75]{panels2.pdf} &
\includegraphics[width=\nebulaqualwidth,page=75]{panels1.pdf}\\[\nebulaqualrowgap]
\includegraphics[width=\nebulaqualwidth,page=74]{panels1.pdf} &
\includegraphics[width=\nebulaqualwidth,page=74]{panels6.pdf} &
\includegraphics[width=\nebulaqualwidth,page=74]{panels4.pdf} &
\includegraphics[width=\nebulaqualwidth,page=74]{panels3.pdf} &
\includegraphics[width=\nebulaqualwidth,page=74]{panels2.pdf} &
\includegraphics[width=\nebulaqualwidth,page=74]{panels5.pdf} &
\includegraphics[width=\nebulaqualwidth,page=73]{panels6.pdf} &
\includegraphics[width=\nebulaqualwidth,page=73]{panels5.pdf}\\[\nebulaqualrowgap]
\includegraphics[width=\nebulaqualwidth,page=70]{panels1.pdf} &
\includegraphics[width=\nebulaqualwidth,page=70]{panels6.pdf} &
\includegraphics[width=\nebulaqualwidth,page=70]{panels4.pdf} &
\includegraphics[width=\nebulaqualwidth,page=70]{panels3.pdf} &
\includegraphics[width=\nebulaqualwidth,page=70]{panels2.pdf} &
\includegraphics[width=\nebulaqualwidth,page=70]{panels5.pdf} &
\includegraphics[width=\nebulaqualwidth,page=69]{panels6.pdf} &
\includegraphics[width=\nebulaqualwidth,page=69]{panels5.pdf}\\[\nebulaqualrowgap]
\includegraphics[width=\nebulaqualwidth,page=66]{panels1.pdf} &
\includegraphics[width=\nebulaqualwidth,page=66]{panels6.pdf} &
\includegraphics[width=\nebulaqualwidth,page=66]{panels4.pdf} &
\includegraphics[width=\nebulaqualwidth,page=66]{panels3.pdf} &
\includegraphics[width=\nebulaqualwidth,page=66]{panels2.pdf} &
\includegraphics[width=\nebulaqualwidth,page=66]{panels5.pdf} &
\includegraphics[width=\nebulaqualwidth,page=65]{panels6.pdf} &
\includegraphics[width=\nebulaqualwidth,page=65]{panels5.pdf}\\[\nebulaqualrowgap]
\includegraphics[width=\nebulaqualwidth,page=82]{panels1.pdf} &
\includegraphics[width=\nebulaqualwidth,page=82]{panels6.pdf} &
\includegraphics[width=\nebulaqualwidth,page=82]{panels4.pdf} &
\includegraphics[width=\nebulaqualwidth,page=82]{panels3.pdf} &
\includegraphics[width=\nebulaqualwidth,page=82]{panels2.pdf} &
\includegraphics[width=\nebulaqualwidth,page=82]{panels5.pdf} &
\includegraphics[width=\nebulaqualwidth,page=81]{panels6.pdf} &
\includegraphics[width=\nebulaqualwidth,page=81]{panels5.pdf}\\[\nebulaqualrowgap]
\includegraphics[width=\nebulaqualwidth,page=78]{panels1.pdf} &
\includegraphics[width=\nebulaqualwidth,page=78]{panels6.pdf} &
\includegraphics[width=\nebulaqualwidth,page=78]{panels4.pdf} &
\includegraphics[width=\nebulaqualwidth,page=78]{panels3.pdf} &
\includegraphics[width=\nebulaqualwidth,page=78]{panels2.pdf} &
\includegraphics[width=\nebulaqualwidth,page=78]{panels5.pdf} &
\includegraphics[width=\nebulaqualwidth,page=77]{panels6.pdf} &
\includegraphics[width=\nebulaqualwidth,page=77]{panels5.pdf}\\[\nebulaqualrowgap]
\includegraphics[width=\nebulaqualwidth,page=67]{panels3.pdf} &
\includegraphics[width=\nebulaqualwidth,page=68]{panels2.pdf} &
\includegraphics[width=\nebulaqualwidth,page=67]{panels6.pdf} &
\includegraphics[width=\nebulaqualwidth,page=67]{panels5.pdf} &
\includegraphics[width=\nebulaqualwidth,page=67]{panels4.pdf} &
\includegraphics[width=\nebulaqualwidth,page=68]{panels1.pdf} &
\includegraphics[width=\nebulaqualwidth,page=67]{panels2.pdf} &
\includegraphics[width=\nebulaqualwidth,page=67]{panels1.pdf}\\[\nebulaqualrowgap]
\includegraphics[width=\nebulaqualwidth,page=68]{panels5.pdf} &
\includegraphics[width=\nebulaqualwidth,page=69]{panels4.pdf} &
\includegraphics[width=\nebulaqualwidth,page=69]{panels2.pdf} &
\includegraphics[width=\nebulaqualwidth,page=69]{panels1.pdf} &
\includegraphics[width=\nebulaqualwidth,page=68]{panels6.pdf} &
\includegraphics[width=\nebulaqualwidth,page=69]{panels3.pdf} &
\includegraphics[width=\nebulaqualwidth,page=68]{panels4.pdf} &
\includegraphics[width=\nebulaqualwidth,page=68]{panels3.pdf}\\[\nebulaqualrowgap]
\includegraphics[width=\nebulaqualwidth,page=71]{panels3.pdf} &
\includegraphics[width=\nebulaqualwidth,page=72]{panels2.pdf} &
\includegraphics[width=\nebulaqualwidth,page=71]{panels6.pdf} &
\includegraphics[width=\nebulaqualwidth,page=71]{panels5.pdf} &
\includegraphics[width=\nebulaqualwidth,page=71]{panels4.pdf} &
\includegraphics[width=\nebulaqualwidth,page=72]{panels1.pdf} &
\includegraphics[width=\nebulaqualwidth,page=71]{panels2.pdf} &
\includegraphics[width=\nebulaqualwidth,page=71]{panels1.pdf}\\[\nebulaqualrowgap]
\includegraphics[width=\nebulaqualwidth,page=64]{panels5.pdf} &
\includegraphics[width=\nebulaqualwidth,page=65]{panels4.pdf} &
\includegraphics[width=\nebulaqualwidth,page=65]{panels2.pdf} &
\includegraphics[width=\nebulaqualwidth,page=65]{panels1.pdf} &
\includegraphics[width=\nebulaqualwidth,page=64]{panels6.pdf} &
\includegraphics[width=\nebulaqualwidth,page=65]{panels3.pdf} &
\includegraphics[width=\nebulaqualwidth,page=64]{panels4.pdf} &
\includegraphics[width=\nebulaqualwidth,page=64]{panels3.pdf}\\[\nebulaqualrowgap]
\includegraphics[width=\nebulaqualwidth,page=83]{panels3.pdf} &
\includegraphics[width=\nebulaqualwidth,page=84]{panels2.pdf} &
\includegraphics[width=\nebulaqualwidth,page=83]{panels6.pdf} &
\includegraphics[width=\nebulaqualwidth,page=83]{panels5.pdf} &
\includegraphics[width=\nebulaqualwidth,page=83]{panels4.pdf} &
\includegraphics[width=\nebulaqualwidth,page=84]{panels1.pdf} &
\includegraphics[width=\nebulaqualwidth,page=83]{panels2.pdf} &
\includegraphics[width=\nebulaqualwidth,page=83]{panels1.pdf}\\[\nebulaqualrowgap]

\end{nebulaqualtable}
\end{nebulacenteredfigure}

% ======================================================================
% STRUCTURED3D
% ======================================================================

\clearpage

\subsection{\nebula on Structured3D}
\label{structured_nebula}

\noindent
We provide qualitative depth and uncertainty predictions on
Structured3D. The examples illustrate predicted indoor scene geometry
and spatially resolved uncertainty under different lighting conditions.

\begin{nebulacenteredfigure}
\begin{nebulaqualtable}

\includegraphics[width=\nebulaqualwidth,page=96]{panels5.pdf} &
\includegraphics[width=\nebulaqualwidth,page=97]{panels4.pdf} &
\includegraphics[width=\nebulaqualwidth,page=97]{panels2.pdf} &
\includegraphics[width=\nebulaqualwidth,page=97]{panels1.pdf} &
\includegraphics[width=\nebulaqualwidth,page=96]{panels6.pdf} &
\includegraphics[width=\nebulaqualwidth,page=97]{panels3.pdf} &
\includegraphics[width=\nebulaqualwidth,page=96]{panels4.pdf} &
\includegraphics[width=\nebulaqualwidth,page=96]{panels3.pdf}\\[\nebulaqualrowgap]
\includegraphics[width=\nebulaqualwidth,page=106]{panels1.pdf} &
\includegraphics[width=\nebulaqualwidth,page=106]{panels6.pdf} &
\includegraphics[width=\nebulaqualwidth,page=106]{panels4.pdf} &
\includegraphics[width=\nebulaqualwidth,page=106]{panels3.pdf} &
\includegraphics[width=\nebulaqualwidth,page=106]{panels2.pdf} &
\includegraphics[width=\nebulaqualwidth,page=106]{panels5.pdf} &
\includegraphics[width=\nebulaqualwidth,page=105]{panels6.pdf} &
\includegraphics[width=\nebulaqualwidth,page=105]{panels5.pdf}\\[\nebulaqualrowgap]
\includegraphics[width=\nebulaqualwidth,page=108]{panels5.pdf} &
\includegraphics[width=\nebulaqualwidth,page=109]{panels4.pdf} &
\includegraphics[width=\nebulaqualwidth,page=109]{panels2.pdf} &
\includegraphics[width=\nebulaqualwidth,page=109]{panels1.pdf} &
\includegraphics[width=\nebulaqualwidth,page=108]{panels6.pdf} &
\includegraphics[width=\nebulaqualwidth,page=109]{panels3.pdf} &
\includegraphics[width=\nebulaqualwidth,page=108]{panels4.pdf} &
\includegraphics[width=\nebulaqualwidth,page=108]{panels3.pdf}\\[\nebulaqualrowgap]
\includegraphics[width=\nebulaqualwidth,page=90]{panels1.pdf} &
\includegraphics[width=\nebulaqualwidth,page=90]{panels6.pdf} &
\includegraphics[width=\nebulaqualwidth,page=90]{panels4.pdf} &
\includegraphics[width=\nebulaqualwidth,page=90]{panels3.pdf} &
\includegraphics[width=\nebulaqualwidth,page=90]{panels2.pdf} &
\includegraphics[width=\nebulaqualwidth,page=90]{panels5.pdf} &
\includegraphics[width=\nebulaqualwidth,page=89]{panels6.pdf} &
\includegraphics[width=\nebulaqualwidth,page=89]{panels5.pdf}\\[\nebulaqualrowgap]
\includegraphics[width=\nebulaqualwidth,page=86]{panels1.pdf} &
\includegraphics[width=\nebulaqualwidth,page=86]{panels6.pdf} &
\includegraphics[width=\nebulaqualwidth,page=86]{panels4.pdf} &
\includegraphics[width=\nebulaqualwidth,page=86]{panels3.pdf} &
\includegraphics[width=\nebulaqualwidth,page=86]{panels2.pdf} &
\includegraphics[width=\nebulaqualwidth,page=86]{panels5.pdf} &
\includegraphics[width=\nebulaqualwidth,page=85]{panels6.pdf} &
\includegraphics[width=\nebulaqualwidth,page=85]{panels5.pdf}\\[\nebulaqualrowgap]
\includegraphics[width=\nebulaqualwidth,page=98]{panels1.pdf} &
\includegraphics[width=\nebulaqualwidth,page=98]{panels6.pdf} &
\includegraphics[width=\nebulaqualwidth,page=98]{panels4.pdf} &
\includegraphics[width=\nebulaqualwidth,page=98]{panels3.pdf} &
\includegraphics[width=\nebulaqualwidth,page=98]{panels2.pdf} &
\includegraphics[width=\nebulaqualwidth,page=98]{panels5.pdf} &
\includegraphics[width=\nebulaqualwidth,page=97]{panels6.pdf} &
\includegraphics[width=\nebulaqualwidth,page=97]{panels5.pdf}\\[\nebulaqualrowgap]
\includegraphics[width=\nebulaqualwidth,page=91]{panels3.pdf} &
\includegraphics[width=\nebulaqualwidth,page=92]{panels2.pdf} &
\includegraphics[width=\nebulaqualwidth,page=91]{panels6.pdf} &
\includegraphics[width=\nebulaqualwidth,page=91]{panels5.pdf} &
\includegraphics[width=\nebulaqualwidth,page=91]{panels4.pdf} &
\includegraphics[width=\nebulaqualwidth,page=92]{panels1.pdf} &
\includegraphics[width=\nebulaqualwidth,page=91]{panels2.pdf} &
\includegraphics[width=\nebulaqualwidth,page=91]{panels1.pdf}\\[\nebulaqualrowgap]
\includegraphics[width=\nebulaqualwidth,page=88]{panels5.pdf} &
\includegraphics[width=\nebulaqualwidth,page=89]{panels4.pdf} &
\includegraphics[width=\nebulaqualwidth,page=89]{panels2.pdf} &
\includegraphics[width=\nebulaqualwidth,page=89]{panels1.pdf} &
\includegraphics[width=\nebulaqualwidth,page=88]{panels6.pdf} &
\includegraphics[width=\nebulaqualwidth,page=89]{panels3.pdf} &
\includegraphics[width=\nebulaqualwidth,page=88]{panels4.pdf} &
\includegraphics[width=\nebulaqualwidth,page=88]{panels3.pdf}\\[\nebulaqualrowgap]
\includegraphics[width=\nebulaqualwidth,page=95]{panels3.pdf} &
\includegraphics[width=\nebulaqualwidth,page=96]{panels2.pdf} &
\includegraphics[width=\nebulaqualwidth,page=95]{panels6.pdf} &
\includegraphics[width=\nebulaqualwidth,page=95]{panels5.pdf} &
\includegraphics[width=\nebulaqualwidth,page=95]{panels4.pdf} &
\includegraphics[width=\nebulaqualwidth,page=96]{panels1.pdf} &
\includegraphics[width=\nebulaqualwidth,page=95]{panels2.pdf} &
\includegraphics[width=\nebulaqualwidth,page=95]{panels1.pdf}\\[\nebulaqualrowgap]
\includegraphics[width=\nebulaqualwidth,page=99]{panels3.pdf} &
\includegraphics[width=\nebulaqualwidth,page=100]{panels2.pdf} &
\includegraphics[width=\nebulaqualwidth,page=99]{panels6.pdf} &
\includegraphics[width=\nebulaqualwidth,page=99]{panels5.pdf} &
\includegraphics[width=\nebulaqualwidth,page=99]{panels4.pdf} &
\includegraphics[width=\nebulaqualwidth,page=100]{panels1.pdf} &
\includegraphics[width=\nebulaqualwidth,page=99]{panels2.pdf} &
\includegraphics[width=\nebulaqualwidth,page=99]{panels1.pdf}\\[\nebulaqualrowgap]
\includegraphics[width=\nebulaqualwidth,page=102]{panels1.pdf} &
\includegraphics[width=\nebulaqualwidth,page=102]{panels6.pdf} &
\includegraphics[width=\nebulaqualwidth,page=102]{panels4.pdf} &
\includegraphics[width=\nebulaqualwidth,page=102]{panels3.pdf} &
\includegraphics[width=\nebulaqualwidth,page=102]{panels2.pdf} &
\includegraphics[width=\nebulaqualwidth,page=102]{panels5.pdf} &
\includegraphics[width=\nebulaqualwidth,page=101]{panels6.pdf} &
\includegraphics[width=\nebulaqualwidth,page=101]{panels5.pdf}\\[\nebulaqualrowgap]
\includegraphics[width=\nebulaqualwidth,page=92]{panels5.pdf} &
\includegraphics[width=\nebulaqualwidth,page=93]{panels4.pdf} &
\includegraphics[width=\nebulaqualwidth,page=93]{panels2.pdf} &
\includegraphics[width=\nebulaqualwidth,page=93]{panels1.pdf} &
\includegraphics[width=\nebulaqualwidth,page=92]{panels6.pdf} &
\includegraphics[width=\nebulaqualwidth,page=93]{panels3.pdf} &
\includegraphics[width=\nebulaqualwidth,page=92]{panels4.pdf} &
\includegraphics[width=\nebulaqualwidth,page=92]{panels3.pdf}\\[\nebulaqualrowgap]
\includegraphics[width=\nebulaqualwidth,page=100]{panels5.pdf} &
\includegraphics[width=\nebulaqualwidth,page=101]{panels4.pdf} &
\includegraphics[width=\nebulaqualwidth,page=101]{panels2.pdf} &
\includegraphics[width=\nebulaqualwidth,page=101]{panels1.pdf} &
\includegraphics[width=\nebulaqualwidth,page=100]{panels6.pdf} &
\includegraphics[width=\nebulaqualwidth,page=101]{panels3.pdf} &
\includegraphics[width=\nebulaqualwidth,page=100]{panels4.pdf} &
\includegraphics[width=\nebulaqualwidth,page=100]{panels3.pdf}\\[\nebulaqualrowgap]
\includegraphics[width=\nebulaqualwidth,page=94]{panels1.pdf} &
\includegraphics[width=\nebulaqualwidth,page=94]{panels6.pdf} &
\includegraphics[width=\nebulaqualwidth,page=94]{panels4.pdf} &
\includegraphics[width=\nebulaqualwidth,page=94]{panels3.pdf} &
\includegraphics[width=\nebulaqualwidth,page=94]{panels2.pdf} &
\includegraphics[width=\nebulaqualwidth,page=94]{panels5.pdf} &
\includegraphics[width=\nebulaqualwidth,page=93]{panels6.pdf} &
\includegraphics[width=\nebulaqualwidth,page=93]{panels5.pdf}\\[\nebulaqualrowgap]
\includegraphics[width=\nebulaqualwidth,page=103]{panels3.pdf} &
\includegraphics[width=\nebulaqualwidth,page=104]{panels2.pdf} &
\includegraphics[width=\nebulaqualwidth,page=103]{panels6.pdf} &
\includegraphics[width=\nebulaqualwidth,page=103]{panels5.pdf} &
\includegraphics[width=\nebulaqualwidth,page=103]{panels4.pdf} &
\includegraphics[width=\nebulaqualwidth,page=104]{panels1.pdf} &
\includegraphics[width=\nebulaqualwidth,page=103]{panels2.pdf} &
\includegraphics[width=\nebulaqualwidth,page=103]{panels1.pdf}\\[\nebulaqualrowgap]
\includegraphics[width=\nebulaqualwidth,page=107]{panels3.pdf} &
\includegraphics[width=\nebulaqualwidth,page=108]{panels2.pdf} &
\includegraphics[width=\nebulaqualwidth,page=107]{panels6.pdf} &
\includegraphics[width=\nebulaqualwidth,page=107]{panels5.pdf} &
\includegraphics[width=\nebulaqualwidth,page=107]{panels4.pdf} &
\includegraphics[width=\nebulaqualwidth,page=108]{panels1.pdf} &
\includegraphics[width=\nebulaqualwidth,page=107]{panels2.pdf} &
\includegraphics[width=\nebulaqualwidth,page=107]{panels1.pdf}\\[\nebulaqualrowgap]
\includegraphics[width=\nebulaqualwidth,page=104]{panels5.pdf} &
\includegraphics[width=\nebulaqualwidth,page=105]{panels4.pdf} &
\includegraphics[width=\nebulaqualwidth,page=105]{panels2.pdf} &
\includegraphics[width=\nebulaqualwidth,page=105]{panels1.pdf} &
\includegraphics[width=\nebulaqualwidth,page=104]{panels6.pdf} &
\includegraphics[width=\nebulaqualwidth,page=105]{panels3.pdf} &
\includegraphics[width=\nebulaqualwidth,page=104]{panels4.pdf} &
\includegraphics[width=\nebulaqualwidth,page=104]{panels3.pdf}\\[\nebulaqualrowgap]
\includegraphics[width=\nebulaqualwidth,page=87]{panels3.pdf} &
\includegraphics[width=\nebulaqualwidth,page=88]{panels2.pdf} &
\includegraphics[width=\nebulaqualwidth,page=87]{panels6.pdf} &
\includegraphics[width=\nebulaqualwidth,page=87]{panels5.pdf} &
\includegraphics[width=\nebulaqualwidth,page=87]{panels4.pdf} &
\includegraphics[width=\nebulaqualwidth,page=88]{panels1.pdf} &
\includegraphics[width=\nebulaqualwidth,page=87]{panels2.pdf} &
\includegraphics[width=\nebulaqualwidth,page=87]{panels1.pdf}\\[\nebulaqualrowgap]

\end{nebulaqualtable}
\end{nebulacenteredfigure}

% ======================================================================
% RESTORE CVPR TWO-COLUMN FORMAT
% ======================================================================

% ======================================================================
% CHALLENGING CASES
% ======================================================================

\clearpage

\subsection{Challenging Cases}
\label{sec:appendix_challenging_cases}

\begin{figure}[!ht]
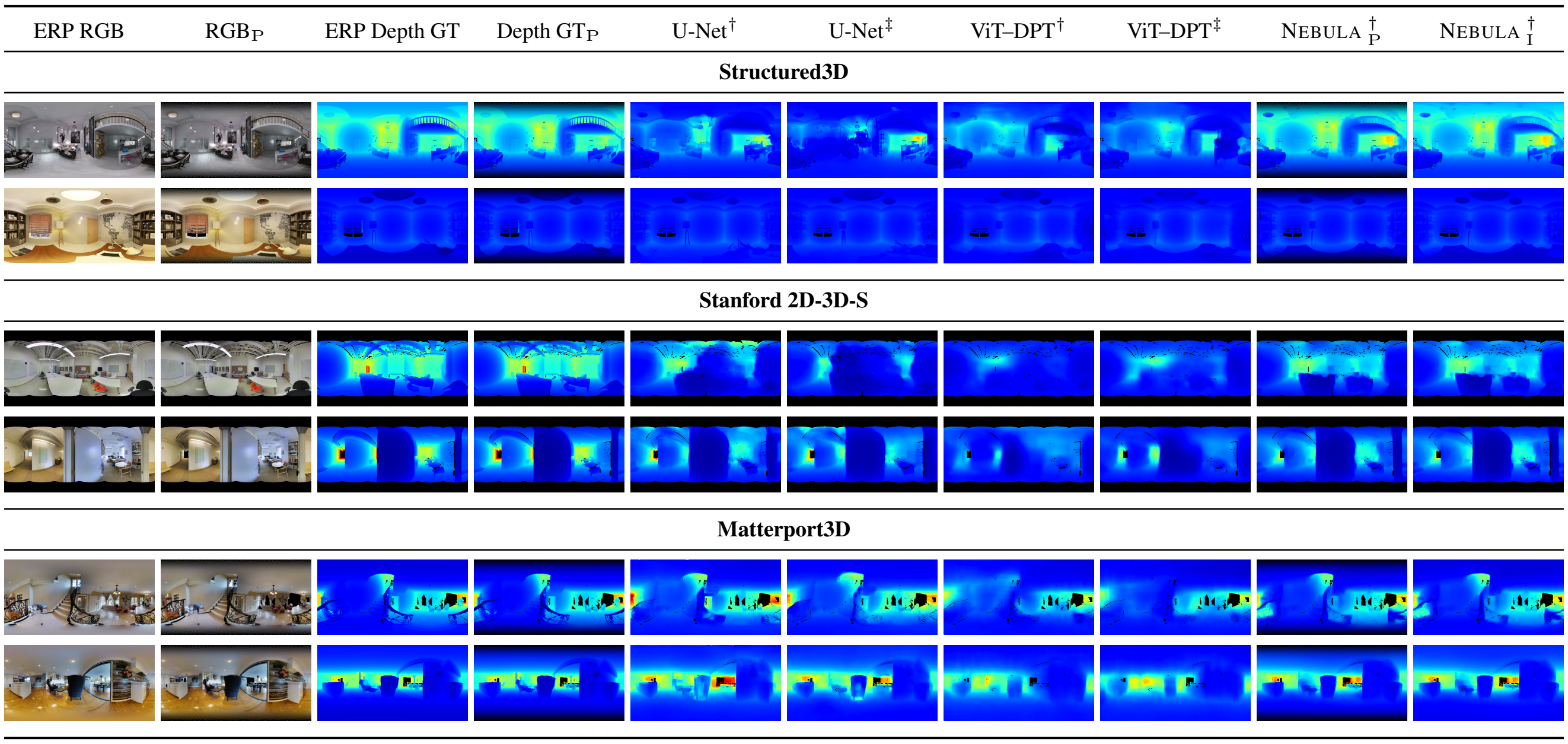

\centering
\begingroup
\setlength{\tabcolsep}{1pt}
\scriptsize
\def\nebulaappcellwidth{0.096\textwidth}
\begin{adjustbox}{max totalsize={\textwidth}{0.82\textheight},center}
\begin{tabular}{@{}*{10}{c}@{}}
\toprule
\shortstack{ERP RGB} & \shortstack{RGB$_{\mathrm P}$} &
\shortstack{ERP Depth GT} & \shortstack{Depth GT$_{\mathrm P}$} &
U-Net$^{\dagger}$ & U-Net$^{\ddagger}$ &
ViT--DPT$^{\dagger}$ & ViT--DPT$^{\ddagger}$ &
\nebula$_{\mathrm P}^{\dagger}$ & \nebula$_{\mathrm I}^{\dagger}$\\
\midrule
\multicolumn{10}{c}{\textbf{Structured3D}}\\
\midrule
\includegraphics[width=\nebulaappcellwidth,page=137]{panels5.pdf} &
\includegraphics[width=\nebulaappcellwidth,page=137]{panels6.pdf} &
\includegraphics[width=\nebulaappcellwidth,page=137]{panels1.pdf} &
\includegraphics[width=\nebulaappcellwidth,page=137]{panels2.pdf} &
\includegraphics[width=\nebulaappcellwidth,page=138]{panels2.pdf} &
\includegraphics[width=\nebulaappcellwidth,page=138]{panels1.pdf} &
\includegraphics[width=\nebulaappcellwidth,page=138]{panels4.pdf} &
\includegraphics[width=\nebulaappcellwidth,page=138]{panels3.pdf} &
\includegraphics[width=\nebulaappcellwidth,page=137]{panels4.pdf} &
\includegraphics[width=\nebulaappcellwidth,page=137]{panels3.pdf}\\[1pt]
\includegraphics[width=\nebulaappcellwidth,page=139]{panels3.pdf} &
\includegraphics[width=\nebulaappcellwidth,page=139]{panels4.pdf} &
\includegraphics[width=\nebulaappcellwidth,page=138]{panels5.pdf} &
\includegraphics[width=\nebulaappcellwidth,page=138]{panels6.pdf} &
\includegraphics[width=\nebulaappcellwidth,page=139]{panels6.pdf} &
\includegraphics[width=\nebulaappcellwidth,page=139]{panels5.pdf} &
\includegraphics[width=\nebulaappcellwidth,page=140]{panels2.pdf} &
\includegraphics[width=\nebulaappcellwidth,page=140]{panels1.pdf} &
\includegraphics[width=\nebulaappcellwidth,page=139]{panels2.pdf} &
\includegraphics[width=\nebulaappcellwidth,page=139]{panels1.pdf}\\[1pt]
\midrule
\multicolumn{10}{c}{\textbf{Stanford 2D-3D-S}}\\
\midrule
\includegraphics[width=\nebulaappcellwidth,page=141]{panels1.pdf} &
\includegraphics[width=\nebulaappcellwidth,page=141]{panels2.pdf} &
\includegraphics[width=\nebulaappcellwidth,page=140]{panels3.pdf} &
\includegraphics[width=\nebulaappcellwidth,page=140]{panels4.pdf} &
\includegraphics[width=\nebulaappcellwidth,page=141]{panels4.pdf} &
\includegraphics[width=\nebulaappcellwidth,page=141]{panels3.pdf} &
\includegraphics[width=\nebulaappcellwidth,page=141]{panels6.pdf} &
\includegraphics[width=\nebulaappcellwidth,page=141]{panels5.pdf} &
\includegraphics[width=\nebulaappcellwidth,page=140]{panels6.pdf} &
\includegraphics[width=\nebulaappcellwidth,page=140]{panels5.pdf}\\[1pt]
\includegraphics[width=\nebulaappcellwidth,page=142]{panels5.pdf} &
\includegraphics[width=\nebulaappcellwidth,page=142]{panels6.pdf} &
\includegraphics[width=\nebulaappcellwidth,page=142]{panels1.pdf} &
\includegraphics[width=\nebulaappcellwidth,page=142]{panels2.pdf} &
\includegraphics[width=\nebulaappcellwidth,page=143]{panels2.pdf} &
\includegraphics[width=\nebulaappcellwidth,page=143]{panels1.pdf} &
\includegraphics[width=\nebulaappcellwidth,page=143]{panels4.pdf} &
\includegraphics[width=\nebulaappcellwidth,page=143]{panels3.pdf} &
\includegraphics[width=\nebulaappcellwidth,page=142]{panels4.pdf} &
\includegraphics[width=\nebulaappcellwidth,page=142]{panels3.pdf}\\[1pt]
\midrule
\multicolumn{10}{c}{\textbf{Matterport3D}}\\
\midrule
\includegraphics[width=\nebulaappcellwidth,page=136]{panels1.pdf} &
\includegraphics[width=\nebulaappcellwidth,page=136]{panels2.pdf} &
\includegraphics[width=\nebulaappcellwidth,page=135]{panels3.pdf} &
\includegraphics[width=\nebulaappcellwidth,page=135]{panels4.pdf} &
\includegraphics[width=\nebulaappcellwidth,page=136]{panels4.pdf} &
\includegraphics[width=\nebulaappcellwidth,page=136]{panels3.pdf} &
\includegraphics[width=\nebulaappcellwidth,page=136]{panels6.pdf} &
\includegraphics[width=\nebulaappcellwidth,page=136]{panels5.pdf} &
\includegraphics[width=\nebulaappcellwidth,page=135]{panels6.pdf} &
\includegraphics[width=\nebulaappcellwidth,page=135]{panels5.pdf}\\[1pt]
\includegraphics[width=\nebulaappcellwidth,page=134]{panels3.pdf} &
\includegraphics[width=\nebulaappcellwidth,page=134]{panels4.pdf} &
\includegraphics[width=\nebulaappcellwidth,page=133]{panels5.pdf} &
\includegraphics[width=\nebulaappcellwidth,page=133]{panels6.pdf} &
\includegraphics[width=\nebulaappcellwidth,page=134]{panels6.pdf} &
\includegraphics[width=\nebulaappcellwidth,page=134]{panels5.pdf} &
\includegraphics[width=\nebulaappcellwidth,page=135]{panels2.pdf} &
\includegraphics[width=\nebulaappcellwidth,page=135]{panels1.pdf} &
\includegraphics[width=\nebulaappcellwidth,page=134]{panels2.pdf} &
\includegraphics[width=\nebulaappcellwidth,page=134]{panels1.pdf}\\[1pt]
\bottomrule
\end{tabular}
\end{adjustbox}
\endgroup
\caption{Examples of challenging depth scenes from Structured3D,
Stanford~2D-3D-S, and Matterport3D. They illustrate remaining local depth and boundary errors alongside comparative scene reconstruction; they do not characterize the frequency
of these errors. $^{\dagger}$ and $^{\ddagger}$ denote Fibonacci- and
ERP-domain depth supervision, respectively. Subscript $\mathrm P$ denotes
canonical Fibonacci points displayed in ERP projection; $\mathrm I$
denotes ERP depth interpolated from the same Fibonacci-supervised
\nebula point predictions. Depth maps share a common 0.1--10\,m color
scale.}
\label{fig:appendix_challenging_cases}
\end{figure}

\noindent
We compare U-Net, ViT--DPT, and \nebula on challenging examples from each dataset in Figure~\ref{fig:appendix_challenging_cases}. These examples highlight \nebula's ability to recover overall scene geometry even in challenging settings. The two \nebula columns show
the Fibonacci-supervised predictions at native point locations (subscript $\mathrm P$) and after interpolation onto the ERP grid (subscript $\mathrm I$).

In Structured3D, \nebula recovers the overall balcony and room structure, although some fine details, such as the balcony railing and furniture boundaries, appear softened. In the first example, the depth of the area beneath the balcony is also overestimated. In Stanford~2D-3D-S, the foreground table depth is underestimated in the conference room, while the distant corridor depth is underestimated in the office example. In Matterport3D, the larger room structure is recovered, with some localized discrepancies around the staircase railing and foreground chair.
Overall, these examples illustrate \nebula's ability to preserve recognizable scene geometry across diverse and challenging environments.

Our Stanford training-data efficiency experiments (Appendix~\ref{sec:appendix_ablation_data_efficiency}) demonstrate consistent improvements in AbsRel as the amount of native supervision increases over the measured range. Large-scale monocular depth studies similarly demonstrate improvements in generalization and fine-grained
detail through data scaling, improved supervision, and increased model capacity
\citep{yang2024depth,yang2024depthv2,cao2025panda,li20252,lin2026depth}. Together, these findings motivate extending \nebula to larger and more diverse panoramic training corpora and investigating increased model capacity as promising directions for further advancing point-native panoramic depth estimation.

\clearpage

\end{document}